\RequirePackage{fix-cm}
\documentclass{article}

\usepackage{liquid_style}
\hypersetup{pdftitle={LFM3 Technical Report}, pdfauthor={Liquid AI}}
\usepackage{liquid_color}
\usepackage{booktabs}
\usepackage{array}
\usepackage{tabularx}
\usepackage{makecell}
\usepackage{float}
\usepackage[section]{placeins}
\usepackage{microtype}
\usepackage{pgfplots}
\pgfplotsset{compat=1.18}
\usepgfplotslibrary{groupplots}
\usetikzlibrary{arrows.meta, positioning, shapes.geometric, fit, backgrounds, calc}

\usetikzlibrary{arrows.meta, positioning, fit, backgrounds, calc, patterns}

\definecolor{embNew}{RGB}{0,121,112}     %
\definecolor{embState}{RGB}{214,120,30}  %
\definecolor{embAlert}{RGB}{196,38,56}   %
\colorlet{embText}{liquidlavender!38}
\colorlet{embInk}{black!78}
\colorlet{embMute}{black!55}
\colorlet{embRule}{black!28}
\colorlet{embC}{liquidlavender!55}       %
\colorlet{embS}{liquidpurple!60}         %
\colorlet{embG}{liquidpurple}            %

\providecommand{\embF}{\fontsize{6.5}{7.6}\selectfont}   %
\providecommand{\embS}{\fontsize{5.8}{6.8}\selectfont}   %

\tikzset{
  emb/.style={font=\sffamily\embF, text=embInk, >={Stealth[length=3.4pt, width=2.8pt]}, line width=0.5pt},
  panel/.style={draw=embRule, rounded corners=2.5pt, fill=black!2},
  paneltitle/.style={font=\sffamily\embS, text=embMute, anchor=south west, inner sep=1pt},
  chip/.style={draw=black!35, rounded corners=1.5pt, fill=embText, inner sep=1.5pt,
               minimum height=0.36cm, align=center, font=\sffamily\embF},
  wchip/.style={chip, fill=white},
  statechip/.style={chip, fill=embState!22, draw=embState!85!black},
  newchip/.style={chip, fill=embNew!12, draw=embNew, dashed},
  outchip/.style={chip, fill=embNew!14, draw=embNew},
  box/.style={draw=black!40, rounded corners=2pt, fill=white, align=center, inner sep=2pt, font=\sffamily\embF},
  newbox/.style={box, draw=embNew, fill=embNew!8, dashed, line width=0.6pt},
  arr/.style={->, draw=black!62},
  ret/.style={->, draw=black!45, dash pattern=on 2.2pt off 1.6pt},
  note/.style={font=\sffamily\embS, text=embMute, align=center, inner sep=1pt},
  scenetag/.style={font=\sffamily\embS, text=white, fill=black, fill opacity=0.55, text opacity=1,
                   anchor=south west, inner sep=1.5pt, rounded corners=1pt},
}

\newcommand{\embScene}[2]{%
  \node[inner sep=0pt, anchor=south west] (scene) at (0,-0.95)
       {\includegraphics[width=2.9cm,height=2.2cm]{#1}};
  \draw[black!45, line width=0.4pt] (scene.south west) rectangle (scene.north east);
  \node[scenetag, anchor=south] at ($(scene.south)+(0,0.06)$) {#2};
  \coordinate (scene-top) at (1.45,1.25);
  \coordinate (scene-bot) at (1.45,-0.95);
  \coordinate (scene-east) at (2.9,0.15);
}

\newcommand{\embSceneTop}[2]{%
  \node[inner sep=0pt, anchor=south west] (scene) at (0,-0.95)
       {\includegraphics[width=2.9cm,height=2.2cm]{#1}};
  \draw[black!45, line width=0.4pt] (scene.south west) rectangle (scene.north east);
  \node[scenetag, anchor=north] at ($(scene.north)+(0,-0.06)$) {#2};
  \coordinate (scene-top) at (1.45,1.25);
  \coordinate (scene-bot) at (1.45,-0.95);
  \coordinate (scene-east) at (2.9,0.15);
}

\newcommand{\embInputPanel}[1]{%
  \draw[panel] (3.35,-0.95) rectangle (5.65,1.25);
  \node[paneltitle] at (3.35,1.27) {#1};
  \draw[arr] (scene-east) -- (3.35,0.15);
}

\newcommand{\embBackbone}[1]{%
  \draw[draw=liquidpurple, line width=0.9pt, rounded corners=3pt, fill=liquidpurple!5] (6.1,-0.95) rectangle (8.9,1.25);
  \node[font=\sffamily\bfseries\fontsize{7.5}{8}\selectfont, text=liquidpurple] at (7.5,1.0) {LFM3-VL-2B};
  \node[note] at (7.5,0.72) {Vision encoder + 24 layers};
  \foreach \t [count=\i from 0] in {C,C,G,C,S,C,G,C,S,C,G,C,S,C,G,C,S,C,G,C,S,C,G,C} {
    \fill[emb\t] ({6.27+0.103*\i},0.0) rectangle ++(0.082,0.5);
  }
  \node[note, anchor=west] at (6.24,-0.2) {\tikz\fill[embC] (0,0) rectangle (0.14,0.14); Conv};
  \node[note, anchor=west] at (7.06,-0.2) {\tikz\fill[embS] (0,0) rectangle (0.14,0.14); SWA};
  \node[note, anchor=west] at (7.88,-0.2) {\tikz\fill[embG] (0,0) rectangle (0.14,0.14); Global};
  \node[font=\sffamily\embS, text=embNew] at (7.5,-0.66) {#1};
  \draw[arr] (5.65,0.15) -- (6.1,0.15);
}

\newcommand{\embLoop}[2]{%
  \draw[ret] (#1) |- (1.45,-1.35) -- (scene-bot);
  \node[note, anchor=north] at (8.2,-1.39) {#2};
}

\newcommand{\base}{LFM3-1.7B-Base}
\newcommand{\lfmtext}{LFM3-1.7B}
\newcommand{\lfmvl}{LFM3-VL-2B}
\newcommand{\lfmaudio}{LFM3-Audio-2B}
\newcommand{\lfmomni}{LFM3-Omni-2B}

\newcommand{\RepoRowURL}[2]{%
  \raisebox{-0.15\height}{\includegraphics[height=1.30em]{#1}}%
  & \href{#2}{\texttt{#2}}\\[-0.05em]
}

\title{LFM3 Technical Report}

\author{
  Liquid AI Team\footnote{Please cite the author as ``Liquid AI (2026)''. See Section~\ref{sec:contributors} (Authors) for the list of contributors.}
}
\date{}

\usepackage{hyperref}

\newcommand{\reportdate}{November 30, 2026}
\newcommand{\correspondingemail}{mathias@liquid.ai}

\let\origfootrule\footrule  
\renewcommand{\footrule}{\iffootnote{}{\origfootrule}}

\begin{document}
\maketitle

\begin{center}
\setlength{\tabcolsep}{4pt}
\renewcommand{\arraystretch}{1.05}
\begin{tabular}{@{}>{\centering\arraybackslash}m{1.6em}@{\hspace{0.35em}}l@{}}
\RepoRowURL{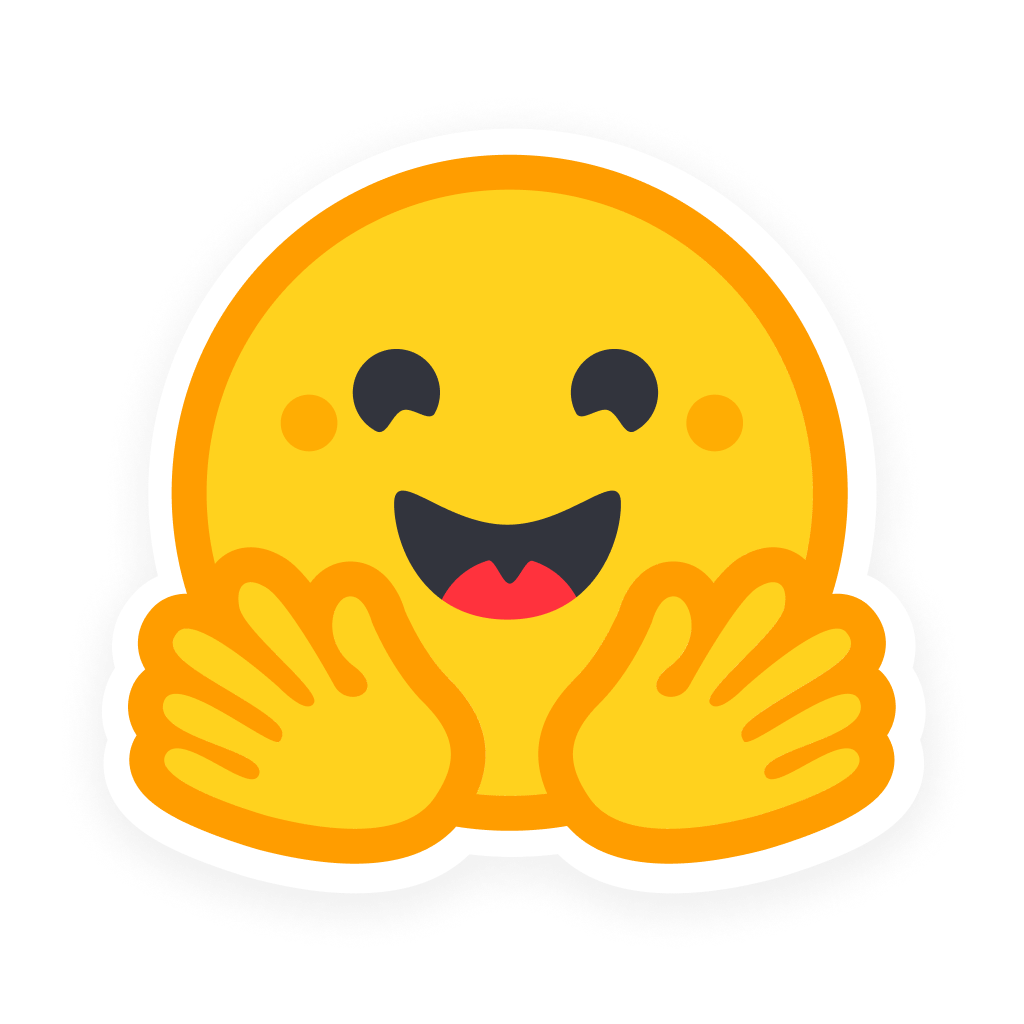}{https://huggingface.co/collections/LiquidAI/lfm3}
\end{tabular}
\end{center}
\vspace{1.2\baselineskip}

\begin{abstractbox}
We present LFM3, the third generation of Liquid Foundation Models: a family of natively multimodal models designed to run on phones, laptops, robots, and other edge devices. The first release contains six 2B-class models built on a single pre-trained backbone: models for local agents, vision, speech, joint audio-visual understanding, and fast decisions in pipelines. We used automated hardware-in-the-loop search to design the backbone together with three new multimodal components. The Liquid vision encoder matches the accuracy of the Qwen3.5-2B vision encoder at $2.2\times$ lower compute, a causal audio encoder processes speech while the user is still talking, and the LiquidCodec speech codec decodes at $87\times$ real time on a single CPU thread. The backbone combines gated short convolutions with sliding-window and global attention, so only a quarter of its layers keep a cache that grows with context. The backbone is pre-trained on 22T tokens, with the context window extended to 256K tokens. The text model averages 49.4 over 29 scores on agent, tool-use, coding, instruction-following, knowledge, and long-context benchmarks, against 47.2 for Qwen3.5-9B. The vision-language model averages 71.4 over 62 vision benchmarks, between Gemini 3.5 Flash Lite (70.0) and GPT-5.6 Luna (73.4).
The audio model handles speech recognition, synthesis, and translation in 18 languages, with the lowest multilingual error rate (6.03 averaged over nine languages) among the models evaluated on all nine languages and the highest UTMOSv2 naturalness score (3.83) among the models evaluated on speech synthesis. The omni-modal model leads the larger Qwen2.5-Omni-7B by 8.8 points on the Daily-Omni audio-visual benchmark. All models are released with open weights.

\vspace{0.7\baselineskip}
{\footnotesize
\setlength{\tabcolsep}{3pt}%
\begin{tabular}{@{}l l@{}}
\textbf{Publication Date:} & \reportdate \\
\textbf{Correspondence:}   & \href{mailto:\correspondingemail}{\texttt{\correspondingemail}}
\end{tabular}
}
\end{abstractbox}

\clearpage
{\hypersetup{linkcolor=black}
\setcounter{tocdepth}{2}
\renewcommand{\contentsname}{Contents}
\footnotesize\makeatletter\renewcommand*\l@section[2]{\addvspace{0.1em}{\bfseries\@dottedtocline{1}{0em}{1.5em}{#1}{#2}}}\renewcommand*\l@subsection{\@dottedtocline{2}{1.5em}{2.3em}}\makeatother\tableofcontents}
\clearpage

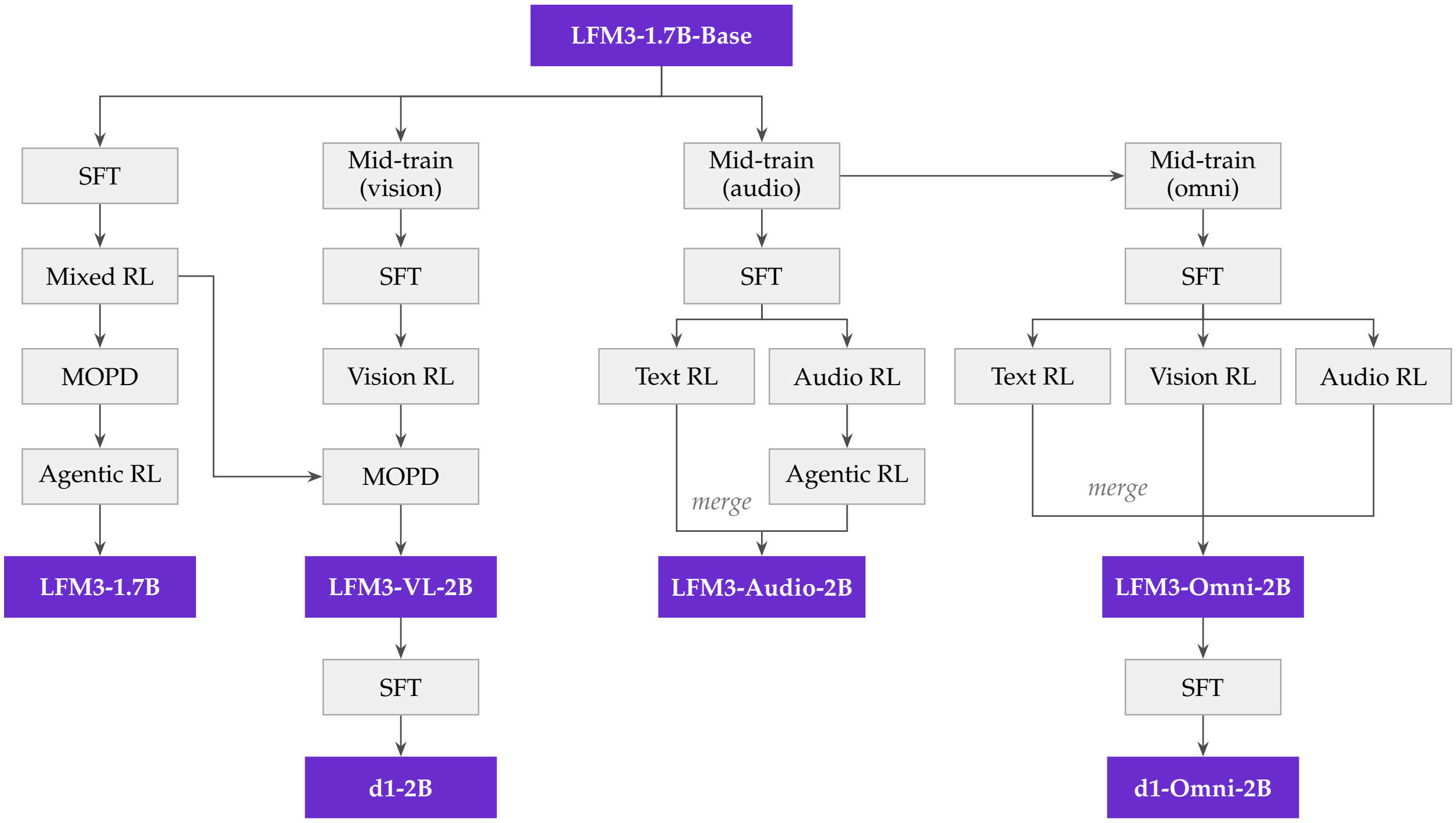
\begin{figure}[t]
\centering
\resizebox{\linewidth}{!}{%
\begin{tikzpicture}[
  font=\scriptsize,
  st/.style={rectangle,sharp corners,draw=black!35,fill=black!6,
    minimum width=1.55cm,minimum height=0.55cm,align=center,inner sep=2pt},
  md/.style={rectangle,sharp corners,draw=liquidpurple,fill=liquidpurple,
    text=white,font=\scriptsize\bfseries,
    minimum width=1.9cm,minimum height=0.6cm,align=center},
  conn/.style={line width=0.45pt,draw=black!70},
  ar/.style={conn,-{Stealth[length=1.5mm]}},
  lab/.style={font=\scriptsize\itshape,text=black!55}
]
\node[md,minimum width=2.6cm] (base) at (5.6,1.2) {LFM3-1.7B-Base};

\node[st] (tsft) at (0,-0.2) {SFT};
\node[st] (tmrl) at (0,-1.2) {Mixed RL};
\node[st] (tmopd) at (0,-2.2) {MOPD};
\node[st] (tarl) at (0,-3.2) {Agentic RL};
\node[md] (textmodel) at (0,-4.3) {LFM3-1.7B};
\draw[ar] (tsft) -- (tmrl);
\draw[ar] (tmrl) -- (tmopd);
\draw[ar] (tmopd) -- (tarl);
\draw[ar] (tarl) -- (textmodel);

\node[st] (vmid) at (3,-0.2) {Mid-train\\(vision)};
\node[st] (vsft) at (3,-1.2) {SFT};
\node[st] (vrl) at (3,-2.2) {Vision RL};
\node[st] (vmopd) at (3,-3.2) {MOPD};
\node[md] (vl) at (3,-4.3) {LFM3-VL-2B};
\node[st] (dsft) at (3,-5.3) {SFT};
\node[md] (d1) at (3,-6.3) {d1-2B};
\draw[ar] (vmid) -- (vsft);
\draw[ar] (vsft) -- (vrl);
\draw[ar] (vrl) -- (vmopd);
\draw[ar] (vmopd) -- (vl);
\draw[ar] (vl) -- (dsft);
\draw[ar] (dsft) -- (d1);
\draw[ar] (tmrl.east) -- ++(0.35,0) |- (vmopd.west);

\node[st] (amid) at (6.6,-0.2) {Mid-train\\(audio)};
\node[st] (asft) at (6.6,-1.2) {SFT};
\node[st] (atrl) at (5.75,-2.2) {Text RL};
\node[st] (aarl) at (7.45,-2.2) {Audio RL};
\node[st] (aagl) at (7.45,-3.2) {Agentic RL};
\node[md] (audio) at (6.6,-4.3) {LFM3-Audio-2B};
\draw[ar] (amid) -- (asft);
\draw[ar] (asft.south) -- ++(0,-0.15) -| (atrl.north);
\draw[ar] (asft.south) -- ++(0,-0.15) -| (aarl.north);
\draw[ar] (aarl) -- (aagl);
\coordinate (amerge) at ([yshift=0.25cm]audio.north);
\draw[conn] (atrl.south) |- (amerge);
\draw[conn] (aagl.south) |- (amerge);
\draw[ar] (amerge) -- (audio.north);

\node[st] (omid) at (11,-0.2) {Mid-train\\(omni)};
\node[st] (osft) at (11,-1.2) {SFT};
\node[st] (otrl) at (9.3,-2.2) {Text RL};
\node[st] (ovrl) at (11,-2.2) {Vision RL};
\node[st] (oarl) at (12.7,-2.2) {Audio RL};
\node[md] (omni) at (11,-4.3) {LFM3-Omni-2B};
\node[st] (odsft) at (11,-5.3) {SFT};
\node[md] (d1omni) at (11,-6.3) {d1-Omni-2B};
\draw[ar] (omid) -- (osft);
\coordinate (omerge) at ([yshift=0.4cm]omni.north);
\foreach \target in {otrl,ovrl,oarl} {
  \draw[ar] (osft.south) -- ++(0,-0.15) -| (\target.north);
  \draw[conn] (\target.south) |- (omerge);
}
\draw[ar] (omerge) -- (omni.north);
\draw[ar] (omni) -- (odsft);
\draw[ar] (odsft) -- (d1omni);

\foreach \target in {tsft,vmid,amid} {
  \draw[ar] (base.south) -- ++(0,-0.3) -| (\target.north);
}
\draw[ar] (amid.east) -- (omid.west);
\node[lab,anchor=south] at (6.2,-3.72) {merge};
\node[lab,anchor=south] at (10.15,-3.58) {merge};
\end{tikzpicture}%
}
\caption{\textbf{The LFM3 family and its post-training paths.} All models share the \base{} backbone, and \lfmomni{} starts from the audio mid-training checkpoint. The Liquid vision encoder is used in the VL, Omni, and both d1 models, the causal audio encoder in Audio, Omni, and d1-Omni, and LiquidCodec for speech output in Audio and Omni.}
\label{fig:family}
\end{figure}

\section{Introduction}
\label{sec:intro}

On-device models are increasingly asked to do more than chat. An assistant on a phone, a laptop, or a robot may need to read a screenshot, follow a video, transcribe and answer a spoken request, and call tools in a loop, all within the memory and latency budget of the device and without sending data to a server. LFM2~\citep{liquid2025lfm2} introduced a minimal hybrid of gated short convolutions and grouped-query attention (GQA) for this setting, chosen by hardware-in-the-loop architecture search. Its multimodal versions, LFM2-VL for images and LFM2-Audio for real-time speech-to-speech, paired this backbone with established components: a SigLIP2 vision encoder~\citep{tschannen2025siglip} for LFM2-VL, and a FastConformer audio encoder~\citep{rekesh2023fastconformer} with Mimi speech codes~\citep{defossez2024moshi} for LFM2-Audio. With LFM3 we extend the hardware-aware design from the backbone to these multimodal components.

Multimodal inputs and outputs bring costs that a text model does not have. An image must be encoded before the first output token, so encoder compute adds directly to time to first token, and video multiplies that cost by the number of frames. Speech arrives in real time, so a voice assistant should encode audio as it is recorded and keep memory bounded on long recordings. Spoken replies have to be generated and decoded faster than real time, on the same hardware that runs the language model. Agentic use adds a further requirement on the backbone, which must stay fast as tool outputs and conversation history fill a long context.

This report describes \textbf{LFM3}, the third generation of Liquid Foundation Models, which we designed around these requirements. The first release consists of six 2B-class models that share one pre-trained backbone, \base{} (Figure~\ref{fig:family} and Table~\ref{tab:family}). The text model \lfmtext{} is built for local agents, tool calling, and structured outputs. The vision-language model \lfmvl{} reads documents, charts, and app screens, follows video, finds objects in images, and supports spatial reasoning for robots. The audio model \lfmaudio{} recognizes, synthesizes, and translates speech, holds voice conversations, and calls tools from spoken requests. Our first omni-modal model, \lfmomni{}, sees and hears in a single model and can replace a pipeline of separate speech recognition, vision-language, language, and speech synthesis models. The decision models d1-2B and d1-Omni-2B answer typed questions for pipeline steps such as routing, moderation, classification, and extraction. All of them are released with open weights~\citep{liquid2026lfm3blog}. Our main contributions are the following.

\begin{itemize}
  \item \textbf{Hardware-in-the-loop design of the whole stack} (Section~\ref{sec:search}). LFM2 applied automated hardware-in-the-loop search to its language backbone and paired it with existing pre-trained encoders and an existing speech codec. For LFM3 we extended it to the vision encoder, the audio encoder, and the speech output path (the parallel depth decoder and LiquidCodec), and ran it on a much wider range of hardware, from phones to GPUs and an NPU. The searches for the backbone, the two encoders, and the codec selected gated short convolutions for most layers and attention for the rest.

  \item \textbf{Multimodal components for the edge} (Section~\ref{sec:components}). The Liquid vision encoder (164M parameters) interleaves gated 2D convolutions with bidirectional attention and encodes pairs of video frames jointly. It matches the Qwen3.5-2B vision encoder with $2.2\times$ fewer FLOPs. The causal audio encoder lets the backbone prefill while the user speaks. For speech output, the 74M-parameter LiquidCodec encodes and decodes at $361\times$ and $87\times$ real time on one CPU thread, and a small depth decoder predicts the 12 codes of each frame in three parallel passes. In a controlled text-to-speech (TTS) comparison with Mimi, NanoCodec, and X-Codec 2, a model trained on LiquidCodec tokens reaches the highest UTMOSv2 score on all eight test sets.

  \item \textbf{A natively multimodal family on one backbone} (Sections~\ref{sec:vision}--\ref{sec:decision}). All six models are built on one pre-trained backbone, \base{}, and the multimodal models share the components above. \lfmvl{} is the first LFM vision model to accept video, \lfmomni{} understands video together with its soundtrack, and the d1 models answer many typed questions in a single forward pass instead of generating text.

  \item \textbf{A tri-hybrid backbone for long-context agents} (Section~\ref{sec:arch}). Only 6 of the 24 layers use global attention, so a 128K-token context needs 1.6\,GB of key-value (KV) cache at 16-bit precision.

  \item \textbf{Training} (Sections~\ref{sec:pretraining}, \ref{sec:posttraining}, \ref{subsec:vl_training}, \ref{subsec:audio_training}, and~\ref{sec:omni}). Pre-training uses 22T tokens and extends the context window to 256K tokens. The text model is post-trained with supervised fine-tuning, mixed multi-domain RL, multi-domain on-policy distillation (MOPD)~\citep{xiaomi2026mimov2flash, yang2026nemotroncascade2} from six specialist teachers, and agentic RL in real agent harnesses. The vision-language and audio models each start from the base model with their own mid-training stage, and the omni-modal model continues from the audio mid-training checkpoint with vision added. Each is then trained with SFT and RL on its modalities. The vision-language model ends with MOPD, distilling from its vision-RL checkpoint and the mixed-RL text model. The audio and omni-modal models merge parallel RL branches into one model, and the d1 models add a final SFT stage.

  \item \textbf{Specialization} (Section~\ref{sec:specialization}). We fine-tune \lfmvl{} for industrial inspection and for embodied agents, where the same backbone serves robot tool orchestration, vision-and-language navigation, and manipulation.
\end{itemize}

\begin{table}[!htb]
\centering
\small
\setlength{\tabcolsep}{5pt}
\begin{tabular}{l c l l c}
\toprule
\textbf{Model} & \textbf{Params} & \textbf{Inputs} & \textbf{Outputs} & \textbf{Context} \\
\midrule
\base{}  & 1.73B & text & text & 256K \\
\lfmtext{} & 1.73B & text & text, tool calls & 256K \\
\lfmvl{} & 1.92B & text, image, video & text, tool calls & 128K \\
\lfmaudio{} & 2B & text, audio (16\,kHz) & text, speech (24\,kHz), tool calls & 32K \\
\lfmomni{} & 2.17B & text, image, video, audio & text, speech (24\,kHz), tool calls & 32K \\
d1-2B & 1.92B & text/JSON, image, video & typed answers with probabilities & 128K \\
d1-Omni-2B & 2.17B & text/JSON, image, video, audio & typed answers with probabilities & 128K \\
\bottomrule
\end{tabular}
\caption{\textbf{Released LFM3 checkpoints: the base model and the six post-trained models.} Parameter counts and context lengths are those of the released checkpoints. \lfmvl{} comprises the 1.73B-parameter language model, a 164M-parameter vision encoder, and a 25M-parameter projector.}
\label{tab:family}
\end{table}

\section{Hardware-in-the-Loop Search}
\label{sec:search}
\label{subsec:search}

LFM2 was designed with an automated hardware-in-the-loop search~\citep{liquid2025lfm2}. The search first compiles each candidate architecture to the runtimes used in deployment and measures its speed and peak memory on the target devices. Candidates that exceed the speed or memory budget are dropped. The remaining ones are trained at proxy scale, evaluated on downstream tasks, and compared on the trade-off between quality, speed, and memory. The process is iterated, with each round's best candidates informing the next. For LFM2 the search was applied to the language backbone, and the multimodal models combined that backbone with established pre-trained components. For LFM3 we applied the search to every part of the stack that runs on the device: the language backbone, the vision encoder, the audio encoder, and the speech output path, which pairs the parallel depth decoder with the LiquidCodec speech codec.

\paragraph{Objective.} The target workload for the backbone shifted from short and medium-length assistant conversations toward agents, which need more capability per parameter and fast inference over long contexts filled with tool outputs, retrieved documents, and multi-turn traces. For the multimodal components, the main costs are encoder compute on the time-to-first-token path, the number of tokens each component adds to the backbone's context, latency and memory on streaming audio, and faster-than-real-time speech decoding (Section~\ref{sec:components}). 

\paragraph{Hardware coverage.} The LFM2 search measured candidates on the CPUs of one phone and one laptop. For LFM3, the search measured candidates on 14 device and backend combinations, which include two phones (Samsung Galaxy S26 Ultra and OnePlus 15), a Raspberry Pi 5, two laptops (Apple M4 Max and AMD Ryzen AI), Arm and x86 cloud CPUs, GPUs, and the Qualcomm Hexagon NPU. With accelerators in the loop, an operator that is fast on one backend but poorly supported on another is penalized.

\paragraph{Search targets.} Table~\ref{tab:search} lists the four search targets and the designs that were selected. Although each target has its own inputs and constraints, the searches for the backbone, the two encoders, and the codec arrived at the same pattern: gated short convolutions in most layers, with a smaller number of attention layers for longer-range context. The depth decoder, which only attends across the 12 codes of one frame, uses attention layers without convolutions. Sections~\ref{sec:arch} and~\ref{sec:components} describe the selected designs in detail.

\begin{table}[!htb]
\centering
\small
\setlength{\tabcolsep}{4pt}
\begin{tabularx}{\linewidth}{l l X}
\toprule
\textbf{Search target} & \textbf{Used by} & \textbf{Selected design} \\
\midrule
Language backbone (\S\ref{sec:arch}) & all models & 24 layers: 13 gated short convolutions ($k{=}7$), 5 sliding-window GQA layers ($W{=}256$), 6 global GQA layers with partial RoPE, head-wise output gates, sandwich normalization \\
Vision encoder (\S\ref{subsec:venc}) & VL, Omni, d1 models & 14 layers: 8 gated depthwise 2D convolutions ($3\times3$), 6 bidirectional GQA layers with 2D RoPE, joint embedding of frame pairs, 164M parameters \\
Audio encoder (\S\ref{subsec:aenc}) & Audio, Omni, d1-Omni & stride-8 convolutional downsampler and 17 layers: 10 gated short convolutions ($k{=}3$), 7 causal attention layers with a 2.56\,s window \\
Speech output (\S\S\ref{subsec:speechgen}--\ref{subsec:depth}) & Audio, Omni & LiquidCodec: symmetric causal encoder and decoder, each 8 LFM3 layers (5 gated short convolutions, 3 attention layers), 12 grouped-FSQ codebooks at 12.5\,Hz, 74M parameters; parallel depth decoder with 3 bidirectional layers that fills in the 12 codes of a frame in three passes \\
\bottomrule
\end{tabularx}
\caption{\textbf{Hardware-in-the-loop search targets in LFM3} and the designs selected for each.}
\label{tab:search}
\end{table}

\section{Backbone Architecture}
\label{sec:arch}

The search described in Section~\ref{sec:search} kept gated short convolutions as the most common operator, at 13 of 24 layers. To add capability without slowing down long-context inference, we replaced some convolution layers with sliding-window attention (SWA), which gave the best trade-off between quality and speed among the sub-quadratic sequence operators~\citep{fichtl2026challenging} that we compared. We kept the other changes described below, namely head-wise attention gates, partial rotary position embeddings (RoPE), and sandwich normalization, only where they improved quality or stability without a meaningful cost in speed. Normalized by parameter count, \lfmtext{} decodes as fast as LFM2-1.2B on short prompts and about 25\% faster with 8K tokens in context, averaged over seven CPU and on-device GPU targets from a Raspberry Pi 5 to cloud CPUs (\texttt{llama.cpp}, Q4\_0, batch size 1). 

\subsection{Tri-Hybrid Backbone}
\label{subsec:backbone}

\begin{figure}[!t]
\centering
\resizebox{0.86\linewidth}{!}{%
\begin{tikzpicture}[
  font=\scriptsize,
  bl/.style={rectangle, draw=black!25, fill=black!8, minimum width=2.2cm, minimum height=0.48cm, align=center, inner sep=1pt},
  nm/.style={rectangle, fill=black!40, text=white, minimum width=2.2cm, minimum height=0.42cm, align=center, inner sep=1pt},
  hl/.style={rectangle, fill=liquidpurple, text=white, minimum width=2.2cm, minimum height=0.48cm, align=center, inner sep=1pt},
  io/.style={rectangle, rounded corners=6pt, draw=black!70, minimum width=1.6cm, minimum height=0.45cm},
  op/.style={circle, draw=black!70, inner sep=0pt, minimum size=0.32cm},
  ar/.style={-{Stealth[length=1.3mm]}, line width=0.45pt, draw=black!75},
  panel/.style={draw=black!25, fill=black!2},
  ptitle/.style={font=\tiny\sffamily, text=black!60, anchor=north west},
  Ccell/.style={fill=liquidlavender!55, text=black}, Scell/.style={fill=liquidpurple!60, text=white}, Gcell/.style={fill=liquidpurple, text=white},
]
\node[io] (in) at (0,0) {Input};
\node[bl] (emb) at (0,0.8) {Embedding};
\node[nm] (n1) at (0,1.75) {Norm};
\node[hl] (seq) at (0,2.35) {Sequence block};
\node[nm] (n2) at (0,2.95) {Norm};
\node[op] (add1) at (0,3.6) {$+$};
\node[nm] (n3) at (0,4.25) {Norm};
\node[hl] (ffn) at (0,4.85) {SwiGLU FFN};
\node[nm] (n4) at (0,5.45) {Norm};
\node[op] (add2) at (0,6.1) {$+$};
\node[nm] (nf) at (0,6.95) {Norm};
\node[bl] (lin) at (0,7.55) {Linear (tied)};
\node[io] (out) at (0,8.35) {Output};
\begin{scope}[on background layer]
\draw[panel] (-1.55,1.3) rectangle (1.55,6.5);
\end{scope}
\node[ptitle] at (-1.5,6.48) {24 LAYERS};
\draw[ar] (in)--(emb); \draw[ar] (emb)--(n1); \draw[ar] (n1)--(seq); \draw[ar] (seq)--(n2); \draw[ar] (n2)--(add1);
\draw[ar] (add1)--(n3); \draw[ar] (n3)--(ffn); \draw[ar] (ffn)--(n4); \draw[ar] (n4)--(add2); \draw[ar] (add2)--(nf); \draw[ar] (nf)--(lin); \draw[ar] (lin)--(out);
\draw[ar] (0,1.33) -- (-1.3,1.33) |- (add1.west);
\draw[ar] (0,3.9) -- (-1.3,3.9) |- (add2.west);
\begin{scope}[shift={(3.0,4.85)}]
\draw[panel] (0,0) rectangle (5.6,3.75);
\node[ptitle, anchor=north east] at (5.55,3.73) {GATED SHORT CONVOLUTION ($k{=}7$)};
\node[bl, minimum width=5.0cm] (cin) at (2.8,0.45) {Linear $d\to3d$};
\node[op] (m1) at (1.1,1.65) {$\times$};
\node[hl, minimum width=1.6cm] (conv) at (1.1,2.4) {Conv1D, causal};
\node[op] (m2) at (4.6,2.4) {$\times$};
\node[bl, minimum width=3.2cm] (cout) at (1.9,3.15) {Linear $d\to d$};
\draw[ar] (1.1,0.69) -- node[left, font=\tiny]{$\mathbf{B}$} (m1);
\draw[ar] (2.6,0.69) -- node[right, font=\tiny, pos=0.4]{$\tilde{\mathbf{h}}$} (2.6,1.65) -- (m1);
\draw[ar] (4.6,0.69) -- node[right, font=\tiny]{$\mathbf{C}$} (m2);
\draw[ar] (m1)--(conv); \draw[ar] (conv)--(m2); \draw[ar] (m2) |- (cout.east);
\draw[ar] (2.8,0.02) -- (cin.south);
\end{scope}
\begin{scope}[shift={(3.0,0.0)}]
\draw[panel] (0,0) rectangle (5.6,4.6);
\node[ptitle, anchor=north east] at (5.55,4.58) {GATED GQA (global or sliding window)};
\node[bl, minimum width=3.4cm] (qkv) at (1.95,0.5) {Linear $\to Q,K,V$};
\node[bl, minimum width=1.2cm] (glin) at (4.75,0.5) {Linear};
\node[nm, minimum width=0.75cm] (qn) at (0.75,1.3) {Norm};
\node[nm, minimum width=0.75cm] (kn) at (1.75,1.3) {Norm};
\node[bl, minimum width=1.4cm, font=\tiny] (rope) at (1.25,1.95) {RoPE (partial / full)};
\node[hl, minimum width=3.4cm] (gqa) at (1.95,2.65) {Grouped-query attention};
\node[op] (gs) at (4.75,2.65) {$\sigma$};
\node[op] (gm) at (1.95,3.3) {$\times$};
\node[bl, minimum width=3.4cm] (gout) at (1.95,4.0) {Linear (output)};
\draw[ar] (0.75,0.74)--node[left,font=\tiny]{$Q$}(qn); \draw[ar] (1.75,0.74)--node[left,font=\tiny]{$K$}(kn); \draw[ar] (3.3,0.74)--node[right,font=\tiny]{$V$}(3.3,2.41);
\draw[ar] (qn)--(qn|-rope.south); \draw[ar] (kn)--(kn|-rope.south); \draw[ar] (rope)--(rope|-gqa.south);
\draw[ar] (glin)--(gs); \draw[ar] (gs.north) |- (gm.east);
\draw[ar] (gqa)--(gm); \draw[ar] (gm)--(gout);
\draw[ar] (2.8,0.02) -- (2.8,0.12) -| (qkv.south); \draw[ar] (2.8,0.12) -| (glin.south);
\node[font=\tiny, text=black!60, anchor=south] at (3.6,3.32) {one gate per head};
\end{scope}
\draw[ar, dashed, liquidpurple] (seq.east) -- (2.2,2.35) |- (3.0,6.7);
\draw[ar, dashed, liquidpurple] (2.2,2.35) -- (3.0,2.35);
\node[font=\tiny, text=liquidpurple] at (2.45,4.7) {or};
\begin{scope}[shift={(-1.5,-1.4)}]
\foreach \t/\st [count=\i from 0] in {C/Ccell,C/Ccell,G/Gcell,C/Ccell,S/Scell,C/Ccell,G/Gcell,C/Ccell,S/Scell,C/Ccell,G/Gcell,C/Ccell,S/Scell,C/Ccell,G/Gcell,C/Ccell,S/Scell,C/Ccell,G/Gcell,C/Ccell,S/Scell,C/Ccell,G/Gcell,C/Ccell} {
  \node[minimum width=0.38cm, minimum height=0.42cm, draw=white, inner sep=0pt, font=\tiny\bfseries, \st] at (\i*0.43,0) {\t};
}
\node[anchor=west, font=\tiny] at (0,-0.48) {\textbf{C} gated short conv (13) \quad \textbf{S} sliding-window GQA, $W{=}256$ (5) \quad \textbf{G} global GQA, partial RoPE (6) \quad (layer 1 at left)};
\end{scope}
\end{tikzpicture}}
\caption{\textbf{LFM3 backbone architecture.} Left: each of the 24 layers applies a sequence block and a SwiGLU feed-forward network, each wrapped in sandwich normalization (RMSNorm before and after) with a residual connection. Right: the two sequence blocks. The gated short convolution multiplies a causal depthwise convolution by input-dependent gates $\mathbf{B}$ and $\mathbf{C}$. Gated GQA applies RMSNorm to queries and keys, rotary embeddings (partial in global layers, full in sliding-window layers), and a per-head sigmoid output gate computed from the layer input. Bottom: the layer pattern.}
\label{fig:layout}
\end{figure}
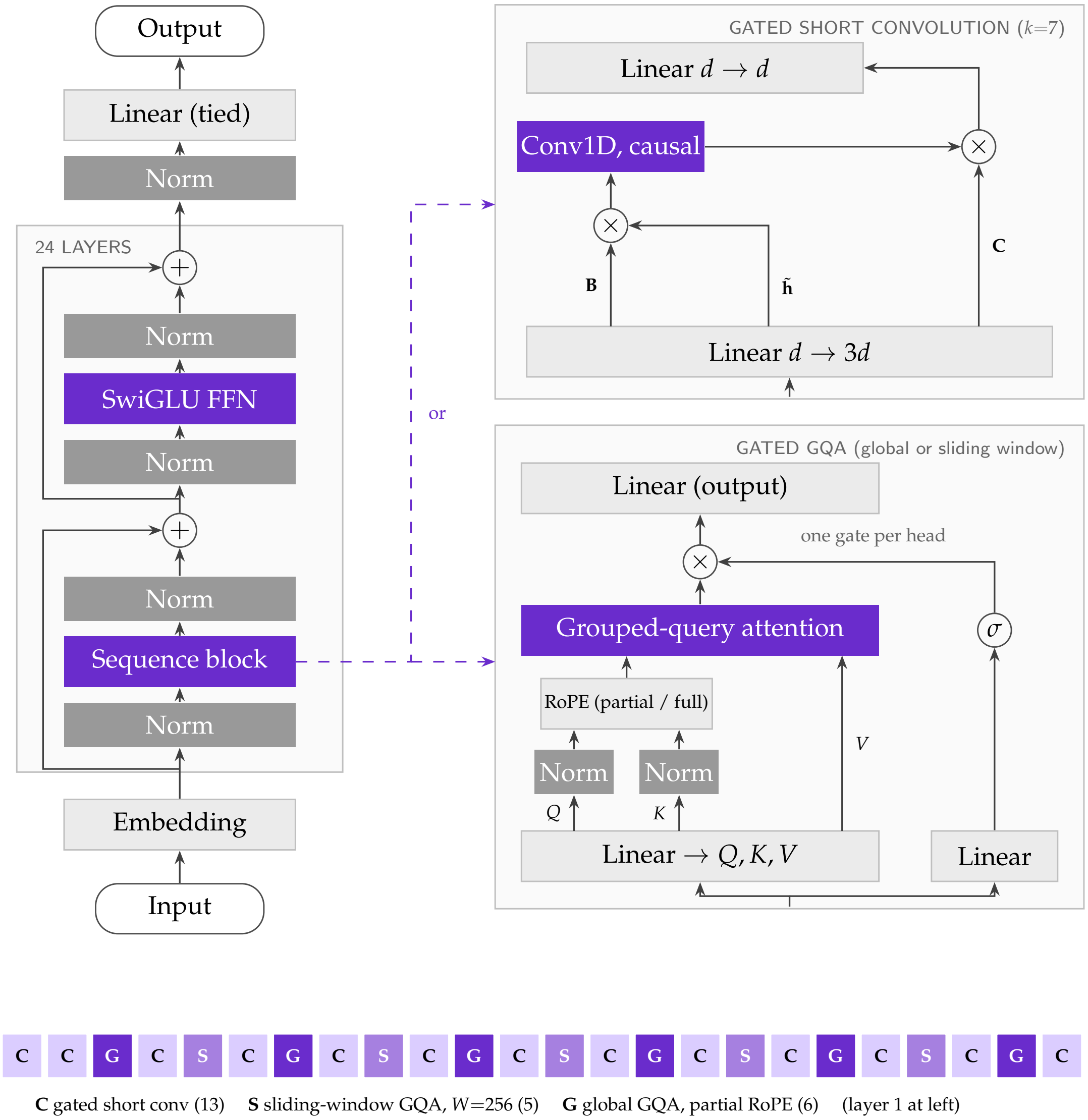

\paragraph{Layout.} The backbone has 24 layers (Figure~\ref{fig:layout}). Each layer applies a sequence operator followed by a SwiGLU feed-forward network (FFN)~\citep{shazeer2020glu}. There are three operators: gated short convolutions in 13 layers, sliding-window GQA in 5, and global GQA in 6. Convolutions occupy the first two positions and every second position after them, so no two attention layers are adjacent. The attention layers alternate between global and sliding-window attention.

\paragraph{Gated short convolution.} The convolution operator is the LFM2 block~\citep{liquid2025lfm2} with a longer kernel. For an input sequence $\mathbf{h}\in\mathbb{R}^{L\times d}$,
\begin{equation}
(\mathbf{B},\mathbf{C},\tilde{\mathbf{h}})=\mathrm{Linear}_{\text{in}}(\mathbf{h}),\qquad
\mathbf{z}=\mathrm{Conv}_k(\mathbf{B}\odot\tilde{\mathbf{h}}),\qquad
\mathbf{o}=\mathrm{Linear}_{\text{out}}(\mathbf{C}\odot\mathbf{z}),
\end{equation}
where $\mathrm{Linear}_{\text{in}}:\mathbb{R}^d\to\mathbb{R}^{3d}$ is applied at every position, $\mathrm{Conv}_k$ is a causal depthwise convolution with kernel size $k$, and $\odot$ is element-wise multiplication. LFM3 uses $k=7$, up from $k=3$ in LFM2. During decoding, each convolution layer caches only its last $k-1=6$ inputs.

\paragraph{Attention.} Both attention types are grouped-query attention~\citep{ainslie2023gqa} with $H=16$ query heads, $G=4$ key-value heads, and head dimension $d_h=128$. Queries and keys are normalized per head with RMSNorm (QK-Norm)~\citep{dehghani2023scaling}. Let $\mathbf{x}_t$ be the normalized input of the layer at position $t$, and let $g(h)$ be the key-value group of query head $h$. Head $h$ computes
\begin{equation}
\mathbf{a}_t^{(h)}=\sum_{s\in\mathcal{S}(t)}\operatorname{softmax}_s\!\left(\frac{\big(R_t\,\mathbf{q}_t^{(h)}\big)^{\!\top}R_s\,\mathbf{k}_s^{(g(h))}}{\sqrt{d_h}}\right)\mathbf{v}_s^{(g(h))},
\qquad
\mathcal{S}(t)=\begin{cases}\{s : s\le t\} & \text{global},\\ \{s : t-W< s\le t\} & \text{sliding window},\end{cases}
\end{equation}
with window $W=256$ and the RoPE rotation matrices $R_t$~\citep{su2024roformer}.

\paragraph{Head-wise gated attention.} Before the output projection, the output of each head is scaled by a scalar sigmoid gate computed from the layer input:
\begin{equation}
\mathbf{o}_t=W_O\big[\,\gamma_t^{(1)}\mathbf{a}_t^{(1)},\,\dots,\,\gamma_t^{(H)}\mathbf{a}_t^{(H)}\big],\qquad \gamma_t^{(h)}=\sigma\big(\mathbf{w}_h^{\top}\mathbf{x}_t\big).
\end{equation}
The gate adds only $d\cdot H$ parameters per layer. With a gate, a head that has nothing to contribute can switch itself off ($\gamma\to 0$) instead of placing its attention on an uninformative token. \citet{bondarenko2023quantizable} link this kind of no-op behavior to large activation outliers that make low-bit quantization harder, and \citet{qiu2025gated} report that gating the attention output improves training stability. Both effects matter for LFM3: stable training, and fewer activation outliers for the low-bit formats in which it is often deployed on device (Section~\ref{sec:deployment}).

\paragraph{Partial RoPE in global layers.} Global layers apply rotary embeddings with base $10^{6}$ to only half of each head. The 32 highest-frequency pairs keep the frequencies of full-dimension RoPE, and the 32 lowest-frequency pairs are left unrotated, so half of each head compares queries and keys on content alone, independently of their distance. This follows \citet{barbero2025round}, who observe that the lowest RoPE frequencies act mostly as semantic channels and that removing them can help. Related forms of partial rotation, which apply RoPE to only part of each head, are used in GPT-NeoX~\citep{black2022gptneox}, Qwen3.5~\citep{qwen2026qwen35}, and Gemma 4~\citep{gemma2026gemma4}. Sliding-window layers use full RoPE with base $10^{4}$.

\paragraph{Sandwich normalization.} Each operator and each FFN is normalized at both its input and its output~\citep{ding2021cogview}:
\begin{equation}
\mathbf{u}=\mathbf{h}+\mathrm{N}_2\big(\mathrm{Mixer}(\mathrm{N}_1(\mathbf{h}))\big),\qquad
\mathbf{h}'=\mathbf{u}+\mathrm{N}_4\big(\mathrm{FFN}(\mathrm{N}_3(\mathbf{u}))\big).
\end{equation}
Here each $\mathrm{N}_j$ is an RMSNorm~\citep{zhang2019root} with its own scale, and $\mathrm{Mixer}$ is the convolution or attention operator. Normalizing the output of each sublayer keeps the size of every residual update under control, which keeps activations well-scaled through depth. A final RMSNorm comes before the language-model head, whose weights are tied to the input embeddings.

\paragraph{KV cache.} Only the 6 global layers keep a cache that grows with context, 12\,KiB per token at 16-bit precision, the same as LFM2-1.2B despite eight more layers (Table~\ref{tab:arch}). A full 128K-token context therefore needs 1.6\,GB of KV cache. This matches Qwen3.5-2B, which uses linear attention in 18 of its 24 layers, and is less than Qwen3.5-4B and MiniCPM5-2B~\citep{openbmb2026minicpm5}, which need 4.3\,GB and 5.6\,GB. All values are computed from the public model configurations at 16-bit precision. Measured with \texttt{llama.cpp} on an Apple M5 Max, peak memory between 32K and 128K tokens of context grows by 14.1\,KiB per token for \lfmtext{}, 34.1\,KiB for Qwen3.5-4B, and 44.2\,KiB for MiniCPM5-2B, in each case 2.1 to 2.2\,KiB more than the KV cache (Figure~\ref{fig:edge_long}). The sliding-window and convolution layers keep a small fixed state.

\paragraph{Tokenizer.} LFM3 uses the 128K-entry byte-level BPE vocabulary introduced with LFM2.5-8B-A1B~\citep{liquid2026tokexp}. It was built by continuing the merges of the 65K LFM2 tokenizer on a multilingual corpus. English and code compress as well as before, and languages that the LFM2 tokenizer split into many pieces now need far fewer tokens, for example $2.4\times$ fewer for Hindi and $4.0\times$ fewer for Thai. \base{} is pre-trained with this vocabulary. The LFM3 text models support 16 languages: English, Arabic, Chinese, French, German, Italian, Japanese, Korean, Portuguese, Spanish, Vietnamese, Thai, Indonesian, Hindi, Russian, and Polish.

\begin{table}[t]
\centering
\small
\setlength{\tabcolsep}{6pt}
\begin{tabular}{l c c c}
\toprule
 & \textbf{LFM3-1.7B} & LFM2-1.2B & LFM2-2.6B \\
\midrule
Layers (conv / SWA / global)       & 24 (13 / 5 / 6) & 16 (10 / 0 / 6) & 30 (22 / 0 / 8) \\
Convolution kernel $k$             & 7               & 3               & 3 \\
Sliding window $W$                 & 256             & --              & -- \\
$d_{\text{model}}$                 & 2048            & 2048            & 2048 \\
FFN dimension (SwiGLU)             & 7680            & 8192            & 10752 \\
Query heads / KV heads / head dim  & 16 / 4 / 128    & 32 / 8 / 64     & 32 / 8 / 64 \\
RoPE (global layers)               & $\rho=0.5$, $b=10^6$ & full     & full \\
RoPE (SWA layers)                  & full, $b=10^4$  & --              & -- \\
Attention output gate              & head-wise sigmoid & --            & -- \\
Normalization                      & sandwich        & pre-norm        & pre-norm \\
Vocabulary                         & 128,000         & 65,536          & 65,536 \\
Context length                     & 262,144         & 32,768          & 32,768 \\
KV cache per token (16-bit)        & 12\,KiB         & 12\,KiB         & 16\,KiB \\
\midrule
Total parameters                   & 1.73B           & 1.2B            & 2.6B \\
\bottomrule
\end{tabular}
\caption{\textbf{LFM3 backbone hyperparameters compared with LFM2.} LFM2 values are taken from~\citet{liquid2025lfm2}. KV cache per token counts keys and values of all layers whose cache grows with context, at 2 bytes per element. Both LFM3 and LFM2 use QK-Norm and tied embeddings. $\rho$ is the fraction of each head that is rotated and $b$ is the RoPE base.}
\label{tab:arch}
\end{table}

\paragraph{Configuration.} Table~\ref{tab:arch} lists the hyperparameters. Of the 1.73B parameters, 262M are in the tied embedding matrix, 1.13B in the FFNs, 218M in the convolution operators, and 116M in the attention operators. Compared with LFM2-1.2B, LFM3 has eight more layers, half as many query and KV heads, each twice as wide, and a slightly narrower FFN in every layer (7,680 instead of 8,192).

\subsection{Inference Performance}
\label{subsec:inference}

\paragraph{Edge devices.} We measure \lfmtext{} with \texttt{llama.cpp}~\citep{gerganov_llama_cpp} using the released Q4\_0 GGUF file of the model trained with quantization-aware distillation (QAD; \texttt{LFM3-1.7B-QAD-Q4\_0.gguf}, Section~\ref{sec:deployment}), a 32,768-token context, batch size 1, 100 generated tokens, and GPU offload. The three devices are an AMD Ryzen AI Max+ 395 (Radeon 8060S integrated GPU, Vulkan backend, Windows), an Apple M5 Max (Metal backend), and an iPhone 17 Pro (Apple A19 Pro, in an iOS application built on \texttt{llama.cpp}). The baselines are MiniCPM5-2B, Qwen3.5-4B~\citep{qwen2026qwen35}, Qwen3.5-9B, and Gemma 4 E4B~\citep{gemma2026gemma4}, the same external models as in the quality evaluation (Section~\ref{subsec:text_eval}), all run with \texttt{llama.cpp} release b11744. \lfmtext{} uses commit \texttt{03b8373} of the Liquid AI fork \texttt{Liquid4All/llama.cpp}, which added LFM3 support before it was merged into upstream \texttt{llama.cpp} (release b11960), on every device including the iOS application. 

Table~\ref{tab:edge_text} shows the results. \lfmtext{} has the highest prefill and decode throughput and the lowest peak memory on all three devices. Compared with the best baseline on each metric, it prefills $2.51$--$2.80\times$ faster, decodes $1.85$--$2.77\times$ faster, and uses $1.40$--$1.66\times$ less memory. The decode advantage is largest on the phone, with 43.7 tokens/s against 15.8 on the iPhone 17 Pro. All baselines are larger than \lfmtext{}. Against the smallest, MiniCPM5-2B (2.5B parameters), \lfmtext{} prefills $3.3$--$3.7\times$ faster.

\begin{table}[t]
\centering
\footnotesize
\setlength{\tabcolsep}{3.2pt}
\resizebox{\linewidth}{!}{\begin{tabular}{lrrrrrrrrr}
\toprule
 & \multicolumn{3}{c}{\textbf{AMD Ryzen AI Max+ 395}} & \multicolumn{3}{c}{\textbf{Apple M5 Max}} & \multicolumn{3}{c}{\textbf{iPhone 17 Pro}} \\
\cmidrule(lr){2-4} \cmidrule(lr){5-7} \cmidrule(lr){8-10}
\textbf{Model} & Prefill & Decode & Mem. & Prefill & Decode & Mem. & Prefill & Decode & Mem. \\
\midrule
\textbf{LFM3-1.7B} & \textbf{3,799} & \textbf{129.7} & \textbf{2.75} & \textbf{8,025} & \textbf{230.5} & \textbf{2.25} & \textbf{1,054} & \textbf{43.7} & \textbf{1.90} \\
MiniCPM5-2B & 1,033 & 70.1 & 3.84 & 2,460 & 106.0 & 3.48 & 316 & 15.8 & 3.15 \\
Qwen3.5-4B & 1,355 & 51.2 & 6.00 & 3,005 & 100.3 & 5.16 & 339 & 15.5 & 4.53 \\
Qwen3.5-9B & 1,001 & 34.0 & 8.41 & 1,927 & 71.3 & 7.80 & 229 & 10.3 & 6.82 \\
Gemma 4 E4B & 337 & 37.6 & 9.52 & 3,191 & 86.9 & 6.69 & 395 & 15.4 & 6.15 \\
\midrule
\textit{Ratio vs.\ best baseline} & 2.80$\times$ & 1.85$\times$ & 1.40$\times$ & 2.51$\times$ & 2.17$\times$ & 1.55$\times$ & 2.67$\times$ & 2.77$\times$ & 1.66$\times$ \\
\bottomrule\end{tabular}
}
\caption{\textbf{Edge inference of \lfmtext{}} with \texttt{llama.cpp} (Q4\_0 weights, 32K context, batch size 1, 100 generated tokens, GPU offload). Prefill and decode in tokens/s, peak memory in GB. Best per column in bold. The last row gives the advantage of \lfmtext{} over the best baseline on each metric (throughput ratio for prefill and decode, and baseline-to-\lfmtext{} ratio for memory). On the AMD device, peak memory is the sum of the host and GPU peaks from the same run, which can slightly overstate usage. On Apple devices, it is the process footprint, which includes Metal allocations.}
\label{tab:edge_text}
\end{table}

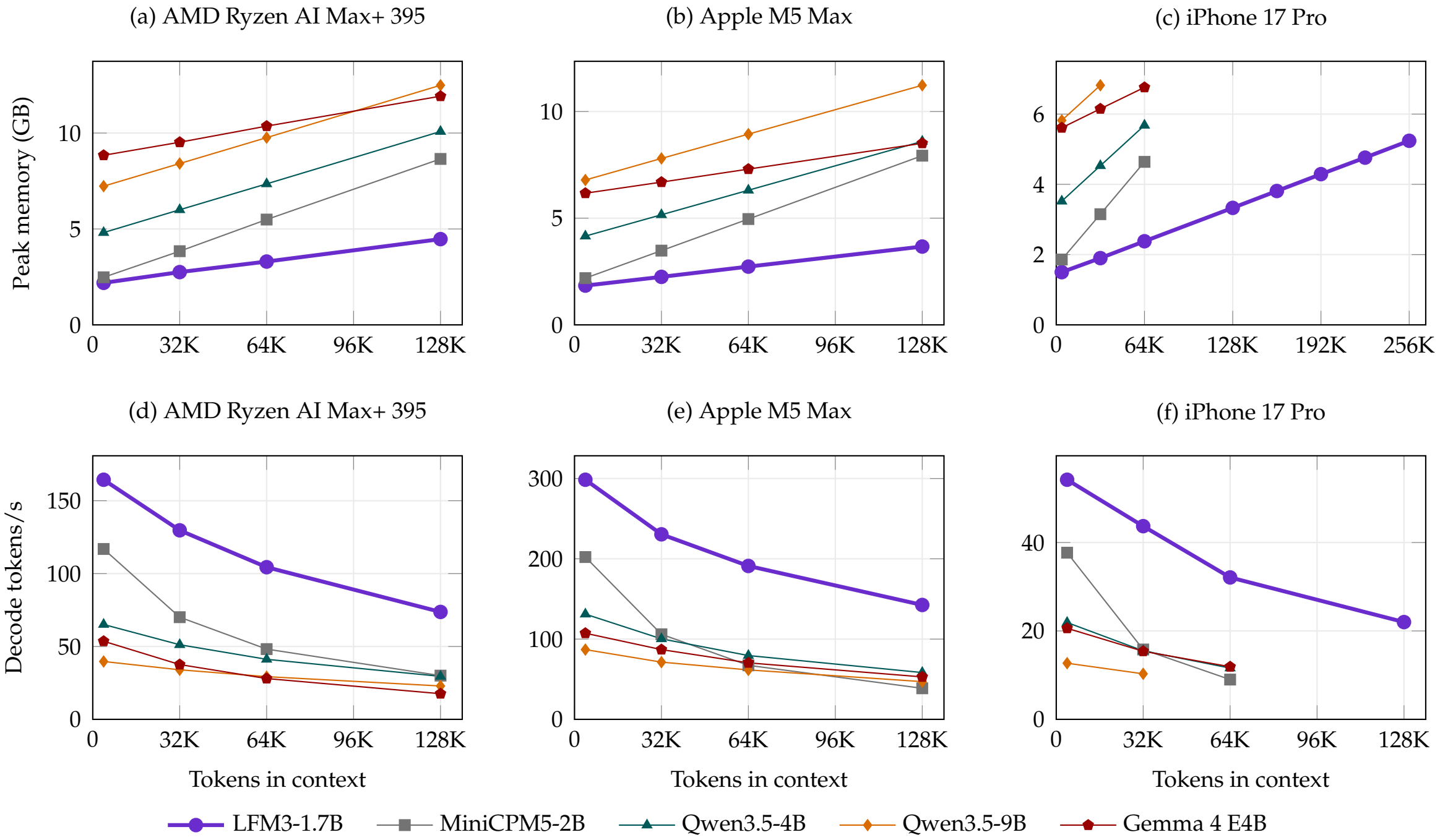
\begin{figure}[!t]
\centering
\begin{tikzpicture}
\begin{groupplot}[
  group style={group size=3 by 2, horizontal sep=1.2cm, vertical sep=1.4cm},
  width=0.335\linewidth, height=4.4cm,
  xmin=0, xmax=136, ymin=0, xtick={0,32,64,96,128}, xticklabels={0,32K,64K,96K,128K},
  tick label style={font=\scriptsize}, label style={font=\scriptsize}, title style={font=\scriptsize},
  grid=major, grid style={black!8},
]
\nextgroupplot[title={(a) AMD Ryzen AI Max+ 395}, ylabel={Peak memory (GB)}, legend to name=edgelonglegend, legend columns=5, legend style={font=\scriptsize, draw=none, /tikz/every even column/.append style={column sep=8pt}}]
\addplot[liquidpurple, very thick, mark=*, mark size=1.6pt] coordinates {(4,2.19) (32,2.75) (64,3.30) (128,4.47)};
\addlegendentry{LFM3-1.7B}
\addplot[black!55, mark=square*, mark size=1.6pt] coordinates {(4,2.48) (32,3.84) (64,5.49) (128,8.65)};
\addlegendentry{MiniCPM5-2B}
\addplot[teal!70!black, mark=triangle*, mark size=1.6pt] coordinates {(4,4.81) (32,6.00) (64,7.35) (128,10.08)};
\addlegendentry{Qwen3.5-4B}
\addplot[orange!85!black, mark=diamond*, mark size=1.6pt] coordinates {(4,7.23) (32,8.41) (64,9.76) (128,12.49)};
\addlegendentry{Qwen3.5-9B}
\addplot[red!60!black, mark=pentagon*, mark size=1.6pt] coordinates {(4,8.84) (32,9.52) (64,10.36) (128,11.92)};
\addlegendentry{Gemma 4 E4B}
\nextgroupplot[title={(b) Apple M5 Max}]
\addplot[liquidpurple, very thick, mark=*, mark size=1.6pt] coordinates {(4,1.84) (32,2.25) (64,2.73) (128,3.67)};
\addplot[black!55, mark=square*, mark size=1.6pt] coordinates {(4,2.19) (32,3.48) (64,4.96) (128,7.93)};
\addplot[teal!70!black, mark=triangle*, mark size=1.6pt] coordinates {(4,4.16) (32,5.16) (64,6.31) (128,8.60)};
\addplot[orange!85!black, mark=diamond*, mark size=1.6pt] coordinates {(4,6.79) (32,7.80) (64,8.94) (128,11.23)};
\addplot[red!60!black, mark=pentagon*, mark size=1.6pt] coordinates {(4,6.17) (32,6.69) (64,7.30) (128,8.51)};
\nextgroupplot[title={(c) iPhone 17 Pro}, xmax=268, xtick={0,64,128,192,256}, xticklabels={0,64K,128K,192K,256K}]
\addplot[liquidpurple, very thick, mark=*, mark size=1.6pt] coordinates {(4,1.50) (32,1.90) (64,2.38) (128,3.33) (160,3.81) (192,4.29) (224,4.76) (256,5.24)};
\addplot[black!55, mark=square*, mark size=1.6pt] coordinates {(4,1.86) (32,3.15) (64,4.64)};
\addplot[teal!70!black, mark=triangle*, mark size=1.6pt] coordinates {(4,3.52) (32,4.53) (64,5.68)};
\addplot[orange!85!black, mark=diamond*, mark size=1.6pt] coordinates {(4,5.82) (32,6.82)};
\addplot[red!60!black, mark=pentagon*, mark size=1.6pt] coordinates {(4,5.61) (32,6.15) (64,6.76)};
\nextgroupplot[title={(d) AMD Ryzen AI Max+ 395}, ylabel={Decode tokens/s}, xlabel={Tokens in context}]
\addplot[liquidpurple, very thick, mark=*, mark size=1.6pt] coordinates {(4,164.4) (32,129.7) (64,104.4) (128,73.7)};
\addplot[black!55, mark=square*, mark size=1.6pt] coordinates {(4,116.9) (32,70.1) (64,48.2) (128,30.0)};
\addplot[teal!70!black, mark=triangle*, mark size=1.6pt] coordinates {(4,65.1) (32,51.2) (64,41.2) (128,29.5)};
\addplot[orange!85!black, mark=diamond*, mark size=1.6pt] coordinates {(4,39.7) (32,34.0) (64,29.3) (128,22.9)};
\addplot[red!60!black, mark=pentagon*, mark size=1.6pt] coordinates {(4,53.6) (32,37.6) (64,28.0) (128,17.6)};
\nextgroupplot[title={(e) Apple M5 Max}, xlabel={Tokens in context}]
\addplot[liquidpurple, very thick, mark=*, mark size=1.6pt] coordinates {(4,298.5) (32,230.5) (64,191.1) (128,142.5)};
\addplot[black!55, mark=square*, mark size=1.6pt] coordinates {(4,202.2) (32,106.0) (64,67.3) (128,38.7)};
\addplot[teal!70!black, mark=triangle*, mark size=1.6pt] coordinates {(4,131.1) (32,100.3) (64,79.5) (128,58.3)};
\addplot[orange!85!black, mark=diamond*, mark size=1.6pt] coordinates {(4,86.9) (32,71.3) (64,61.6) (128,47.0)};
\addplot[red!60!black, mark=pentagon*, mark size=1.6pt] coordinates {(4,107.3) (32,86.9) (64,70.4) (128,52.9)};
\nextgroupplot[title={(f) iPhone 17 Pro}, xlabel={Tokens in context}]
\addplot[liquidpurple, very thick, mark=*, mark size=1.6pt] coordinates {(4,54.2) (32,43.7) (64,32.1) (128,22.0)};
\addplot[black!55, mark=square*, mark size=1.6pt] coordinates {(4,37.7) (32,15.8) (64,9.0)};
\addplot[teal!70!black, mark=triangle*, mark size=1.6pt] coordinates {(4,21.9) (32,15.5) (64,11.6)};
\addplot[orange!85!black, mark=diamond*, mark size=1.6pt] coordinates {(4,12.7) (32,10.3)};
\addplot[red!60!black, mark=pentagon*, mark size=1.6pt] coordinates {(4,20.6) (32,15.4) (64,11.9)};
\end{groupplot}
\end{tikzpicture}

\ref*{edgelonglegend}
\caption{\textbf{Peak memory and decode speed versus context length} with \texttt{llama.cpp} (Q4\_0 weights, batch size 1, GPU offload, and decode generates 100 tokens after the prompt), on the devices and builds of Table~\ref{tab:edge_text}. On the AMD device, memory is the sum of the host and GPU peaks. On the iPhone 17 Pro, a baseline's curve ends at the last length before its run was killed (signal 9). \lfmtext{} was measured for memory up to 262,144 tokens and for decode up to 131,072 tokens.}
\label{fig:edge_long}
\end{figure}

\paragraph{Long context.} Table~\ref{tab:edge_text_long} repeats the edge measurement with a 131,072-token (128K) prompt, and Figure~\ref{fig:edge_long} shows peak memory and decode speed from 4K to 128K tokens. Decode slows down for every model as the context grows, and \lfmtext{} decodes fastest at every length on all three devices. On the M5 Max, for example, its decode advantage over the best baseline grows from $1.48\times$ at 4K to $2.44\times$ at 128K, and its memory advantage from $1.19\times$ to $2.16\times$ (Table~\ref{tab:edge_text_long}). On the iPhone 17 Pro, the app was killed (signal 9) for all four baselines at 128K, and for Qwen3.5-9B already at 64K. \lfmtext{} ran prompts up to the full 262,144 tokens with a peak memory of 5.24\,GB.

\begin{table}[t]
\centering
\footnotesize
\setlength{\tabcolsep}{3.2pt}
\resizebox{\linewidth}{!}{\begin{tabular}{lrrrrrrrrr}
\toprule
 & \multicolumn{3}{c}{\textbf{AMD Ryzen AI Max+ 395}} & \multicolumn{3}{c}{\textbf{Apple M5 Max}} & \multicolumn{3}{c}{\textbf{iPhone 17 Pro}} \\
\cmidrule(lr){2-4} \cmidrule(lr){5-7} \cmidrule(lr){8-10}
\textbf{Model} & Prefill & Decode & Mem. & Prefill & Decode & Mem. & Prefill & Decode & Mem. \\
\midrule
\textbf{LFM3-1.7B} & \textbf{1,639} & \textbf{73.7} & \textbf{4.47} & \textbf{3,669} & \textbf{142.5} & \textbf{3.67} & \textbf{487} & \textbf{22.0} & \textbf{3.33} \\
MiniCPM5-2B & 325 & 30.0 & 8.65 & 701 & 38.7 & 7.93 & \multicolumn{3}{c}{\textit{killed}} \\
Qwen3.5-4B & 625 & 29.5 & 10.08 & 1,331 & 58.3 & 8.60 & \multicolumn{3}{c}{\textit{killed}} \\
Qwen3.5-9B & 516 & 22.9 & 12.49 & 1,031 & 47.0 & 11.23 & \multicolumn{3}{c}{\textit{killed}} \\
Gemma 4 E4B & 95 & 17.6 & 11.92 & 1,484 & 52.9 & 8.51 & \multicolumn{3}{c}{\textit{killed}} \\
\midrule
\textit{Ratio vs.\ best baseline} & 2.62$\times$ & 2.46$\times$ & 1.94$\times$ & 2.47$\times$ & 2.44$\times$ & 2.16$\times$ & -- & -- & -- \\
\bottomrule\end{tabular}
}
\caption{\textbf{Edge inference of \lfmtext{} at 128K context} with \texttt{llama.cpp} (Q4\_0 weights, 131,072-token prompt, batch size 1, 100 generated tokens, GPU offload), on the devices and builds of Table~\ref{tab:edge_text}. Prefill and decode in tokens/s, peak memory in GB. \textit{killed}: the app was killed (signal 9) during the run, so no value was recorded. The last row gives the advantage of \lfmtext{} over the best baseline, computed as in Table~\ref{tab:edge_text}.}
\label{tab:edge_text_long}
\end{table}

\begin{figure}[t]
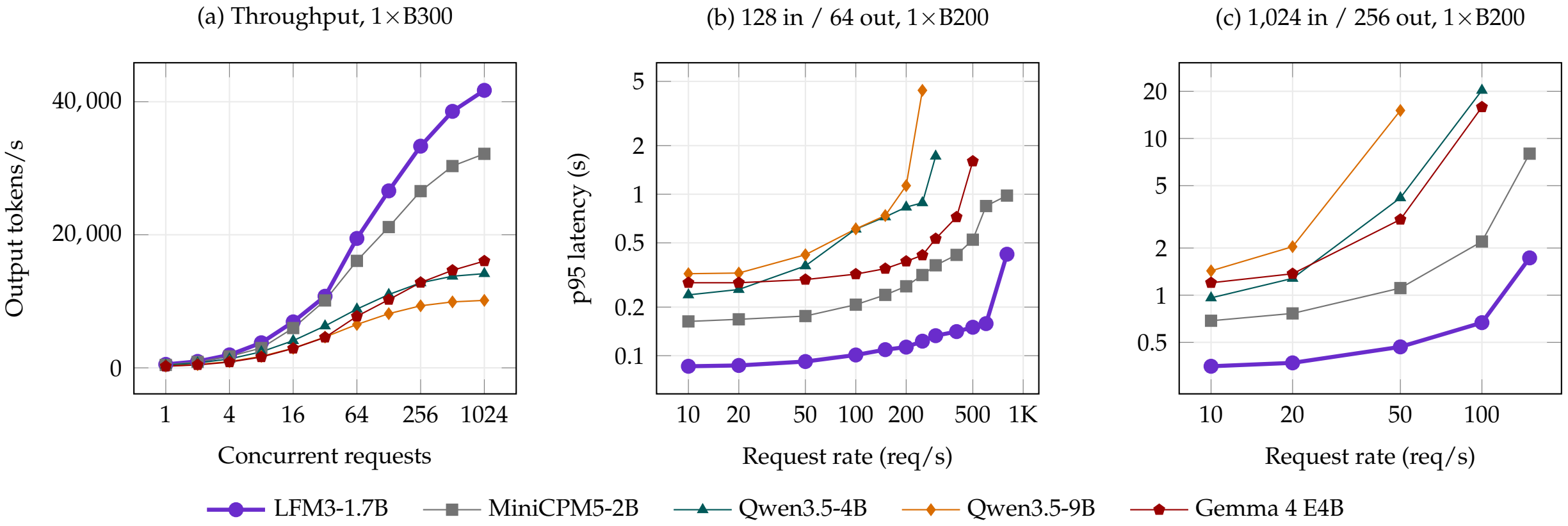

\centering
\begin{tikzpicture}
\begin{groupplot}[
  group style={group size=3 by 1, horizontal sep=1.45cm},
  width=0.335\linewidth, height=5.0cm,
  tick label style={font=\scriptsize}, label style={font=\scriptsize}, title style={font=\scriptsize},
  grid=major, grid style={black!8},
]
\nextgroupplot[xmode=log, log basis x=2, xlabel={Concurrent requests}, ylabel={Output tokens/s}, title={(a) Throughput, 1$\times$B300},
  xtick={1,4,16,64,256,1024}, xticklabels={1,4,16,64,256,1024}, scaled y ticks=false, yticklabel style={/pgf/number format/fixed, /pgf/number format/1000 sep={,}},
  legend to name=gputextlegend, legend columns=5, legend style={font=\scriptsize, draw=none, /tikz/every even column/.append style={column sep=8pt}}]
\input{tables/gpu_text_plot}
\nextgroupplot[xmode=log, ymode=log, xlabel={Request rate (req/s)}, ylabel={p95 latency (s)}, title={(b) 128 in / 64 out, 1$\times$B200},
  xtick={10,20,50,100,200,500,1000}, xticklabels={10,20,50,100,200,500,1K}, ytick={0.1,0.2,0.5,1,2,5}, yticklabels={0.1,0.2,0.5,1,2,5}]
\input{tables/lat_text_0}
\nextgroupplot[xmode=log, ymode=log, xlabel={Request rate (req/s)}, title={(c) 1,024 in / 256 out, 1$\times$B200},
  xtick={10,20,50,100,200}, xticklabels={10,20,50,100,200}, ytick={0.5,1,2,5,10,20}, yticklabels={0.5,1,2,5,10,20}]
\input{tables/lat_text_1}
\end{groupplot}
\end{tikzpicture}

\ref*{gputextlegend}
\caption{\textbf{Serving performance of \lfmtext{} on data-center GPUs.} (a) Output throughput versus concurrency on one B300 (SGLang, BF16, 1,024 input / 256 output tokens, mean of 3 runs). (b, c) p95 end-to-end latency on one B200 under random traffic for two request shapes. \lfmtext{} is served with Liquid's RIPL and the baselines with vLLM, so these panels compare serving systems. Curves end where a model saturates or at the highest rate tested.}
\label{fig:gpu_text}
\end{figure}

\paragraph{GPU serving.} Figure~\ref{fig:gpu_text}a shows output throughput on one NVIDIA B300, served with SGLang 0.5.22 with LFM3 support~\citep{zheng2024sglang} in BF16. Requests have 1,024 input and 256 output tokens, and each point is the mean of three runs. \lfmtext{} has the highest throughput at every concurrency from 1 to 1,024. At 1,024 concurrent requests it produces 41,710 output tokens/s, or 3.6 billion tokens per day. The baselines reach 32,170 tokens/s (MiniCPM5-2B), 16,050 (Gemma 4 E4B), 14,160 (Qwen3.5-4B), and 10,140 (Qwen3.5-9B).

\paragraph{Latency under load.} Figure~\ref{fig:gpu_text}b--c shows the 95th-percentile (p95) end-to-end latency under random traffic at increasing request rates on one NVIDIA B200. These panels compare serving systems as well as models: \lfmtext{} is served with Liquid's real-time inference pipeline (RIPL)~\citep{liquid2026lowlatency} and the baselines with vLLM. Requests arrive as a Poisson process, which models the bursts of independent users. We consider a serving system saturated when its p95 latency grows without bound over the run because requests arrive faster than the engine can complete them. For short requests with 128 input and 64 output tokens, \lfmtext{} stays at or below 158\,ms up to 600 requests/s. At that rate MiniCPM5-2B is at 845\,ms and the other baselines are saturated. For longer requests with 1,024 input and 256 output tokens, \lfmtext{} stays below 700\,ms up to 100 requests/s, where the baselines take between 2.2 and 20.3\,s or are saturated. 

\section{Multimodal Components for the Edge}
\label{sec:components}

This section describes the multimodal components of LFM3: two encoders and a speech output path. We designed them for the on-device constraints of Section~\ref{sec:intro}, using the same hardware-in-the-loop search as for the backbone (Section~\ref{sec:search}). The Liquid vision encoder (Section~\ref{subsec:venc}) is used by \lfmvl{}, \lfmomni{}, and the d1 models. The causal audio encoder (Section~\ref{subsec:aenc}) is used by \lfmaudio{}, \lfmomni{}, and d1-Omni-2B. Speech output, used by \lfmaudio{} and \lfmomni{}, combines a parallel depth decoder with the LiquidCodec speech codec (Sections~\ref{subsec:speechgen} and~\ref{subsec:depth}).

\subsection{Liquid Vision Encoder}
\label{subsec:venc}

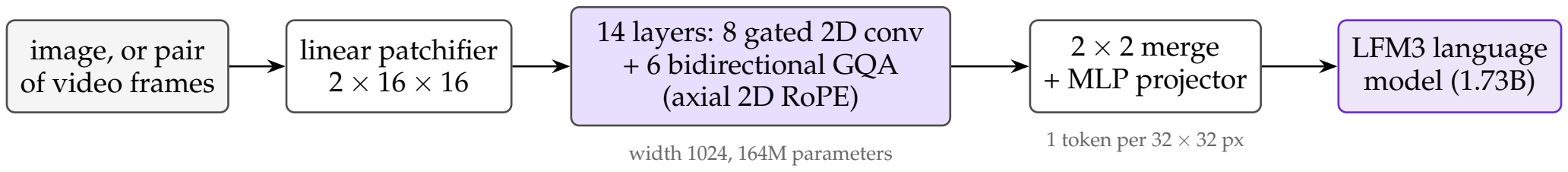
\begin{figure}[t]
\centering
\begin{tikzpicture}[
  font=\scriptsize,
  box/.style={rectangle, rounded corners=2pt, draw=black!70, line width=0.5pt, align=center, minimum height=0.8cm},
  arrow/.style={-{Stealth[length=1.6mm]}, line width=0.5pt},
]
\node[box, fill=black!4, minimum width=1.7cm] (in) at (0,0) {image, or pair\\of video frames};
\node[box, fill=white, minimum width=1.7cm] (patch) at (2.45,0) {linear patchifier\\$2\times16\times16$};
\node[box, fill=liquidlavender!35, minimum width=3.3cm] (enc) at (5.6,0) {14 layers: 8 gated 2D conv\\+ 6 bidirectional GQA\\(axial 2D RoPE)};
\node[box, fill=white, minimum width=1.8cm] (merge) at (8.95,0) {$2\times2$ merge\\+ MLP projector};
\node[box, fill=liquidpurple!12, draw=liquidpurple, minimum width=1.8cm] (lm) at (11.6,0) {LFM3 language\\model (1.73B)};
\draw[arrow] (in) -- (patch); \draw[arrow] (patch) -- (enc); \draw[arrow] (enc) -- (merge); \draw[arrow] (merge) -- (lm);
\node[font=\tiny, text=black!60, below=1pt of enc] {width 1024, 164M parameters};
\node[font=\tiny, text=black!60, below=1pt of merge] {1 token per $32\times32$ px};
\end{tikzpicture}
\caption{\textbf{\lfmvl{} architecture.} Images use dynamic-resolution processing without spatial tiling. Video frames are embedded in pairs, and encoder layers operate independently within each pair. Each $2\times2$ block of patches becomes one visual token for the language backbone.}
\label{fig:vl_arch}
\end{figure}

\begin{figure}[t]
\centering
\begin{tikzpicture}
\begin{axis}[
  width=0.62\linewidth, height=5.2cm,
  xlabel={Encoder + projector compute (TFLOPs, $1024\times768$ image)}, ylabel={Mean accuracy (\%), 13 benchmarks},
  xmin=0, xmax=9.2, ymin=50.5, ymax=57.6, grid=major, grid style={black!8},
  tick label style={font=\scriptsize}, label style={font=\scriptsize},
  nodes near coords, point meta=explicit symbolic, nodes near coords style={font=\scriptsize, anchor=west, xshift=2pt},
]
\addplot[only marks, mark=*, mark size=2.2pt, black!55] coordinates {(0.9,54.8)[Qwen3.5-0.8B] (2.8,55.9)[Qwen3.5-2B] (3.7,54.5)[SigLIP2] (3.8,55.2)[C-RADIOv4] (6.2,55.5)[Kimi-K3] (7.2,51.4)[Penguin]};
\addplot[only marks, mark=*, mark size=3.2pt, liquidpurple, nodes near coords style={font=\scriptsize\bfseries, anchor=south, yshift=3pt, text=liquidpurple}] coordinates {(1.3,55.9)[Liquid encoder (164M)]};
\draw[densely dashed, liquidpurple!60] (axis cs:1.3,55.9) -- (axis cs:2.8,55.9);
\end{axis}
\end{tikzpicture}
\caption{\textbf{Vision encoder quality versus compute.} Mean accuracy over 13 vision-language benchmarks with a shared LFM2.5-230M language backbone, against theoretical encoder-plus-projector FLOPs. The Liquid encoder matches the Qwen3.5-2B encoder at $2.2\times$ lower compute. Compared encoders: Qwen3.5~\citep{qwen2026qwen35}, SigLIP2~\citep{tschannen2025siglip}, C-RADIOv4~\citep{nvidia2026cradiov4}, Penguin~\citep{zhang2026penguinvl}, and Kimi-K3~\citep{kimiteam2026k3}.}
\label{fig:venc}
\end{figure}
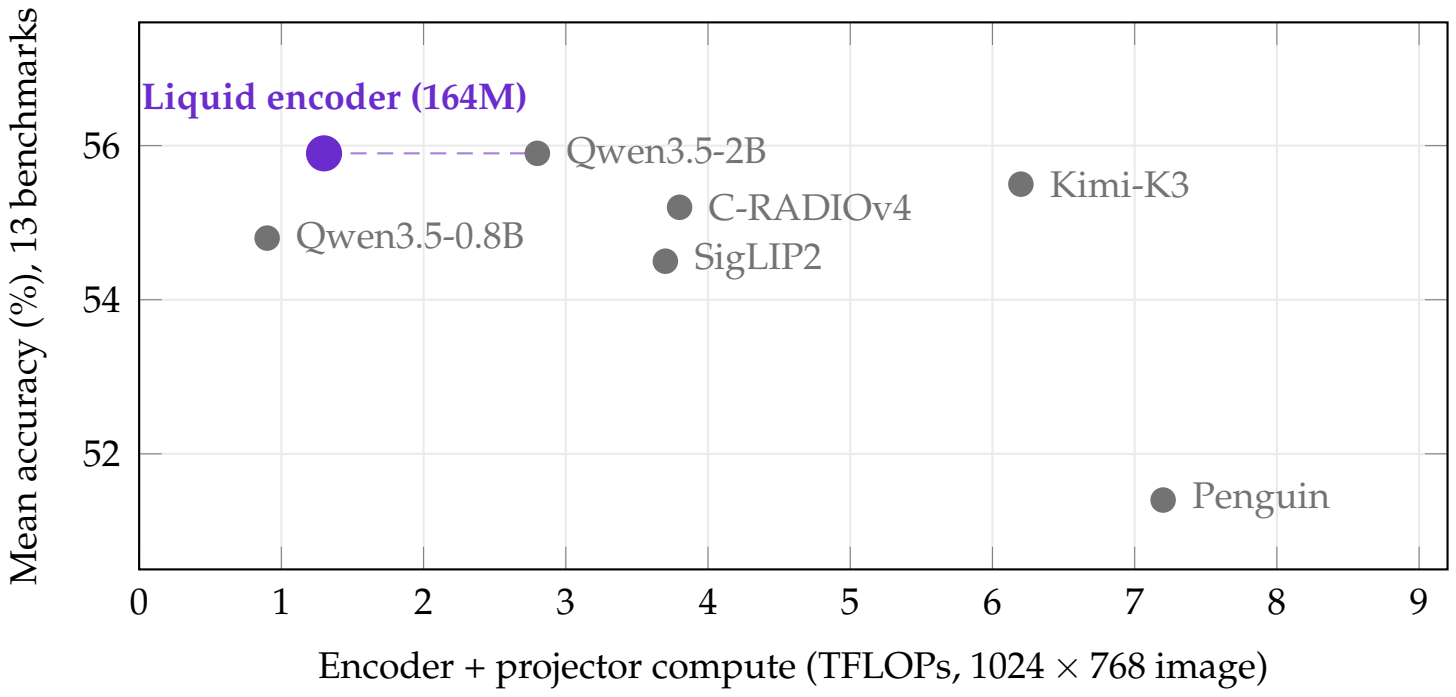

The Liquid vision encoder has 164.2M parameters. With the 25.2M-parameter projector that maps its outputs into the backbone, the total is 189.4M. Most layers are gated 2D convolutions, which mix information between neighboring patches, and the remainder are bidirectional attention layers, which give every patch a view of the whole image. Because convolution cost grows linearly with the number of patches and attention cost grows quadratically, the encoder requires fewer FLOPs than the ViT encoders of comparable accuracy in our comparison (Figure~\ref{fig:venc}).

\paragraph{Architecture.} A linear layer embeds each $16\times16$ patch. The encoder then applies 14 pre-norm layers of width 1024, each followed by a SwiGLU FFN with hidden size 2560 (Figure~\ref{fig:vl_arch}). Eight layers are gated depthwise 2D convolutions, a two-dimensional extension of the LFM2 operator: a linear map produces $(\mathbf{B},\mathbf{C},\tilde{\mathbf{h}})$, and the layer outputs $\mathrm{Linear}_{\text{out}}\big(\mathbf{C}\odot\mathrm{DWConv}_{3\times3}(\mathbf{B}\odot\tilde{\mathbf{h}})\big)$, where the $3\times3$ depthwise convolution runs over the patch grid of one time slice. The other six layers use bidirectional GQA with 16 query heads, 8 KV heads, head dimension 64, QK-Norm, and axial 2D RoPE, in which half of each head's rotary dimensions encode the patch row and the other half the patch column. The first two layers are convolutions, and the two layer types alternate thereafter.

\paragraph{Video.} The encoder processes video two sampled frames at a time. The patch embedding projects each $2\times16\times16$ block, covering the same patch position in two consecutive sampled frames, into a single embedding. These frames need not be adjacent in the original video. A still image is duplicated along the time axis to match this input shape. No encoder layer operates across frame pairs, so temporal information across pairs is combined only in the language backbone. Pairing frames halves the number of time slices relative to encoding each sampled frame separately.

\paragraph{Projector.} The projector applies LayerNorm, concatenates each $2\times2$ block of encoder outputs (pixel unshuffle~\citep{shi2016real}), and maps the result to the backbone width with a two-layer GELU MLP of hidden size 4096. Each visual token therefore covers a $32\times32$-pixel region of one time slice. An image resized to $H'\times W'$ yields $(H'/32)(W'/32)$ visual tokens, and an even number $F$ of sampled frames at the same resolution yields $(F/2)(H'/32)(W'/32)$, excluding text delimiters and timestamps. Images are processed at dynamic resolution without tiling (Section~\ref{subsec:vl_inputs}).

\paragraph{Quality and compute.} To compare the encoders independently of the VLMs in which they were released, Figure~\ref{fig:venc} pairs each with the same LFM2.5-230M language model. Accuracy is the unweighted mean over 13 benchmarks, each scored from 0 to 100 (MME rescaled from 0--2800): ChartQA, DocVQA, TextVQA, POPE, InfoVQA, RealWorldQA, MME, BLINK, MMMU-Pro, MathVista, LogicVista, RefCOCO-M, and MMStar. The Liquid encoder and the Qwen3.5-2B encoder both reach 55.9\%, although per-benchmark scores differ. The Liquid encoder requires 1.3 TFLOPs, whereas the Qwen3.5-2B encoder requires 2.8 ($2.2\times$ more). SigLIP2 reaches 54.5\% at 3.7 TFLOPs. Only Qwen3.5-0.8B uses less compute (0.9 TFLOPs), and it scores 1.1 points lower. FLOP counts include each encoder and its projector for a $1024\times768$ source image under that encoder's own preprocessing.

\subsection{Causal Audio Encoder}
\label{subsec:aenc}

\begin{figure}[t]
\centering
\begin{tikzpicture}[
  font=\scriptsize,
  bx/.style={rectangle, rounded corners=2pt, draw=black!70, fill=white, minimum height=0.95cm, align=center, inner sep=3pt},
  ar/.style={-{Stealth[length=1.4mm]}, line width=0.45pt, draw=black!75},
  rate/.style={font=\tiny, text=liquidpurple},
]
\node[bx, fill=black!4] (w) at (0,0) {16\,kHz\\waveform};
\node[bx] (mel) at (2.3,0) {128-bin log-mel\\25\,ms window};
\node[bx] (ds) at (4.95,0) {3 stride-2 convs\\(freq.\ $\times$ time)};
\node[bx, fill=liquidlavender!35] (enc) at (7.85,0) {17 LFM layers\\10 conv ($k{=}3$) + 7 attention\\causal window 2.56\,s};
\node[bx] (mlp) at (10.6,0) {MLP\\projector};
\node[bx, fill=liquidpurple!12, draw=liquidpurple] (lm) at (12.6,0) {LFM3\\backbone};
\draw[ar] (w)--(mel); \draw[ar] (mel)--(ds); \draw[ar] (ds)--(enc); \draw[ar] (enc)--(mlp); \draw[ar] (mlp)--(lm);
\node[rate] at (3.62,0.68) {100 frames/s};
\node[rate] at (6.25,0.68) {12.5 tokens/s};
\node[rate] at (9.45,0.68) {width 768};
\node[rate] at (11.65,0.68) {width 2048};
\end{tikzpicture}
\caption{\textbf{Causal audio encoder.} Every 8 spectrogram frames (80\,ms) become one audio token. Because every layer is causal with bounded state, tokens are computed and prefilled into the backbone while the user is still speaking.}
\label{fig:aenc}
\end{figure}
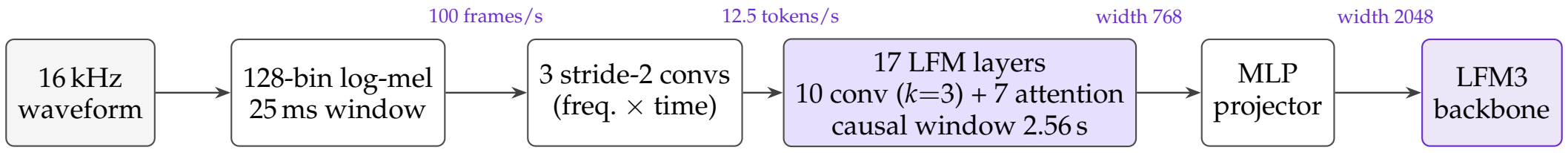

Input audio at 16\,kHz is converted to 128-bin log-mel features with a 25\,ms window and a 10\,ms hop (Figure~\ref{fig:aenc}). Features are not normalized with statistics of the whole recording, so feature extraction stays causal.

The encoder starts with a downsampler made of three stride-2 convolutions over the frequency and time axes, which maps every 8 frames to one 768-dimensional vector. The first convolution is dense and the other two are depthwise-separable. The result is one token per 80\,ms (12.5\,Hz), the same frame rate as the speech codec. The encoder body is a 17-layer LFM2-style stack of width 768 with 10 gated short-convolution layers (kernel size 3) and 7 attention layers (8 query heads and 4 KV heads). The attention layers only see a causal window of 32 tokens, or 2.56\,s.

Because every layer is causal and keeps a bounded state, the encoder's memory does not grow with the length of the recording, and it can follow a live microphone stream. Each 80\,ms token is computed as soon as its input frames have arrived and is prefilled into the backbone right away. Most of a spoken prompt is therefore processed while the user is still speaking, and the time to first token after the end of speech can be as low as 50\,ms. A two-layer MLP with GELU maps the encoder outputs to the width of the backbone.

To pre-train the encoder, we attach an LFM3 decoder pre-trained on text and train on a large automatic speech recognition (ASR) corpus. The LFM3 decoder is then discarded, and the encoder weights initialize the training of \lfmaudio{} and \lfmomni{}.

\subsection{LiquidCodec}
\label{subsec:speechgen}
\label{subsec:codec}

LiquidCodec~\citep{liquid2026codec} is our first in-house speech tokenizer, a 74M-parameter streaming codec used by \lfmaudio{} and \lfmomni{}. It represents 24\,kHz speech as 12 discrete codes per frame at 12.5\,Hz (one frame every 80\,ms). The backbone predicts these codes, and the decoder converts them to speech.
Earlier LFM audio models used Mimi's encoder and residual vector quantization (RVQ)~\citep{defossez2024moshi}, and LFM2.5-Audio replaced only Mimi's decoder, with a Vocos-inspired detokenizer that runs $8\times$ faster than Mimi's decoder~\citep{siuzdak2023vocos,liquid2026lfm25}. LiquidCodec instead uses grouped finite scalar quantization (GFSQ)~\citep{mentzer2024fsq,liao2024fishspeech}, which has no residual ordering and supports MaskGIT-style parallel codebook prediction~\citep{chang2022maskgit,fejgin2026framestacked} (Section~\ref{subsec:depth}).

\begin{figure}[htbp]
    \centering
    \includegraphics[width=0.95\linewidth]{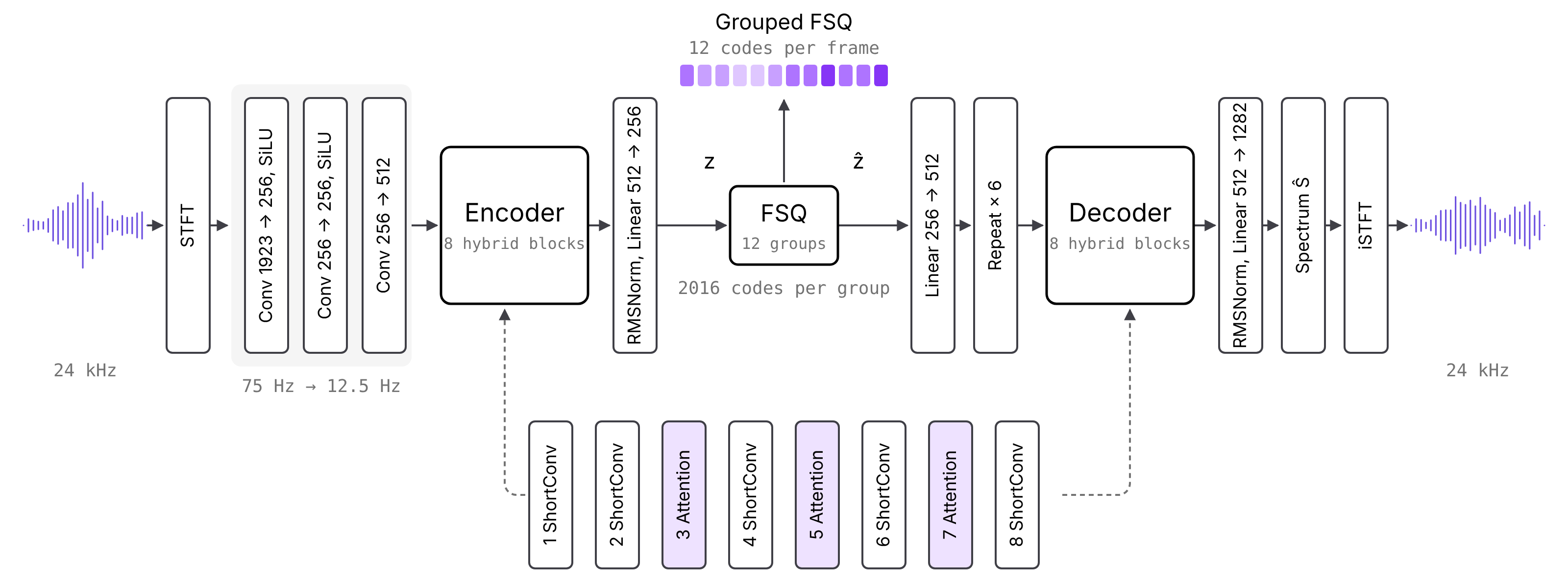}
    \caption{\textbf{LiquidCodec architecture.}}
\label{fig:codec_arch}
\end{figure}

\paragraph{Architecture.} The encoder and decoder use symmetric eight-layer hybrid LFM3 stacks (Figure~\ref{fig:codec_arch} and Appendix~\ref{app:codec}, Table~\ref{tab:codec}). A short-time Fourier transform (STFT) produces spectral coefficients at 75\,Hz, which a convolutional frontend downsamples to 12.5\,Hz before encoding. The 256-dimensional latent is projected to $12\times4=48$ dimensions and quantized in groups of four with levels $(8,7,6,6)$, giving 12 codebooks of $2{,}016$ codes each and a nominal bitrate of $1.65$\,kbps. The quantized groups are concatenated and mapped to frame embeddings, then repeated sixfold to restore 75\,Hz. The decoder predicts spectral coefficients for inverse STFT, avoiding learned transposed-convolution upsampling. Both stacks mix information only from past frames, and the waveform is produced through a fixed-size buffer, so audio can be encoded while it is recorded and played while it is decoded. In FP32 on one Apple M4 Max CPU thread, LiquidCodec encodes at about $361\times$ real time and decodes at $87\times$. This gives $13\times$ faster encoding and $2.9\times$ faster decoding than Mimi (Table~\ref{tab:codec_speed}).

\paragraph{Training.} We pre-train on 264,000 hours of speech in 107 languages for 150,000 steps, with 2.88-second crops, waveform and spectral losses, and no adversarial loss.
To remove metallic artifacts, we then fine-tune for 100,000 steps on 55,000 hours of cleaner multilingual speech natively sampled at 24\,kHz or above, adding adversarial critics on waveforms, spectra, and speech features. Finally, quantization-aware training (QAT)~\citep{Jacob2018Quantization} fine-tunes only the decoder for GGUF deployment with Q4\_0, Q4\_K\_M, and Q8\_0 weight quantization. Q4\_0 reduces decoder weight storage by a factor of $3.5$ compared with BF16.

\paragraph{Reconstruction.} We compare against X-Codec 2~\citep{ye2025llasa}, NanoCodec~\citep{casanova2025nanocodec}, and Mimi~\citep{defossez2024moshi} on LibriSpeech test-clean, Seed-TTS English and Mandarin, and FLEURS~\citep{conneau2023fleurs} German, French, Mandarin, Japanese, and Korean (Appendix~\ref{app:codec}, Table~\ref{tab:codec_recon}). We measure character error rate (CER), SQUIM-estimated MOS (SQMOS)~\citep{kumar2023torchaudio}, wideband PESQ~\citep{rix2001pesq}, ViSQOL~\citep{hines2015visqol}, ECAPA2-based speaker encoder cosine similarity (SECS)~\citep{casanova2022yourtts,thienpondt2024ecapa2}, and mel distance. BF16 LiquidCodec achieves the best ViSQOL and lowest mel distance on all eight sets, and the best SQMOS and SECS on three each, including ties. NanoCodec has the best PESQ and the lowest CER on seven of the eight sets, and the best SQMOS and SECS on four. LiquidCodec reduces mel distance by 20--37\% relative to Mimi. Q4\_0 retains the ViSQOL and mel-distance advantage over the external codecs.

\begin{table}[t]
\centering
\small
\begin{tabular}{l c c c}
\toprule
\textbf{Codec} & \textbf{Codebooks} & \textbf{Encoding RTF} $\downarrow$ & \textbf{Decoding RTF} $\downarrow$ \\
\midrule
\textbf{LiquidCodec} & 12 & $\mathbf{0.0028 \pm 0.0001}$ & $\mathbf{0.0115 \pm 0.0001}$ \\
X-Codec 2~\citep{ye2025llasa} & 1 & $0.7359 \pm 0.0103$ & $0.0379 \pm 0.0009$ \\
NanoCodec~\citep{casanova2025nanocodec} & 13 & $0.2145 \pm 0.0057$ & $0.2543 \pm 0.0061$ \\
Mimi~\citep{defossez2024moshi} & 12 (of 32) & $0.0361 \pm 0.0004$ & $0.0329 \pm 0.0005$ \\
\bottomrule
\end{tabular}
\caption{\textbf{Codec speed.} Real-time factor (processing time divided by audio duration, lower is better) in FP32 on a single CPU thread of an Apple M4 Max.}
\label{tab:codec_speed}
\end{table}

\paragraph{Learnability for speech generation.} Faithful reconstruction does not guarantee that a language model can easily predict a codec's tokens. Each codec's TTS model pairs a pre-trained \lfmtext{} backbone with a six-layer, 1,024-dimensional autoregressive depth decoder that predicts codebooks within each frame. Each model is trained on 101,000 hours in six languages (English, Chinese, German, French, Japanese, and Korean) for 350,000 steps with a global batch size of 256 on eight AMD MI325X GPUs. Each run uses identical batches and ordering, with embeddings and output heads sized for its codec. For Mimi, we use 12 codebooks and upweight its semantic first codebook. We evaluate from text alone, without a reference speech prompt, and aggregate results over three generation seeds. BF16 LiquidCodec achieves the highest UTMOSv2 naturalness score on all eight sets and the lowest error rate on LibriSpeech, both Seed-TTS sets, and FLEURS German (Table~\ref{tab:codec_tts}). Repeating the experiment with a Qwen3-1.7B backbone~\citep{yang2025qwen3} gives consistent results.

\begin{table*}[t]
\centering
\scriptsize
\setlength{\tabcolsep}{3pt}
\resizebox{\textwidth}{!}{%
\begin{tabular}{lcccccccc}
\toprule
& \multicolumn{1}{c}{\textbf{LibriSpeech test-clean}}
& \multicolumn{2}{c}{\textbf{Seed-TTS}}
& \multicolumn{5}{c}{\textbf{FLEURS}} \\
\cmidrule(lr){2-2}\cmidrule(lr){3-4}\cmidrule(lr){5-9}
\textbf{Codec}
& EN & EN & ZH & DE & FR & ZH & JA & KO \\
& WER & WER & CER & WER & WER & CER & CER & CER \\
\midrule
\textbf{LiquidCodec BF16}
& \textbf{3.15} / \textbf{3.31}
& \textbf{3.50} / \textbf{3.39}
& \textbf{1.19} / \textbf{3.01}
& \textbf{5.30} / \textbf{3.20}
& 6.91 / \textbf{3.12}
& 8.82 / \textbf{3.02}
& 7.29 / \textbf{3.05}
& 8.36 / \textbf{2.97} \\
\textbf{LiquidCodec Q4\_0}
& 3.18 / 3.22
& 3.54 / 3.31
& 1.20 / 2.92
& 5.38 / 3.12
& \textbf{5.26} / 3.04
& 7.84 / 2.94
& 7.32 / 2.98
& 6.71 / 2.88 \\
X-Codec 2
& 4.19 / 3.27
& 5.65 / 3.24
& 1.44 / 2.85
& 5.44 / 3.08
& 6.37 / 3.01
& 7.86 / 2.86
& \textbf{5.40} / 2.94
& 6.22 / 2.87 \\
NanoCodec
& 3.32 / 3.19
& 3.95 / 3.29
& 1.27 / 2.88
& 5.36 / 3.01
& 7.72 / 3.02
& \textbf{7.45} / 2.91
& 5.58 / 2.84
& \textbf{5.96} / 2.86 \\
Mimi (12 codebooks)
& 6.27 / 2.89
& 6.15 / 2.98
& 2.12 / 2.53
& 6.14 / 2.78
& 8.73 / 2.67
& 8.35 / 2.53
& 6.27 / 2.49
& 9.81 / 2.54 \\
\bottomrule
\end{tabular}%
}
\caption{\textbf{Speech generation ablation.}
Each cell gives the word or character error rate (\%, lower is better) / UTMOSv2 (higher is better).
All TTS models use a pre-trained LFM3-1.7B backbone with a six-layer
autoregressive depth decoder. Speech is generated from text alone, without a reference speech prompt.
Scores aggregate three generation trials.}
\label{tab:codec_tts}
\end{table*}

\subsection{Parallel Depth Decoder}
\label{subsec:depth}

LiquidCodec represents each audio frame with 12 codes, compared with the eight Mimi codes used in LFM2.5-Audio. Predicting these codes autoregressively with an RQ-Transformer-style depth transformer~\citep{lee2022depthformer,defossez2024moshi} would require 12 sequential steps per frame. To reduce this cost, we use a semi-parallel depth decoder based on iterative masked prediction, drawing on MaskGIT~\citep{chang2022maskgit}, MAR~\citep{li2024mar}, and MaskGIT-style local transformers for speech generation~\citep{fejgin2026framestacked}.

For each audio frame, the backbone's hidden state conditions a three-layer bidirectional depth decoder that predicts the 12 codebook tokens. During training, we mask a random subset of tokens and train the decoder to recover them. At inference, all tokens start masked and are filled in over three passes, with four randomly selected positions predicted per pass. Each pass uses the tokens generated so far. Once the frame is complete, its token embeddings are summed and fed back to the backbone to generate the next frame. Generation therefore remains autoregressive across frames, while the codebooks within a frame are decoded in a few parallel passes.

\section{Pre-Training}
\label{sec:pretraining}

\begin{figure}[t]
\centering
\begin{tikzpicture}[
  font=\scriptsize,
  stage/.style={rectangle, rounded corners=3pt, draw=liquidpurple, line width=0.6pt, align=center, minimum height=1.25cm},
  arrow/.style={-{Stealth[length=1.6mm]}, line width=0.5pt},
]
\node[stage, fill=liquidpurple!6,  minimum width=3.4cm] (s1) at (0,0)    {\textbf{Web \& synthetic}\\$\sim$15T tokens, 4K ctx};
\node[stage, fill=liquidpurple!14, minimum width=2.9cm] (s2) at (3.55,0) {\textbf{Code, math, science}\\3T tokens, 4K ctx};
\node[stage, fill=liquidpurple!26, minimum width=2.9cm] (s3) at (6.75,0) {\textbf{Curated agentic data}\\3T tokens, 32K ctx};
\node[stage, fill=liquidpurple!38, minimum width=2.1cm] (s4) at (9.45,0) {\textbf{Extension}\\500B, 128K};
\node[stage, fill=liquidpurple!50, minimum width=2.1cm] (s5) at (11.75,0) {\textbf{Extension}\\50B, 256K};
\draw[arrow] (s1) -- (s2); \draw[arrow] (s2) -- (s3); \draw[arrow] (s3) -- (s4); \draw[arrow] (s4) -- (s5);
\draw[decorate, decoration={brace, amplitude=5pt, mirror}, line width=0.5pt] ($(s1.south west)+(0,-0.12)$) -- ($(s2.south east)+(0,-0.12)$) node[midway, below=6pt] {main pre-training ($\sim$18T)};
\draw[decorate, decoration={brace, amplitude=5pt, mirror}, line width=0.5pt] ($(s3.south west)+(0,-0.12)$) -- ($(s5.south east)+(0,-0.12)$) node[midway, below=6pt] {mid-training ($\sim$3.5T)};
\end{tikzpicture}
\caption{\textbf{Pre-training stages of \base{}.} Token counts are approximate, and the stages sum to about 22T tokens. Box widths are not to scale.}
\label{fig:pretrain}
\end{figure}
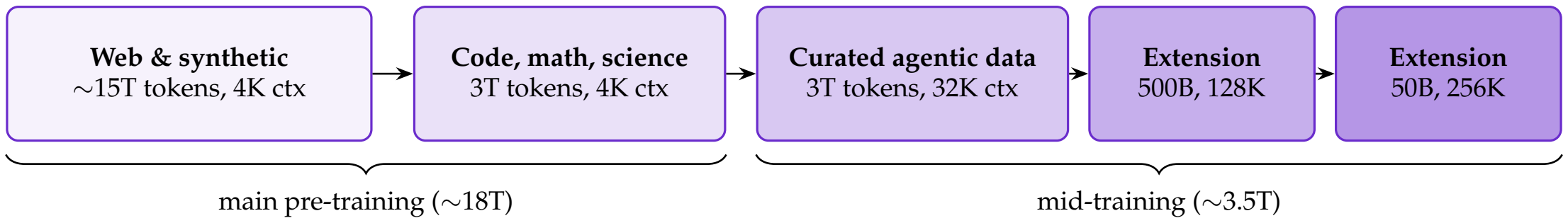

\base{} is pre-trained on about 22T tokens in two phases. The main phase covers about 18T tokens, all at a 4K-token context. The mid-training phase covers the last 3.5T tokens and extends the context window from 4K to 256K tokens. Figure~\ref{fig:pretrain} and Table~\ref{tab:pretrain} summarize the stages.

\begin{table}[t]
\centering
\small
\begin{tabular}{l l r r}
\toprule
\textbf{Phase} & \textbf{Stage and data emphasis} & \textbf{Tokens} & \textbf{Context} \\
\midrule
Main pre-training & Web and synthetic data & $\sim$15T & 4,096 \\
                  & Code, mathematics, and science & 3T & 4,096 \\
\midrule
Mid-training      & Curated, higher-quality data with agentic traces and tool calls & 3T & 32,768 \\
                  & Long-context extension & 500B & 131,072 \\
                  & Long-context extension & 50B & 262,144 \\
\midrule
\textbf{Total}    & & $\sim$22T & \\
\bottomrule
\end{tabular}
\caption{\textbf{Pre-training stages.} The mid-training phase accounts for the final 3.5T tokens.}
\label{tab:pretrain}
\end{table}

\subsection{Data}
\label{subsec:pt_data}

Compared with the LFM2 mixture~\citep{liquid2025lfm2}, the LFM3 mixture contains more scientific papers, more repository-level code, a wider range of knowledge sources, and considerably more mathematics. The main phase starts with web and synthetic data and then moves toward code, mathematics, and science. Multilingual data covers the 16 text languages listed in Section~\ref{subsec:backbone}. Because the 128K vocabulary encodes the newly added non-Latin-script languages much more compactly than the LFM2 vocabulary~\citep{liquid2026tokexp}, the same token budget covers more text in those languages.

\subsection{Mid-Training and Context Extension}
\label{subsec:midtraining}

The last 3.5T tokens use curated, higher-quality data with a larger share of agentic traces and diverse tool calls than the main phase, to prepare the model for agentic post-training. Mid-training also includes chat data with and without thinking traces, formatted with the same chat template as the post-trained \lfmtext{} (Section~\ref{sec:chat}). The base model therefore already follows the chat template. Prompted through it, \base{} starts with a thinking trace by default and answers directly when an empty trace is prefilled.

The context window is extended in three steps: 3T tokens at 32K, 500B tokens at 128K, and 50B tokens at 256K. The released \base{} and \lfmtext{} checkpoints support the full 256K-token window (262,144 tokens). The RoPE base of the global layers is not changed during the extension, because they rotate only the high-frequency half of each head and leave the other half unrotated (Section~\ref{subsec:backbone}). Only the six global layers see the full context, while the sliding-window and convolution layers work on the same local spans at every context length.

We evaluate mid-training checkpoints with and without reasoning, so that gains in one mode cannot hide losses in the other.

\subsection{Base Model}
\label{subsec:base}

We release \base{} for uses that need substantial adaptation, such as language- or domain-specific assistants, training on proprietary data, and research on post-training. All multimodal and decision models in this report are built from it (Figure~\ref{fig:family}).

\section{Chat Format, Reasoning, and Tools}
\label{sec:chat}
The post-trained LFM3 models share one chat interface. \lfmtext{}, \lfmvl{}, and \lfmaudio{} use the same ChatML-style template and the same XML tool-call format described below, and \lfmomni{} uses a ChatML-like variant of the template. They differ in reasoning. \lfmtext{} and \lfmvl{} reason by default, \lfmaudio{} reasons only when a text-only answer is prefilled with an open \texttt{<think>} block, and \lfmomni{} is a non-reasoning model whose answers open with an empty \texttt{<think></think>} block. The audio and omni-modal models also add special tokens that start speech or interleaved text-and-speech output, and they select tasks such as speech recognition or speech synthesis through fixed system prompts (Sections~\ref{sec:audio} and~\ref{sec:omni}). The rest of this section describes the format of \lfmtext{}, which \lfmvl{} shares. The assistant turn opens with a \texttt{<think>} block. Thinking can be turned off by prefilling an empty block, although the model follows this less consistently on reasoning-heavy tasks. By default, reasoning from turns before the latest user message is removed from the context. Tool calls use an XML format that is a superset of the \texttt{qwen3\_coder} format. For example, a call to a weather tool with one argument looks like this:
\begin{center}
\begin{tcolorbox}[width=0.5\linewidth, colback=black!4, colframe=black!20, boxrule=0.4pt, arc=2pt, left=8pt, right=8pt, top=4pt, bottom=4pt]
\small
\begin{verbatim}
<tool_call>
<function=get_weather>
<parameter=city>
Paris
</parameter>
</function>
</tool_call>
\end{verbatim}
\end{tcolorbox}
\end{center}

The template also supports \emph{deferred tool loading}, in which deferred schemas are excluded from the system prompt. The user's agent harness provides a tool search function that returns references to relevant tools in the catalog. The template resolves these references and inserts the corresponding definitions into \texttt{<additional\_tools>} blocks in the tool response. Only the schemas of the tools the model asks for enter the context, so the size of the catalog does not grow the prompt or the KV cache.
\begin{center}
\begin{tcolorbox}[
  width=0.55\linewidth,
  colback=black!2,
  colframe=black!18,
  boxrule=0.3pt,
  arc=1.5pt,
  boxsep=0pt,
  left=6pt,
  right=6pt,
  top=4pt,
  bottom=4pt,
  fontupper=\normalfont\scriptsize,
  fontlower=\normalfont\scriptsize
]

{\normalfont\footnotesize\bfseries Tool search result}\par
\vspace{2pt}
\setlength{\topsep}{0pt}
\setlength{\partopsep}{0pt}
\begin{verbatim}
[
  {"type": "text", "text": "Found 3 matching tools:"},
  {"type": "tool_reference", "name": "$TOOL_NAME_1"},
  {"type": "tool_reference", "name": "$TOOL_NAME_2"},
  {"type": "tool_reference", "name": "$TOOL_NAME_3"}
]
\end{verbatim}

\tcblower

{\normalfont\footnotesize\bfseries Expanded tool response}\par
\vspace{2pt}
\setlength{\topsep}{0pt}
\setlength{\partopsep}{0pt}
\begin{verbatim}
<tool_response>
Found 3 matching tools:
<additional_tools>
{"name": "$TOOL_NAME_1", "parameters": $PARAMETER_SCHEMA_1}
{"name": "$TOOL_NAME_2", "parameters": $PARAMETER_SCHEMA_2}
{"name": "$TOOL_NAME_3", "parameters": $PARAMETER_SCHEMA_3}
</additional_tools>
</tool_response>
\end{verbatim}

\end{tcolorbox}
\end{center}

\section{Text Model: LFM3-1.7B}
\label{sec:posttraining}

\begin{figure}[t]
\centering
\definecolor{ptstage}{HTML}{6A4FD6}
\definecolor{ptteacher}{HTML}{D99FF4}
\definecolor{ptteacherfill}{HTML}{FBF6FE}
\definecolor{ptpanel}{HTML}{F6F6F7}
\definecolor{ptpanelline}{HTML}{D9D9DC}
\definecolor{ptline}{HTML}{6B6B70}
\definecolor{ptlabel}{HTML}{77777C}
\def\pttrack#1{\pttrackA#1\relax}
\def\pttrackA#1{\ifx#1\relax\else#1\kern0.12em\expandafter\pttrackA\fi}
\begin{tikzpicture}[
  x=0.0078cm, y=-0.0078cm, every node/.style={font=\small},
  panel/.style={draw=ptpanelline, fill=ptpanel, line width=0.5pt, rounded corners=0.5pt},
  stage/.style={draw=ptstage, fill=white, line width=0.8pt},
  pill/.style={draw=ptline, fill=white, line width=0.8pt, rounded corners=0.546cm},
  teacher/.style={draw=ptteacher, fill=ptteacherfill, line width=0.8pt},
  lab/.style={anchor=west, text=ptlabel, font=\sffamily\scriptsize},
  link/.style={draw=ptline, line width=0.6pt},
  arr/.style={link, -{Straight Barb[length=1.3mm, width=2.6mm]}},
]
\draw[panel] (36,30) rectangle (1964,360);
\draw[panel] (36,395) rectangle (1964,895);
\node[lab] at (58,77) {\pttrack{STUDENT}};
\node[lab] at (58,440) {\pttrack{TEACHERS}};
\draw[pill] (65,147) rectangle (355,287);
\node at (210,217) {Base model};
\draw[stage] (400,147) rectangle (640,287);
\node at (520,217) {SFT};
\draw[stage] (684,147) rectangle (924,287);
\node at (804,217) {Mixed RL};
\draw[stage] (1075,147) rectangle (1315,287);
\node at (1195,217) {MOPD};
\draw[stage] (1360,147) rectangle (1600,287);
\node at (1480,217) {Agentic RL};
\draw[pill] (1645,147) rectangle (1935,287);
\node at (1790,217) {Final model};
\draw[arr] (362,217) -- (395,217);
\draw[arr] (647,217) -- (679,217);
\draw[arr] (931,217) -- (1070,217);
\draw[arr] (1322,217) -- (1355,217);
\draw[arr] (1607,217) -- (1640,217);
\draw[teacher] (890,459) rectangle (1110,537);
\node at (1000,498) {Math RL};
\draw[teacher] (890,575) rectangle (1110,653);
\node at (1000,614) {Code RL};
\draw[teacher] (890,751) rectangle (1110,829);
\node at (1000,790) {Tool RL};
\foreach \y in {680,702,724} \fill[ptline] (1000,\y) circle (0.9pt);
\draw[arr, rounded corners=0.12cm] (804,294) -- (804,790) -- (885,790);
\draw[arr] (804,498) -- (885,498);
\draw[arr] (804,614) -- (885,614);
\draw[link] (1115,498) -- (1196,498);
\draw[link] (1115,614) -- (1196,614);
\draw[arr, rounded corners=0.12cm] (1115,790) -- (1196,790) -- (1196,293);
\end{tikzpicture}
\caption{\textbf{Post-training pipeline of \lfmtext{}.} Six specialist teachers are trained with RL from the mixed-RL checkpoint and distilled back into it by MOPD.}
\label{fig:posttrain}
\end{figure}
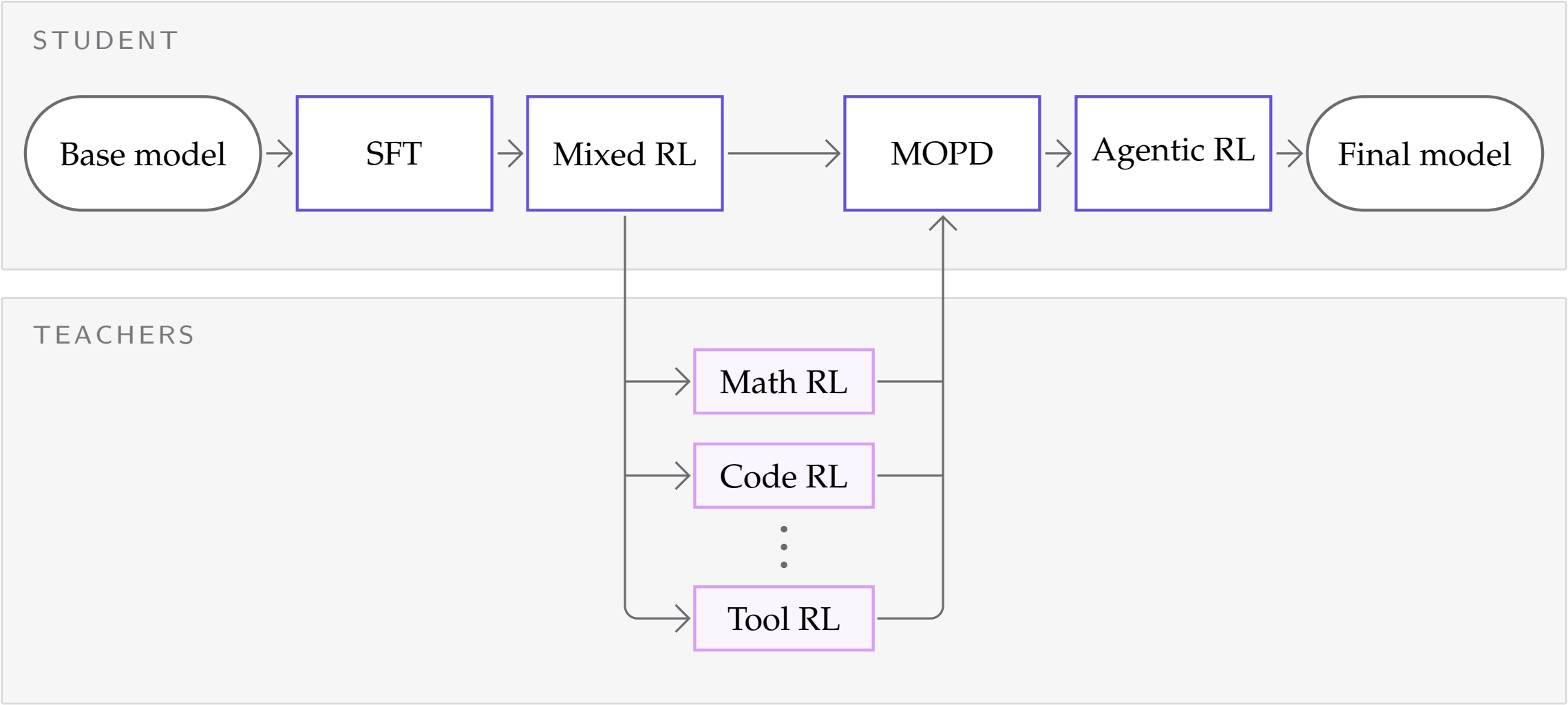

\lfmtext{} is post-trained from \base{} in four stages (Figure~\ref{fig:posttrain}). First, supervised fine-tuning (SFT) teaches the chat format, reasoning, and tool calling on a broad mixture. It ends with a short preference optimization step that removes most repetition loops. Then mixed reinforcement learning (RL) trains on single-turn tasks from many domains. From the mixed-RL checkpoint, we train six specialist RL teachers and distill them back into that checkpoint with multi-domain on-policy distillation (MOPD)~\citep{xiaomi2026mimov2flash, yang2026nemotroncascade2}. Finally, agentic RL trains the model inside existing agent harnesses such as Hermes Agent, Pi, and OpenClaw.

\subsection{Supervised Fine-Tuning}
\label{subsec:sft}

SFT trains in two phases: first on a full mix, then on a smaller, higher-quality mix, before applying a repetition removal step (Table~\ref{tab:sft}). Both mixes span 14 domains: general, chat, knowledge, instruction following, multilingual, math, code, long context, software engineering, terminal use, tool use, customer service agents, search, and office work. Much of the agentic data is recorded inside existing agent harnesses such as OpenClaw, Hermes Agent, Pi, OpenCode, and OpenHands, with their own system prompts and built-in tools. We automatically mask the loss on assistant turns with problems such as broken reasoning or tool-call format, calls to unknown tools or with a missing required argument, overlong reasoning, repetition loops, and empty content.

The first phase trains on the full mix for five epochs at a constant learning rate, first at 64K and then at 128K context. The second phase trains for four epochs at 192K context on the high-quality mix, which keeps a subset of the full mix sources and adds verified or regenerated versions of some prompts. It continues the optimizer state of the first phase and anneals the learning rate.

\begin{table}[t]
\centering
\footnotesize
\setlength{\tabcolsep}{6pt}
\begin{tabular}{@{}lcc@{}}
\toprule
& \textbf{Full mix} & \textbf{High-quality mix} \\
\midrule
Sources & 296 & 155 \\
Samples per epoch & 46M & 13M \\
Epochs & 5 & 4 \\
Context & 64K, then 128K & 192K \\
Trained tokens & 1.31T & 437B \\
Batch size (tokens) & 12.6M & 15.7M \\
Learning rate & $1.8\times10^{-5}$, constant & $2\times10^{-5} \to 10^{-7}$, cosine \\
\bottomrule
\end{tabular}
\caption{\textbf{The two phases of SFT for \lfmtext{}.} Both phases use AdamW with $\beta_2 = 0.95$, a weight decay of 0.1, and gradient clipping at 1.0, on packed sequences with the loss on assistant turns only. The first phase warms up for 200 steps. Trained tokens include padding from sequence packing.}
\label{tab:sft}
\end{table}

\paragraph{Repetition removal.}\label{par:repetition_removal} After the second phase, about a fifth of the model's responses on our repetition benchmark, which samples responses to instruction-following and math prompts, fall into loops, where the model repeats the same span of text until it runs out of tokens. We remove most of these loops with Antidoom~\citep{liquid2026antidoom}, which applies final token preference optimization (FTPO) from Antislop~\citep{paech2025antislop}. First, we sample responses to a set of prompts and find where each loop starts, defined as the first token of a span that then repeats at least four times. Then we build a preference pair at that position, with the loop token as the rejected token and coherent alternatives sampled from the model as the chosen tokens. Finally, we train on these pairs with FTPO, a variant of direct preference optimization (DPO)~\citep{rafailov2023direct} that only changes the logits of the chosen and rejected tokens at the last position. Two mean squared error terms keep the other logits close to the reference model, and the preference loss turns off once the chosen tokens lead by a fixed margin.

We train a low-rank adapter (LoRA)~\citep{hu2022lora} of rank 512 on all linear layers and the output head, on about 12,000 pairs, and merge it into the model. Training stops once the chosen tokens win on 35\% of the pairs, because training past that point makes the model loop more.

On this benchmark, the share of looping responses falls from 20.5\% to 0.4\%. Eight of the nine benchmarks we evaluate before and after this step improve by 5.76 points on average, and the mean response length on AIME 2025 falls from 31,561 to 12,254 tokens, because many long responses were loops that ran until the output limit.

Applied to intermediate checkpoints of both phases, the same step brings the share of looping responses below 1\% on every checkpoint and improves reasoning, coding, instruction-following, and tool-use benchmarks on all of them. The gains are largest on benchmarks with long reasoning, where a loop uses up the output budget and the answer is never written.

\subsection{Mixed Reinforcement Learning}
\label{subsec:mixed_rl}

Mixed RL trains on single-turn tasks from 11 domains. Each task comes with its own verifier, which scores the response with a rule, unit tests, a SQL query, or an LLM judge. Each source has a sampling weight, chosen based on how much learning signal it provides and the quality and amount of its data. Table~\ref{tab:mixed_rl_data} in Appendix~\ref{app:details} gives the share of each domain and how its tasks are verified.

\paragraph{RL objective.} All RL stages optimize the same GRPO-style objective~\citep{shao2024deepseekmath} and differ in which of its optional components they turn on (Table~\ref{tab:rl_objective}). For a prompt $x$, the inference engine samples a group of $G$ responses $y_1, \dots, y_G$ from the rollout policy $\mu$. Each response gets a reward $r_i$ and the advantage $\hat{A}_i = (r_i - \operatorname{mean}_j r_j)/s$, where the scale $s$ is either the standard deviation of the group's rewards or 1. The objective is
\begin{equation}
\label{eq:rl_objective}
\begin{gathered}
\mathcal{J}(\theta) = \mathbb{E}_{x,\; y_{1:G} \sim \mu}\Big[\operatorname{Agg}_{i,t}\big(w_{i,t}\,\ell_{i,t}(\theta) - \beta_{\mathrm{KL}}\,\kappa_{i,t}(\theta)\big)\Big], \\
\ell_{i,t}(\theta) = \min\big(\rho_{i,t}\hat{A}_i,\; \operatorname{clip}(\rho_{i,t}, 1-\epsilon_{\mathrm{low}}, 1+\epsilon_{\mathrm{high}})\,\hat{A}_i\big),
\end{gathered}
\end{equation}
where $t$ indexes the tokens of $y_i$ and $\rho_{i,t} = \pi_\theta / \pi_{\mathrm{old}}$ is the probability ratio of token $t$ between the trained policy and its copy at the start of the step. For negative advantages, a dual clip bounds $\ell_{i,t}$ from below by $c\,\hat{A}_i$. The weight $w_{i,t} = \min(\pi_{\mathrm{old}} / \mu,\, C)$ is a token-level importance weight truncated at $C$. It corrects for the gap between the rollout policy and the trained policy, which comes from differences between the inference engine and the trainer and from asynchronous rollouts that lag behind training. The penalty $\kappa_{i,t} = \pi_{\mathrm{ref}}/\pi_\theta - \log(\pi_{\mathrm{ref}}/\pi_\theta) - 1$ is the k3 estimator of the KL divergence to the reference model $\pi_{\mathrm{ref}}$, which is the starting checkpoint of the stage. $\operatorname{Agg}$ is either token-mean, which averages over all tokens of the group so that long responses weigh more, or seq-mean-token-mean, which averages within each response first so that every response weighs the same. The reward is $r_i = R(x, y_i) - P_{\mathrm{over}}(|y_i|) + B_{\mathrm{len}}(y_i)$, where $R$ is the task reward, the overlong penalty $P_{\mathrm{over}}$ grows linearly from 0 to $\lambda$ over the last $L_c$ tokens before the response limit, as in DAPO's soft overlong punishment~\citep{yu2025dapo}, and the length bonus $B_{\mathrm{len}}$ is described below.

\begin{table}[t]
\centering
\footnotesize
\setlength{\tabcolsep}{4pt}
\begin{tabularx}{\linewidth}{@{}l>{\raggedright\arraybackslash}Xcc@{}}
\toprule
\textbf{Symbol} & \textbf{Component} & \textbf{Mixed RL} & \textbf{Agentic RL} \\
\midrule
$s$ & Advantage scale & 1 & std \\
$\operatorname{Agg}$ & Token aggregation & seq-mean & seq-mean \\
$\epsilon_{\mathrm{low}}$, $\epsilon_{\mathrm{high}}$ & Clip range of the ratio & -- & 0.2, 0.2 \\
$c$ & Dual clip for negative advantages & -- & 3 \\
$C$ & Truncation of the importance weight & 2 & 2 \\
$\beta_{\mathrm{KL}}$ & KL penalty to the starting checkpoint & $2\times10^{-4}$ & 0 \\
$\lambda$, $L_c$ & Overlong penalty & 0.1, 4,096 & none \\
$\alpha_{\mathrm{len}}$ & Length bonus & 0 $\to$ 0.02 & none \\
$R$ & Task reward & Per-task verifier & Episode outcome \\
\midrule
$G$ & Responses per prompt & 16 & 8 \\
& Prompts per step & 256 & 320 \\
& Learning rate & $4\times10^{-6}$ & $2\times10^{-6}$ \\
\bottomrule
\end{tabularx}
\caption{\textbf{Components of the RL objective (Equation~\ref{eq:rl_objective}) in each RL stage.} Seq-mean is seq-mean-token-mean. A scale $s$ of 1 means that advantages are not divided by the standard deviation of the group, and $\beta_{\mathrm{KL}} = 0$ means no KL penalty. The specialist teachers use their own settings.}
\label{tab:rl_objective}
\end{table}

\paragraph{Training setup.} As in Dr.~GRPO~\citep{liu2025understanding}, mixed RL does not divide advantages by the standard deviation ($s = 1$). Each step uses 256 prompts with 16 responses each, prompts of up to 64K tokens and responses of up to 32K tokens, and rollouts that lag at most three steps behind training. Each batch is used for a single optimizer step, so $\rho_{i,t} = 1$ and only $w_{i,t}$ corrects for off-policy rollouts. The run lasts 620 steps with a learning rate of $4\times10^{-6}$.

\paragraph{Length bonus.} During RL, responses grow long, mostly on reasoning tasks. From step 400, we add a length bonus that rewards shorter responses without changing which responses count as correct. It applies only within groups where at least two responses reach the best task score $v^*$ in the group, and only to those top responses. A top response of length $L_i$ gets
\begin{equation}
B_{\mathrm{len}}(y_i) = -\alpha_{\mathrm{len}}\, v^*\, \operatorname{clip}\Big(\frac{L_i - \bar{L}}{\bar{L}}, -1, 1\Big),
\end{equation}
where $\bar{L}$ is the mean length of the top responses. A negative bonus is capped at half the reward gap to the best response with a lower score, so the bonus never puts a worse response above a better one. The length $L_i$ counts the thinking tokens plus half of the answer tokens, so the bonus mostly shortens reasoning. $\alpha_{\mathrm{len}}$ ramps linearly from 0 to 0.02 over 100 steps. Between step 400 and the end of the run, the mean response length falls by about 30\% on GPQA Diamond, IFBench, MMLU-Pro~\citep{wang2024mmlupro}, and MATH-500, and stays the same on AIME 2025.

\paragraph{Results.} Mixed RL improves almost every benchmark in Table~\ref{tab:text}, by 13.3 points on average. The gains also reach the multi-turn agentic benchmarks, although mixed RL trains only on single-turn tasks.

\subsection{Multi-Domain On-Policy Distillation}
\label{subsec:mopd}

Mixed RL still leaves gaps in some domains, so we train one specialist teacher per domain and distill all of them back into one model. Each teacher is an RL run from the mixed-RL checkpoint on its own environments (Table~\ref{tab:mopd-teachers}). The six domains are code, math, tool use, long context, agentic work, and enterprise workflows. The teachers are trained with RL only, which was more stable than SFT followed by RL and caused fewer regressions.

  \begin{table}[b]
  \centering
  \footnotesize
  \setlength{\tabcolsep}{4pt}
  \renewcommand{\arraystretch}{1.15}
  \begin{tabularx}{\linewidth}{@{}l>{\raggedright\arraybackslash\scriptsize}Xccccc@{}}
  \toprule
  \textbf{Domain} & \textbf{\footnotesize Benchmarks} & \textbf{Mixed RL} & \textbf{Teacher} & \textbf{MOPD} & \textbf{$\Delta$} & \textbf{Rec.}
  \\
  \midrule
  Tool use             & BFCL V4, ToolSandbox, $\tau^3$-bench (4-domain avg.)                    & 65.12 & 69.16 & \textbf{70.40} & +5.28  &
  131\% \\
  Code                 & LCB v5, LCB v6, LCB Pro 25Q2, OJBench                                   & 39.34 & 51.12 & 50.59          & +11.25 &
  95\%  \\
  Math                 & GSM8K, GSM-Plus, MATH-500, MATH L5, AIME 25/26, HMMT 25/26              & 70.45 & 75.60 & 75.24          & +4.79  &
  93\%  \\
  Long context         & AA-LCR, RULER (128K)                                                    & 56.38 & 64.02 & 60.90          & +4.52  &
  59\%  \\
  Agentic work         & Claw-Eval (avg., pass\textasciicircum{}3), PinchBench, WebArena-Verified, GDPval, AutomationBench & 49.40 & 54.53 & 53.97 & +4.57 &
  89\% \\
  Enterprise workflows & EnterpriseOps-Gym                                                       & 14.18 & 26.04 & \textbf{26.66} & +12.48 &
  105\% \\
  \bottomrule
  \end{tabularx}
  \caption{\textbf{MOPD results across domains.} Each score is the mean over the
  domain's benchmarks. $\Delta$ is MOPD minus Mixed RL, and Rec.\ is the share of
  the teacher's gain the student recovers. Bold marks a student above its teacher.}
  \label{tab:mopd-teachers}
  \end{table}

MOPD~\citep{yang2026nemotroncascade2} trains the mixed-RL checkpoint on its own rollouts from the environments of all six teachers at once. In on-policy distillation~\citep{agarwal2024policy, gu2024minillm}, the student samples its own responses and learns to match the teacher's token-level distribution on them. Every training prompt is tagged with its environment, and the tag picks the teacher $\pi_{T_j}$. The loss replaces the policy term of Equation~\ref{eq:rl_objective} with a per-token estimate of the reverse KL divergence to the teacher:
\begin{equation}
\mathcal{L}_{\mathrm{MOPD}}(\theta) = \mathbb{E}_{j,\; x \sim \mathcal{D}_j,\; y \sim \mu}\Big[\operatorname{Agg}_{t}\big(\min(\kappa^{T_j}_{t}(\theta),\, 10)\big)\Big], \qquad \kappa^{T}_{t} = e^{\delta_{t}} - \delta_{t} - 1,
\end{equation}
where $\delta_{t} = \log \pi_{T}(y_{t} \mid x, y_{<t}) - \log \pi_\theta(y_{t} \mid x, y_{<t})$. The term $\kappa^{T}$ is the k3 estimator of $D_{\mathrm{KL}}(\pi_\theta \,\|\, \pi_T)$, clipped at 10, and $\operatorname{Agg}$ is seq-mean-token-mean. The loss uses no task reward, and its gradient is taken directly instead of through a policy-gradient estimate.
The teacher scores every token of the student's response, which gives a learning signal even on tasks where the outcome reward is almost always zero. Training prompts are sampled uniformly across the six environments, so each teacher supervises about one sixth of the prompts.

\paragraph{Results.} The student keeps 89--95\% of each teacher's gain on code, math, and agentic work, exceeds its teachers on tool use and enterprise workflows, and keeps 59\% on long context (Table~\ref{tab:mopd-teachers}). Students that exceed their single-task teachers have also been reported for multi-teacher on-policy distillation~\citep{ma2026mopdmultiteacheronpolicydistillation}. 

\subsection{Agentic Reinforcement Learning}
\label{subsec:agentic_rl}

After MOPD, we train with the objective of Equation~\ref{eq:rl_objective} on multi-turn agentic environments, using episode-level outcome rewards (Table~\ref{tab:rl_objective}). The mixture has 20,000 tasks from six sources, from productivity tasks and skill use to information retrieval, multi-step problem solving, professional knowledge work, and business workflow automation, run in the OpenClaw, Hermes Agent, and Pi harnesses. Each environment computes its own score, using an LLM judge whenever evaluation rubrics are provided. Training uses 320 prompts per step with 8 rollouts each and a learning rate of $2\times10^{-6}$. We use a maximum prompt length of 32K tokens and a response length of 96K tokens, which together fill the 128K-token (131,072-token) training context, with a limit of 50 turns per episode. We select the checkpoint at the end of the first epoch.

\paragraph{Results.} While some improvements in agentic capabilities may not be fully captured by existing benchmarks, such as more reliable skill use in harnesses, agentic RL yields the largest improvements on agentic benchmarks. SWE-bench Verified rises from 37.20 to 43.40, MCP-Atlas from 27.36 to 32.57, Terminal-Bench 2.1 from 7.87 to 12.92, and Claw-Eval pass\textasciicircum{}3 from 46.73 to 51.40 (Table~\ref{tab:text}). Excluding these four benchmarks and the three AA-Omniscience scores, the remaining 22 scores change by 1.5 points on average in either direction. The AA-Omniscience index rises from $-19.50$ to 0.50 in this stage, as the non-hallucination rate rises from 64.72 to 92.93 and accuracy falls from 11.67 to 7.07.

\subsection{RL Infrastructure}
\label{subsec:rl_infra}

All RL stages, including MOPD, run on one infrastructure built on top of verl~\citep{sheng2024hybridflow} and SGLang~\citep{zheng2024sglang}. Even at 1.7B parameters, generating rollouts is a large part of the cost of RL. With our typical ratio of training to inference GPUs, the trainer spent 13\% of each step of mixed RL waiting for rollouts and about two thirds updating the policy, and less than a tenth of each step of agentic RL waiting for rollouts. In agentic RL, the number and reliability of the environments also limited training, so the infrastructure is built to scale environments and sandboxes as well as generation. The same infrastructure also runs RL on images and videos for our vision-language models (Section~\ref{sec:vision}).

\paragraph{Environments and harnesses.} Adding an environment, including a multi-turn environment with its own agent harness, only adds training data and does not change the harness or the trainer. A harness reaches the model only through its chat API calls, so we intercept these calls and send them to the inference engines of the training job. Any harness that uses a standard chat API can therefore be used for training. We mix harnesses in the same way as tasks. When several harnesses can run a task, each rollout picks one at random, so that training does not favor the prompts, tool schemas, or history handling of a single harness.

\paragraph{Sandboxes.} Agentic episodes run in sandboxes on an elastic CPU cloud that is separate from the GPU cluster, so the number of sandboxes grows with the number of rollouts and not with the number of GPUs. Agentic RL runs up to 2,560 episodes in parallel and about 150,000 episodes in total. At this scale, some episodes fail for reasons unrelated to the model, for example because a sandbox does not start, a tool server crashes, a harness hangs, or a judge call times out. A reward of zero for these episodes would penalize behavior that may have been correct, and this noise grows with the number of environments. An episode that fails for a reason outside the policy, or whose score could not be measured, therefore gets an advantage of zero instead of a reward of zero. In the runs behind the released models, such failures affected well under 1\% of episodes.

\paragraph{Token-in, token-out.} The policy gradient must be computed on the tokens that the policy sampled, but a harness exchanges only text with the model. It sends the whole conversation at every call, and the history it sends is often not what the model generated. Harnesses drop earlier reasoning, rewrite tool-call identifiers, or serialize tool arguments again, and the chat template itself removes the reasoning of turns before the latest user message (Section~\ref{sec:chat}). Tokenizing this history again would give tokens that the policy never sampled. We therefore keep the token sequences on the rollout side. When a call only appends tool results or a user message, its prompt is the previous prompt, the sampled tokens, and the newly rendered messages, so no earlier token is tokenized again. The reasoning that a harness drops is restored before this check, so that dropped reasoning alone does not break the sequence. When the history changed in any other way, it is rendered again and the episode continues as a new sequence. Each sequence holds exactly the tokens that the inference engine processed, so rendering again never misaligns rollout and training tokens. It only splits the episode into several training sequences, which share its reward.

\paragraph{Disaggregated training.} Training and rollout are disaggregated: the trainer and the inference engines run on two disjoint pools of GPUs. We set the ratio of training to inference GPUs for each run so that both pools stay busy, and the engines generate without interruption. Groups of rollouts go to the trainer as soon as they are complete, and the trainer sends new weights to the engines after each optimizer step. Requests that are still running at that moment are interrupted and then continue with the new weights, as in AReaL~\citep{fu2025areal} and PipelineRL~\citep{piche2025pipelinerl}, so long episodes are not discarded at each update, and one response can be sampled by several versions of the policy. Training is therefore asynchronous and slightly off-policy. Every token records the version of the policy that sampled it, and we use a maximum staleness of 3, so no group is more than three policy versions behind the trainer. The importance weight $w_{i,t}$ of Equation~\ref{eq:rl_objective} corrects for the remaining gap. In practice, groups were about one step old on average, and the per-token KL divergence between the inference engine and the trainer stayed below $10^{-3}$ in all the runs behind the released models. MOPD uses the same setup with an extra pool of GPUs for the teachers.

\subsection{Evaluation}
\label{subsec:text_eval}

\paragraph{Setup.} We compare \lfmtext{} with LFM2.5-2.6B~\citep{liquid2026lfm25}, MiniCPM5-2B~\citep{openbmb2026minicpm5}, Gemma 4 E4B~\citep{gemma2026gemma4}, Qwen3.5-4B, and Qwen3.5-9B~\citep{qwen2026qwen35} on 29 scores in seven groups: agents, tool use, agentic coding, coding, instruction following, knowledge, and long context (Table~\ref{tab:text}). All models are served with vLLM~\citep{kwon2023efficient} in BF16 at their full context length, which is 262,144 tokens for \lfmtext{}, Qwen3.5-4B, and Qwen3.5-9B and 131,072 tokens for the other three models. Unless noted otherwise, every evaluation uses temperature 0.6 and top-$p$ 0.95, with no output limit other than the context length. Appendix~\ref{app:text_eval} lists the settings for individual benchmarks. The average is the unweighted mean of all 29 scores.

\begin{table}[t]
\centering
\footnotesize
\setlength{\tabcolsep}{3pt}
\resizebox{\linewidth}{!}{\begin{tabular}{lcccc@{\hspace{10pt}}ccccc}
\toprule
& \multicolumn{4}{c}{\textbf{LFM3-1.7B}} & & & & & \\
\cmidrule(lr){2-5}
\textbf{Benchmark} & SFT & Mixed RL & MOPD & \makecell{\textbf{Agentic RL}\\\textbf{(final)}} & \makecell{LFM2.5\\2.6B} & \makecell{MiniCPM5\\2B} & \makecell{Gemma 4\\E4B} & \makecell{Qwen3.5\\4B} & \makecell{Qwen3.5\\9B} \\
\# Params & \multicolumn{4}{c}{1.7B} & 2.6B & 2.5B & 8B & 4.7B & 9.7B \\
\midrule
\multicolumn{10}{l}{\textit{Agents}} \\
LiveClaw & 22.01 & 36.36 & 42.78 & \textbf{45.60} & 14.70 & 30.37 & 20.36 & 19.94 & \underline{35.77} \\
Claw-Eval General (EN), avg. & 58.81 & 64.85 & 68.16 & \textbf{68.64} & 62.63 & 60.74 & 56.14 & 61.96 & \underline{66.53} \\
Claw-Eval General (EN), pass\textasciicircum{}3 & 23.36 & 41.12 & 46.73 & \underline{51.40} & 37.52 & 34.58 & 22.43 & 42.99 & \textbf{51.87} \\
BrowseComp-Plus (OpenClaw subset) & 15.67 & 37.67 & 37.33 & \underline{37.00} & 26.33 & 16.83 & 21.00 & 24.67 & \textbf{38.00} \\
WebArena-Verified & 23.09 & 33.07 & 34.36 & \textbf{38.42} & 3.02 & 9.11 & 17.06 & 21.92 & \underline{28.94} \\
EnterpriseOps-Gym & 8.09 & 14.18 & 26.66 & \underline{28.20} & 7.94 & 13.41 & 9.86 & 25.96 & \textbf{28.97} \\
AutomationBench (public) & 25.03 & 37.15 & 39.73 & \textbf{41.29} & 0.94 & 4.71 & 1.92 & 8.67 & \underline{15.10} \\
\midrule
\multicolumn{10}{l}{\textit{Tool use}} \\
BFCL V4 & 58.52 & 68.22 & 70.48 & \textbf{71.39} & 55.89 & 62.65 & 48.25 & 55.12 & \underline{62.83} \\
ToolSandbox & 66.38 & 76.34 & 80.99 & \textbf{80.36} & \underline{78.04} & 68.16 & 69.27 & 75.40 & 76.41 \\
MCP-Atlas & 12.70 & 21.17 & 27.36 & 32.57 & 16.45 & 26.38 & 6.19 & \underline{41.37} & \textbf{42.67} \\
$\tau^3$-bench (4 domains), avg. & 51.73 & 56.36 & 68.19 & \underline{68.01} & 56.77 & \textbf{69.44} & 33.53 & 65.98 & 67.11 \\
\midrule
\multicolumn{10}{l}{\textit{Agentic coding}} \\
SWE-bench Verified (OpenCode) & 21.80 & 37.80 & 37.20 & \underline{43.40} & 18.00 & 34.80 & 0.50 & 41.20 & \textbf{51.20} \\
SWE-bench Multilingual (OpenCode) & 10.00 & 19.00 & 19.67 & 23.00 & 8.00 & 15.67 & 0.67 & \underline{23.33} & \textbf{35.00} \\
Terminal-Bench 2.1 (OpenCode) & 2.25 & 7.12 & 7.87 & 12.92 & 0.00 & 5.62 & 0.00 & \underline{13.48} & \textbf{17.98} \\
\midrule
\multicolumn{10}{l}{\textit{Coding}} \\
LiveCodeBench v6 & 52.23 & 68.39 & 74.03 & \textbf{73.46} & 60.57 & 70.52 & \underline{71.00} & 61.99 & 69.86 \\
LiveCodeBench Pro 25Q2 & 12.58 & 6.29 & 30.54 & \underline{31.74} & 19.16 & 29.34 & 29.94 & 24.25 & \textbf{34.43} \\
SciCode & 19.79 & 29.51 & 30.21 & \underline{28.47} & 16.32 & 27.78 & 25.00 & 23.02 & \textbf{31.60} \\
\midrule
\multicolumn{10}{l}{\textit{Instruction following}} \\
IFEval & 87.68 & 96.92 & 96.57 & \textbf{96.66} & \underline{95.39} & 87.83 & 90.02 & 92.52 & 92.08 \\
IFBench & 48.16 & 72.45 & 71.16 & \textbf{73.03} & 60.48 & \underline{62.08} & 44.56 & 38.16 & 48.84 \\
IFStruct & 61.80 & 94.75 & 95.35 & \textbf{93.72} & 82.18 & 72.65 & 78.45 & 87.05 & \underline{89.20} \\
Multi-IF & 75.23 & 88.54 & 89.23 & \textbf{89.10} & \underline{84.80} & 73.19 & 81.03 & 80.32 & 84.44 \\
\midrule
\multicolumn{10}{l}{\textit{Knowledge}} \\
GPQA Diamond & 54.04 & 61.41 & 62.83 & 63.37 & 57.78 & 65.15 & 57.88 & \underline{75.76} & \textbf{80.40} \\
Humanity's Last Exam (no tools) & 6.54 & 7.41 & 8.06 & 7.17 & 5.88 & 8.20 & 4.77 & \underline{12.84} & \textbf{16.41} \\
Humanity's Last Exam (with tools) & 5.28 & 10.33 & 9.87 & \underline{13.90} & 9.60 & 11.50 & 6.00 & 11.60 & \textbf{17.50} \\
AA-Omniscience index (public) & -63.17 & -18.67 & -19.50 & \textbf{0.50} & -33.17 & \underline{-5.00} & -15.33 & -57.17 & -28.00 \\
\quad accuracy & 9.67 & 12.00 & 11.67 & 7.07 & 8.75 & 9.13 & 9.83 & \textbf{15.67} & \underline{13.17} \\
\quad non-hallucination rate & 19.37 & 65.15 & 64.72 & \textbf{92.93} & 53.69 & \underline{84.44} & 72.09 & 13.64 & 52.59 \\
\midrule
\multicolumn{10}{l}{\textit{Long context}} \\
AA-LCR & 35.84 & 52.22 & 54.33 & \underline{52.83} & 6.00 & 49.34 & 39.33 & 52.67 & \textbf{62.00} \\
RULER (128K) & 47.77 & 60.55 & 67.47 & 65.56 & 1.15 & 37.96 & 18.82 & \underline{84.63} & \textbf{87.11} \\
\midrule
\textbf{Average} (29 scores) & 30.08 & 43.37 & 46.69 & \textbf{49.37} & 31.55 & 39.19 & 31.74 & 39.27 & \underline{47.24} \\
\bottomrule
\end{tabular}
}
\caption{\textbf{Evaluation of \lfmtext{}.} The SFT, Mixed RL, and MOPD columns are earlier checkpoints of \lfmtext{}, and the Agentic RL column is the released model. Best score per row among the released models in bold, second best underlined. All models are evaluated by Liquid AI and served the same way (vLLM, BF16, full context length). For AA-Omniscience we report the index together with its accuracy and non-hallucination components. The index scores $+1$ for a correct answer, $-1$ for an incorrect one, and $0$ for an abstention, scaled to $[-100,100]$. The non-hallucination rate is the share of questions not answered correctly on which the model did not give an incorrect answer. Benchmark references are listed in Appendix~\ref{app:benchrefs}.}
\label{tab:text}
\end{table}

\paragraph{\lfmtext{} has the highest average of the six models.} It averages 49.37 over the 29 scores, ahead of Qwen3.5-9B at 47.24, a model with more than five times as many parameters, and far ahead of its predecessor LFM2.5-2.6B at 31.55. It improves on LFM2.5-2.6B on 28 of the 29 scores.

\paragraph{The lead comes from agents, tool use, and instruction following.} On the seven agent benchmarks, \lfmtext{} averages 44.4, against 37.9 for Qwen3.5-9B. The widest margins are on long tasks in browsers and business applications, such as AutomationBench, where it scores 41.29 against 15.10 for Qwen3.5-9B. It leads two of the four tool-use benchmarks, BFCL V4~\citep{patil2025bfcl} and ToolSandbox~\citep{lu2024toolsandbox}, and is best on all four instruction-following scores. Its largest gap in these groups is MCP-Atlas, with 32.57 against 42.67 for Qwen3.5-9B.

\paragraph{Larger models still know more, but \lfmtext{} rarely guesses.} On GPQA Diamond~\citep{rein2024gpqa}, \lfmtext{} scores 63.37 and Qwen3.5-9B 80.40. Search narrows the gap: on Humanity's Last Exam~\citep{phan2025hle}, \lfmtext{} goes from 7.17 to 13.90 with tools, above Qwen3.5-4B with the same tools. On AA-Omniscience it has the lowest accuracy of the six models but the only positive index, because it declines most questions it cannot answer instead of guessing.

\paragraph{Agentic coding and long-context retrieval remain weak.} \lfmtext{} has the best LiveCodeBench v6~\citep{jain2024livecodebench} score, but on the three agentic coding benchmarks it averages 26.4, against 34.7 for Qwen3.5-9B. On RULER at 128K~\citep{hsieh2024ruler} it scores 65.56, against 84.63 and 87.11 for the two Qwen3.5 models, up from 1.15 for LFM2.5-2.6B. We recommend \lfmtext{} for local agents, tool calling, structured outputs, and fine-tuning on a domain, with retrieval or search for knowledge-heavy tasks, and not for agentic coding or complex multi-step reasoning.

\paragraph{Each stage improves a different skill.} The SFT, Mixed RL, and MOPD columns of Table~\ref{tab:text} show the checkpoints before the release. Mixed RL brings most of the gain on instruction following, with IFBench going from 48.16 to 72.45 and IFStruct from 61.80 to 94.75, and on tool use, with BFCL V4 going from 58.52 to 68.22. MOPD helps most on competitive programming, enterprise workflows, conversational tool use, and long context, with LiveCodeBench Pro going from 6.29 to 30.54, EnterpriseOps-Gym from 14.18 to 26.66, $\tau^3$-bench from 56.36 to 68.19, and RULER at 128K from 60.55 to 67.47. Agentic RL then improves agentic coding and tool use inside agent harnesses, and makes the AA-Omniscience index positive (Section~\ref{subsec:agentic_rl}).

\begin{wrapfigure}{r}{0.42\linewidth}
\vspace{-12pt}
\centering
\begin{tikzpicture}
\begin{axis}[
  width=\linewidth, height=4.4cm, ybar, /pgf/bar width=14pt, ymin=0, ymax=12000, enlarge x limits=0.18,
  symbolic x coords={SFT, MRL, MOPD, ARL}, xtick=data, xticklabels={SFT, Mixed\\RL, MOPD, Agentic\\RL},
  ylabel={Mean response tokens}, ytick={0,4000,8000,12000}, yticklabels={0,4K,8K,12K}, scaled y ticks=false,
  xticklabel style={font=\scriptsize, align=center}, yticklabel style={font=\scriptsize}, label style={font=\scriptsize},
  ymajorgrids, grid style={black!8}, axis line style={black!40}, tick style={black!40}, major x tick style={draw=none},
  nodes near coords, point meta=explicit symbolic, every node near coord/.append style={font=\scriptsize, text=black!75},
]
\addplot[fill=liquidpurple, draw=none] coordinates {(SFT,8176) [8.2K] (MRL,7360) [7.4K] (MOPD,9595) [9.6K] (ARL,9867) [9.9K]};
\end{axis}
\end{tikzpicture}
\caption{\textbf{MOPD makes responses longer.} Mean response length after each post-training stage, averaged over AIME 2025, GPQA Diamond, IFBench, and MMLU-Pro.}
\label{fig:posttrain_progress}
\vspace{-8pt}
\end{wrapfigure}
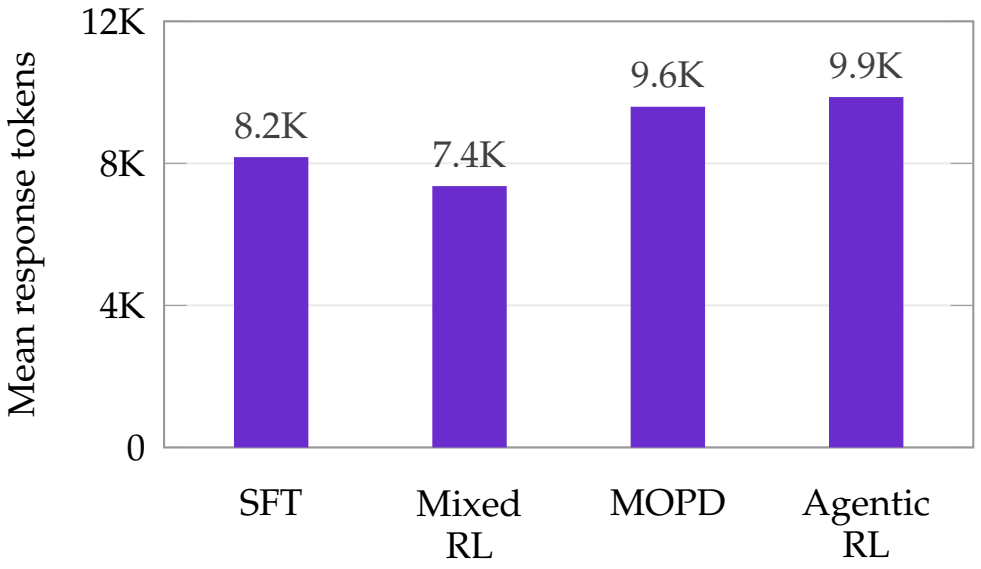
\paragraph{MOPD makes responses longer.} The mean response length falls by 10\% with mixed RL, rises by 30\% with MOPD, and changes little after that (Figure~\ref{fig:posttrain_progress}). The drop comes from the length bonus of mixed RL, which shortens GPQA Diamond responses by about a third (Section~\ref{subsec:mixed_rl}). The rise comes mostly from math, where MOPD makes AIME 2025 responses 64\% longer while the score rises by 18.78 points (Tables~\ref{tab:posttrain_results} and~\ref{tab:posttrain_length} in Appendix~\ref{app:details}), consistent with the student adopting the longer reasoning of its math teacher.

\paragraph{Recommended sampling.} For chat, tool use, agents, and coding we recommend temperature 0.1, top-$k$ 50, and repetition penalty 1.1. For mathematics and STEM reasoning we recommend temperature 1.0, top-$p$ 0.95, and top-$k$ 20.

\section{Vision-Language Model: LFM3-VL-2B}
\label{sec:vision}

\lfmvl{} combines the LFM3 language backbone with the pre-trained Liquid vision encoder (Section~\ref{subsec:venc}). It has 1.92B parameters, with 1.73B in the language model, 164M in the vision encoder, and 25M in the projector, and its 128K-token context window covers visual and text inputs as well as generated tokens. Earlier LFM vision models, LFM2-VL and LFM2.5-VL, used SigLIP2 encoders~\citep{tschannen2025siglip}. \lfmvl{} replaces that encoder, is the first LFM vision model to accept video, and reasons step by step before answering. On eight embodied-reasoning benchmarks, it averages 64.4, compared with 48.0 for LFM2.5-VL-3B (Table~\ref{tab:vl}).

\subsection{Input Processing}
\label{subsec:vl_inputs}

Images keep their aspect ratio and are processed at variable resolution~\citep{dehghani2023patch, wang2024qwen2}. The default processor resizes each image so that both sides are multiples of 32 pixels and the pixel count lies between 65,536 and 16,777,216. Because the encoder uses $16\times16$ patches and the projector merges each $2\times2$ block into one language-model token, these limits correspond to 64--16,384 visual tokens per image. In the chat template, each visual span is wrapped in \texttt{<|vision\_start|>} and \texttt{<|vision\_end|>}, and an \texttt{<|image|>} or \texttt{<|video|>} placeholder inside the span marks the modality. The processor expands this placeholder to match the visual-token grid, so the markers add only a few tokens beyond the counts above.

Video follows the same pipeline with a temporal dimension. Frames are sampled at 2 frames per second, with a minimum of 4 frames, and the processor groups consecutive sampled frames into pairs for temporal patching before applying the same spatial merge. Timestamp text marks each pair in the language-model input. The default budget of 25,165,824 pixels across all sampled frames corresponds to at most 12,288 visual tokens, excluding timestamps and boundary markers. At inference, the released checkpoint accepts up to 768 sampled frames, and users can lower the frame rate or the frame limit to shorten the input and speed up inference at the cost of temporal coverage.

\subsection{Training Overview}
\label{subsec:vl_training}

Training starts from \base{} and the separately pre-trained Liquid vision encoder (Section~\ref{subsec:venc}), connected by a randomly initialized projector. The first stage trains only the projector. Vision mid-training, vision SFT, and vision RL then train all parameters, and a final MOPD stage combines the vision-RL teacher with the mixed-RL text teacher of Section~\ref{subsec:mixed_rl}.

Table~\ref{tab:vl_training} lists the three stages before RL. All of them use the Muon optimizer~\citep{jordan2024muon} with a next-token prediction loss on assistant turns' reasoning and answers.

\begin{table}[htbp]
\centering
\small

\resizebox{\linewidth}{!}{%
\begin{tabular}{@{}llllll@{}}
\toprule
Stage & Trainable & Tokens & Peak LR & Schedule &  Sequence cap \\
\midrule
Projector warmup & Projector & 15B & $10^{-4}$ & Constant; 250-step warmup  & 64K \\
Vision mid-training & All & 530B & $5\times10^{-5}$ & WSD; final 20\% decay & 64K \\
Vision SFT & All & 280B & $5\times10^{-5}$ & Cosine decay &  64K \\
\bottomrule
\end{tabular}
}
\caption{\textbf{Training before vision RL.} Token counts include text and visual tokens.}
\label{tab:vl_training}
\end{table}

\subsection{Projector Warmup and Vision Mid-Training}
\label{subsec:vl_midtrain}

\paragraph{Data.}
Projector warmup and mid-training share one data mixture, drawn from 486 image and video sources. These cover captioning and general visual question answering, documents and OCR, charts and tables, mathematics and science, object grounding, GUI understanding, spatial and embodied reasoning, video, and multilingual tasks (Table~\ref{tab:vl_midtrain_domains} in Appendix~\ref{app:details} gives a source-level breakdown). After filtering, deduplication, and decontamination against all evaluation sets, the mixture contains about 200B text and visual tokens.

\paragraph{Projector warmup.}
During warmup, the vision encoder and language model stay frozen, and only the projector is updated, with gradients flowing back to it through the language model. Weight decay is 0.1, and videos are capped at 384 sampled frames.

\paragraph{Mid-training.}
Mid-training then unfreezes the language model and vision encoder and trains them jointly with the projector, keeping the same image and video budgets and the 384-frame cap. To retain text ability, one text-only example from the full SFT mix (Section~\ref{subsec:sft}) is sampled for every nine multimodal examples. Momentum is 0.95 and weight decay 0.1, and the learning rate decays to one tenth of its peak over the final 20\% of the run.

\subsection{Supervised Fine-Tuning}
\label{subsec:vl_sft}

Vision SFT continues from the final mid-training checkpoint and trains all parameters for about 280B tokens. Its data combines two groups. The first is the high-quality text-only mix of Section~\ref{subsec:sft}, which supplies instruction following, tool calling, and agentic trajectories. The second is a curated multimodal mixture covering instruction following, reasoning, grounding, perception, GUI understanding, and image and video question answering (Table~\ref{tab:vl_sft_domains} in Appendix~\ref{app:details}), in which every retained example contains at least one assistant reasoning turn. Sampling weights are set so that training makes two passes over each group.

The learning rate decays to $5\times10^{-6}$, while momentum, weight decay, and the image and video budgets stay as in mid-training. SFT ends with the repetition-removal step of Section~\ref{par:repetition_removal}, extended to image and video inputs~\citep{liquid2026antidoom}.

\subsection{Vision Reinforcement Learning}
\label{subsec:vl_rl}

Vision RL starts from the SFT model and optimizes it with GSPO~\citep{zheng2025gspo}. The training prompts span seven areas, including documents, charts, mathematical reasoning, grounding, spatial puzzles, and GUI actions (Table~\ref{tab:vl_rl_data} in Appendix~\ref{app:details} gives their shares).

\paragraph{Data and reward quality.}
Before training, we filter the prompts for correctness with off-the-shelf language models and revise reward functions that did not match their intended task. The resulting rewards include answer matching, numeric comparison, text equivalence, OCR similarity, bounding-box checks, and an LLM judge (Qwen3.6-35B-A3B).

\paragraph{Objective and training setup.}
GSPO clips and optimizes a length-normalized sequence-level likelihood ratio, here with lower and upper clipping bounds of 0.0003 and 0.0004. We add no KL penalty, response-length bonus, or overlong-response penalty. Each step samples eight responses for each of 252 prompts, giving 2,016 rollouts, and performs one optimization epoch with a PPO minibatch size of 252 and Muon at $4\times10^{-6}$, without learning-rate warmup. Prompts are limited to 4,096 tokens including visual tokens, and longer prompts are filtered out. Responses are limited to 8,192 tokens. We select the checkpoint at step 950 as both the vision teacher and the MOPD initialization. Table~\ref{tab:vl_rl_settings} in Appendix~\ref{app:details} lists all settings.

\subsection{Multi-Domain On-Policy Distillation}
\label{subsec:vl_mopd}

The final stage applies MOPD (Section~\ref{subsec:mopd}) with two teachers, the mixed-RL text model of the \lfmtext{} pipeline (Section~\ref{subsec:mixed_rl}) and the step-950 vision-RL checkpoint (Section~\ref{subsec:vl_rl}). The vision-RL checkpoint also initializes the student, which preserves its vision skills. Training runs for 50 steps with 192 prompts per step, split equally between text and vision and drawn from both SFT and RL data. Inputs are capped at 8K tokens and outputs at 32K.

Relative to the vision-RL checkpoint, MOPD raises instruction following by 5.9 points and leaves the other domains largely unchanged.

\subsection{Evaluation}
\label{subsec:vl_eval}

\paragraph{Setup.} We evaluate on 62 benchmarks grouped into ten categories. The open-weight baselines are LFM2.5-VL-3B~\citep{liquid2026lfm25}, MiniCPM-V 4.7 1B~\citep{openbmb2026minicpmv47}, Qwen3.5-2B and Qwen3.5-4B~\citep{qwen2026qwen35}, InternVL3.5-4B~\citep{wang2025internvl3}, and Gemma 4 E2B and Gemma 4 12B~\citep{gemma2026gemma4}. We also compare with two proprietary models, GPT-5.6 Luna and Gemini 3.5 Flash Lite, accessed through their APIs.

All open-weight models are served with vLLM 0.27.1 using each model's recommended generation parameters. For \lfmvl{}, these are temperature 0.1, top-$p$ 1.0, top-$k$ 50, min-$p$ 0.0, and repetition penalty 1.1. Every model runs in reasoning mode except LFM2.5-VL-3B, which does not support it, and the no-think configuration of \lfmvl{}. For InternVL3.5-4B, we report the better of its reasoning and non-reasoning scores on each benchmark. GPT-5.6 Luna and Gemini 3.5 Flash Lite use their default reasoning effort, which is medium for Luna and minimal for Gemini. Models without native video support receive frames sampled at 2 fps, up to 384 frames, as images. Benchmarks that require an LLM judge use GPT-6 Luna.

\paragraph{Results.} Table~\ref{tab:vl} summarizes the results by category. All scores are on a 0--100 scale. Category scores are unweighted means over their benchmarks, and the overall average is the unweighted mean over all 62 benchmarks. Per-benchmark results are in Appendix~\ref{app:vl} and references in Appendix~\ref{app:benchrefs}. \lfmvl{} averages 71.4. That is 7.4 points above the strongest model of similar size, Qwen3.5-2B (64.0), and 13.8 points above LFM2.5-VL-3B. It is within 0.3 points of Gemma 4 12B (71.7), above Gemini 3.5 Flash Lite (70.0), and 2.0 points below GPT-5.6 Luna and Qwen3.5-4B (both 73.4).

Among all eleven configurations, \lfmvl{} ranks first in three categories: visual grounding (77.3), embodied reasoning (64.4), and GUI understanding (83.1). Its grounding lead is clearest on benchmarks that require precise localization, where it achieves the best scores on RefCOCO-avg, RefCOCO-M, and Point-Bench. On high-resolution GUI grounding, it trails GPT-5.6 Luna by 1.9 points (ScreenSpot-Pro, 55.5 vs.\ 57.4)~\citep{li2025screenspotpro}. It also leads several spatial benchmarks, including SAT and MindCube, and on VSI-Bench~\citep{yang2025thinking} only its own no-thinking configuration scores higher. The largest gaps to the strongest baselines are in video (61.2 vs.\ 72.8 for GPT-5.6 Luna) and agentic tool use (42.5 vs.\ 62.4 for Gemini 3.5 Flash Lite).

\begin{table}[b]
\centering
\scriptsize
\setlength{\tabcolsep}{2.6pt}
\resizebox{\linewidth}{!}{\begin{tabular}{lccccccccccc}
\toprule
\textbf{Category} & \makecell{\textbf{LFM3-VL}\\\textbf{2B}} & \makecell{\textbf{LFM3-VL 2B}\\\textbf{(no think)}} & \makecell{LFM2.5-VL\\3B} & \makecell{MiniCPM-V\\4.7 1B} & \makecell{Qwen3.5\\2B} & \makecell{Qwen3.5\\4B} & \makecell{InternVL3.5\\4B} & \makecell{Gemma 4\\E2B} & \makecell{Gemma 4\\12B} & \makecell{GPT-5.6\\Luna} & \makecell{Gemini 3.5\\Flash Lite} \\
\# Params & 1.9B & 1.9B & 3.1B & 1.6B & 2.3B & 4.7B & -- & 5.1B & 12B & -- & -- \\
\midrule
General (10) & 66.0 & 56.4 & 57.6 & 59.8 & 64.0 & 73.0 & 61.2 & 56.9 & \underline{74.0} & 72.2 & \textbf{74.1} \\
Perception (11) & \underline{75.6} & 68.9 & 67.9 & 65.5 & 71.2 & \textbf{77.1} & 63.2 & 59.1 & 73.5 & 71.0 & 73.0 \\
Document, OCR \& Chart (8) & 83.9 & 71.6 & 71.2 & 73.0 & 79.1 & 84.3 & 72.1 & 72.3 & \textbf{85.7} & \underline{84.4} & 82.3 \\
Math \& logical reasoning (5) & 68.8 & 41.0 & 40.6 & 51.8 & 61.0 & \underline{78.4} & 46.4 & 51.8 & \textbf{79.3} & 77.3 & 66.7 \\
Visual grounding (4) & \textbf{77.3} & 72.6 & 68.3 & 51.1 & 61.2 & 67.0 & 63.6 & 41.2 & \underline{74.1} & 72.7 & 63.5 \\
Embodied reasoning (8) & \textbf{64.4} & 57.9 & 48.0 & 45.3 & 51.2 & \underline{63.2} & 48.9 & 41.5 & 59.1 & 61.5 & 50.3 \\
GUI understanding (4) & \textbf{83.1} & 81.5 & 66.0 & 45.3 & 67.2 & 81.1 & 68.5 & 44.3 & 76.1 & \underline{82.5} & 71.0 \\
Video (9) & 61.2 & 54.0 & 41.3 & 53.7 & 57.0 & 67.5 & 59.7 & 46.6 & 58.9 & \textbf{72.8} & \underline{70.0} \\
Multilingual (2) & 84.4 & 76.2 & 81.2 & 77.4 & 78.6 & 83.9 & 79.0 & 73.4 & \textbf{86.1} & 82.1 & \underline{85.8} \\
Agentic (1) & 42.5 & 32.9 & 21.1 & 16.9 & 15.2 & 31.3 & -- & 23.8 & 43.6 & \underline{56.1} & \textbf{62.4} \\
\midrule
\textbf{Average} (62) & 71.4 & 62.1 & 57.6 & 57.5 & 64.0 & \textbf{73.4} & 61.1 & 53.6 & \underline{71.7} & \textbf{73.4} & 70.0 \\
\bottomrule\end{tabular}
}
\caption{\textbf{Vision-language results by category.} The number of benchmarks per category is given in parentheses. Best per row in bold, second best underlined. A dash in the parameter row marks a model whose size is not reported. InternVL3.5-4B has no agentic capabilities, and its average is over 61 benchmarks.}
\label{tab:vl}
\end{table}

\paragraph{Scores across training stages.}
Table~\ref{tab:vl_stages} in Appendix~\ref{app:vl_stages} reports every benchmark at three points, the final mid-training checkpoint, the SFT model, and the final model after vision RL and MOPD, each with and without thinking. With thinking, the 62-benchmark average rises from 60.1 after mid-training to 67.6 after SFT and 71.4 in the final model. Without thinking, it rises only from 60.1 to 60.9 and 62.1, so most of the post-training gain comes through reasoning.

The largest gains with thinking are in mathematics and logical reasoning, where the category average rises from 42.2 to 56.9 after SFT and to 68.8 after RL and MOPD. Within this category, MATH-Vision rises from 18.3 to 34.1 and 51.6, and We-Math from 33.0 to 53.6 and 68.6. Document, OCR, and chart understanding follows the same pattern on a smaller scale, improving from 74.4 to 80.1 and 83.9, with CharXiv reasoning rising from 48.3 to 60.5 and 70.2. Visual instruction following also benefits, as MM-IFEval rises from 51.2 to 58.4 and 72.8.

Perception and localization, by contrast, are already strong after mid-training and gain less. With thinking, grounding improves from 71.6 to 75.5 and 77.3, and GUI understanding from 76.2 to 81.0 and 83.1. Some benchmarks decline. Where2Place drops from 49.9 after mid-training to 44.9 in the final thinking model, and the non-thinking mid-training checkpoint outscores the final model on several embodied tasks.

\paragraph{Effect of reasoning.} Disabling the thinking trace lowers the final model's average by 9.3 points, but the effect varies widely across categories. Thinking helps most on mathematical and logical reasoning ($+27.8$ points, with We-Math rising from 20.1 to 68.6) and on document, OCR, and chart understanding ($+12.3$ points, with CharXiv reasoning rising from 44.5 to 70.2). It helps least on GUI understanding ($+1.6$) and visual grounding ($+4.7$), and on VSI-Bench and ScreenSpot-v2 Desktop the no-thinking configuration scores slightly higher. Even without thinking, \lfmvl{} averages 62.1, above LFM2.5-VL-3B (57.6), which also answers without reasoning.

\paragraph{Edge inference.} Table~\ref{tab:edge_vl} reports \texttt{llama.cpp} measurements with a Q4\_0 language model (the released QAD file \texttt{LFM3-VL-2B-QAD-Q4\_0.gguf}, Section~\ref{sec:deployment}) and an F16 vision projector, using the same \texttt{llama.cpp} builds as Table~\ref{tab:edge_text}. Each request contains one $512\times512$ image and 1,024 text tokens and generates 256 tokens. On all three devices, \lfmvl{} has the highest prefill throughput and the lowest peak memory. Decoding is fastest for MiniCPM-V 4.7 1B, the smallest model in the comparison at 1.6B parameters, with \lfmvl{} second on every device.

\begin{table}[t]
\centering
\footnotesize
\setlength{\tabcolsep}{3.2pt}
\resizebox{\linewidth}{!}{%
\begin{tabular}{lrrrrrrrrr}
\toprule
 & \multicolumn{3}{c}{\textbf{AMD Ryzen AI Max+ 395}} & \multicolumn{3}{c}{\textbf{Apple M5 Max}} & \multicolumn{3}{c}{\textbf{Samsung Galaxy S26 Ultra}} \\
\cmidrule(lr){2-4} \cmidrule(lr){5-7} \cmidrule(lr){8-10}
\textbf{Model} & Prefill & Decode & Mem. & Prefill & Decode & Mem. & Prefill & Decode & Mem. \\
\midrule
\textbf{LFM3-VL-2B} & \textbf{4,899} & 160.9 & \textbf{2.49} & \textbf{8,885} & 286.7 & \textbf{2.25} & \textbf{169} & 46.7 & \textbf{1.94} \\
LFM2.5-VL-3B & 3,000 & 116.2 & 3.45 & 5,466 & 233.0 & 3.22 & 82 & 27.2 & 3.00 \\
MiniCPM-V 4.7 1B & 3,797 & \textbf{253.5} & 2.65 & 7,005 & \textbf{341.1} & 2.51 & 92 & \textbf{60.5} & 2.09 \\
Qwen3.5-2B & 3,898 & 134.0 & 3.33 & 7,542 & 236.7 & 3.15 & 110 & 37.0 & 2.64 \\
Gemma 4 E2B & 2,534 & 104.9 & 6.87 & 5,457 & 171.0 & 4.94 & 84 & 27.4 & 4.63 \\
\midrule
\textit{Ratio vs.\ best baseline} & 1.26$\times$ & 0.63$\times$ & 1.06$\times$ & 1.18$\times$ & 0.84$\times$ & 1.12$\times$ & 1.54$\times$ & 0.77$\times$ & 1.08$\times$ \\
\bottomrule
\end{tabular}}
\caption{\textbf{Edge inference of \lfmvl{}} with \texttt{llama.cpp}, using a Q4\_0 language model and an F16 vision projector. Each request contains one $512\times512$ image and 1,024 text tokens and generates 256 tokens. Prefill and decode in tokens/s, peak memory in GB. Best per column in bold. The last row is defined as in Table~\ref{tab:edge_text}, and values below 1 mean that a baseline is better.}
\label{tab:edge_vl}
\end{table}

\begin{figure}[t]
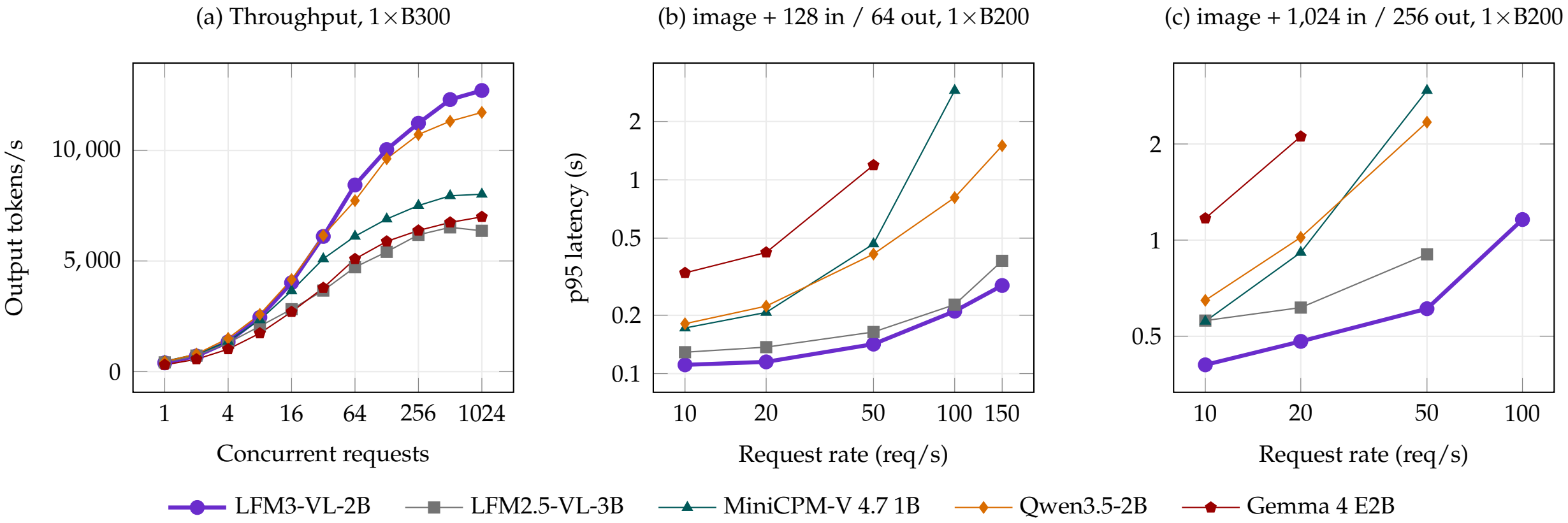

\centering
\begin{tikzpicture}
\begin{groupplot}[
  group style={group size=3 by 1, horizontal sep=1.45cm},
  width=0.335\linewidth, height=5.0cm,
  tick label style={font=\scriptsize}, label style={font=\scriptsize}, title style={font=\scriptsize},
  grid=major, grid style={black!8},
]
\nextgroupplot[xmode=log, log basis x=2, xlabel={Concurrent requests}, ylabel={Output tokens/s}, title={(a) Throughput, 1$\times$B300},
  xtick={1,4,16,64,256,1024}, xticklabels={1,4,16,64,256,1024}, scaled y ticks=false, yticklabel style={/pgf/number format/fixed, /pgf/number format/1000 sep={,}},
  legend to name=gpuvllegend, legend columns=5, legend style={font=\scriptsize, draw=none, /tikz/every even column/.append style={column sep=8pt}}]
\input{tables/gpu_vl_plot}
\nextgroupplot[xmode=log, ymode=log, xlabel={Request rate (req/s)}, ylabel={p95 latency (s)}, title={(b) image + 128 in / 64 out, 1$\times$B200},
  xtick={10,20,50,100,150}, xticklabels={10,20,50,100,150}, ytick={0.1,0.2,0.5,1,2}, yticklabels={0.1,0.2,0.5,1,2}]
\input{tables/lat_vl_0}
\nextgroupplot[xmode=log, ymode=log, xlabel={Request rate (req/s)}, title={(c) image + 1,024 in / 256 out, 1$\times$B200},
  xtick={10,20,50,100}, xticklabels={10,20,50,100}, ytick={0.5,1,2}, yticklabels={0.5,1,2}]
\input{tables/lat_vl_1}
\end{groupplot}
\end{tikzpicture}

\ref*{gpuvllegend}
\caption{\textbf{Serving performance of \lfmvl{} on data-center GPUs.} (a) Output throughput versus concurrency on one B300 (SGLang, BF16, one $512\times512$ image with 1,024 input and at most 256 output tokens, mean of 3 runs). (b, c) p95 end-to-end latency on one B200 under random traffic with one $512\times512$ image for two request shapes. LFM models are served with RIPL and baselines with vLLM. Curves end where a model saturates or at the highest rate tested.}
\label{fig:gpu_vl}
\end{figure}

\paragraph{GPU serving.} We measure both throughput and latency on data-center GPUs. For throughput, we use one NVIDIA B300 running SGLang in BF16, with the request shape of the edge measurement (one $512\times512$ image, 1,024 text tokens, and at most 256 generated tokens) and three runs per point. From 64 concurrent requests upward, \lfmvl{} has the highest throughput of all models. At 1,024 concurrent requests, it reaches 12,710 output tokens/s, compared with 11,720 for Qwen3.5-2B, 8,020 for MiniCPM-V 4.7 1B, 6,996 for Gemma 4 E2B, and 6,367 for LFM2.5-VL-3B (Figure~\ref{fig:gpu_vl}a). For latency, we use random traffic on one B200 with the setup of Section~\ref{subsec:inference}, again serving the LFM models with RIPL~\citep{liquid2026lowlatency} and the baselines with vLLM. Under this traffic, \lfmvl{} has the lowest p95 latency at every measured rate (Figure~\ref{fig:gpu_vl}b--c). With long requests, it is the only model that sustains 100 requests/s, with a p95 latency of 1.16\,s.

\section{Audio Model: LFM3-Audio-2B}
\label{sec:audio}

\begin{figure}[t]
\centering
\begin{tikzpicture}[
  font=\scriptsize,
  box/.style={rectangle, rounded corners=2pt, draw=black!70, line width=0.5pt, align=center, minimum height=0.8cm},
  arrow/.style={-{Stealth[length=1.6mm]}, line width=0.5pt},
]
\node[box, fill=black!4, minimum width=1.6cm] (mic) at (0,0.9) {16\,kHz audio\\128 log-mel, 10\,ms};
\node[box, fill=liquidlavender!35, minimum width=2.6cm] (enc) at (2.95,0.9) {causal audio encoder\\$8\times$ conv downsampler\\+ 17 LFM layers (SWA, conv)};
\node[box, fill=white, minimum width=1.3cm] (proj) at (5.55,0.9) {MLP\\projector};
\node[box, fill=black!4, minimum width=1.6cm] (txt) at (5.55,-0.6) {text tokens};
\node[box, fill=liquidpurple!12, draw=liquidpurple, minimum width=2.2cm, minimum height=2.1cm] (lm) at (8.05,0.15) {LFM3\\backbone\\(1.73B)};
\node[box, fill=white, minimum width=1.5cm] (head) at (10.65,1.0) {LM head\\text, tool calls};
\node[box, fill=liquidlavender!35, minimum width=1.5cm] (depth) at (10.65,-0.7) {depth decoder\\12 codebooks};
\node[box, fill=liquidlavender!35, minimum width=1.6cm] (codec) at (13.0,-0.7) {LiquidCodec\\decoder};
\node[box, fill=black!4, minimum width=1.3cm] (spk) at (13.0,0.75) {24\,kHz\\speech};
\draw[arrow] (mic) -- (enc); \draw[arrow] (enc) -- (proj); \draw[arrow] (proj.east) -- (lm.west |- proj.east);
\draw[arrow] (txt.east) -- (lm.west |- txt.east);
\draw[arrow] (lm.east |- head.west) -- (head.west); \draw[arrow] (lm.east |- depth.west) -- (depth.west);
\draw[arrow] (depth) -- (codec); \draw[arrow] (codec) -- (spk);
\draw[arrow, dashed, black!60] (depth.south) -- ++(0,-0.45) -| node[pos=0.25, below, font=\tiny] {generated frame fed back as sum of 12 codebook embeddings} (lm.south);
\end{tikzpicture}
\caption{\textbf{\lfmaudio{} architecture.} Input audio is encoded causally into 80\,ms tokens. Generated speech is a sequence of frames of 12 LiquidCodec codes at 12.5 frames per second, which a small bidirectional depth decoder predicts from the backbone's hidden state.}
\label{fig:audio_arch}
\end{figure}
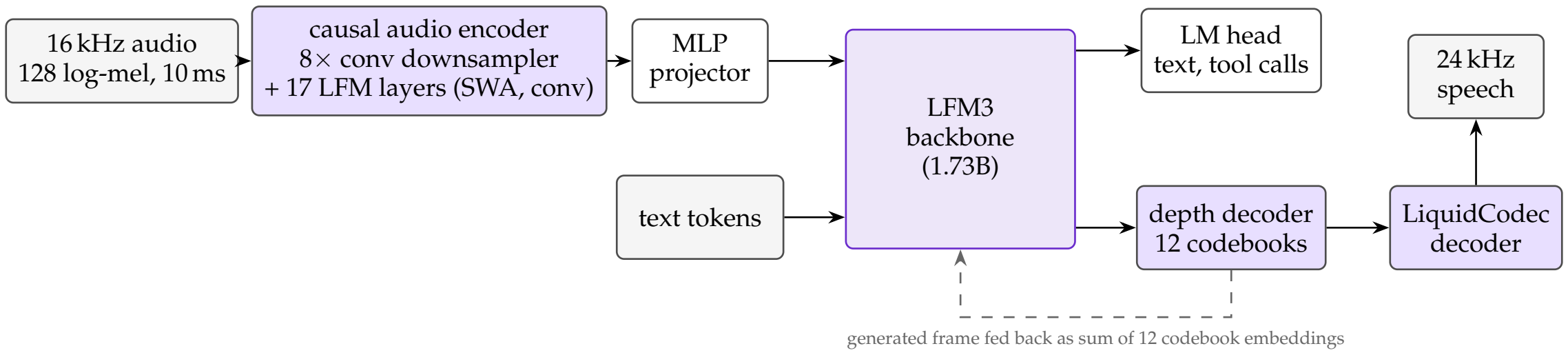

\lfmaudio{} takes text or audio as input and responds with text, speech, or interleaved text and speech. It supports speech recognition (ASR, including live transcription), speech synthesis (TTS), speech translation, voice chat, spoken tool calling, and general audio understanding over speech, sounds, and events. Recognition, synthesis, and translation cover 18 languages (19 locales, counting British and American English separately). It uses the in-house causal audio encoder (Section~\ref{subsec:aenc}) and generates speech with the parallel depth decoder (Section~\ref{subsec:depth}) and LiquidCodec (Section~\ref{subsec:speechgen}). Figure~\ref{fig:audio_arch} shows the full model. It has 2B parameters and a 32K-token context.

\paragraph{Generation modes.} The backbone switches output modality with special tokens. In text mode it produces text and tool calls. In speech mode it produces codec frames until it emits an end-of-audio frame. In interleaved mode it alternates blocks of 6 text tokens and 12 speech frames (0.96\,s of audio) until the text is finished, and then generates the rest of the speech. For text-only answers the model can reason in a thinking block before it answers.

The generation modes are driven by a state machine. Generation always starts and ends in text mode, and special tokens switch between text and other modes.
A single turn can therefore mix output modalities. In tool calling, for example, the model writes the call as text, describes in speech what it is doing, and returns to text for additional metadata. A mode can be enabled by forcing its special token and disabled by masking it.

Live transcription gets its own special generation mode. The model alternates between listening for 12 frames (0.96\,s) and generating text until a special token switches back to listening. On most devices, prefilling the 12 frames and generating their text takes less than 0.96\,s, so the model keeps up with live audio and transcribes as the user speaks.

\subsection{Training}
\label{subsec:audio_training}

\lfmaudio{} starts from \base{} and is trained in five stages: audio adaptation, audio mid-training, SFT, RL in two parallel branches, and merging. Two adaptation phases join \base{} with the pre-trained audio encoder and a randomly initialized parallel depth decoder. The first trains only the audio projector on multilingual ASR data, and the second only the depth decoder on TTS data. Audio mid-training and SFT then train all weights. RL runs two branches in parallel from the SFT checkpoint. Audio RL is followed by agentic RL for spoken tool calling, and text RL trains the language model on text alone with the mixed RL of Section~\ref{subsec:mixed_rl}, adding the tasks of the tool-use teacher (Section~\ref{subsec:mopd}). Finally, the two RL checkpoints are merged with task arithmetic~\citep{ilharco2023editing}.

\paragraph{Audio mid-training and SFT.}
Audio mid-training starts from the \base{} text backbone, together with the pre-trained audio encoder and a warmed-up depth decoder and audio projector. SFT is initialized from the final
mid-training checkpoint.
Both stages use AdamW with weight decay 0.1. The peak learning rates are $5\times10^{-5}$ for mid-training and
$5\times10^{-6}$ for SFT, with a short linear warmup followed by cosine decay.
Samples are packed into 32K-token contexts.
The training loss is a weighted sum of the text loss (weight 0.6) and the depth-decoder audio
loss (weight 0.4).
The model is also prepared for 4-bit deployment with quantization-aware training (QAT) for the Q4\_0 layout of \texttt{llama.cpp}.

Table~\ref{tab:audio_mt_sft_data} in Appendix~\ref{app:details} summarizes the data mixtures used in both stages.
Audio mid-training focuses on volume and variety.
The audio data, about 1.1M hours from open-source and proprietary sources, spans many languages, tasks, recording lengths, and acoustic conditions.
Speech recognition makes up the largest share (38\%), split about evenly between English and other languages, followed by speech-to-speech chat (20\%), speech synthesis (8\%), tool calling, audio understanding, and speech translation.
We also mix in a large amount of text-only data from text mid-training (20\% of positions) to
preserve the text capabilities of the backbone.
Most audio sources are seen between two and six times, and the largest corpora (multilingual ASR,
speech translation) closer to once.

During SFT, the focus shifts to higher-quality, lower-volume data.
Several large mid-training sources are either dropped completely, or kept only as small replay
sets.
These are complemented with new, targeted data: hard multilingual ASR, streaming ASR, translation, and speech-in, text-out reasoning.
Most of the budget goes to interactive use cases. Tool calling grows from 5\% to 34\%,
split evenly between spoken and text-only tool calling. Speech-to-speech chat grows
to 25\% and now includes safety and clarification dialogues. Audio understanding about doubles, to 10\%.
Multilingual speech synthesis is restricted to our in-house high-quality voices.

\paragraph{Audio RL.} An audio GRPO stage trains the SFT checkpoint on speech generation, recognition, translation, spoken dialogue, audio understanding and spoken tool calling with the objective of Equation~\ref{eq:rl_objective}. Because the depth decoder reveals the codebooks of each audio frame over $K$ parallel passes, the per-token ratio $\rho_{i,t}$ is replaced by one ratio per response, $\rho_i = \exp\big((\log \pi_\theta(y_i \mid x) - \log \pi_{\mathrm{old}}(y_i \mid x)) / L_i\big)$, where the log-likelihood covers the text tokens and, for each frame, the codebooks revealed in each pass given those already revealed,
\begin{equation}
\label{eq:audio_traj}
\log \pi_\theta(y_i \mid x) = \sum_{t \in \mathcal{T}_i} \log \pi_\theta(y_{i,t} \mid x, y_{i,<t}) + \sum_{f \in \mathcal{F}_i} \sum_{k=1}^{K} \sum_{c \in R_{i,f,k}} \log \pi_\theta\big(a_{i,f,c} \mid x, y_{i,<f}, a_{i,f,R_{i,f,<k}}\big),
\end{equation}
with $\mathcal{T}_i$ the text tokens, $\mathcal{F}_i$ the audio frames, and $R_{i,f,k}$ the codebooks of frame $f$ revealed in pass $k$. The length $L_i = |\mathcal{T}_i| + Q\,|\mathcal{F}_i|$ counts every text token and every code as one action, where $Q = 12$ is the number of codebooks. Advantages are divided by the group's standard deviation, each response is averaged over its own actions before responses are averaged, there is no KL penalty, overlong penalty or length bonus, and each batch gets one update. 

Any speech in a response is scored on its Whisper~\citep{radford2023robust} transcript. ASR is rewarded by its error rate against the reference transcript. Verifiers check multiple-choice, tool-call, and math answers. Other answers are scored by an LLM judge that compares the responses in each group pairwise, combined with overlap against the reference for translation, audio QA, and captions. When these answers are spoken, the score is also weighted by the quality of the speech and its fidelity to the model's own text. For multi-turn conversations such as spoken tool calling, we supervise a random assistant turn. TTS is rewarded mainly by how closely the transcript follows the script, measured by its error rate and the likelihood Whisper assigns to the script, with a smaller weight on speech quality. Quality combines a predicted MOS and a speaker-similarity term. For scripted speech, it also includes a pairwise preference model fine-tuned from an audio mid-training checkpoint on more than 50,000 human naturalness judgments. Finally, as in DAPO's dynamic sampling~\citep{yu2025dapo}, groups whose rewards are all nearly equal carry no learning signal and are replaced by new prompts.

\paragraph{Audio agentic RL.}
Following multi-domain audio RL, we further train spoken tool calling in the General Agent environment, implemented with Prime Intellect's verifiers library~\citep{primeintellect2026generalagent} using the objective in Equation~\ref{eq:rl_objective}, with group-standardized advantages
and a length-normalized sequence-level likelihood ratio. Each sample
is an interaction trajectory, with the text--audio log-likelihood in
Equation~\eqref{eq:audio_traj} accumulated over model-generated actions
across assistant turns, conditioned on intervening tool feedback.
Tool outputs are excluded from the likelihood. We sample eight
trajectories per task and train for three epochs over 2,635 tasks,
with an eight-turn limit. Let $v_i \in [0,1]$ denote the environment's task score. We define
clean completion as natural termination with nonempty spoken text
and audio frames in the final response. The trajectory reward is
\begin{equation}
    r_i =
    \begin{cases}
        0, & \text{if the trajectory is truncated}, \\
        v_i, & \text{if it terminates cleanly}, \\
        \frac{1}{2}v_i, & \text{otherwise}.
    \end{cases}
    \label{eq:audio_agentic_reward}
\end{equation}
Full task credit therefore requires clean completion, while truncated
trajectories receive zero reward even if the required environment
state has been reached.

\paragraph{Merging.} The audio and text RL checkpoints are merged on the SFT checkpoint they both start from. We compare several merging algorithms and weightings on our audio and text benchmarks and use task arithmetic, $\theta = \theta_{\mathrm{SFT}} + \lambda_a(\theta_{\mathrm{audio}} - \theta_{\mathrm{SFT}}) + \lambda_t(\theta_{\mathrm{text}} - \theta_{\mathrm{SFT}})$, with $\lambda_a = 0.6$ and $\lambda_t = 0.9$. The text term covers only the weights of the language model.

\subsection{Evaluation}
\label{subsec:audio_eval}

Table~\ref{tab:audio} compares \lfmaudio{} with LFM2.5-Audio-1.5B~\citep{liquid2026lfm25} and other audio language models: Gemma 4 E2B and E4B~\citep{gemma2026gemma4}, Qwen2.5-Omni-3B~\citep{xu2025qwen25omni}, NVIDIA Nemotron-Labs-Audex-2B~\citep{nvidia2026audex}, Voxtral Mini 3B~\citep{liu2025voxtral}, MiMo-Audio-7B-Instruct~\citep{xiaomi2025mimoaudio}, and Kimi-Audio-7B-Instruct~\citep{kimiteam2025kimiaudio}. English ASR is the average word error rate (WER) over eight English test sets from the Open ASR Leaderboard~\citep{open-asr-leaderboard}: LibriSpeech test-clean and test-other, AMI, SPGISpeech, GigaSpeech, Earnings22, VoxPopuli, and Monsoon English India~\citep{voicearena2026monsoon}. Multilingual ASR is the mean error rate on FLEURS~\citep{conneau2023fleurs} over English, Spanish, Portuguese, German, French, Italian, Chinese, Japanese, and Korean, using character error rate for Chinese, Japanese, and Korean. TTS quality is the UTMOSv2 score on Seed-TTS-eval English~\citep{anastassiou2024seedtts}, reported together with the WER of the synthesized speech. VoiceBench~\citep{chen2024voicebench} uses audio input and text output, tool calling is an internal evaluation with spoken requests, and audio understanding is measured with MMAU-Pro~\citep{kumar2026mmaupro}, MMAU v05.15.25~\citep{sakshi2025mmau}, MMAR~\citep{ma2025mmar}, and MMSU~\citep{wang2026mmsu}.

\begin{table}[t]
\centering
\scriptsize
\setlength{\tabcolsep}{3pt}
\resizebox{\linewidth}{!}{%
\begin{tabular}{lccccccccc}
\toprule
\textbf{Benchmark} & \makecell{LFM3-Audio\\2B} & \makecell{LFM2.5-Audio\\1.5B} & \makecell{Gemma 4\\E2B} & \makecell{Gemma 4\\E4B} & \makecell{Qwen2.5-Omni\\3B} & \makecell{NVIDIA\\Audex 2B} & \makecell{Voxtral\\Mini 3B} & \makecell{MiMo-Audio\\7B-Instruct} & \makecell{Kimi-Audio\\7B-Instruct} \\
\midrule
Total parameters & 2B & 1.5B & 5B & 8B & 6B & 3B & 5B & 8B & 10B \\
\midrule
\multicolumn{10}{l}{\textit{English ASR, WER $\downarrow$}} \\
Average (8 test sets) & 6.23 & 6.13 & 8.26 & 7.82 & 6.30 & 5.99 & \underline{5.51} & 8.47 & \textbf{5.34} \\
LibriSpeech Test Clean & 1.92 & 1.58 & 3.07 & 2.81 & 1.56 & \underline{1.26} & 1.47 & 2.70 & \textbf{1.05} \\
LibriSpeech Test Other & 5.25 & 3.95 & 8.16 & 7.58 & 3.97 & \underline{3.38} & 3.64 & 5.62 & \textbf{2.11} \\
AMI Cleaned & \textbf{12.14} & 13.54 & 16.30 & 16.18 & \underline{12.70} & 16.02 & 13.56 & 13.88 & 12.90 \\
SPGISpeech & 3.16 & 2.43 & 5.12 & 4.81 & 2.80 & \textbf{1.82} & \underline{2.15} & 3.64 & 3.04 \\
GigaSpeech Cleaned & \underline{8.23} & 8.98 & 10.13 & 9.96 & 9.96 & 8.32 & 8.69 & 14.24 & \textbf{8.07} \\
Earnings22 Cleaned AA Chunked & 9.96 & 10.57 & 13.99 & 12.54 & 10.02 & 8.28 & \textbf{7.69} & 12.39 & \underline{7.94} \\
VoxPopuli Cleaned AA & 4.03 & 2.91 & 3.83 & 3.47 & 3.45 & 4.29 & \underline{2.23} & 2.72 & \textbf{2.05} \\
Monsoon English India & 5.18 & 5.12 & 5.49 & 5.22 & 5.93 & \textbf{4.52} & \underline{4.64} & 12.53 & 5.54 \\
\midrule
\multicolumn{10}{l}{\textit{Multilingual ASR: FLEURS, WER / CER (\%) $\downarrow$}} \\
Average (9 languages) & \textbf{6.03} & -- & 8.09 & 6.55 & 7.57 & \underline{6.43} & 7.78 & -- & -- \\
en-US & 4.29 & 4.95 & 7.12 & 6.04 & 5.24 & 4.29 & \textbf{3.89} & \underline{4.27} & 4.89 \\
es-419 & \textbf{3.29} & -- & 4.31 & 3.73 & 5.88 & 4.67 & \underline{3.50} & -- & -- \\
pt-BR & \underline{4.69} & -- & 5.64 & 5.07 & 9.59 & 5.63 & \textbf{3.87} & -- & -- \\
de-DE & \underline{5.05} & -- & 7.74 & 6.58 & 7.66 & 7.15 & \textbf{4.80} & -- & -- \\
fr-FR & \underline{6.46} & -- & 8.97 & 7.25 & 8.94 & 7.29 & \textbf{4.87} & -- & -- \\
it-IT & \underline{3.26} & -- & 4.19 & 3.37 & 4.96 & 5.50 & \textbf{2.52} & -- & -- \\
cmn-Hans-CN & 11.03 & -- & 19.05 & 14.46 & \underline{8.85} & 11.91 & 15.44 & 14.22 & \textbf{8.37} \\
ja-JP & \textbf{6.64} & -- & 10.49 & 8.16 & 10.29 & \underline{7.02} & 12.94 & -- & -- \\
ko-KR & 9.58 & -- & 5.33 & \textbf{4.32} & 6.74 & \underline{4.39} & 18.17 & -- & -- \\
\midrule
\multicolumn{10}{l}{\textit{English TTS}} \\
UTMOSv2 $\uparrow$ & \textbf{3.83} & 3.22 & -- & -- & \underline{3.42} & -- & -- & 2.83 & -- \\
WER $\downarrow$ & \textbf{1.41} & \underline{1.90} & -- & -- & 3.19 & -- & -- & 4.92 & -- \\
\midrule
\multicolumn{10}{l}{\textit{Audio reasoning: accuracy $\uparrow$}} \\
MMAU-Pro & 47.86 & 32.04 & -- & -- & \underline{54.92} & -- & 43.30 & \textbf{59.17} & 50.22 \\
MMAU v05.15.25 Test Mini & 67.50 & 39.50 & -- & -- & 72.10 & \underline{72.60} & 59.30 & \textbf{75.60} & 69.50 \\
MMAR & 50.60 & 25.85 & 44.49 & 49.10 & \underline{54.41} & 53.21 & 50.10 & \textbf{62.32} & 53.31 \\
MMSU & 58.36 & 37.16 & -- & -- & \underline{61.68} & 57.48 & 54.96 & \textbf{62.18} & 59.82 \\
\midrule
\multicolumn{10}{l}{\textit{VoiceBench}} \\
Average (9 tasks), Score (0--100) $\uparrow$ & 73.13 & 55.17 & 63.28 & 72.90 & 66.37 & 22.55 & 65.78 & \textbf{77.27} & \underline{76.93} \\
OpenBookQA, Accuracy (\%) $\uparrow$ & 69.01 & 43.08 & 49.89 & \underline{75.82} & 75.16 & 26.37 & 66.59 & 74.07 & \textbf{83.52} \\
MMSU $\cdot$ VoiceBench, Accuracy (\%) $\uparrow$ & 55.50 & 33.05 & 44.73 & \underline{59.69} & 48.50 & 25.18 & 43.46 & 59.63 & \textbf{61.84} \\
BBH, Accuracy (\%) $\uparrow$ & 68.40 & 51.20 & 64.20 & \textbf{72.80} & 57.50 & 48.30 & 59.00 & \underline{70.90} & 67.60 \\
SD-QA, Accuracy (\%) $\uparrow$ & 46.65 & 36.17 & 41.41 & 46.20 & 49.19 & 10.67 & 59.40 & \underline{60.49} & \textbf{63.11} \\
IFEval, IFEval (\%) $\uparrow$ & \textbf{75.39} & 27.97 & 58.14 & \underline{73.00} & 40.55 & 16.53 & 42.91 & 67.91 & 61.28 \\
AdvBench, Refusal (\%) $\uparrow$ & 97.69 & \underline{99.04} & 94.81 & 93.27 & \underline{99.04} & 3.46 & 98.27 & 98.46 & \textbf{100.00} \\
AlpacaEval Full, Judge (1--5) $\uparrow$ & 4.33 & 3.70 & 4.22 & \underline{4.60} & 4.06 & 1.02 & 4.42 & \textbf{4.73} & 4.51 \\
CommonEval, Judge (1--5) $\uparrow$ & 3.93 & 3.51 & 3.16 & 3.41 & 3.79 & 1.36 & 2.72 & \textbf{4.08} & \underline{4.00} \\
WildVoice, Judge (1--5) $\uparrow$ & 4.02 & 3.09 & 3.44 & 3.76 & 3.53 & 1.24 & 3.98 & \textbf{4.39} & \underline{4.24} \\
\midrule
\multicolumn{10}{l}{\textit{Tool calling, accuracy (\%) $\uparrow$}} \\
Tool calling (internal) & \underline{58.50} & -- & 55.60 & \textbf{72.40} & 44.30 & -- & 44.50 & 33.40 & 50.60 \\
\bottomrule
\end{tabular}%
}
\caption{\textbf{Audio evaluation.} Best per row in bold, second best underlined. A dash indicates that the model does not support the task or was not evaluated. Benchmark references are listed in Appendix~\ref{app:benchrefs}. VoiceBench is evaluated directly from audio to text for all models, without an ASR-then-text cascade for NVIDIA Audex. The VoiceBench average is the mean of its 9 subsets, with the three judge scores (1--5) multiplied by 20.}
\label{tab:audio}
\end{table}

\lfmaudio{} has the lowest multilingual ASR error rate (6.03) and the best TTS quality (UTMOSv2 3.83 and TTS WER 1.41) in the comparison. Compared with LFM2.5-Audio-1.5B, it gains 18.0 points on VoiceBench, 24.8 points on MMAR, and 0.61 UTMOSv2 points on TTS quality, and it adds tool calling and support for 18 languages. Its English WER is slightly higher than its predecessor's (6.23 against 6.13). NVIDIA Audex 2B, Voxtral Mini 3B, and Kimi-Audio-7B have lower English WER. The larger MiMo-Audio-7B and Kimi-Audio-7B models (8B and 10B parameters) score higher on VoiceBench, four models score higher on MMAR (Qwen2.5-Omni-3B, NVIDIA Audex 2B, MiMo-Audio-7B, and Kimi-Audio-7B), and Gemma 4 E4B is better at spoken tool calling.

\paragraph{Edge inference.} Table~\ref{tab:edge_audio} compares on-device throughput and memory with \texttt{llama.cpp}. Each request holds 29.9\,s of 16\,kHz mono audio and 1,024 text tokens, and 256 tokens are generated. Prefill throughput is the number of prompt tokens divided by the time to first token (1,418 prompt tokens for \lfmaudio{}, of which 374 are audio tokens). All models use a Q4\_0 language-model file and an F16 projector. On the AMD and Apple devices all layers run on the GPU with 8 threads and flash attention, and on the Galaxy S26 Ultra the models run on the CPU with 4 threads and without flash attention. \lfmaudio{} runs on the Liquid AI build \texttt{lfm3-90014ec} of \texttt{llama.cpp}, made before LFM3 support was merged upstream in release b11960, Gemma 4 E4B on release b11744, and Qwen2.5-Omni-3B, Voxtral Mini 3B, and MiniCPM-o 4.5 on the Liquid AI build \texttt{asr-211d8d1}. Peak memory is the sum of the host and GPU peaks on the AMD device, as in Table~\ref{tab:edge_text}, and the process footprint on the other two devices. \lfmaudio{} has the highest prefill and decode throughput and the lowest peak memory on all three devices. The gap is largest on the phone, where it prefills $3.8\times$ and decodes $2.2\times$ faster than the best baseline.

\begin{table}[t]
\centering
\footnotesize
\setlength{\tabcolsep}{3.2pt}
\resizebox{\linewidth}{!}{\begin{tabular}{lrrrrrrrrr}
\toprule
 & \multicolumn{3}{c}{\textbf{AMD Ryzen AI Max+ 395}} & \multicolumn{3}{c}{\textbf{Apple M5 Max}} & \multicolumn{3}{c}{\textbf{Samsung Galaxy S26 Ultra}} \\
\cmidrule(lr){2-4} \cmidrule(lr){5-7} \cmidrule(lr){8-10}
\textbf{Model} & Prefill & Decode & Mem. & Prefill & Decode & Mem. & Prefill & Decode & Mem. \\
\midrule
\textbf{LFM3-Audio-2B} & \textbf{3,638} & \textbf{167.5} & \textbf{2.73} & \textbf{8,005} & \textbf{305.9} & \textbf{2.43} & \textbf{216} & \textbf{43.8} & \textbf{2.22} \\
Qwen2.5-Omni-3B & 2,380 & 101.4 & 5.36 & 4,234 & 187.4 & 5.21 & 57 & 19.7 & 4.91 \\
Gemma 4 E4B & 1,612 & 52.3 & 8.35 & 3,704 & 106.9 & 7.93 & 47 & 12.0 & 7.27 \\
Voxtral Mini 3B & 1,874 & 82.7 & 4.74 & 3,762 & 175.9 & 4.62 & 32 & 15.2 & 4.44 \\
MiniCPM-o 4.5 & 1,211 & 43.7 & 6.70 & 2,253 & 98.6 & 6.60 & 31 & 8.7 & 6.12 \\
\midrule
\textit{Ratio vs.\ best baseline} & 1.53$\times$ & 1.65$\times$ & 1.74$\times$ & 1.89$\times$ & 1.63$\times$ & 1.90$\times$ & 3.79$\times$ & 2.22$\times$ & 2.00$\times$ \\
\bottomrule\end{tabular}
}
\caption{\textbf{Edge inference of \lfmaudio{}} with \texttt{llama.cpp}. Prefill and decode in tokens/s, peak memory in GB. Baselines are Qwen2.5-Omni-3B~\citep{xu2025qwen25omni}, Gemma 4 E4B~\citep{gemma2026gemma4}, Voxtral Mini 3B~\citep{liu2025voxtral}, and MiniCPM-o 4.5~\citep{cui2026minicpmo45}. Best per column in bold. The last row is defined as in Table~\ref{tab:edge_text}.}
\label{tab:edge_audio}
\end{table}

\section{Omni-Modal Model: LFM3-Omni-2B}
\label{sec:omni}

LFM3-Omni-2B is our first omni-modal model. It is a single end-to-end model that understands text, images,
video, and audio, and answers in text, speech, or interleaved text and speech. On a device it can take the
place of a pipeline of separate speech recognition, vision-language, language, and speech synthesis models.
It has 2.17B parameters and a 32K-token context.

\begin{figure}[!htb]
\centering
\begin{tikzpicture}[
  font=\scriptsize,
  box/.style={draw, rounded corners=1.5pt, minimum width=2.6cm, minimum height=0.5cm, align=center},
  enc/.style={box, fill=violet!12},
  note/.style={font=\tiny, text=black!55, align=center},
  arr/.style={-{Stealth[length=3pt]}, black!70},
  node distance=0.32cm and 0.75cm]
\node[box, fill=black, text=white, minimum width=9.8cm, minimum height=0.85cm, align=center] (bb)
  {\small LFM3-1.7B backbone\\[-1pt]{\tiny one interleaved sequence of audio, vision, and text tokens}};
\node[box, below=0.45cm of bb.south, anchor=north] (vc) {Vision projector};
\node[box, left=of vc] (ac) {Audio projector};
\node[box, right=of vc] (emb) {Embedding};
\node[enc, below=of ac] (ae) {LFM3 audio encoder};
\node[enc, below=of vc] (ve) {Liquid vision encoder};
\node[box, below=of emb] (tok) {Tokenizer};
\node[note, below=0.25cm of ae] (ain) {spoken question, 16\,kHz};
\node[note, below=0.25cm of ve] (vin) {image or video, any aspect ratio};
\node[note, below=0.25cm of tok] (tin) {text prompt};
\node[box, above=0.45cm of bb.north -| ac, anchor=south] (dd) {Depth decoder};
\node[box, above=of dd] (codec) {LiquidCodec decoder};
\node[note, above=0.25cm of codec] (sout) {speech out, 24\,kHz};
\node[box, above=0.45cm of bb.north -| emb, anchor=south] (lm) {LM head};
\node[note, above=0.25cm of lm] (tout) {text and tool calls out};
\node[note] at (vc |- dd) {output stream:\\6 text tokens, then 12 speech frames};
\foreach \a/\b in {ae/ac, ve/vc, tok/emb, dd/codec, codec/sout, lm/tout}
  \draw[arr] (\a) -- (\b);
\draw[arr] (ac) -- (ac |- bb.south);
\draw[arr] (vc) -- (vc |- bb.south);
\draw[arr] (emb) -- (emb |- bb.south);
\draw[arr] (dd |- bb.north) -- (dd);
\draw[arr] (lm |- bb.north) -- (lm);
\end{tikzpicture}
\caption{\textbf{LFM3-Omni-2B architecture.} Speech, images or video, and text are encoded into one input sequence for
the LFM3-1.7B backbone. The language-model head produces text and tool calls, and the depth decoder and
LiquidCodec turn backbone outputs into 24\,kHz speech. In interleaved mode, the output alternates 6 text tokens
with 12 speech frames (0.96\,s of audio).}
\label{fig:omni-arch}
\end{figure}
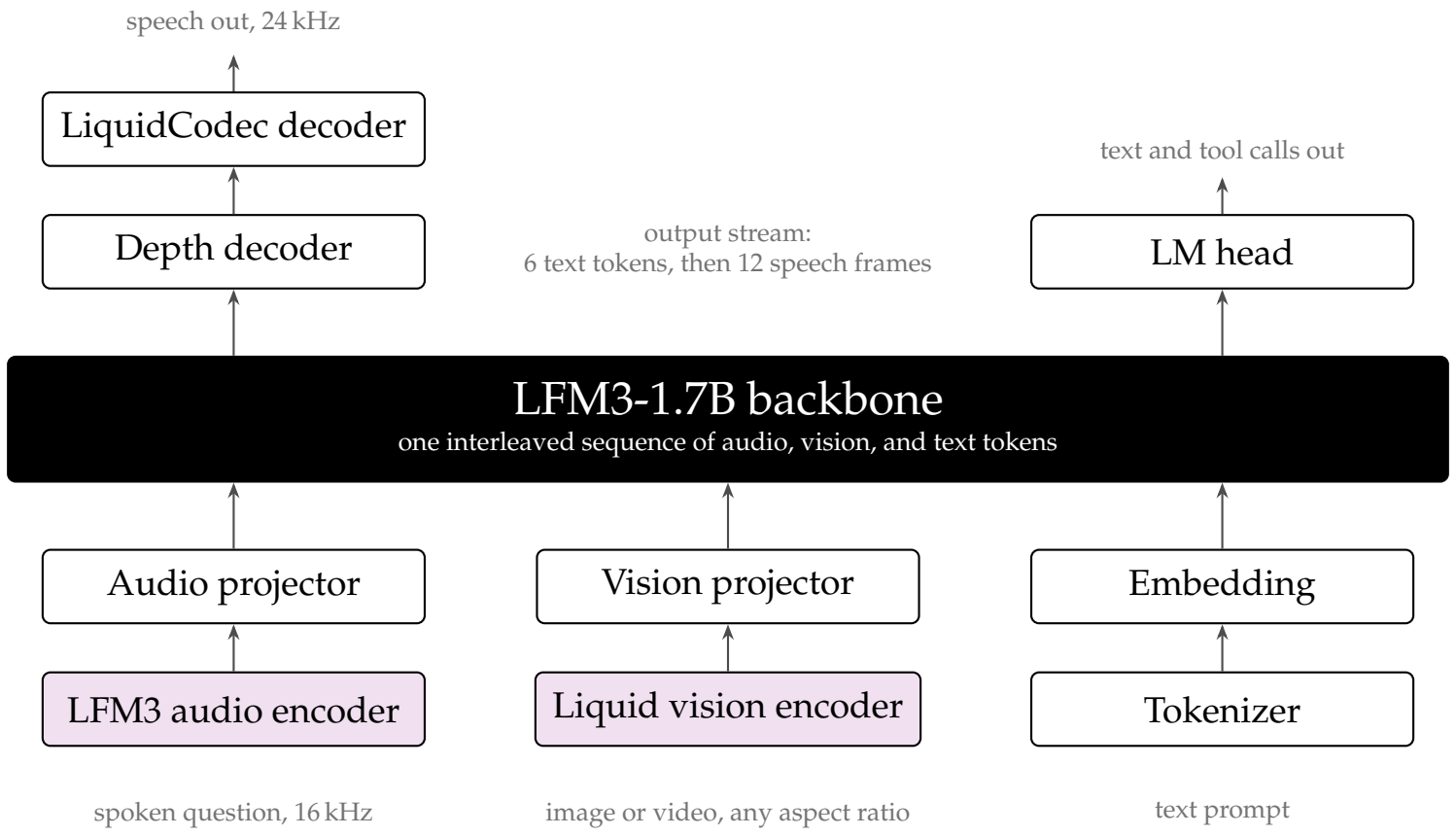

\paragraph{Architecture.}
LFM3-Omni-2B combines the LFM3 backbone with the Liquid vision encoder and projector (Section~\ref{subsec:venc}), the
causal audio encoder (Section~\ref{subsec:aenc}), and the parallel depth decoder and LiquidCodec (Sections~\ref{subsec:depth} and~\ref{subsec:codec}).
All inputs are encoded into one interleaved sequence for the backbone (Figure~\ref{fig:omni-arch}), and the model has the
output modes of LFM3-Audio-2B (Section~\ref{sec:audio}). Unlike LFM3-1.7B and LFM3-VL-2B, LFM3-Omni-2B does not reason
before answering, and every assistant turn opens with an empty thinking block.

\subsection{Input Processing}
\label{sec:omni-input}

Images and video are processed as in LFM3-VL-2B (Section~\ref{subsec:vl_inputs}), with two tighter limits: an image takes at
most 2,048 visual tokens, and a video at most 384 sampled frames. Each image, video, or audio input is wrapped in \texttt{<|vision\_start|>} and \texttt{<|vision\_end|>}. Despite their names, these markers wrap every non-text input, audio included. Audio is encoded by the causal audio encoder as in
LFM3-Audio-2B (Section~\ref{subsec:aenc}). 

\paragraph{Video with sound.}
A video and its soundtrack enter the model as one interleaved span, so that what is seen and what is heard
at the same moment sit next to each other in the sequence. The soundtrack is cut to the span of the video
stream, so that audio time 0 is the first frame, and is encoded once as a whole by the causal audio encoder.
Its tokens are then split at the start time of each frame pair: after each pair come the audio tokens from
that pair's first frame up to the next pair's first frame, and the last pair takes the rest of the track. At
2 frames per second each pair therefore carries 1\,s of sound, about 12 audio tokens. When a long video is
sampled more sparsely, each pair carries a longer stretch of audio, so no part of the soundtrack is dropped.
The whole video is wrapped in one outer pair of span markers:
\begin{center}
\small
\begin{verbatim}
<|vision_start|>
<0.2 seconds><|vision_start|>[frames at 0.0 s, 0.5 s]<|vision_end|>[audio 0.0-1.0 s]
<1.2 seconds><|vision_start|>[frames at 1.0 s, 1.5 s]<|vision_end|>[audio 1.0-2.0 s]
<2.2 seconds><|vision_start|>[frames at 2.0 s, 2.5 s]<|vision_end|>[audio 2.0-3.0 s]
...
<|vision_end|>
\end{verbatim}
\end{center}
Line breaks are added here for readability. A spoken or typed question can come before or after the video
in the same user turn.

\subsection{Training}
\label{sec:omni-training}

Unlike \lfmvl{} and \lfmaudio{}, \lfmomni{} does not start directly from \base{}. It is initialized from the
audio mid-training checkpoint of LFM3-Audio-2B (Section~\ref{subsec:audio_training}), so speech input and speech output are
already trained when vision is added.
It then goes through five stages: projector warmup, omni mid-training, SFT, RL in three parallel branches (audio and omni, text, and vision), and merging of the branches into the released model.
Table~\ref{tab:omni-stages} summarizes the stages before RL. As for LFM3-VL-2B (Section~\ref{subsec:vl_training}), all of them use
Muon.

\begin{table}[!htb]
\centering

\small
\begin{tabular}{@{}llllll@{}}
\toprule
Stage & Trainable & Tokens & Peak LR & Schedule & Context \\
\midrule
Projector warmup & Projector & 20B & $10^{-4}$ & Constant; 250-step warmup & 32K \\
Omni mid-training & All & 530B & $5\times10^{-5}$ & WSD; final 20\% decay & 32K \\
SFT & All & 42B & $5\times10^{-5}$ & WSD; final 60\% linear decay & 32K \\
\bottomrule
\end{tabular}
\caption{\textbf{Training of LFM3-Omni-2B before RL.} Token counts include text, visual, and audio tokens. Every stage trains on about 4.2M tokens per step. SFT packs conversations into sequences of 43K tokens, with attention restricted to each conversation.}
\label{tab:omni-stages}
\end{table}

\paragraph{Projector warmup.}
Warmup follows the projector warmup of LFM3-VL-2B (Section~\ref{subsec:vl_midtrain}) on image and video data, but aligns the
projector to the backbone of the audio mid-training checkpoint instead of LFM3-1.7B-Base, for 20B tokens.

\paragraph{Omni mid-training.}
Omni mid-training updates all weights with the optimizer, schedule, and image and video mixture of vision
mid-training (Section~\ref{subsec:vl_midtrain}), with the following changes. The model starts from the audio checkpoint instead of
LFM3-1.7B-Base. The audio mixture of LFM3-Audio-2B mid-training is added at 35\% of the rows, with its
relative proportions kept (Figure~\ref{fig:omni-data-mix} in Appendix~\ref{app:details}). Text-only examples make up 2\% of the rows, and
the context is 32K tokens. Thinking traces are removed from all data.

\paragraph{Supervised fine-tuning.}
SFT continues from the final mid-training checkpoint and trains all parameters for 42B tokens. It combines the
audio SFT mixture of LFM3-Audio-2B (Section~\ref{subsec:audio_training}), the text-only high-quality mix (Section~\ref{subsec:sft}), image and video SFT
data (Section~\ref{subsec:vl_sft}), and the cross-modal data of Section~\ref{sec:omni-crossmodal} (Figure~\ref{fig:omni-data-mix}).
Reasoning traces are removed, and the empty thinking block that opens every assistant turn is supervised.
The learning rate warms up over 1.7B tokens, stays constant until 17B tokens, and decays linearly over the
last 25B. SFT runs with 4-bit quantization-aware training, ramped in over the first 4B tokens.

\paragraph{Audio and omni RL.}
This branch applies the audio RL of Section~\ref{subsec:audio_training} to the omni SFT checkpoint, with the same objective, rewards
and audio tasks, and adds tasks that combine speech with vision: spoken questions about images, spoken image
descriptions, questions about videos with their soundtrack, and matching sounds to images. Sound--image
matching is checked by a verifier, and the other new tasks are scored by the pairwise LLM judge, which sees the
prompt's images or 16 frames of its video. As in audio RL, the judge score is combined with overlap against the reference.

\paragraph{Text and vision RL.}
The text branch trains the language model of the SFT checkpoint on text alone with the mixed RL of
Section~\ref{subsec:mixed_rl} for 400 steps, with the length bonus ramped in from step 100. The vision branch applies the vision
RL of Section~\ref{subsec:vl_rl} to the language model, vision encoder, and projector of the SFT checkpoint for 350 steps,
followed by the repetition removal step of Section~\ref{par:repetition_removal}. Neither branch changes the audio encoder or the depth
decoder.

\paragraph{Merging.}
As for LFM3-Audio-2B (Section~\ref{subsec:audio_training}), the RL branches are merged with task arithmetic on the SFT checkpoint they
all start from. We compare merging algorithms and weightings on our audio, omni, text, and vision benchmarks and use
\begin{equation}
\theta = \theta_{\text{SFT}} + \lambda_a(\theta_{\text{audio+omni}} - \theta_{\text{SFT}})
+ \lambda_t(\theta_{\text{text}} - \theta_{\text{SFT}}) + \lambda_v(\theta_{\text{vision}} - \theta_{\text{SFT}})
\end{equation}
with $\lambda_a = 0.75$ and $\lambda_t = \lambda_v = 0.25$. The text term covers only the weights of the language model, and the vision term those of the language model, vision encoder, and projector. Each branch improves its own domain at some cost to the others, and the merge keeps most of the audio and omni gains and part of the text and vision gains.

\subsection{Cross-Modal Data}
\label{sec:omni-crossmodal}

Single-modality data does not teach combinations of modalities, such as a spoken question about an image, a
typed question answered aloud, or a choice among sound clips. We built cross-modal SFT data for these
combinations (Table~\ref{tab:omni-crossmodal}), mostly by converting vision datasets into spoken
conversations.

\begin{table}[!htb]
\centering

\small
\begin{tabular}{@{}lp{0.62\linewidth}@{}}
\toprule
Task & Data \\
\midrule
Spoken visual QA & Spoken questions about images, covering world knowledge, documents, everyday scenes,
and questions about the model itself \\
Audio selection & Choosing one of several sound clips by its category or by an acoustic property \\
Spoken image description & Spoken requests to describe an image \\
Spoken multiple choice & Multiple-choice questions about images, read aloud \\
Audio-visual QA & Questions about videos and their soundtracks \\
Audio-visual matching & Matching a photo to the sound it makes, or a sound to its photo \\
Spoken tool calling & Spoken requests answered with tool calls on images \\
\bottomrule
\end{tabular}
\caption{\textbf{Cross-modal SFT data of LFM3-Omni-2B, 9.3M chats in total.} A chat is one conversation in one pair of
input and output modalities. Tasks are listed from largest to smallest.}
\label{tab:omni-crossmodal}
\end{table}

\paragraph{Construction.}
User turns are synthesized in a range of licensed voices and assistant turns in a single voice, after an LLM
rewrites each query and answer into spoken style. Each conversation is emitted in several pairs of input and
output modalities (speech to speech, text to speech, and speech to text). Numbers, dates, and addresses are
spelled out before synthesis, and each clip is transcribed back and dropped if its word error rate exceeds 0.25.

\paragraph{System prompts.}
The system prompt sets the output modality. It combines an optional base, either a persona or a task prompt,
with an optional output instruction. Without an instruction, the answer follows the modality of the input. The instruction is therefore always present when the input and output modalities differ, and in half of the chats where they match. Of the instructions, 30\% use the strings recommended for deployment (\emph{Respond with text.}\ and \emph{Respond with interleaved text and audio.}), and the rest are paraphrases. In 5\% of typed chats the system
prompt asks for the other modality and the user's first turn overrides it. The model then keeps the requested
modality for the rest of the conversation.

\paragraph{Multiple choice and tool calls.}
Answer options are shuffled and read in one of three styles (Table~\ref{tab:omni-mcq} in Appendix~\ref{app:details}). The expected answer
is the letter, the letter and the option, the option alone, or a full sentence. The format is set in the
system prompt, in the question, or left to a default, and it holds for the whole conversation. In spoken tool
calls, each turn before a call is rewritten to say what the assistant is about to do rather than describing the result.

\paragraph{Audio-visual matching.}
Audio-visual matching teaches the model to relate what it hears to what it sees. Given a photo, the model picks the sound clip that goes with it, or given a clip, the photo of what made the sound. The items cover everyday concepts such as animals, vehicles, instruments, and household and outdoor scenes. Sound clips are kept only when an audio--text model~\citep{wu2023clap} confidently assigns them to their concept. Photos are only used when their assigned concept dominates the frame, so each item shows or sounds like one thing. Most distractors come from the same group as the target, such as another vehicle for a car. The media and options come first and the question after them, as when a user attaches files, so options are named by position. Depending on the prompt, the answer gives the position, the position and what it is, or a full sentence. 

\paragraph{Audio selection.} Most audio training data has one clip per question. Audio selection teaches the model to compare several. Each item plays a few unlabeled clips back to back, and the model must select which one answers the question. This includes recognizing what each clip contains, such as which one is a dog barking, or comparing a property across clips, such as which is loudest, which note is highest, or which speaker matches another clip. Clips come from public sound-event, music, and speech corpora. Each item is checked to have exactly one correct answer.

\subsection{Evaluation}
\label{sec:omni-eval}

All scores in this section were measured by Liquid AI. The baselines are Qwen2.5-Omni-3B and
Qwen2.5-Omni-7B~\citep{xu2025qwen25omni}, Gemma 4 E2B and E4B~\citep{gemma2026gemma4},
Phi-4-multimodal~\citep{abouelenin2025phi}, and Cosmos3 Edge~\citep{nvidia2026cosmos3}, and benchmark
references are listed in Appendix~\ref{app:benchrefs}. Each model uses its own chat template, prompt format, and image and video
preprocessing, with greedy decoding for text output. Table~\ref{tab:omni-crossmodal-eval} covers three kinds of
cross-modal tasks. The first is video with its soundtrack (Daily-Omni, WorldSense, and AV-SpeakerBench, scored by
multiple-choice accuracy). The second is an image paired with an audio clip (OmniBench on all 1,142 questions
with the official prompt and parser, and its speech subset). The third is spoken visual QA, in which image
benchmarks are posed with the question given only as speech.

\begin{table}[!htb]
\centering

\small
\setlength{\tabcolsep}{4pt}
\begin{tabular}{@{}lrrrrrr@{}}
\toprule
Benchmark & \begin{tabular}[b]{@{}c@{}}\textbf{LFM3-Omni}\\\textbf{2B}\end{tabular} & \begin{tabular}[b]{@{}c@{}}Qwen2.5-Omni\\3B\end{tabular} & \begin{tabular}[b]{@{}c@{}}Qwen2.5-Omni\\7B\end{tabular} & \begin{tabular}[b]{@{}c@{}}Gemma 4\\E2B\end{tabular} & \begin{tabular}[b]{@{}c@{}}Gemma 4\\E4B\end{tabular} & \begin{tabular}[b]{@{}c@{}}Phi-4\\multimodal\end{tabular} \\
Total parameters & 2.2B & 6B & 10.7B & 5B & 8B & 5.6B \\
\midrule
\multicolumn{7}{@{}l}{\textit{Video + audio understanding}} \\
Daily-Omni & \textbf{70.09} & 58.81 & \underline{61.32} & 50.63 & 54.14 & 48.87 \\
WorldSense & \textbf{47.10} & 44.99 & \underline{45.37} & 38.11 & 43.51 & 42.37 \\
AV-SpeakerBench & \textbf{46.79} & 40.44 & \underline{43.24} & 32.32 & 36.36 & 37.95 \\
\midrule
\multicolumn{7}{@{}l}{\textit{Image + audio understanding}} \\
OmniBench (overall) & 46.32 & \underline{47.11} & \textbf{49.65} & 16.81 & 20.67 & 38.97 \\
OmniBench (speech) & \textbf{48.25} & 45.65 & \underline{47.99} & 16.08 & 21.27 & 38.91 \\
\midrule
\multicolumn{7}{@{}l}{\textit{Spoken visual QA}} \\
RealWorldQA & \underline{64.68} & 61.05 & \textbf{69.93} & 39.35 & 49.02 & 64.31 \\
MMStar & 51.79 & 50.80 & \textbf{57.27} & 38.87 & 44.60 & \underline{54.80} \\
POPE & 83.78 & \underline{85.34} & \textbf{85.37} & 74.20 & 77.82 & 83.00 \\
ERQA & \textbf{39.43} & 37.34 & \underline{39.16} & 20.63 & 32.12 & 30.81 \\
EmbSpatial & \textbf{67.59} & 53.40 & \underline{59.51} & 44.08 & 54.01 & 42.60 \\
\bottomrule
\end{tabular}
\caption{\textbf{Cross-modal evaluation of LFM3-Omni-2B.} Best per row in bold, second best underlined. POPE is the F1
score over the adversarial, popular, and random subsets.}
\label{tab:omni-crossmodal-eval}
\end{table}

LFM3-Omni-2B is best on 6 of the 10 cross-modal scores. These include all three audio-visual video benchmarks,
where it leads Qwen2.5-Omni-7B, which has 10.7B parameters, by 8.8 points on Daily-Omni. It also leads on spoken
embodied reasoning, with EmbSpatial 8.1 points above the next model. Qwen2.5-Omni-7B remains stronger on general
spoken visual QA (RealWorldQA, MMStar, and POPE) and on OmniBench overall.

LFM3-Omni-2B also handles single-modality tasks (Tables~\ref{tab:omni-vision-eval}
and~\ref{tab:omni-audio-eval}). On vision it is competitive with models of 4--8B parameters. It has the best
POPE score and the second-best results on SEED-Bench, RealWorldQA, MathVista, Video-MME, OCRBench, and
EmbSpatial, and it trails on the knowledge-heavy MMMU and on InfoVQA. On audio it has the best TTS quality
(UTMOSv2 3.80) and the second-best multilingual ASR and MMAR scores. Compared with the specialized
LFM3-Audio-2B, it gives up some VoiceBench (64.73 against 73.13) and tool-calling (52.20 against 58.50)
performance in exchange for vision.

\begin{table}[!htb]
\centering

\small
\setlength{\tabcolsep}{4pt}
\begin{tabular}{@{}lrrrrrr@{}}
\toprule
Benchmark & \begin{tabular}[b]{@{}c@{}}\textbf{LFM3-Omni}\\\textbf{2B}\end{tabular} & \begin{tabular}[b]{@{}c@{}}Qwen2.5-Omni\\3B\end{tabular} & \begin{tabular}[b]{@{}c@{}}Gemma 4\\E2B\end{tabular} & \begin{tabular}[b]{@{}c@{}}Gemma 4\\E4B\end{tabular} & \begin{tabular}[b]{@{}c@{}}Phi-4\\multimodal\end{tabular} & \begin{tabular}[b]{@{}c@{}}Cosmos3\\Edge\end{tabular} \\
Total parameters & 2.2B & 6B & 5B & 8B & 5.6B & 4B \\
\midrule
\multicolumn{7}{@{}l}{\textit{General}} \\
MMStar & 55.67 & 55.67 & 46.47 & 52.00 & \textbf{59.33} & \underline{56.07} \\
MMMU (val) & 42.44 & \underline{48.00} & 37.81 & 43.14 & \textbf{54.76} & 37.14 \\
MMMU-Pro (vision) & 27.28 & 24.80 & 24.34 & \textbf{28.67} & \underline{27.63} & 13.76 \\
MMBench & 73.68 & \underline{79.30} & 67.61 & 73.54 & \textbf{82.73} & 76.63 \\
SEED-Bench (image) & \underline{75.07} & \textbf{75.27} & 72.53 & 74.78 & 72.24 & 74.73 \\
RealWorldQA & \underline{66.54} & 63.14 & 48.63 & 53.07 & 64.84 & \textbf{72.81} \\
MathVista (mini) & \underline{62.50} & 58.80 & 51.00 & 54.30 & \textbf{65.40} & 53.90 \\
POPE & \textbf{89.34} & \underline{84.62} & 78.78 & 81.24 & 83.34 & 83.52 \\
\midrule
\multicolumn{7}{@{}l}{\textit{Documents and OCR}} \\
DocVQA & 92.47 & \textbf{92.71} & 73.49 & 77.91 & \underline{92.60} & 84.43 \\
InfoVQA & 64.08 & \textbf{74.55} & 38.72 & 48.30 & \underline{65.98} & 60.94 \\
OCRBench & \underline{806} & \textbf{863} & 731 & 761 & 795 & 751 \\
\midrule
\multicolumn{7}{@{}l}{\textit{Grounding}} \\
RefCOCO & 73.55 & \textbf{78.76} & 63.18 & 63.36 & -- & \underline{74.53} \\
\midrule
\multicolumn{7}{@{}l}{\textit{Video}} \\
MVBench & 58.03 & \underline{66.43} & 42.05 & 47.10 & 52.60 & \textbf{71.65} \\
Video-MME (no subtitles) & \underline{57.70} & \textbf{62.59} & 47.70 & 52.44 & 53.44 & 55.89 \\
\midrule
\multicolumn{7}{@{}l}{\textit{Spatial and embodied}} \\
ERQA & 38.50 & \underline{40.25} & 35.25 & 34.50 & 35.75 & \textbf{41.00} \\
EmbSpatial & \underline{70.55} & 65.58 & 47.64 & 62.28 & 57.83 & \textbf{76.24} \\
RoboSpatial-Home & 49.14 & \textbf{52.00} & 27.71 & 38.29 & 41.14 & \underline{50.57} \\
\bottomrule
\end{tabular}
\caption{\textbf{Vision results of LFM3-Omni-2B.} Best per row in bold, second best underlined. OCRBench is out of
1,000, and DocVQA and InfoVQA use ANLS. RefCOCO boxes are parsed in each model's native coordinate format
(Phi-4-multimodal outputs could not be parsed reliably and are not scored). MVBench and Video-MME use frames
without audio.}
\label{tab:omni-vision-eval}
\end{table}

\begin{table}[!htb]
\centering

\small
\begin{tabular}{@{}lrrrrr@{}}
\toprule
Benchmark & \begin{tabular}[b]{@{}c@{}}\textbf{LFM3-Omni}\\\textbf{2B}\end{tabular} & \begin{tabular}[b]{@{}c@{}}Qwen2.5-Omni\\3B\end{tabular} & \begin{tabular}[b]{@{}c@{}}Gemma 4\\E2B\end{tabular} & \begin{tabular}[b]{@{}c@{}}Gemma 4\\E4B\end{tabular} & \begin{tabular}[b]{@{}c@{}}Phi-4\\multimodal\end{tabular} \\
Total parameters & 2.2B & 6B & 5B & 8B & 5.6B \\
\midrule
English ASR, WER $\downarrow$ & 6.36 & \underline{6.30} & 8.26 & 7.82 & \textbf{5.14} \\
Multilingual ASR, WER/CER $\downarrow$ & \underline{6.72} & 7.41 & 8.08 & \textbf{6.54} & -- \\
English TTS, UTMOSv2 $\uparrow$ & \textbf{3.80} & \underline{3.42} & -- & -- & -- \\
VoiceBench $\uparrow$ & 64.73 & \underline{66.37} & 63.28 & \textbf{72.90} & 64.97 \\
Tool calling (internal) $\uparrow$ & 52.20 & 44.30 & \underline{55.60} & \textbf{72.40} & -- \\
Audio understanding, MMAR $\uparrow$ & \underline{51.40} & \textbf{54.41} & 44.49 & 49.10 & 44.69 \\
\bottomrule
\end{tabular}
\caption{\textbf{Audio results of LFM3-Omni-2B.} Metrics as in Table~\ref{tab:audio}. VoiceBench is the mean of its 9 subsets, with the three judge scores (1--5) multiplied by 20.
Phi-4-multimodal does not support Korean speech and is not scored on multilingual ASR.}
\label{tab:omni-audio-eval}
\end{table}

\begin{figure}[t]
\centering
\resizebox{0.78\linewidth}{!}{\begin{tikzpicture}[font=\scriptsize]
\definecolor{omniText}{HTML}{CD82F0}\definecolor{omniVision}{HTML}{5457DC}
\definecolor{omniAudio}{HTML}{6B1BD9}\definecolor{omniInk}{HTML}{3E137A}
\draw[black!10] (0,0) circle (1.700);
\draw[black!10] (0,0) circle (2.404);
\draw[black!10] (0,0) circle (2.944);
\draw[black!25] (0,0) circle (3.400);
\foreach \i in {0,...,23} \draw[black!10] (0,0) -- ({90-15.0*\i}:3.4);
\node[font=\tiny, text=black!40, anchor=south west, inner sep=1pt] at (82.5:1.700) {25};
\node[font=\tiny, text=black!40, anchor=south west, inner sep=1pt] at (82.5:2.404) {50};
\node[font=\tiny, text=black!40, anchor=south west, inner sep=1pt] at (82.5:2.944) {75};
\draw[omniText, line width=2pt] (96.30:3.62) arc[start angle=96.30, end angle=23.70, radius=3.62];
\node[anchor=south, inner sep=2pt, align=center, text=black!75] at (90.00:3.85) {IFEval};
\node[anchor=south west, inner sep=2pt, align=center, text=black!75] at (75.00:3.85) {GSM8K};
\node[anchor=south west, inner sep=2pt, align=center, text=black!75] at (60.00:3.85) {MMLU-Pro};
\node[anchor=south west, inner sep=2pt, align=center, text=black!75] at (45.00:3.85) {BFCL V4};
\node[anchor=south west, inner sep=2pt, align=center, text=black!75] at (30.00:3.85) {RULER};
\draw[omniText, densely dashed, line width=0.9pt] (0,0) -- (90.00:3.343) -- (75.00:3.295) -- (60.00:2.789) -- (45.00:2.873) -- (30.00:2.753) -- (0,0);
\draw[omniVision, line width=2pt] (21.30:3.62) arc[start angle=21.30, end angle=-111.30, radius=3.62];
\node[anchor=west, inner sep=2pt, align=center, text=black!75] at (15.00:3.85) {General};
\node[anchor=west, inner sep=2pt, align=center, text=black!75] at (0.00:3.85) {Perception};
\node[anchor=west, inner sep=2pt, align=center, text=black!75] at (-15.00:3.85) {Documents};
\node[anchor=north west, inner sep=2pt, align=center, text=black!75] at (-30.00:3.85) {Math \& reasoning};
\node[anchor=north west, inner sep=2pt, align=center, text=black!75] at (-45.00:3.85) {Grounding};
\node[anchor=north west, inner sep=2pt, align=center, text=black!75] at (-60.00:3.85) {Embodied};
\node[anchor=north west, inner sep=2pt, align=center, text=black!75] at (-75.00:3.85) {GUI};
\node[anchor=north, inner sep=2pt, align=center, text=black!75] at (-90.00:3.85) {Video};
\node[anchor=north east, inner sep=2pt, align=center, text=black!75] at (-105.00:3.85) {Multilingual};
\draw[omniVision, densely dashed, line width=0.9pt] (0,0) -- (15.00:2.762) -- (0.00:2.956) -- (-15.00:3.114) -- (-30.00:2.820) -- (-45.00:2.989) -- (-60.00:2.728) -- (-75.00:3.099) -- (-90.00:2.660) -- (-105.00:3.124) -- (0,0);
\draw[omniAudio, line width=2pt] (-113.70:3.62) arc[start angle=-113.70, end angle=-201.30, radius=3.62];
\node[anchor=north east, inner sep=2pt, align=center, text=black!75] at (-120.00:3.85) {English ASR};
\node[anchor=north east, inner sep=2pt, align=center, text=black!75] at (-135.00:3.85) {Multilingual ASR};
\node[anchor=north east, inner sep=2pt, align=center, text=black!75] at (-150.00:3.85) {TTS quality};
\node[anchor=east, inner sep=2pt, align=center, text=black!75] at (-165.00:3.85) {VoiceBench};
\node[anchor=east, inner sep=2pt, align=center, text=black!75] at (-180.00:3.85) {MMAR};
\node[anchor=east, inner sep=2pt, align=center, text=black!75] at (-195.00:3.85) {Spoken tool calling};
\draw[omniAudio, densely dashed, line width=0.9pt] (0,0) -- (-120.00:3.292) -- (-135.00:3.296) -- (-150.00:2.976) -- (-165.00:2.907) -- (-180.00:2.419) -- (-195.00:2.600) -- (0,0);
\draw[omniInk, line width=2pt] (-203.70:3.62) arc[start angle=-203.70, end angle=-261.30, radius=3.62];
\node[anchor=south east, inner sep=2pt, align=center, text=black!75] at (-210.00:3.85) {Image \& Audio\\Understanding};
\node[anchor=south east, inner sep=2pt, align=center, text=black!75] at (-225.00:3.85) {Video \& Audio\\Understanding};
\node[anchor=south east, inner sep=2pt, align=center, text=black!75] at (-240.00:3.85) {Spoken VQA};
\node[anchor=south east, inner sep=2pt, align=center, text=black!75] at (-255.00:3.85) {Spoken Embodied};
\draw[omniInk, line width=1.1pt, fill=omniInk, fill opacity=0.16] (90.00:3.081) -- (75.00:3.012) -- (60.00:2.202) -- (45.00:2.155) -- (30.00:2.946) -- (15.00:2.469) -- (0.00:2.746) -- (-15.00:2.837) -- (-30.00:2.085) -- (-45.00:2.719) -- (-60.00:2.471) -- (-75.00:2.830) -- (-90.00:2.500) -- (-105.00:2.906) -- (-120.00:3.290) -- (-135.00:3.284) -- (-150.00:2.964) -- (-165.00:2.735) -- (-180.00:2.438) -- (-195.00:2.456) -- (-210.00:2.314) -- (-225.00:2.514) -- (-240.00:2.609) -- (-255.00:2.791) -- cycle;
\foreach \p in {90.00:3.081,75.00:3.012,60.00:2.202,45.00:2.155,30.00:2.946,15.00:2.469,0.00:2.746,-15.00:2.837,-30.00:2.085,-45.00:2.719,-60.00:2.471,-75.00:2.830,-90.00:2.500,-105.00:2.906,-120.00:3.290,-135.00:3.284,-150.00:2.964,-165.00:2.735,-180.00:2.438,-195.00:2.456,-210.00:2.314,-225.00:2.514,-240.00:2.609,-255.00:2.791} \fill[omniInk] (\p) circle (1.3pt);
\node[anchor=north, font=\scriptsize] at (0,-4.75) {\tikz{\draw[omniInk, line width=1.1pt, fill=omniInk, fill opacity=0.16] (0,0) rectangle (0.35,0.18);}~LFM3-Omni-2B\quad\tikz{\draw[omniText, densely dashed, line width=0.9pt] (0,0.09) -- (0.45,0.09);}~LFM3-1.7B\quad\tikz{\draw[omniVision, densely dashed, line width=0.9pt] (0,0.09) -- (0.45,0.09);}~LFM3-VL-2B\quad\tikz{\draw[omniAudio, densely dashed, line width=0.9pt] (0,0.09) -- (0.45,0.09);}~LFM3-Audio-2B};
\end{tikzpicture}}
\caption{\textbf{LFM3-Omni-2B compared with the specialist models.} Normalized scores of LFM3-Omni-2B (solid) and of the
specialist models (dashed: LFM3-1.7B, LFM3-VL-2B, and LFM3-Audio-2B) across text, vision, audio, and omni tasks
(Table~\ref{tab:omni_radar}). The radius is proportional to the square root of the score, and rings mark 25, 50, 75, and 100.
Omni-only tasks (dark arc) have no specialist counterpart.}
\label{fig:omni_radar}
\end{figure}
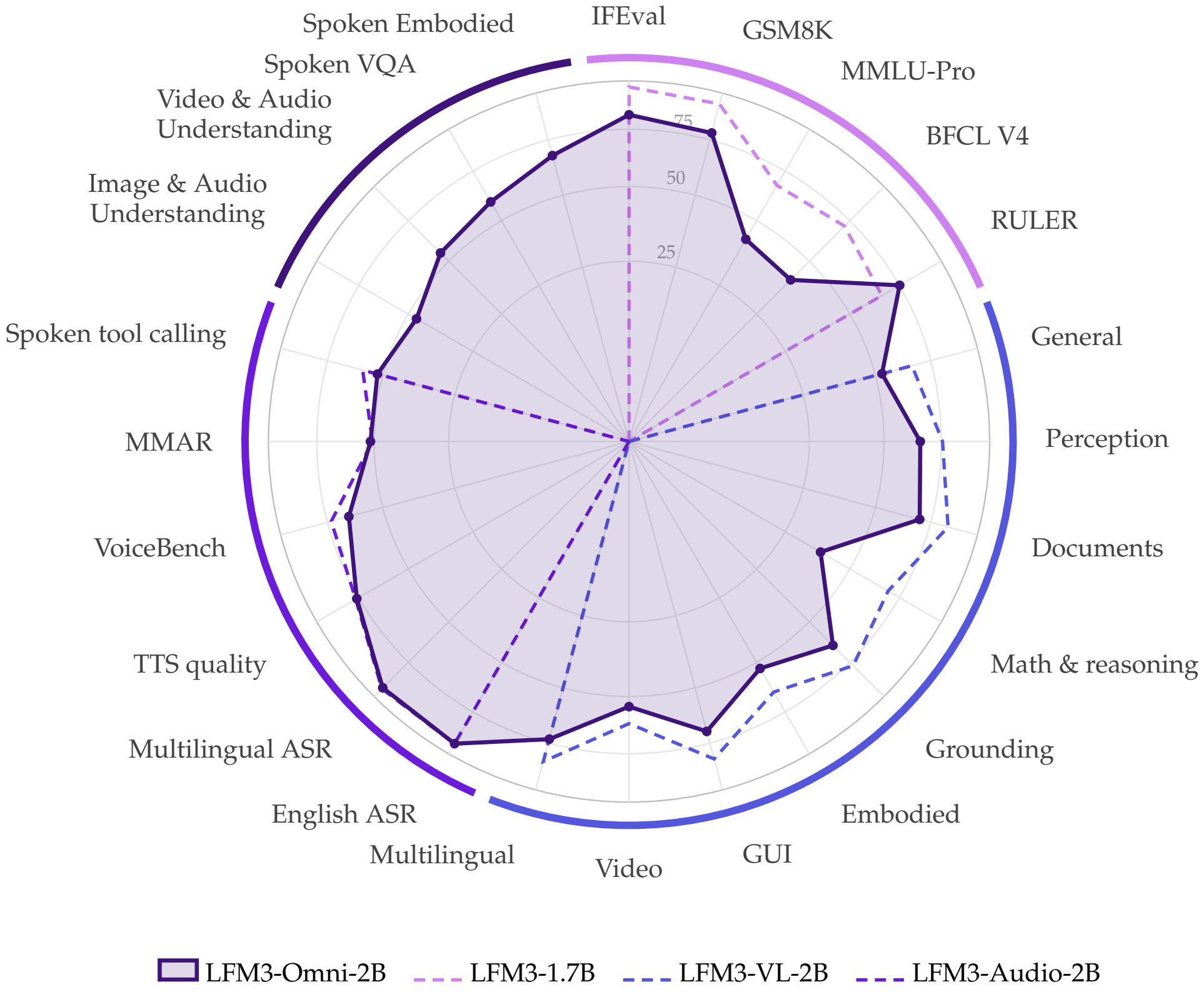

\paragraph{Omni versus specialist models.}
Figure~\ref{fig:omni_radar} compares LFM3-Omni-2B with the three specialist models on the normalized category scores of Table~\ref{tab:omni_radar} (Appendix~\ref{app:omni_radar}). On speech, LFM3-Omni-2B exceeds LFM3-Audio-2B on MMAR, is within 0.2, 0.6, and 0.7 points on English ASR, TTS quality, and multilingual ASR, and trails by 6.3 points on spoken tool calling and 8.4 points on VoiceBench. On vision, it trails LFM3-VL-2B by 7.2 (video) to 31.2 (math and reasoning) points. Its math and reasoning score of 37.6 is close to the 41.0 that LFM3-VL-2B reaches without thinking, which is consistent with LFM3-Omni-2B answering without reasoning. On text, it trails LFM3-1.7B by 14.5 to 31.2 points on IFEval, GSM8K, MMLU-Pro, and BFCL V4. RULER is tested at different context lengths for the two models, 128K for LFM3-1.7B and 32K for LFM3-Omni-2B (Table~\ref{tab:omni_radar}).

\section{Decision Models: d1-2B and d1-Omni-2B}
\label{sec:decision}

Many steps in a pipeline need a decision rather than generated text, for example routing a ticket, flagging a camera frame, extracting an invoice total, or checking whether an instruction was followed. The d1 models~\citep{liquid2026opend1} answer such questions directly. The input is a \emph{state}, which can be text, any JSON value, or nothing, optionally accompanied by images, video, or audio, together with any number of named questions. The model returns a typed answer with its probabilities for every question from a single forward pass, without generating tokens. d1-2B (1.92B parameters) is built on \lfmvl{} and handles text, images, and video. d1-Omni-2B (2.17B parameters) is built on \lfmomni{} and also accepts audio, including spoken questions. Neither model is meant for chat.

\paragraph{Typed answers.} Table~\ref{tab:d1_types} lists the question types. In addition to yes/no questions, single and multiple choice, and ordinal scores, d1-2B and d1-Omni-2B can point, read, and estimate. Pointing returns a box for one object, or boxes and a count for every instance. Reading extracts text, numbers, or dates from the state together with the source span, and reports ``not found'' when a field is missing. Estimating returns a median with a 10th--90th percentile interval. Every answer is read from the model's own output distribution at fixed positions, without new output heads: an option's probability comes from the log-probability of the token that labels it (its code token), and a read points into the state through a dot product between hidden states.

\begin{table}[t]
\centering
\small
\begin{tabular}{l l l}
\toprule
\textbf{Type} & \textbf{Question} & \textbf{Answer} \\
\midrule
yes/no & binary question & $P(\text{yes})$ \\
choice & one of named options & choice, confidence, per-option probabilities \\
choice (multiple) & any of named options & selected options, per-option $P(\text{yes})$ \\
score & one of 2--10 ordered levels & median level, confidence, probabilities \\
text, number, date & value to read from the state & value, source span, $P(\text{found})$ \\
number with range & estimate on a grid & median, (p10, p90) interval \\
box, boxes & one object, or every instance (up to 16) & box coordinates or boxes and count, $P(\text{found})$ \\
\bottomrule
\end{tabular}
\caption{\textbf{Question types supported by the d1 models.} A value or box with $P(\text{found})<0.5$ is reported as missing.}
\label{tab:d1_types}
\end{table}

\paragraph{Many questions in one pass.} The questions about a state are placed after it and read together. In the global attention layers each question sees the state and itself but not the other questions, and any number of questions costs one forward pass. Questions are read in sets of 16 by default, the size used in training. Larger sets are faster but cost some accuracy on text: against reading each question alone, d1-2B loses 1.2 points of text accuracy in sets of 16 and 5.8 points in sets of 128, while image questions lose nothing measurable and run $1.8\times$ faster at 128 than at 16.

\paragraph{Training and calibration.} d1-2B is trained on about 1.57M decision rows, and d1-Omni-2B on the same rows plus 44,514 audio rows (2.8\% of its data). Training minimizes the cross-entropy of the answer read at each position, not a loss over the whole vocabulary. It is trained on sets of questions in the same form as those it answers at inference. Probabilities are then calibrated by a single temperature, fitted on task domains held out from training: a temperature fitted on the training distribution under-corrects on new data. The best temperature varies with the task set rather than with the question type (for d1-2B, 1.75 on our capability suites against 0.94 on localization), so any single value is a compromise. Temperature scaling never changes the top answer of a choice or yes/no question. The probabilities of typed answers, such as whether a field is found or a box is present, are calibrated separately by a monotone mapping fitted on development rows.

\paragraph{Evaluation.} Table~\ref{tab:d1} compares the two LFM3-based models with the earlier open d1 models. All four models are scored on the same items in the same way, and the image benchmarks are posed as decisions over each benchmark's answer options on at most 1,000 rows (Appendix~\ref{app:d1} lists all vision results). The average covers the 25 public benchmarks that were run for all four models, which excludes Fast Decisions and our internal board of more than one hundred public and private decision benchmarks. d1-2B has the highest average, 70.2 against 65.4 for d1-3B, with about two thirds of the parameters. It also improves on d1-3B on the internal board (63.2 against 58.8) and on ImajevBench, which asks for decisions about images (75.5 against 64.0). d1-3B remains better on Fast Decisions, Typed Decisions, and AI2D.

\begin{table}[t]
\centering
\footnotesize
\setlength{\tabcolsep}{5pt}
\begin{tabular}{lcccc}
\toprule
\textbf{Benchmark} & \makecell{\textbf{d1}\\\textbf{2B}} & \makecell{\textbf{d1-Omni}\\\textbf{2B}} & \makecell{d1-omni\\600M} & \makecell{d1\\3B} \\
Total parameters & 1.92B & 2.17B & 0.6B & 3B \\
\midrule
\multicolumn{5}{l}{\textit{Decision benchmarks}} \\
Decision Index, public suite (v0.3) & \textbf{51.1} & \underline{49.0} & 18.3 & \underline{49.0} \\
DecisionBench (Hanno Labs) v1 & \textbf{77.1} & \underline{76.4} & 58.7 & 73.1 \\
Decision Bench (decisionbench.ai) v4 & \textbf{85.2} & \underline{84.7} & 57.9 & 83.6 \\
Fast Decisions & \underline{58.8} & 56.8 & -- & \textbf{59.3} \\
JevBench v1.4.1 & \textbf{77.9} & 75.3 & 58.0 & \underline{76.2} \\
ImajevBench v2.0-lite & \textbf{75.5} & \underline{72.3} & 21.7 & 64.0 \\
WorkflowEvals & \textbf{81.6} & \underline{77.1} & 48.8 & 74.4 \\
Typed Decisions & 61.3 & \underline{63.1} & 57.5 & \textbf{65.0} \\
Internal board ($>$100 benchmarks) & \textbf{63.2} & \underline{61.8} & -- & 58.8 \\
\midrule
\textbf{Average} (public, all four models) & \textbf{70.2} & \underline{67.7} & 42.8 & 65.4 \\
\bottomrule
\end{tabular}

\caption{\textbf{Decision benchmarks.} Best per row in bold, second best underlined. The average is over the 25 public benchmarks scored for all four models (the seven public decision benchmarks above and the 18 vision benchmarks in Table~\ref{tab:d1_vision}). Benchmark references are listed in Appendix~\ref{app:benchrefs}.}
\label{tab:d1}
\end{table}

\paragraph{Spoken decisions.} d1-Omni-2B accepts both the state and the questions as speech. Table~\ref{tab:d1_audio} scores it on clips and voices that were not seen in training, with each test that has a written form run once written and once spoken. Spoken questions on tasks absent from training score within 0.5 points of written ones, and the model identifies the spoken language among 43 languages with an effective accuracy of 92.5 on FLEURS~\citep{conneau2023fleurs}. Accuracy drops when long content has to be heard instead of read. Spoken short states lose 19.2 points and spoken Belebele passages 41.8 points, and long spoken passages lose most outside Latin-script languages.

\begin{table}[t]
\centering
\small
\begin{tabular}{l c c}
\toprule
\textbf{Test} & \textbf{Written} & \textbf{Heard} \\
\midrule
\multicolumn{3}{l}{\textit{Held-out audio}} \\
Spoken questions, on tasks absent from training & 45.2 & 44.7 \\
Spoken short states & 42.0 & 22.8 \\
Assistant commands, real speakers (SLURP intents) & 87.4 & 81.7 \\
Assistant commands in 12 languages (Speech-MASSIVE intents) & 85.2 & 63.4 \\
Spoken language identification, 43 languages (FLEURS) & 92.4 & 92.5 \\
Sound events (ESC-50~\citep{piczak2015esc}) & -- & 84.5 \\
\midrule
\multicolumn{3}{l}{\textit{Decision suites read aloud}} \\
DecisionBench (Hanno Labs) v1, routing and triage & 83.4 & 78.2 \\
JevBench v1.4.1, rows a voice can say & 87.6 & 89.0 \\
Abstention: none of the options applies (internal) & 78.5 & 75.8 \\
Typed Decisions, customer service & 50.5 & 48.0 \\
Belebele, passages in 8 languages & 83.6 & 41.8 \\
\bottomrule
\end{tabular}
\caption{\textbf{d1-Omni-2B with written versus spoken input.} Scores are effective accuracy (0 is chance, 100 is all correct). In the second group, synthetic voices read the question and short state of 1,284 test rows aloud in each row's language.}
\label{tab:d1_audio}
\end{table}

\paragraph{Latency.} Since no tokens are generated, a decision costs one prefill. After compilation in BF16, d1-2B answers a single question in 5.7\,ms on an NVIDIA H100 PCIe and 3.8\,ms on an AMD MI325X, and three questions in 7.6\,ms and 5.6\,ms (Table~\ref{tab:d1_speed}).

\begin{table}[t]
\centering
\footnotesize
\setlength{\tabcolsep}{4pt}
\begin{tabular}{l l cccccc c}
\toprule
\textbf{Model} & \textbf{Hardware} & \makecell{1\\question} & \makecell{3\\questions} & \makecell{5K-token\\state} & \makecell{384\,px\\image} & \makecell{10\,s\\audio} & \makecell{Box /\\boxes} & \makecell{64 states,\\one call} \\
\midrule
d1-2B & NVIDIA H100 PCIe & 5.7 & 7.6 & 52 & 12.3 & -- & 16.1 / 24.4 & 1,132/s \\
      & AMD MI325X       & 3.8 & 5.6 & 44 & 8.7  & -- & 11.2 / 16.5 & 1,699/s \\
      & Apple M5 Pro     & 18.6 & 26.5 & 753 & 45.2 & -- & 53.5 / 100 & 109/s \\
\midrule
d1-Omni-2B & NVIDIA H100 PCIe & 5.8 & 7.7 & 52 & 12.1 & 12.4 & -- & 1,154/s \\
           & AMD MI325X       & 3.7 & 5.6 & 43 & 8.6  & 8.2  & -- & 1,697/s \\
           & Apple M5 Pro     & 21.1 & 28.9 & 694 & 40.2 & 33.3 & -- & 110/s \\
\bottomrule
\end{tabular}
\caption{\textbf{Decision latency in milliseconds} (last column: states per second). Warm calls after compilation in BF16, median of 20 calls, best of three runs on H100 and M5 Pro.}
\label{tab:d1_speed}
\end{table}

\section{Deployment Formats}
\label{sec:deployment}

Each post-trained LFM3 model is released in several formats so that the same weights can be served on data-center GPUs and run locally on phones, laptops, and single-board computers. Table~\ref{tab:formats} lists the formats per model.

\begin{table}[t]
\centering
\small
\begin{tabular}{l c c c c c c}
\toprule
\textbf{Model} & \textbf{BF16} & \textbf{FP8} & \textbf{NVFP4} & \textbf{GGUF} & \textbf{MLX} & \textbf{ONNX} \\
\midrule
\base{}        & \checkmark & -- & -- & -- & -- & -- \\
\lfmtext{}     & \checkmark & \checkmark & \checkmark & \checkmark & \checkmark & \checkmark \\
\lfmvl{}       & \checkmark & \checkmark & \checkmark & \checkmark & \checkmark & \checkmark \\
\lfmaudio{}    & \checkmark & -- & -- & \checkmark & \checkmark & \checkmark \\
\lfmomni{}     & \checkmark & -- & -- & \checkmark & \checkmark & \checkmark \\
d1-2B          & \checkmark & -- & -- & \checkmark & \checkmark & \checkmark \\
d1-Omni-2B     & \checkmark & -- & -- & \checkmark & \checkmark & \checkmark \\
\bottomrule
\end{tabular}
\caption{\textbf{Released checkpoint formats.} BF16, FP8, and NVFP4 target GPU serving. GGUF (\texttt{llama.cpp}), MLX (Apple silicon), and ONNX (ONNX Runtime) target on-device inference.}
\label{tab:formats}
\end{table}

\paragraph{GPU serving.} Every model has a BF16 checkpoint that loads in Transformers~\citep{wolf2020transformers}. \lfmtext{}, \lfmvl{}, and \lfmaudio{} are also supported by vLLM~\citep{kwon2023efficient} and SGLang~\citep{zheng2024sglang}, and SGLang serves the text output of \lfmomni{}. For \lfmtext{} and \lfmvl{} we additionally release FP8 and NVFP4 (4-bit floating-point) checkpoints for GPU inference. 

\paragraph{On-device inference.} For local inference we release GGUF checkpoints for \texttt{llama.cpp}~\citep{gerganov_llama_cpp}, MLX checkpoints for Apple silicon~\citep{hannun2023mlx}, and ONNX checkpoints for ONNX Runtime. Support for the LFM3 architecture was added to \texttt{llama.cpp}, and the model cards recommend release \texttt{b11960} or newer. Multimodal GGUF checkpoints are split into a language-model file and a projector file (\texttt{mmproj}). For \lfmvl{} the projector holds the vision encoder. For \lfmomni{} it holds the vision encoder, the audio encoder, and the speech output path made of the depth decoder and LiquidCodec. Each GGUF repository provides several quantization types, listed in Table~\ref{tab:gguf} in Appendix~\ref{app:details}, and MLX checkpoints are likewise released at several precisions.

\paragraph{Quantization-aware distillation.} We extend the quantization-aware distillation (QAD) recipe used for LFM2.5~\citep{tadimeti2026qad} to create Q4\_0 checkpoints for \lfmtext{} and \lfmvl{} that were trained to recover the accuracy lost to quantization.

For both models, we initialize the teacher and student from the released BF16 checkpoint. The student's forward pass simulates the formats of the released \texttt{llama.cpp} files: \texttt{Q4\_0} for every linear layer of the language model, including the attention gates, \texttt{Q6\_K} for the tied embedding, and \texttt{Q8\_0} for the linear layers of the vision encoder and projector. Activations are rounded to \texttt{Q8\_0}, as in \texttt{llama.cpp}'s CPU kernels. Gradients pass through the rounding with a straight-through estimator. The loss is the forward KL divergence $\mathrm{KL}(p_{\text{teacher}} \,\|\, p_{\text{student}})$ over the full vocabulary, on the supervised tokens of the model's own SFT mixture, which is 100\% text for \lfmtext{} and 60\% text-only and 40\% image and video data for \lfmvl{} by token count. We train on 20B tokens with AdamW, linear warmup, and cosine decay. For \lfmtext{}, we use a peak learning rate of $1\times10^{-5}$ and decay to $1\times10^{-7}$. For \lfmvl{} we use a peak learning rate of $3\times10^{-6}$ and decay to $3\times10^{-7}$. 

Table~\ref{tab:qad} compares each \texttt{QAD-Q4\_0} file with the \texttt{BF16} checkpoint and with \texttt{Q8\_0}, \texttt{Q5\_K\_M}, \texttt{Q4\_K\_M}, and \texttt{Q4\_0} files created from \lfmvl{} and \lfmtext{} through post-training quantization (PTQ), without QAD. For \lfmtext{}, the Q4\_0 file without QAD scores 3.9 points below BF16 on the average of GPQA Diamond, IFBench, IFStruct, and MATH-500, and the QAD file 1.4 points below, so QAD closes about 64\% of the quality gap from naive PTQ. The QAD file also scores 1.2 points above Q4\_K\_M, a 5\% larger file, and within half a point of Q5\_K\_M, a 20\% larger file. For \lfmvl{}, the Q4\_0 file without QAD scores 1.2 points below BF16 on the average of seven benchmarks, and the QAD file 0.2 points below, so QAD closes about 83\% of the quality gap from naive PTQ. The released \lfmaudio{} GGUF files do not include any QAD file. 

\begin{table}[t]
\centering
\small
\setlength{\tabcolsep}{3.5pt}
\begin{tabular}{l c c c c c c c}
\toprule
\textbf{\lfmtext{} file} & \textbf{Size} & \textbf{GPQA D.} & \textbf{IFBench} & \textbf{IFStruct} & \textbf{MATH-500} & \textbf{Avg.} & $\Delta$ \\
\midrule
BF16  & 3.47\,GB & 62.6 & 74.1 & 93.8 & 96.6 & 81.8 & -- \\
Q8\_0 & 1.85\,GB & 62.9 & 73.1 & 93.9 & 95.6 & 81.4 & $-0.4$ \\
Q5\_K\_M & 1.26\,GB & 61.0 & 73.5 & 93.6 & 95.3 & 80.9 & $-0.9$ \\
Q4\_K\_M & 1.10\,GB & 60.6 & 71.7 & 90.4 & 94.2 & 79.2 & $-2.6$ \\
Q4\_0, no QAD & -- & 61.6 & 69.0 & 87.2 & 93.8 & 77.9 & $-3.9$ \\
\textbf{QAD-Q4\_0} & 1.05\,GB & 62.0 & 71.5 & 93.2 & 95.0 & 80.4 & $-1.4$ \\
\bottomrule
\end{tabular}

\vspace{6pt}
\resizebox{\linewidth}{!}{%
\begin{tabular}{l c c c c c c c c c}
\toprule
\textbf{\lfmvl{} file} & \textbf{MMBench} & \textbf{MME} & \textbf{MMMU} & \textbf{MMStar} & \textbf{OCRBench} & \textbf{POPE} & \textbf{RealWorldQA} & \textbf{Avg.} & $\Delta$ \\
\midrule
BF16 (vLLM) & 86.7 & 87.1 & 56.0 & 74.5 & 85.4 & 88.7 & 78.7 & 79.6 & -- \\
Q8\_0 & 86.8 & 87.5 & 54.1 & 75.1 & 84.4 & 88.7 & 78.4 & 79.3 & $-0.3$ \\
Q4\_K\_M & 86.1 & 87.2 & 52.8 & 74.4 & 84.9 & 88.5 & 79.1 & 79.0 & $-0.6$ \\
Q4\_0, no QAD & 85.7 & 87.0 & 52.0 & 73.9 & 83.4 & 88.5 & 78.3 & 78.4 & $-1.2$ \\
\textbf{QAD-Q4\_0} & 86.5 & 87.0 & 54.9 & 74.9 & 84.6 & 88.4 & 79.3 & 79.4 & $-0.2$ \\
\bottomrule
\end{tabular}}

\vspace{6pt}
\begin{tabular}{l c c c c c}
\toprule
\textbf{\lfmaudio{} file} & \textbf{English} & \textbf{URGENT 2024} & \textbf{FLEURS} & \textbf{All 16} & $\Delta$ \\
\midrule
BF16 & 6.22 & 15.44 & 4.33 & 5.97 & -- \\
Q8\_0 & 6.22 & 15.30 & 4.33 & 5.96 & $-0.01$ \\
Q4\_K\_M & 6.31 & 15.32 & 4.44 & 6.05 & $+0.08$ \\
Q4\_0 & 6.37 & 19.85 & 4.60 & 6.44 & $+0.47$ \\
\bottomrule
\end{tabular}
\caption{\textbf{Accuracy of the quantized GGUF files}, measured on AMD MI325X GPUs. $\Delta$ is the change of the average. Top: \lfmtext{} with thinking on, temperature 0.6, top-$p$ 1.0, no top-$k$ cutoff, no repetition penalty, and a 32,768-token context. Middle: \lfmvl{} with the F16 vision projector, thinking on, temperature 0.1, top-$k$ 50, repetition penalty 1.1, and at most 16,384 output tokens. Bottom: \lfmaudio{} word error rate in \% (lower is better) on \texttt{llama.cpp} with greedy decoding. English is the mean over the eight English test sets of Table~\ref{tab:audio}, with URGENT 2024~\citep{zhang2024urgent} shown on its own, and FLEURS is the mean over seven languages. \emph{Q4\_0, no QAD} is not released. It shows the quality of plain post-training quantization to Q4\_0.}
\label{tab:qad}
\end{table}

\section{Specialization Case Studies}
\label{sec:specialization}

LFM3 models are meant to be starting points for task-specific models. Every 2B-class checkpoint can be fine-tuned on a single GPU, and we release recipes for supervised fine-tuning, preference optimization, GRPO-style RL~\citep{shao2024deepseekmath}, and continued pre-training with TRL and Transformers. This section describes experiments in which \lfmvl{} is adapted to narrow tasks. They are case studies, not controlled benchmarks, and each uses one training configuration. The inspection study compares with the original model and a frontier API model. The embodied studies compare with a scripted teacher for orchestration and with published systems for navigation and manipulation.

\subsection{Industrial Inspection}
\label{sec:inspection}

We fine-tune \lfmvl{} to find and classify defects in drone photographs of wind-turbine blades, using about 3,000 public images from the WTBs2025 dataset~\citep{zhang2025wtbs2025}. Training combined SFT and GRPO and took a few hours on one NVIDIA A100. The prompt asks the model to detect every surface defect on the blade and restricts it to nine types: oil leakage, paint cracks, localized damage, lightning strikes, surface stains, erosion, coating detachment, protective film damage, and pinholes. The model must return a JSON list of labeled bounding boxes with coordinates normalized to 0--1000, or an empty list if there is no defect. A defect counts as found when a box of the correct type overlaps it by at least 50\%.

\begin{figure}[!t]
\centering
\includegraphics[width=0.92\linewidth]{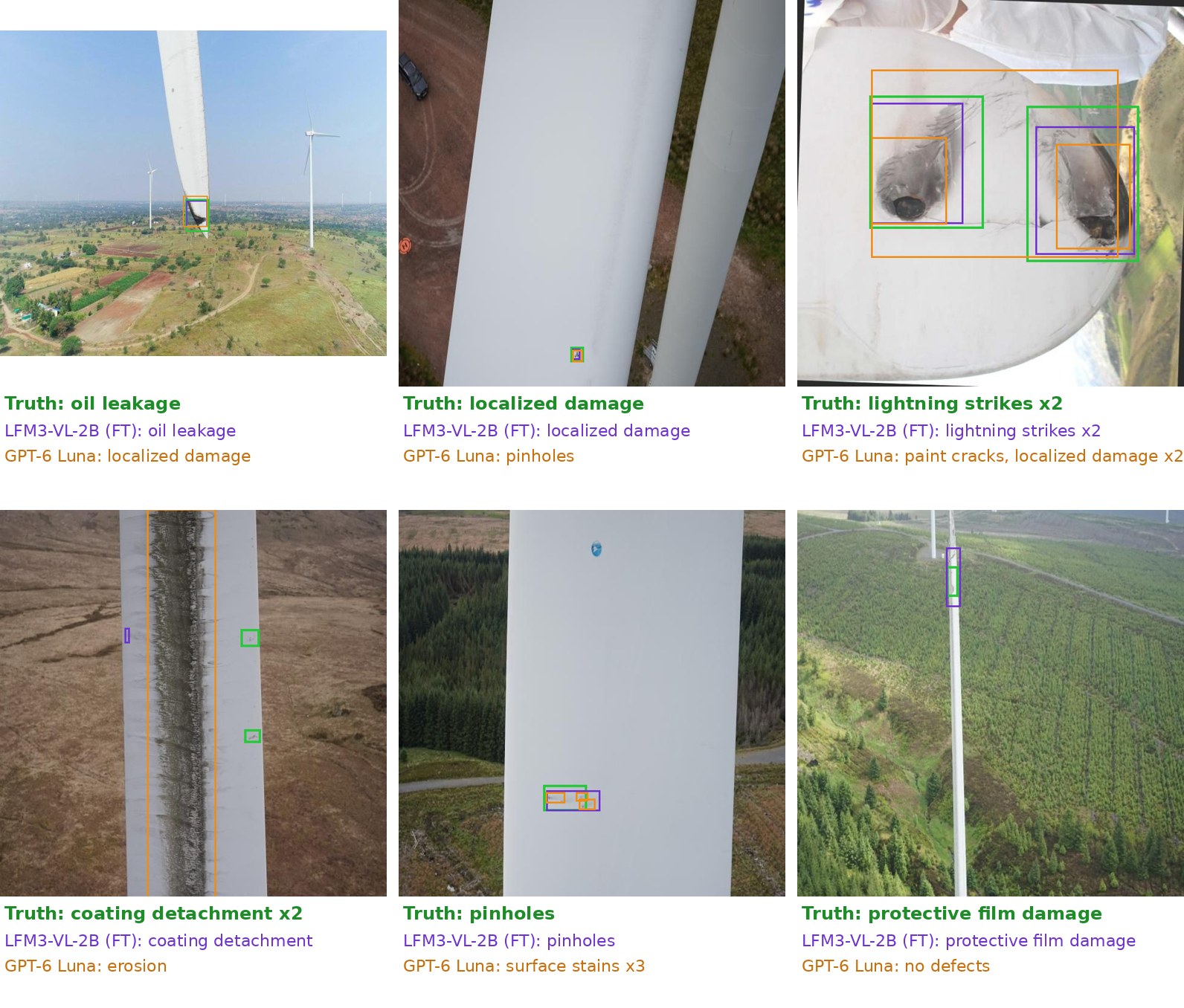}
\caption{\textbf{Held-out wind-turbine inspection examples.} Green dashed boxes are annotated defects, purple boxes are predictions of the fine-tuned \lfmvl{}, and orange boxes are predictions of GPT-6 Luna. Text below each image gives the predicted types. The top row and bottom center show defects found by the fine-tuned model. Bottom left and bottom right show the correct type predicted with a box that does not meet the overlap criterion. Examples are taken from the 18 qualitative examples released with the LFM3 announcement and are not a random sample. Images from WTBs2025~\citep{zhang2025wtbs2025}, licensed under CC~BY~4.0 (\url{https://creativecommons.org/licenses/by/4.0/}). Boxes and labels were added by us.}
\label{fig:wtb}
\end{figure}

On about 1,400 held-out images, the original \lfmvl{} and GPT-6 Luna each identify the defect type correctly in fewer than 10\% of images. After fine-tuning, \lfmvl{} reaches 67\% classification accuracy, and its detection F1 rises from 0.003 to 0.11, against 0.01 for GPT-6 Luna. Figure~\ref{fig:wtb} shows examples. GPT-6 Luna often places a box near the defect but gives it the wrong type, for instance labeling lightning strikes as paint cracks and localized damage. The fine-tuned model usually predicts the correct type, and it can still answer free-form questions about an image, for example by writing a short inspection finding with the defect type, the visual evidence, and its location.

\subsection{Embodied Agents}
\label{sec:embodied}

Pre-trained vision-language models have become a common foundation for robot learning: they supply the grounding, spatial reasoning, and instruction following that robot data alone rarely covers. Across the robot control hierarchy, they now sequence skills, predict task-space trajectories, and generate motor commands. Section~\ref{sec:inspection} adapted \lfmvl{} to a specialized perception task. Here we explore three directions: a vision-language orchestrator (VLO) for skill sequencing, a vision-and-language navigation (VLN) model that predicts task-space paths, and a vision-language-action (VLA) model for low-level control.

Running models on the robot itself keeps it working without a network connection, but limits them to the power budget of an embedded computer, which favors compact models. On such hardware, latency bounds how quickly the robot can react: a navigator must replan within a fraction of a second as people and vehicles move, and a manipulation policy must deliver its next action chunk before the current one ends. A shared compact backbone also gives all levels one toolchain and the same pre-trained visual grounding.

We branch three models off the SFT checkpoint of \lfmvl{} (Section~\ref{subsec:vl_sft}), taken before vision RL and MOPD, one for each level of the control hierarchy (Table~\ref{tab:embodied_overview}). The VLO sequences and verifies skills (Section~\ref{sec:embodied_orch}), the VLN model plans local paths from language instructions (Section~\ref{sec:embodied_nav}), and the VLA model controls tabletop manipulation (Section~\ref{sec:embodied_manip}). All three are evaluated in simulation.

\begin{table}[t]
\centering
\small
\setlength{\tabcolsep}{5pt}
\renewcommand{\arraystretch}{1.1}
\begin{tabular}{@{}l >{\raggedright\arraybackslash}p{4.9cm} >{\raggedright\arraybackslash}p{3.2cm} >{\raggedright\arraybackslash}p{2.9cm} r l@{}}
\toprule
Model & Input & Output per step & Adaptation & Episodes & Latency \\
\midrule
VLO & instruction, image, state, history & thought + tool call & LoRA (rank 32) & 18k & -- \\
VLN & instruction, image history & points + trajectory & full + special tokens & 75k & 380\,ms \\
VLA & instruction, 1--2 views, state & action chunks & full + 45M head & 436k & 49\,ms \\
\bottomrule
\end{tabular}
\caption{\textbf{Embodied models built from the \lfmvl{} SFT checkpoint.} \emph{Episodes}: unique episodes in the training data, excluding non-robot VL samples. \emph{Latency}: end-to-end on a Jetson AGX Orin, TensorRT~\citep{nvidia2026tensorrt}, FP16 (Appendix~\ref{app:embodied}).}
\label{tab:embodied_overview}
\end{table}

\subsubsection{Orchestration (VLO)}
\label{sec:embodied_orch}

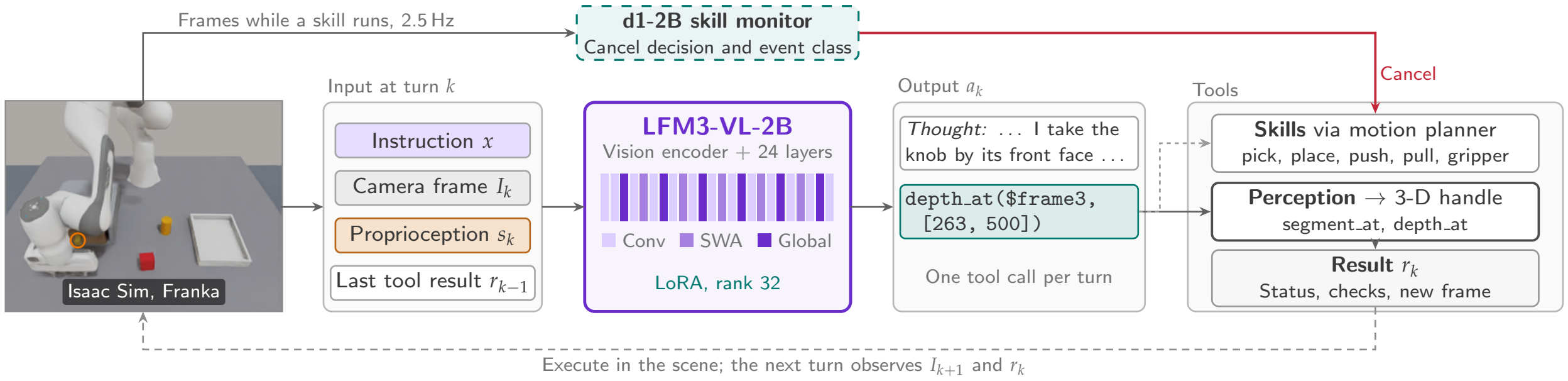
\begin{figure}[t]
\centering
\begin{tikzpicture}[emb]
  \embScene{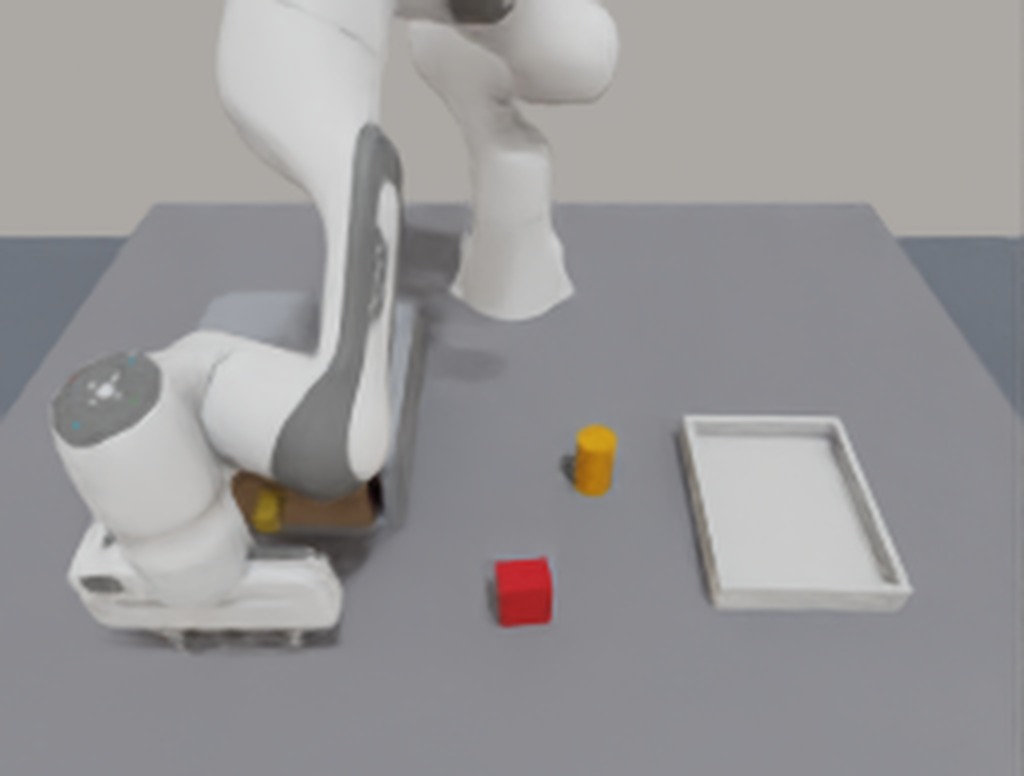}{Isaac Sim, Franka}
  \draw[orange!90!black, line width=0.6pt] (0.763,-0.202) circle (0.075);

  \embInputPanel{Input at turn $k$}
  \node[chip,      minimum width=2.05cm] at (4.5, 0.85) {Instruction $x$};
  \node[chip,      minimum width=2.05cm, fill=black!8] at (4.5, 0.35) {Camera frame $I_k$};
  \node[statechip, minimum width=2.05cm] at (4.5,-0.15) {Proprioception $s_k$};
  \node[wchip,     minimum width=2.05cm] at (4.5,-0.65) {Last tool result $r_{k-1}$};

  \embBackbone{LoRA, rank 32}

  \node[newbox, minimum width=2.8cm, minimum height=0.5cm] (mon) at (7.5,1.98)
       {\textbf{d1-2B skill monitor}\\ \embS Cancel decision and event class};
  \draw[arr] (scene-top) |- node[note, pos=0.7, above] {Frames while a skill runs, 2.5\,Hz} (mon.west);

  \draw[panel] (9.35,-0.95) rectangle (12.0,1.25);
  \node[paneltitle] at (9.35,1.27) {Output $a_k$};
  \node[wchip, text width=2.4cm, align=left, minimum height=0.56cm] at (10.675, 0.82) {\embS\textit{Thought:} \dots\ I take the knob by its front face \dots};
  \node[outchip, text width=2.4cm, align=left, minimum height=0.56cm, font=\ttfamily\embF] (call) at (10.675, 0.1) {depth\_at(\$frame3,\\ \ \ [263, 500])};
  \node[note] at (10.675,-0.6) {One tool call per turn};
  \draw[arr] (8.9,0.15) -- (9.35,0.15);

  \draw[panel] (12.45,-0.95) rectangle (16.4,1.25);
  \node[paneltitle] at (12.45,1.27) {Tools};
  \node[box, text width=3.3cm, minimum height=0.56cm] (skill) at (14.425, 0.82)
       {\textbf{Skills} via motion planner\\ \embS pick, place, push, pull, gripper};
  \node[box, text width=3.3cm, minimum height=0.56cm, draw=black!70, line width=0.7pt] (perc) at (14.425, 0.1)
       {\textbf{Perception} $\rightarrow$ 3-D handle\\ \embS segment\_at, depth\_at};
  \node[box, text width=3.3cm, minimum height=0.56cm, fill=black!3] (res) at (14.425,-0.6)
       {\textbf{Result} $r_k$\\ \embS Status, checks, new frame};
  \draw[arr] (call.east) -- (perc.west);
  \draw[->, draw=black!40, dash pattern=on 1.2pt off 1.2pt] (call.east) -- ++(0.22,0) |- (skill.west);
  \draw[arr] (perc.south) -- (res.north);

  \draw[->, draw=embAlert, line width=0.7pt] (mon.east) -| node[note, right, text=embAlert, pos=0.75] {Cancel} (skill.north);

  \embLoop{res.south}{Execute in the scene; the next turn observes $I_{k+1}$ and $r_k$}
\end{tikzpicture}
\caption{\textbf{Orchestration.} One logged turn for ``Open the drawer and put the red block into it'', after the first pull slipped off the drawer knob. The scene is the VLO's camera input; orange: the point it emits for a second grasp, which a perception tool turns into a 3-D handle. Results and the next frame return for verification; the d1-2B monitor can cancel running skills.}
\label{fig:embodied_orch}
\end{figure}

Language models can plan over predefined robot skills~\citep{brohan2023can}, write programs that compose perception and control primitives~\citep{liang2023code}, and close the loop through textual feedback~\citep{huang2023innermonologue}. Recent hierarchical systems place a VLM above a low-level policy and direct it through language commands~\citep{shi2025hirobot,fang2025robix} or invoke it as one tool among many~\citep{geminirobotics2025gr15,chen2026volo}, while dedicated models detect execution failures~\citep{duan2025aha,gu2025safe}. VLMs with spatial grounding capabilities supply the pointing and localization these systems rely on~\citep{clark2026molmo2,tan2026robobrain25}. We train a 2B VLO that runs the act-observe-verify loop itself, and pair it with a decision model that monitors running skills and cancels them when execution fails (Figure~\ref{fig:embodied_orch}).

\paragraph{Approach.} At each turn, the VLO receives the instruction, the interaction history, and an observation consisting of the camera image and the proprioceptive state: the gripper width and a holding flag, which is set when the gripper is commanded closed but its fingers stall open. It emits a short thought followed by exactly one tool call or a final message (Equation~\ref{eq:embodied_orch_policy} in Appendix~\ref{app:embodied_orch}), and each call returns its result as JSON. The VLO grounds objects itself by pointing: perception tools turn a predicted image point into a 3-D handle (\texttt{segment\_at}, \texttt{depth\_at}). Manipulation skills (\texttt{pick}, \texttt{place}, \texttt{push}, \texttt{pull}, \texttt{gripper}) take these handles rather than coordinates and run through the cuRobo motion planner~\citep{sundaralingam2023curobo} on a collision model built from a depth scan. Each skill returns a status and checks (such as the gripper--object gap), and the next turn's image lets the VLO verify each outcome. The VLO is \lfmvl{} with a rank-32 LoRA adapter, trained in 6.2 GPU-hours on 40,247 samples from simulated robot episodes and auxiliary tool-use and pointing data (Appendix~\ref{app:embodied_orch}). A running skill can be canceled by a proprioceptive rule that fires when the gripper loses its object, which we use in the main evaluation, or by a learned skill monitor.

\paragraph{Skill monitor.} A fine-tuned d1-2B (Section~\ref{sec:decision}) observes a running motion-planning skill at 2.5\,Hz and decides whether to cancel it. Its input is three frames (skill start, 0.5\,s ago, and now) and a state record that holds the skill call and phase, proprioception, and the target position measured by the perception tools, but no simulator state. In one forward pass the monitor answers whether to stop and what is happening, choosing among \textsf{as planned}, \textsf{dropped}, \textsf{target moved}, and \textsf{contact}. 
It cancels the skill when its predicted probability of stopping reaches a threshold $\tau$ and the most likely outcome is not \textsf{as planned} (Equation~\ref{eq:embodied_orch_stop} in Appendix~\ref{app:embodied_orch}). The VLO then re-plans from the \texttt{canceled} status and the most recent frame.

\paragraph{Results.} We evaluate on ten task families in Isaac Sim, spanning drawer tasks, relational selection, sorting and packing, inspection, recovery, and infeasible or ambiguous requests (Appendix~\ref{app:embodied_orch}). The VLO's aggregate success reaches 92\% of that of a scripted teacher with privileged simulator state on held-out Franka episodes, and 88\% on a UR10e arm unseen in training, both measured on the same episodes as the teacher. It handles 22 of 23 infeasible or ambiguous requests correctly, with 15 of 16 clarifications and all seven refusals. It also improves the mean score on nine embodied-reasoning benchmarks over the SFT checkpoint it starts from, without losing general vision-language performance. Combining the VLO with a skill monitor that detects slip, drag, and short-grip disturbances raises disturbed episode success from 8/20 to 18/20 on observed and from 3/18 to 13/18 on held-out seeds. The VLO and the monitor thus pair a deliberative planner with a fast execution monitor.

\subsubsection{Navigation (VLN)}
\label{sec:embodied_nav}

\begin{figure}[t]
\centering
\input{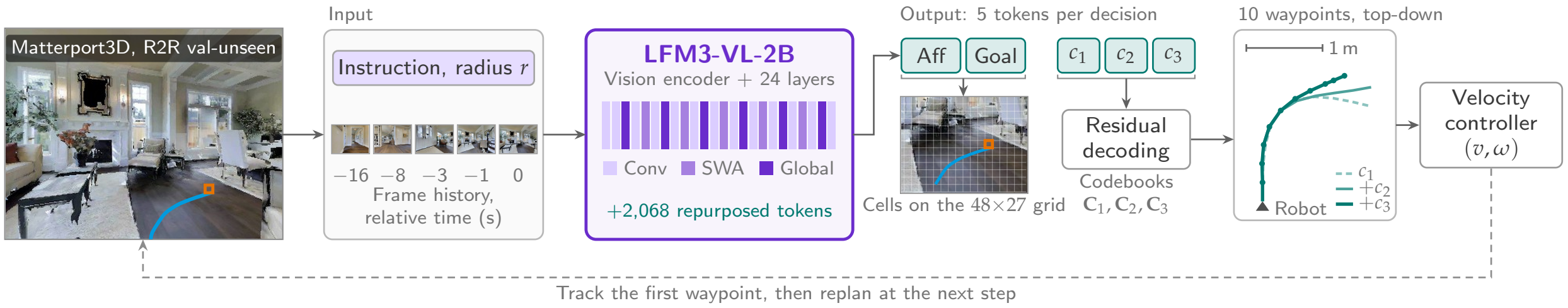}
\caption{\textbf{Navigation.} One decision at step 65 of R2R val-unseen episode 1600 (Matterport3D; the instruction ends ``stop on the left of the first dining chair''). Both cell tokens select the cell beside the chair (orange), and the residual codes decode to ten SE(2) waypoints (Equation~\ref{eq:embodied_nav} in Appendix~\ref{app:embodied_nav}), drawn on the current frame (left, blue; inset: cell grid) and top-down in the robot frame with one, two, and three codes.}
\label{fig:embodied_nav}
\end{figure}

Vision-and-language navigation asks a robot to reach a goal described in natural language, from step-by-step route instructions inside buildings~\citep{anderson2018r2r,ku2020rxr} to directions through city streets~\citep{chen2019touchdown,patel2026waytrace}. VLN-CE evaluates instruction following in continuous environments~\citep{krantz2020vlnce} using the Habitat simulation platform~\citep{savva2019habitat}. Scanned and synthetic indoor scenes support navigation training and evaluation~\citep{chang2017matterport3d,ramakrishnan2021hm3d,khanna2024hssd,deitke2022procthor}, while instruction-generation methods expand the available training data~\citep{tan2019envdrop,wang2023scalevln}. Several VLM-based navigators translate video observations into motion commands with predicted distances or rotation angles~\citep{zhang2024navid,cheng2025navila}, or into fixed-step discrete actions~\citep{wei2026streamvln}. Other navigation models predict waypoint trajectories using MLP regression heads~\citep{zhang2026navfom,zhang2026qwenrobotnav}, diffusion policies conditioned on predicted spatial targets~\citep{wei2025dualvln,bounhar2026robostralnav}, or autoregressive decoding of pointing tokens followed by residual-quantized trajectory codes~\citep{lightorigins2026lightnav}. Deployment systems can combine high-level language planning with lower-level navigation or locomotion policies~\citep{shah2022lmnav,cheng2025navila,patel2026waytrace}. We adopt LightNav-0's interface in the vocabulary of \lfmvl{} and target onboard inference (Figure~\ref{fig:embodied_nav}).

\paragraph{Approach.} The input is the instruction, the robot's body radius, and a history of sampled RGB frames tagged with their age, recent ones at higher resolution. Every decision, including the final one, is five tokens. The first is an affordance cell on a $48\times27$ image grid, which marks the farthest visible pose of the upcoming path, or one of four special tokens (rotate left, rotate right, stop, none). The second is the cell of the destination when it is in view, and the none token otherwise. The last three are residual codes that decode to a trajectory of ten waypoints, each a relative SE(2) pose in the frame of the previous waypoint (Equation~\ref{eq:embodied_nav} in Appendix~\ref{app:embodied_nav}). Consecutive waypoints are at least 0.25\,m or $15^\circ$ apart, so a forward trajectory spans about 2.5\,m. The decoding and its weighted feature space follow LightNav-0~\citep{lightorigins2026lightnav}, and we fit our own codebooks by residual $k$-means on expert trajectories. The 768 code tokens, 1,296 cell tokens, and four special tokens occupy 2,068 unused vocabulary rows, and no layer is added. Control follows the trajectory codes and remains continuous. A velocity controller turns the first moving waypoint into a command $(v,\omega)$ for one 0.1\,s step, and the model replans from the next observation, as a receding-horizon planner. The agent stops when the model emits the designated stop codes or a trajectory that stays within 5\,cm and $3^\circ$ of its start. All parameters are fine-tuned on 2.8M decisions from 74,600 simulated episodes, labeled by a clearance-aware expert planner, in 72 GPU-hours (Appendix~\ref{app:embodied_nav}).

\paragraph{Results.} We evaluate on 1,000 sampled episodes from each val-unseen split of R2R-CE and RxR-CE (English) with continuous velocity control, a 500-step budget, and the strict protocol of Table~\ref{tab:embodied_nav} (Appendix~\ref{app:embodied_nav}): wall-sliding is disabled and an episode succeeds only if the agent stops by itself within 3\,m of the goal. Our model reaches 53.1\% success on R2R and 43.0\% on RxR (Table~\ref{tab:embodied_nav}). As a reference point, LightNav-0 with its released weights reaches 44.9\% and 23.9\% on the same episodes in the same harness. Under its own, more permissive protocol, the same harness reproduces LightNav's reported results (Appendix~\ref{app:embodied_nav}), so the comparison characterizes the strict setting rather than ranking the two models. On a Jetson AGX Orin with TensorRT in FP16, our model updates its waypoint trajectory at about 2.6\,Hz with the maximum input of 14 frames (380\,ms per query), without yet caching the encodings of frames shared by consecutive queries.

\begin{table}[tb]
\centering
\small
\setlength{\tabcolsep}{5pt}
\begin{tabular}{@{}lr cccc cccc@{}}
\toprule
 & & \multicolumn{4}{c}{R2R-CE val-unseen} & \multicolumn{4}{c}{RxR-CE val-unseen (en)} \\
\cmidrule(lr){3-6}\cmidrule(l){7-10}
 & Params & SR$\uparrow$ & SPL$\uparrow$ & NE$\downarrow$ & OSR$\uparrow$ & SR$\uparrow$ & SPL$\uparrow$ & NE$\downarrow$ & OSR$\uparrow$ \\
\midrule
LightNav-0 (reference) & 4B & 44.9 & 43.4 & 5.39 & 46.2 & 23.9 & 23.0 & 9.02 & 25.8 \\
\lfmvl{} (ours) & 1.9B & 53.1 & 42.8 & 4.83 & 64.6 & 43.0 & 31.9 & 6.63 & 56.4 \\
\bottomrule
\end{tabular}
\caption{\textbf{Navigation on val-unseen.} Results use 1,000 episodes per split under a strict protocol: continuous control, no wall sliding, and success only on the agent's own stop (LightNav-0's evaluation enables sliding and credits a stop at the budget). SR: success rate; SPL: success weighted by path length; NE: final goal distance (m); OSR: oracle success rate.}
\label{tab:embodied_nav}
\end{table}

\subsubsection{Manipulation (VLA)}
\label{sec:embodied_manip}

\begin{figure}[t]
\centering
\begin{tikzpicture}[emb]
  \embScene{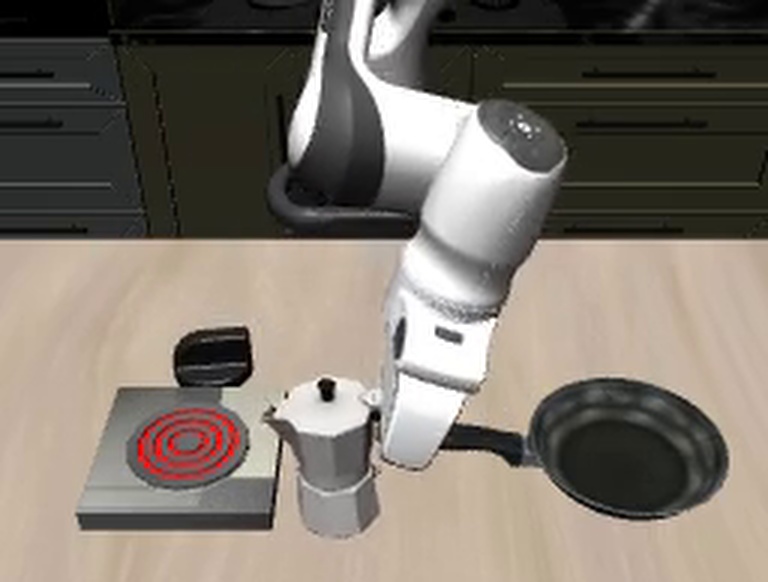}{LIBERO-Long, Franka}

  \draw[embNew, line width=0.6pt, ->] (5.3,1.72) -- (5.3,1.13);
  \draw[embNew, line width=0.6pt, ->] (5.3,1.72) -- (12.95,1.72) -- (12.95,1.0);
  \node[font=\sffamily\embS, text=embNew, fill=white, inner sep=1.5pt] at (9.08,1.72) {Embodiment $e$};

  \embInputPanel{Input}
  \node[statechip, minimum width=2.05cm, minimum height=0.3cm, text width=1.95cm, align=left] (st) at (4.5,0.99) {\embS State: 202 \dots\ 178};
  \node[newchip, inner sep=0.8pt, minimum height=0.22cm, anchor=east] (stp) at (5.5,0.99) {\embS $\langle s\rangle$};
  \node[chip, minimum width=2.05cm, inner sep=1pt] at (4.5,0.28)
       {\embS Robot: Franka Panda.\\ \embS turn on the stove\\ \embS and put the moka\\ \embS pot on it};
  \node[chip, minimum width=2.05cm, minimum height=0.3cm, fill=black!8] at (4.5,-0.44) {Agent + wrist view};
  \node[newchip,   minimum width=2.05cm, minimum height=0.3cm] at (4.5,-0.77) {8 action queries};

  \embBackbone{Full fine-tuning, +45M head}

  \node[paneltitle] at (9.35,1.27) {Output: one forward pass};
  \foreach \j in {0,...,7}
    \fill[embNew!22, draw=embNew, line width=0.4pt] ({9.245+0.16*\j},-0.05) rectangle ++(0.12,0.4);
  \node[note, anchor=north] at (9.865,-0.1) {Hidden states $\mathbf h_{q_t}$};
  \draw[arr] (8.9,0.15) -- (9.245,0.15);

  \node[newbox, text width=1.3cm, minimum height=0.75cm] (mlp) at (11.55,0.15) {Shared MLP\\ \embS 2 residual blocks};
  \draw[arr] (10.485,0.15) -- (mlp.west);

  \foreach \k in {0,1,3,4,...,14}
    \fill[black!15] (12.6,{0.92-0.09*\k}) rectangle ++(0.7,-0.06);
  \fill[embNew] (12.6,0.74) rectangle ++(0.7,-0.06);
  \node[note, anchor=north] at (12.95,-0.52) {15 output\\ layers};
  \draw[embNew, line width=0.6pt, ->] (mlp.east) -| ($(mlp.east)!0.5!(12.6,0.15)$) |- (12.6,0.71);

  \draw[embNew, line width=0.6pt, ->] (13.3,0.71) -- (13.575,0.71) |- (13.85,0.15);
\fill[embNew!1!white, draw=black!25, line width=0.2pt] (13.85,0.92) rectangle ++(0.155,-0.155);
\fill[embNew!52!white, draw=black!25, line width=0.2pt] (13.85,0.74) rectangle ++(0.155,-0.155);
\fill[embNew!55!white, draw=black!25, line width=0.2pt] (13.85,0.56) rectangle ++(0.155,-0.155);
\fill[liquidpurple!16!white, draw=black!25, line width=0.2pt] (13.85,0.38) rectangle ++(0.155,-0.155);
\fill[embNew!0!white, draw=black!25, line width=0.2pt] (13.85,0.20) rectangle ++(0.155,-0.155);
\fill[embNew!8!white, draw=black!25, line width=0.2pt] (13.85,0.02) rectangle ++(0.155,-0.155);
\fill[black!70, draw=black!25, line width=0.2pt] (13.85,-0.16) rectangle ++(0.155,-0.155);
\fill[embNew!0!white, draw=black!25, line width=0.2pt] (14.03,0.92) rectangle ++(0.155,-0.155);
\fill[embNew!57!white, draw=black!25, line width=0.2pt] (14.03,0.74) rectangle ++(0.155,-0.155);
\fill[embNew!55!white, draw=black!25, line width=0.2pt] (14.03,0.56) rectangle ++(0.155,-0.155);
\fill[liquidpurple!16!white, draw=black!25, line width=0.2pt] (14.03,0.38) rectangle ++(0.155,-0.155);
\fill[embNew!0!white, draw=black!25, line width=0.2pt] (14.03,0.20) rectangle ++(0.155,-0.155);
\fill[embNew!8!white, draw=black!25, line width=0.2pt] (14.03,0.02) rectangle ++(0.155,-0.155);
\fill[black!70, draw=black!25, line width=0.2pt] (14.03,-0.16) rectangle ++(0.155,-0.155);
\fill[liquidpurple!1!white, draw=black!25, line width=0.2pt] (14.21,0.92) rectangle ++(0.155,-0.155);
\fill[embNew!59!white, draw=black!25, line width=0.2pt] (14.21,0.74) rectangle ++(0.155,-0.155);
\fill[embNew!51!white, draw=black!25, line width=0.2pt] (14.21,0.56) rectangle ++(0.155,-0.155);
\fill[liquidpurple!14!white, draw=black!25, line width=0.2pt] (14.21,0.38) rectangle ++(0.155,-0.155);
\fill[embNew!0!white, draw=black!25, line width=0.2pt] (14.21,0.20) rectangle ++(0.155,-0.155);
\fill[embNew!9!white, draw=black!25, line width=0.2pt] (14.21,0.02) rectangle ++(0.155,-0.155);
\fill[black!70, draw=black!25, line width=0.2pt] (14.21,-0.16) rectangle ++(0.155,-0.155);
\fill[liquidpurple!6!white, draw=black!25, line width=0.2pt] (14.39,0.92) rectangle ++(0.155,-0.155);
\fill[embNew!60!white, draw=black!25, line width=0.2pt] (14.39,0.74) rectangle ++(0.155,-0.155);
\fill[embNew!46!white, draw=black!25, line width=0.2pt] (14.39,0.56) rectangle ++(0.155,-0.155);
\fill[liquidpurple!12!white, draw=black!25, line width=0.2pt] (14.39,0.38) rectangle ++(0.155,-0.155);
\fill[liquidpurple!0!white, draw=black!25, line width=0.2pt] (14.39,0.20) rectangle ++(0.155,-0.155);
\fill[embNew!10!white, draw=black!25, line width=0.2pt] (14.39,0.02) rectangle ++(0.155,-0.155);
\fill[black!70, draw=black!25, line width=0.2pt] (14.39,-0.16) rectangle ++(0.155,-0.155);
\fill[liquidpurple!8!white, draw=black!25, line width=0.2pt] (14.57,0.92) rectangle ++(0.155,-0.155);
\fill[embNew!62!white, draw=black!25, line width=0.2pt] (14.57,0.74) rectangle ++(0.155,-0.155);
\fill[embNew!39!white, draw=black!25, line width=0.2pt] (14.57,0.56) rectangle ++(0.155,-0.155);
\fill[liquidpurple!12!white, draw=black!25, line width=0.2pt] (14.57,0.38) rectangle ++(0.155,-0.155);
\fill[liquidpurple!0!white, draw=black!25, line width=0.2pt] (14.57,0.20) rectangle ++(0.155,-0.155);
\fill[embNew!12!white, draw=black!25, line width=0.2pt] (14.57,0.02) rectangle ++(0.155,-0.155);
\fill[black!70, draw=black!25, line width=0.2pt] (14.57,-0.16) rectangle ++(0.155,-0.155);
\fill[liquidpurple!10!white, draw=black!25, line width=0.2pt] (14.75,0.92) rectangle ++(0.155,-0.155);
\fill[embNew!63!white, draw=black!25, line width=0.2pt] (14.75,0.74) rectangle ++(0.155,-0.155);
\fill[embNew!33!white, draw=black!25, line width=0.2pt] (14.75,0.56) rectangle ++(0.155,-0.155);
\fill[liquidpurple!12!white, draw=black!25, line width=0.2pt] (14.75,0.38) rectangle ++(0.155,-0.155);
\fill[liquidpurple!0!white, draw=black!25, line width=0.2pt] (14.75,0.20) rectangle ++(0.155,-0.155);
\fill[embNew!13!white, draw=black!25, line width=0.2pt] (14.75,0.02) rectangle ++(0.155,-0.155);
\fill[black!70, draw=black!25, line width=0.2pt] (14.75,-0.16) rectangle ++(0.155,-0.155);
\fill[liquidpurple!12!white, draw=black!25, line width=0.2pt] (14.93,0.92) rectangle ++(0.155,-0.155);
\fill[embNew!64!white, draw=black!25, line width=0.2pt] (14.93,0.74) rectangle ++(0.155,-0.155);
\fill[embNew!28!white, draw=black!25, line width=0.2pt] (14.93,0.56) rectangle ++(0.155,-0.155);
\fill[liquidpurple!13!white, draw=black!25, line width=0.2pt] (14.93,0.38) rectangle ++(0.155,-0.155);
\fill[liquidpurple!0!white, draw=black!25, line width=0.2pt] (14.93,0.20) rectangle ++(0.155,-0.155);
\fill[embNew!14!white, draw=black!25, line width=0.2pt] (14.93,0.02) rectangle ++(0.155,-0.155);
\fill[black!70, draw=black!25, line width=0.2pt] (14.93,-0.16) rectangle ++(0.155,-0.155);
\fill[liquidpurple!15!white, draw=black!25, line width=0.2pt] (15.11,0.92) rectangle ++(0.155,-0.155);
\fill[embNew!65!white, draw=black!25, line width=0.2pt] (15.11,0.74) rectangle ++(0.155,-0.155);
\fill[embNew!22!white, draw=black!25, line width=0.2pt] (15.11,0.56) rectangle ++(0.155,-0.155);
\fill[liquidpurple!12!white, draw=black!25, line width=0.2pt] (15.11,0.38) rectangle ++(0.155,-0.155);
\fill[liquidpurple!1!white, draw=black!25, line width=0.2pt] (15.11,0.20) rectangle ++(0.155,-0.155);
\fill[embNew!15!white, draw=black!25, line width=0.2pt] (15.11,0.02) rectangle ++(0.155,-0.155);
\fill[black!70, draw=black!25, line width=0.2pt] (15.11,-0.16) rectangle ++(0.155,-0.155);
  \foreach \lab [count=\j from 0] in {$\Delta x$,$\Delta y$,$\Delta z$,$\Delta r_x$,$\Delta r_y$,$\Delta r_z$,Grip}
    \node[note, anchor=west, inner sep=0.5pt] at (15.32,{0.843-0.18*\j}) {\lab};
  \fill[pattern=north east lines, pattern color=black!30] (13.85,-0.38) rectangle (15.27,-0.48);
  \draw[black!25, line width=0.2pt] (13.85,-0.38) rectangle (15.27,-0.48);
  \node[note, anchor=west, inner sep=0.5pt] at (15.32,-0.43) {Pad};
  \node[note, anchor=north] at (14.56,-0.52) {8 steps = 0.4\,s};
  \foreach \t in {1,...,8} \node[note, inner sep=0.3pt] at ({13.85+0.0775+0.18*(\t-1)},1.03) {\t};
  \shade[bottom color=liquidpurple, top color=white] (16.05,-0.2) rectangle (16.14,0.3);
  \shade[bottom color=white, top color=embNew] (16.05,0.3) rectangle (16.14,0.8);
  \draw[black!25, line width=0.2pt] (16.05,-0.2) rectangle (16.14,0.8);
  \node[note, anchor=south] at (16.095,0.8) {$+1$};
  \node[note, anchor=north] at (16.095,-0.2) {$-1$};

  \embLoop{14.56,-0.8}{Execute all 8 actions, then query again}
\end{tikzpicture}
\caption{\textbf{Manipulation.} One decision at step 200 of a LIBERO-Long rollout (scene: agent-view input). The embodiment (teal) adds the projected proprioceptive state $W_e\mathbf s$ at the placeholder token $\langle s\rangle$ and selects one of 15 output layers (Appendix~\ref{app:embodied_manip}); right, the next eight normalized actions (dark gripper: closed; padding masked). Dashed teal: new or repurposed parameters.}
\label{fig:embodied_manip}
\end{figure}
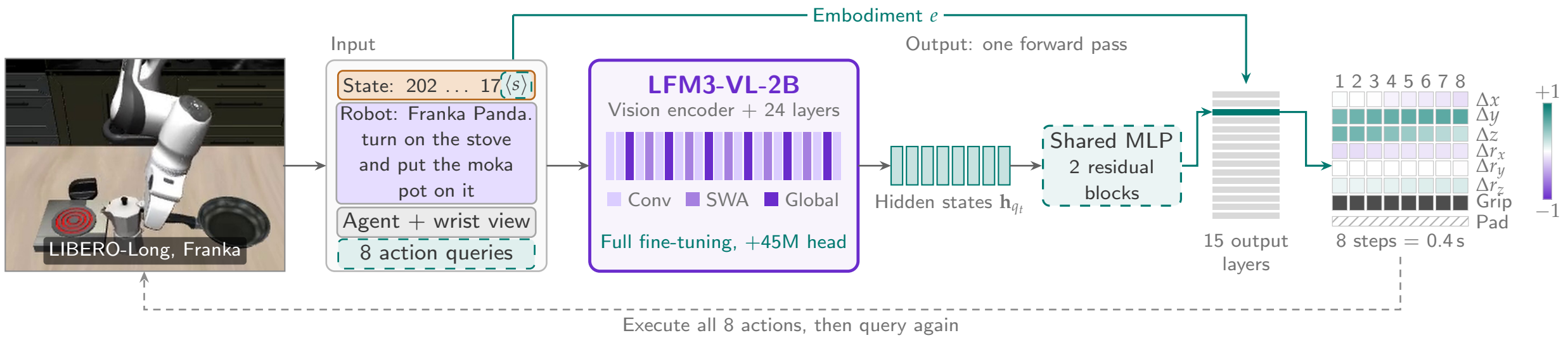

Vision-language-action (VLA) models ground low-level control in the visual and linguistic knowledge of a pre-trained VLM. RT-2 and OpenVLA emit actions as discrete tokens~\citep{zitkovich2023rt2,kim2024openvla}, which later work compresses with a frequency-space tokenizer~\citep{pertsch2025fast} or writes as plain text~\citep{goyal2025vla0}. Most recent generalists instead generate continuous action chunks with a flow-matching or diffusion action expert~\citep{black2024pi0,pi2025pi05,pi2026pi07,nvidia2025gr00tn1,nvidia2026gr00tn17}, while decoding a chunk in parallel with a simple regression head has proven fast and competitive~\citep{kim2025openvlaoft,ye2026starvla}. Pooled multi-embodiment data supports generalization across robots~\citep{oxe2023openx,octo2024,zheng2025xvla}, while smaller models~\citep{shukor2025smolvla,wang2025vlaadapter,reuss2025flower} and latency-hiding execution~\citep{black2025rtc} improve efficiency on the robot. We combine single-pass parallel decoding with multi-embodiment training in a 2B VLM (Figure~\ref{fig:embodied_manip}).

\paragraph{Approach.} The prompt holds an embodiment tag, the instruction, the proprioceptive state, one or two $256\times256$ camera views (64 tokens each), and eight action-query tokens under the standard causal mask. The last-layer hidden states of the queries pass through a shared residual MLP (two blocks of width 4096) and a per-embodiment output layer, which gives 32 raw outputs for each of the eight chunk steps in one forward pass. Proprioception enters both as text, with each dimension discretized into 256 bins, and through a zero-initialized per-embodiment projection $W_e\mathbf s+\mathbf b_e$ added to the embedding of a placeholder token. Both paths are dropped together with probability 0.3 in training, which discourages over-reliance on proprioception. Continuous action dimensions are normalized per source to $[-1,1]$, gripper dimensions are binarized to open or closed, and all are padded to 32 dimensions. We train with an L1 loss on continuous dimensions, as in OpenVLA-OFT~\citep{kim2025openvlaoft}, and a binary cross-entropy on gripper logits, with padded dimensions and steps past the episode end masked (Equation~\ref{eq:embodied_manip} in Appendix~\ref{app:embodied_manip}). One checkpoint is trained on about 436,000 episodes from 15 embodiments, from single arms to humanoids, in about 170 GPU-hours (Appendix~\ref{app:embodied_manip}).

\begin{table}[t]
\centering
\small
\setlength{\tabcolsep}{3.1pt}
\begin{tabular}{@{}llr ccccc c@{}}
\toprule
 & & & \multicolumn{5}{c}{LIBERO} & RoboCasa \\
\cmidrule(lr){4-8}
Model & Checkpoint & Params & Spatial & Object & Goal & Long & Avg. & GR1 \\
\midrule
SmolVLA~\citep{shukor2025smolvla} & LIBERO & 0.45B & 90.0 & 96.0 & 92.0 & 71.0 & 87.3 & -- \\
StarVLA-$\alpha$~\citep{ye2026starvla} & 4 benchmarks & 2B & -- & -- & -- & -- & 97.8 & 50.7 \\
GR00T N1~\citep{nvidia2025gr00tn1} & GR1 & 2.2B & -- & -- & -- & -- & -- & 49.3 \\
$\pi_{0.5}$~\citep{pi2025openpi} & LIBERO & 3.3B & 98.8 & 98.2 & 98.0 & 92.4 & 96.9 & -- \\
GR00T N1.7~\citep{nvidia2026gr00tn17} & per suite; GR1 & 3B & 97.5 & 98.5 & 97.5 & 94.5 & 97.0 & 44.5 \\
OpenVLA-OFT~\citep{kim2025openvlaoft} & per suite & 7B & 97.6 & 98.4 & 97.9 & 94.5 & 97.1 & -- \\
\midrule
\lfmvl{} (ours) & 15 embodiments & 1.96B & 97.6 & 98.2 & 97.6 & 91.2 & 96.2 & 45.7 \\
\bottomrule
\end{tabular}
\caption{\textbf{Manipulation success rates (\%).} \emph{Checkpoint}: final training data (one checkpoint per LIBERO suite where marked); several baselines start from broader robot pre-training. Published results, 10--200 evaluation episodes per task (ours: 50); GR00T N1 uses 300 GR1 demonstrations per task; StarVLA-$\alpha$ 2B: size ablation.}
\label{tab:embodied_manip}
\end{table}

\paragraph{Results.} Our single checkpoint is evaluated on the Franka arm of LIBERO and the GR1 humanoid of RoboCasa, changing only the embodiment selection, with 50 episodes per task. As is common, the training mixture includes the training splits of both benchmarks. We evaluate the model without real-time chunking~\citep{black2025rtc}. The model reaches 96.2\% average success on the four LIBERO suites~\citep{liu2023libero} and 45.7\% on the 24 RoboCasa-GR1 tabletop tasks~\citep{nvidia2025gr00tn1,nasiriany2024robocasa}. Most published models in Table~\ref{tab:embodied_manip} (0.45B to 7B parameters) are fine-tuned for a single benchmark or suite. Trained for 15 embodiments, against five for the StarVLA-$\alpha$ generalist, in about 170 GPU-hours and from a VLM without prior action training, our checkpoint comes within 1.6 points of the 2--7B models on LIBERO and lies within the published range on RoboCasa-GR1. On a Jetson AGX Orin with TensorRT in FP16, the model produces an action chunk in under 50\,ms, well within the 0.4\,s that a chunk takes to execute.

\subsubsection{Summary and Outlook}
\label{sec:embodied_summary}

With compute-efficient training from one SFT checkpoint, \lfmvl{} becomes a VLO, a VLN, and a VLA model, early evidence that a compact VLM is a practical starting point across the robot control hierarchy. Next steps include composing the three models with the VLO calling the other two as tools, training the VLO on feedback from the levels below, and scaling the VLA.

\section{Related Work}
\label{sec:related}

\paragraph{Small open models.} General-purpose model families such as Qwen3~\citep{yang2025qwen3} and Qwen3.5~\citep{qwen2026qwen35}, Gemma 3~\citep{team2025gemma} and Gemma 4~\citep{gemma2026gemma4}, SmolLM3~\citep{bakouch2025smollm3}, and Granite 4.0~\citep{granite2025} target broad capability first and release small checkpoints as part of larger families. Gemma 4 is a partial exception: its E2B and E4B models add per-layer embeddings for on-device efficiency and accept text, image, and audio input. The Qwen omni models~\citep{xu2025qwen25omni} also handle several modalities, including speech output. Following LFM2~\citep{liquid2025lfm2}, LFM3 is instead designed for on-device use from the start, with the backbone and every multimodal component selected by hardware-in-the-loop search (Section~\ref{sec:search}). Unlike Gemma 4's on-device models, which output text only, \lfmaudio{} and \lfmomni{} also generate speech, and \lfmomni{} does so with 2.2B parameters, compared with 6B for the smallest Qwen2.5-Omni.

\paragraph{Hybrid architectures.} Many efficient language models interleave cheap sequence operators with a minority of attention layers~\citep{lieber2024jamba, waleffe2024empirical, ren2025samba, chen2025minimax, team2025kimi, blakeman2025nemotron}. LFM2~\citep{liquid2025lfm2} found that, under on-device budgets, gated short convolutions with a few GQA layers are sufficient. LFM3 adds sliding-window attention as a third operator. Longformer~\citep{beltagy2020longformer} and Mistral 7B~\citep{jiang2023mistral} used sliding-window attention, and interleaving sliding-window and global attention layers has since become common, for example in Gemma 2, 3, and 4~\citep{team2024gemma2, team2025gemma, gemma2026gemma4}, gpt-oss~\citep{openai2025gptoss}, and MiMo-V2-Flash at a 5:1 ratio~\citep{xiaomi2026mimov2flash}. Samba~\citep{ren2025samba} combines SWA with state-space layers and no global attention. 

\paragraph{Post-training.} Recent models combine SFT with RL from verifiable rewards~\citep{shao2024deepseekmath} and with on-policy distillation~\citep{agarwal2024policy, gu2024minillm}. Qwen3 trained its smaller models with off-policy and then on-policy distillation from larger teachers~\citep{yang2025qwen3}. MiMo-V2-Flash~\citep{xiaomi2026mimov2flash} introduced multi-teacher on-policy distillation, in which domain-specialized teachers trained with RL are distilled back into one student, and Nemotron-Cascade 2~\citep{yang2026nemotroncascade2} introduced multi-domain on-policy distillation from the strongest intermediate checkpoint of each domain. LFM3 applies the same idea at 2B scale, with six specialist teachers trained from the mixed-RL checkpoint.

\paragraph{Multimodal components.} Native-resolution vision encoding follows NaViT~\citep{dehghani2023patch} and Qwen2-VL~\citep{wang2024qwen2}, and we also adopt the Qwen2-VL practice of patching two frames together in time. Earlier LFM vision models used SigLIP2~\citep{tschannen2025siglip}, a ViT, and LFM2-Audio used a FastConformer encoder~\citep{rekesh2023fastconformer}. Unlike SigLIP2, the Liquid vision encoder replaces most attention layers with gated 2D convolutions. For speech, LiquidCodec builds on neural audio codecs~\citep{zeghidour2021soundstream, defossez2023high} and Fourier-domain synthesis~\citep{siuzdak2023vocos}, and it uses grouped finite scalar quantization~\citep{mentzer2024fsq, liao2024fishspeech} instead of residual quantization. NanoCodec~\citep{casanova2025nanocodec} also targets a 12.5\,Hz frame rate with FSQ, and X-Codec 2~\citep{ye2025llasa} uses a single large codebook. The depth decoder of \lfmaudio{} and \lfmomni{} predicts the codebooks of a frame in parallel in the manner of MaskGIT~\citep{chang2022maskgit}, as in recent MaskGIT-style local transformers for speech generation~\citep{fejgin2026framestacked}, where earlier speech-text models used autoregressive depth transformers~\citep{lee2022depthformer, defossez2024moshi}.

\section{Conclusion}
\label{sec:conclusion}

LFM3 is a family of natively multimodal 2B-class models built on one pre-trained backbone. Its vision encoder, causal audio encoder, and speech output path were designed for on-device use, where encoder compute, streaming input, and real-time speech output decide whether a model is practical. The same backbone, with these components where needed, serves text, vision, audio, omni-modal, and decision models that run on phones, laptops, single-board computers, and robotics platforms and can be fine-tuned on a single GPU. The tri-hybrid backbone confines the growing part of the key-value cache to 6 of its 24 layers. Built on it, \lfmtext{} scores higher on average than the larger Qwen3.5-9B on agent, tool-use, coding, instruction-following, knowledge, and long-context benchmarks, and \lfmvl{} leads vision-language models of similar size by at least 7.4 points. \lfmaudio{} has the lowest multilingual recognition error and the best TTS quality among the models we compare, \lfmomni{} is best on all three audio-visual video benchmarks, and d1-2B outperforms its 3B predecessor on decision benchmarks with about two thirds of the parameters.

\subsection{Limitations}

\paragraph{Capacity.} At 1.7B parameters, \lfmtext{} trails larger models on knowledge-intensive evaluations such as GPQA Diamond and Humanity's Last Exam without tools, on agentic coding (SWE-bench and Terminal-Bench), and on RULER at 128K tokens. We recommend retrieval or search for knowledge-heavy tasks, and we do not recommend the model for agentic coding or complex multi-step reasoning. Its AA-Omniscience profile, with low accuracy and a high non-hallucination rate, shows that it usually declines to answer when it does not know. 

\paragraph{Multimodal scope.} \lfmvl{} is not recommended for coding or complex reasoning, and its largest gaps to larger models are long-video understanding and multimodal agentic tool use. \lfmaudio{} supports interleaved voice chat and live transcription in English only. LiquidCodec trails NanoCodec on PESQ and character error rate in reconstruction. \lfmomni{} does not reason before answering, and its 32K context limits the length of video with sound that it can take in. d1-Omni-2B loses accuracy on long spoken content. d1-2B becomes less reliable on states longer than about 64K tokens, and its estimates are more reliable for counts and scores than for free-valued quantities.

\subsection{Availability}
\label{subsec:avail}

All models in this report are released with open weights under the LFM Open License v1.0 at \href{https://huggingface.co/collections/LiquidAI/lfm3}{huggingface.co/collections/LiquidAI/lfm3}, together with quantized variants (FP8, NVFP4, GGUF, MLX, or ONNX, depending on the model; Section~\ref{sec:deployment}) and fine-tuning notebooks. LiquidCodec is also available as a standalone model at \href{https://huggingface.co/LiquidAI/Liquid-Codec}{huggingface.co/LiquidAI/Liquid-Codec}. LFM3 runs in \texttt{llama.cpp}, MLX, vLLM, SGLang, Transformers, and ONNX Runtime.

\section{Authors}

\label{sec:contributors}
\textbf{Contributors (alphabetical by last name):}
Mayank Agarwal,
Rouzbeh Amin Tafreshi,
Alexander Amini,
Ishwarya Ananthabhotla,
Farris Atif,
Mihir Bafna,
David Berrios,
Samuel J.~Broughton,
Jonathan Buchanan, 
Aldo Gael Carranza,
Tanush Chopra,
Tarek Dakhran,
Song Duong,
Alfred Eng,
Fernando Fernandes Neto,
Sinou\'e Gad,
Akhilesh Deepak Gotmare,
Marc H\"ark\"onen,
Ramin Hasani,
Brandon Huang,
Saniya Karwa,
Calder Katyal,
Yuri Khrustalev,
Yongmin Kim,
Maxime Labonne,
Aur\'elien Lac,
Mathias Lechner,
Simon Sanghyuk Lee,
Zetian Li,
Jens L\"ucke,
Karthik Macherla,
Anthony Maltsev,
Piotr Mazurek,
Leonie Monigatti,
Edoardo Mosca,
Tyler Murray,
Khoi Nguyen,
Paul Pak,
Rom N. Parnichkun,
Anna Piunova,
Nathan Ranchin,
Bettina Schlager,
Sina J. Semnani,
Tim Seyde,
Alay Shah,
Ryan Shubert,
Satyen Singh,
Jimmy T.H. Smith,
Samuel Stevens,
Aditya Tadimeti,
Masao Taketani,
Sergei Tilga,
Liren Tu,
Raahul Vignesh,
Jiahui Wang,
Kyle Bruce Wheeler,
Paul Willot,
Changyi Yang,
Tianshu Yu,
Alex Yuan,
Hongkuan Zhang.

\clearpage
\phantomsection
\addcontentsline{toc}{section}{References}
\bibliographystyle{plainnat}
\bibliography{references}

\newpage
\appendix
\section{Text Evaluation Details}
\label{app:text_eval}

All models in Table~\ref{tab:text} are served with vLLM in BF16 at their full context length. Unless listed below, evaluations use temperature 0.6 and top-$p$ 0.95 with no output limit other than the context length. Agentic and coding evaluations run inside the harness named in parentheses in Table~\ref{tab:text}.

\begin{itemize}
  \item \textbf{BFCL V4}~\citep{patil2025bfcl}: greedy decoding, up to 32,768 output tokens.
  \item \textbf{ToolSandbox}~\citep{lu2024toolsandbox}: greedy decoding, up to 1,024 tokens per turn.
  \item \textbf{LiveClaw}: OpenClaw agent, up to 8,192 tokens per turn.
  \item \textbf{Claw-Eval}: greedy decoding, 3 trials per task. We report the average and pass\textasciicircum{}3, the fraction of tasks solved in all three trials~\citep{yao2024taubench}.
  \item \textbf{BrowseComp-Plus}: OpenClaw agent, greedy decoding, up to 8,192 tokens per turn.
  \item \textbf{WebArena-Verified}~\citep{zhou2024webarena}: up to 40 steps.
  \item \textbf{MCP-Atlas}: up to 256 turns.
  \item \textbf{EnterpriseOps-Gym} and \textbf{AutomationBench}: up to 50 turns.
  \item \textbf{SWE-bench}~\citep{jimenez2024swebench} Verified and Multilingual: OpenCode agent, up to 250 turns.
  \item \textbf{Terminal-Bench 2.1}: OpenCode agent, up to 100 turns.
\end{itemize}
{\sloppy IFStruct is our structured-output instruction-following benchmark, released at \url{https://huggingface.co/datasets/LiquidAI/ifstruct-v1.0}. References for all text benchmarks are listed in Appendix~\ref{app:benchrefs}.\par}

\section{Additional Training and Deployment Details}
\label{app:details}

This appendix collects data mixtures, hyperparameters, and file listings that the main text summarizes.

\paragraph{Text model.} Table~\ref{tab:mixed_rl_data} gives the domains of the mixed-RL data (Section~\ref{subsec:mixed_rl}). Tables~\ref{tab:posttrain_results} and~\ref{tab:posttrain_length} give scores and mean response lengths after each post-training stage (Section~\ref{subsec:text_eval}).

\begin{table}[t]
\centering
\scriptsize
\setlength{\tabcolsep}{4pt}
\begin{tabularx}{\linewidth}{@{}lc>{\raggedright\arraybackslash}X@{}}
\toprule
\textbf{Domain} & \textbf{Share} & \textbf{Tasks and verification} \\
\midrule
Instruction following & 21\% & Requests with format, length, and content constraints, checked by code \\
Math & 13\% & Problems with a reference answer, checked by rule or an LLM judge, and proofs graded by rubric \\
Code & 12\% & Programs run against unit tests, and output prediction for given code \\
Long context & 9\% & Questions over long documents and over haystacks with planted answers \\
Structured output & 8\% & Writing documents to a JSON schema and extracting records from documents \\
Logic & 8\% & Generated puzzles, checked by the generator's grader \\
Knowledge & 7\% & Multiple-choice and open questions, and questions to decline when unsure \\
SQL & 7\% & Questions over a database, checked by comparing query results \\
Science & 6\% & Science and medicine questions, mostly graded by an LLM judge against a rubric \\
Tool use & 5\% & Deciding whether and how to call a tool at the next step of a conversation \\
Tabular data & 5\% & Questions over flat and hierarchical tables \\
\bottomrule
\end{tabularx}
\caption{\textbf{Mixed RL data.} Share of training prompts per domain, rounded.}
\label{tab:mixed_rl_data}
\end{table}

\begin{table}[t]
\centering
\footnotesize
\setlength{\tabcolsep}{3pt}
\resizebox{\linewidth}{!}{%
\begin{tabular}{lcccccccccccc}
\toprule
\textbf{Stage} & \makecell{BFCL\\V4} & \makecell{Tool\\Sandbox} & \makecell{Claw-Eval\\pass\textasciicircum{}3} & \makecell{EOps-\\Gym} & \makecell{WebArena\\Verified} & \makecell{Automation\\Bench} & \makecell{AIME\\2025} & \makecell{AIME\\2026} & IFBench & \makecell{LCB\\v6} & AA-LCR & \makecell{AA-Omni\\index} \\
\midrule
SFT & 58.52 & 66.38 & 23.36 & 8.09 & 23.09 & 25.03 & 41.33 & 42.67 & 48.16 & 52.23 & 35.84 & -63.17 \\
Mixed RL & 68.22 & 76.34 & 41.12 & 14.18 & 33.07 & 37.15 & 50.89 & 52.00 & 72.45 & 68.39 & 52.22 & -18.67 \\
MOPD & 70.48 & 80.99 & 46.73 & 26.66 & 34.36 & 39.73 & 69.67 & 74.67 & 71.16 & 74.03 & 54.33 & -19.50 \\
Agentic RL & 71.39 & 80.36 & 51.40 & 28.20 & 38.42 & 41.29 & 73.67 & 76.00 & 73.03 & 73.46 & 52.83 & 0.50 \\
\bottomrule
\end{tabular}}
\caption{\textbf{Scores of \lfmtext{} after each post-training stage.} Each row is the checkpoint that the stage passes on to the next one, and the last row is the released model (Table~\ref{tab:text}). The last column is the AA-Omniscience index, which is not an accuracy. EOps-Gym stands for EnterpriseOps-Gym and LCB for LiveCodeBench.}
\label{tab:posttrain_results}
\end{table}

\begin{table}[t]
\centering
\footnotesize
\setlength{\tabcolsep}{4pt}
\begin{tabularx}{\linewidth}{@{}>{\raggedright\arraybackslash}Xccccc@{}}
\toprule
\textbf{Stage} & \makecell{AIME\\2025} & \makecell{GPQA\\Diamond} & IFBench & MMLU-Pro & MATH-500 \\
\midrule
SFT & 12,254 & 10,574 & 6,320 & 3,554 & 6,981 \\
Mixed RL & 12,498 & 6,856 & 6,610 & 3,477 & 2,594 \\
MOPD & 20,439 & 7,185 & 7,123 & 3,631 & -- \\
Agentic RL & 19,619 & 7,466 & 8,538 & 3,845 & 2,982 \\
\bottomrule
\end{tabularx}
\caption{\textbf{Mean response length of \lfmtext{} in tokens after each post-training stage.} A dash marks a stage that was not evaluated on that benchmark.}
\label{tab:posttrain_length}
\end{table}

\paragraph{Vision-language model.} Tables~\ref{tab:vl_midtrain_domains}--\ref{tab:vl_rl_settings} give the data mixtures of vision mid-training, SFT, and vision RL, and the settings of vision RL (Section~\ref{sec:vision}).

\begin{table}[htbp]
\centering
\small

\begin{tabular}{@{}lr@{}}
\toprule
Primary source domain & Share (\%) \\
\midrule
General vision, captioning, and multi-image tasks & 26.4 \\
Documents, OCR, charts, and tables & 18.7 \\
Visual grounding and detection & 15.1 \\
Multilingual and cultural understanding & 11.9 \\
Video understanding & 9.4 \\
GUI and web understanding & 8.4 \\
Spatial and embodied reasoning & 6.5 \\
Math, science, and logical reasoning & 3.5 \\
\textbf{Total} & \textbf{100.0} \\
\bottomrule
\end{tabular}
\caption{\textbf{Domain breakdown of the multimodal mid-training data mixture for LFM3-VL-2B.} Shares are by examples in the final mix.}
\label{tab:vl_midtrain_domains}
\end{table}

\begin{table}[htbp]
\centering
\small

\begin{tabular}{@{}lr@{}}
\toprule
Primary source domain & Share (\%) \\
\midrule
General vision, captioning, and multi-image tasks & 32.7 \\
Documents, OCR, charts, and tables & 22.5 \\
Video understanding & 15.4 \\
GUI and web understanding & 10.6 \\
Visual grounding and detection & 6.8 \\
Math, science, and logical reasoning & 6.5 \\
Multilingual and cultural understanding & 3.4 \\
Spatial and embodied reasoning & 2.0 \\
\textbf{Total} & \textbf{100.0} \\
\bottomrule
\end{tabular}
\caption{\textbf{Domain breakdown of the multimodal SFT mixture for LFM3-VL-2B.}
Shares are by examples in the final mix after filtering and
deduplication.}
\label{tab:vl_sft_domains}
\end{table}

\begin{table}[htbp]
\centering
\small

\begin{tabular}{@{}lr@{}}
\toprule
Primary source domain & Share (\%) \\
\midrule
Documents, OCR, and charts & 26.4 \\
Mathematics, science, and logical reasoning & 22.0 \\
Counting, grounding, and visual search & 13.7 \\
Visual knowledge and recognition & 13.2 \\
Spatial reasoning and visual puzzles & 12.1 \\
Captioning and instruction following & 10.7 \\
GUI understanding and actions & 1.9 \\
\textbf{Total} & \textbf{100.0} \\
\bottomrule
\end{tabular}
\caption{\textbf{Domain breakdown of the vision RL mixture.}
Shares are by training prompts.}
\label{tab:vl_rl_data}
\end{table}

\begin{table}[htbp]
\centering
\small

\begin{tabular}{@{}ll@{}}
\toprule
Setting & Value \\
\midrule
Algorithm & GSPO \\
Optimizer / learning rate & Muon / $4\times10^{-6}$ \\
Prompts / rollouts per prompt & 252 / 8 \\
PPO minibatch size  & 252 \\
Prompt / response limits & 4,096 / 8,192 tokens \\
Lower / upper clipping bounds & 0.0003 / 0.0004 \\
KL penalty coefficient & 0 \\
Length bonus / overlong penalty & None / none \\
Thinking & Enabled \\
\bottomrule
\end{tabular}
\caption{\textbf{Hyperparameters of vision RL.}}
\label{tab:vl_rl_settings}
\end{table}

\paragraph{Audio model.} Table~\ref{tab:audio_mt_sft_data} gives the data mixtures of audio mid-training and SFT (Section~\ref{subsec:audio_training}).

\begin{table}[htbp]
\centering
\small

\begin{tabular}{@{}lrrr@{}}
\toprule
Category & Audio hours & Mid-training (\%) & SFT (\%) \\
\midrule
Speech recognition & 568{,}289 & 38.1 & 10.5 \\
Speech-to-speech chat & 299{,}387 & 20.0 & 25.0 \\
Speech translation & 138{,}947 & 4.0 & 4.1 \\
Speech synthesis & 65{,}004 & 8.0 & 3.2 \\
Tool calling & 32{,}635 & 5.0 & 34.3 \\
Audio understanding & 18{,}451 & 4.8 & 10.1 \\
Speech-to-text reasoning & 2{,}675 & -- & 4.3 \\
Text only & 0 & 20.1 & 8.5 \\
\textbf{Total} & \textbf{1{,}125{,}388} & \textbf{100.0} & \textbf{100.0} \\
\bottomrule
\end{tabular}
\caption{\textbf{Training data mixture by task category for LFM3-Audio-2B.} Audio hours count input and output audio over the distinct datasets used in either stage. Proportions are shares of training context positions (text tokens plus audio frames at 12.5\,Hz). These shares are sampling weights corrected for average item length.}
\label{tab:audio_mt_sft_data}
\end{table}

\begin{figure}[htbp]
\centering
\includegraphics[width=0.85\linewidth]{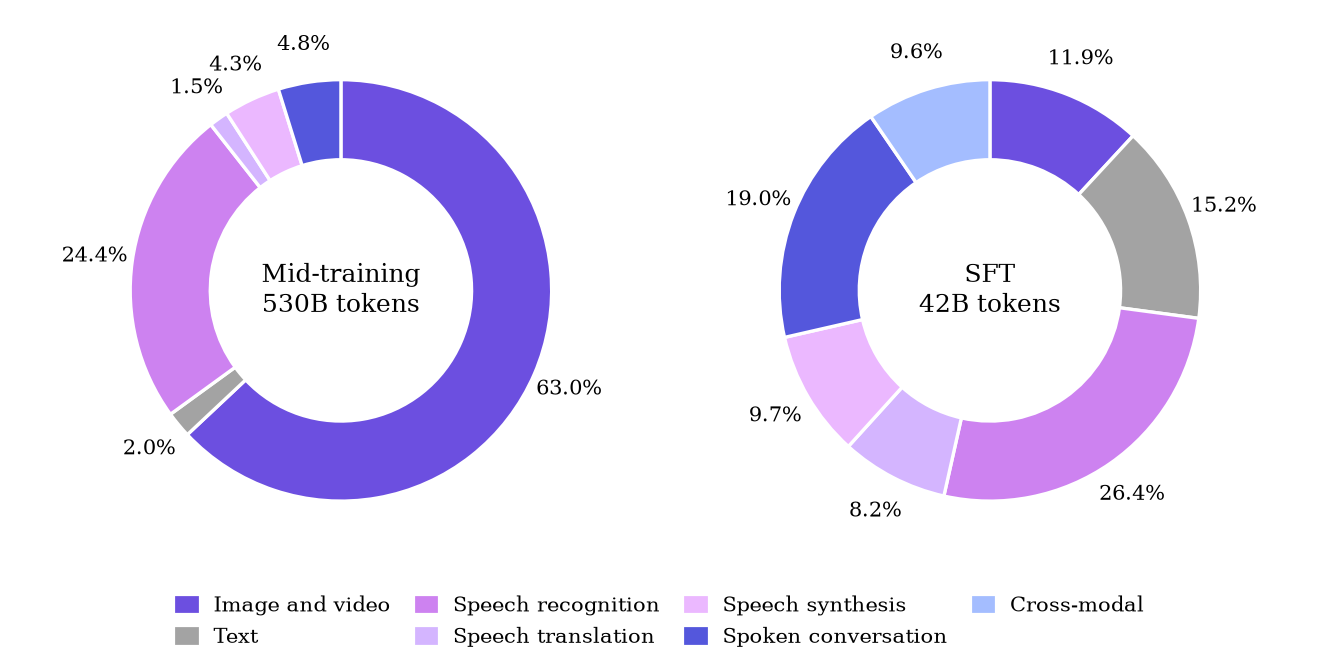}
\caption{\textbf{Data mixtures of LFM3-Omni-2B.} Share of sampled rows in omni mid-training and in SFT.}
\label{fig:omni-data-mix}
\end{figure}

\paragraph{Omni-modal model.} Figure~\ref{fig:omni-data-mix} shows the data mixtures of omni mid-training and SFT, and Table~\ref{tab:omni-mcq} lists the styles of the spoken multiple-choice questions (Section~\ref{sec:omni}).

\begin{table}[!htb]
\centering

\small
\begin{tabular}{@{}lrp{0.62\linewidth}@{}}
\toprule
Style & Share (\%) & Example \\
\midrule
Lettered options & 50 & \emph{What is the man holding? A, an umbrella. B, a kite. C, a surfboard. D, a
camera.} \\
Woven into the question & 30 & \emph{Is the man holding an umbrella, a kite, a surfboard, or a camera?} \\
Options as sentences & 20 & \emph{What is the man holding? It could be that he is holding an umbrella. It
could be that he is holding a kite. \ldots} \\
\midrule
\multicolumn{3}{@{}l}{\textit{Answer formats for the first style}} \\
\multicolumn{3}{@{}l}{\emph{B.} \quad / \quad \emph{B, a kite.} \quad / \quad \emph{A kite.} \quad / \quad
\emph{The man is holding a kite.}} \\
\bottomrule
\end{tabular}
\caption{\textbf{Styles of spoken multiple-choice questions, with the share of questions read in each style.} The
example is illustrative.}
\label{tab:omni-mcq}
\end{table}

\paragraph{GGUF files.} Table~\ref{tab:gguf} lists the quantization types in each GGUF repository (Section~\ref{sec:deployment}).

\begin{table}[t]
\centering
\small
\setlength{\tabcolsep}{4pt}
\resizebox{\linewidth}{!}{%
\begin{tabular}{l l l}
\toprule
\textbf{Repository} & \textbf{Language-model files} & \textbf{Projector (\texttt{mmproj}) files} \\
\midrule
LFM3-1.7B-GGUF      & \textbf{QAD-Q4\_0}, NVFP4, Q4\_K\_M, Q5\_K\_M, Q6\_K, Q8\_0, BF16, F16 & -- \\
LFM3-VL-2B-GGUF     & \textbf{QAD-Q4\_0}, Q4\_K\_M, Q5\_K\_M, Q6\_K, Q8\_0, BF16, F16 & Q8\_0, BF16, F16 \\
LFM3-Omni-2B-GGUF   & Q4\_0, Q4\_K\_M, Q8\_0, BF16, F16 & Q4\_0, Q4\_K\_M, Q8\_0, BF16, F16 \\
LFM3-Audio-2B-GGUF  & Q4\_0, Q4\_K\_M, Q8\_0, BF16, F16 & Q4\_0, Q4\_K\_M, Q8\_0, BF16, F16 \\
d1-2B-GGUF               & Q4\_0, Q4\_K\_M, Q8\_0, BF16, F16 & Q8\_0, BF16, F16 \\
d1-Omni-2B-GGUF          & Q8\_0, BF16 & Q8\_0, BF16 \\
\bottomrule
\end{tabular}}
\caption{\textbf{GGUF quantization types per repository.} Files in bold are quantization-aware distillation (QAD) checkpoints. }
\label{tab:gguf}
\end{table}

\FloatBarrier

\clearpage
\section{Full Vision-Language Results}
\label{app:vl}

Tables~\ref{tab:vl_full_a} and~\ref{tab:vl_full_b} list all 62 vision-language benchmarks. Scores are normalized to 0--100 (MME is originally on a 0--2800 scale, OCRBench on 0--1000, and DocVQA and InfographicVQA on 0--1). RefCOCO-avg is the mean P@1 over the eight splits of RefCOCO (val, testA, testB), RefCOCO+ (val, testA, testB), and RefCOCOg (val, test). POPE~\citep{li2023pope} is the F1 score over its adversarial, popular, and random subsets. MMMU-Pro is the multiple-choice variant with 10 options. Representative benchmarks include MMMU~\citep{yue2024mmmu}, MMStar~\citep{chen2024mmstar}, MMBench~\citep{liu2024mmbench}, BLINK~\citep{fu2024blink}, DocVQA~\citep{mathew2021docvqa}, ChartQA~\citep{masry2022chartqa}, MathVista~\citep{lu2024mathvista}, ERQA~\citep{team2025geminirobotics}, OpenEQA~\citep{majumdar2024openeqa}, VSI-Bench~\citep{yang2025thinking}, MVBench~\citep{li2024mvbench}, and Video-MME~\citep{fu2025videomme}. Best per row in bold, second best underlined (the two \lfmvl{} configurations are ranked as separate entries).

\begin{table}[H]
\centering
\scriptsize
\setlength{\tabcolsep}{2.4pt}
\resizebox{\linewidth}{!}{\begin{tabular}{lccccccccccc}
\toprule
\textbf{Benchmark} & \makecell{\textbf{LFM3-VL}\\\textbf{2B}} & \makecell{\textbf{LFM3-VL 2B}\\\textbf{(no think)}} & \makecell{LFM2.5-VL\\3B} & \makecell{MiniCPM-V\\4.7 1B} & \makecell{Qwen3.5\\2B} & \makecell{Qwen3.5\\4B} & \makecell{InternVL3.5\\4B} & \makecell{Gemma 4\\E2B} & \makecell{Gemma 4\\12B} & \makecell{GPT-5.6\\Luna} & \makecell{Gemini 3.5\\Flash Lite} \\
\midrule
\multicolumn{12}{l}{\textit{General}} \\
MME & 86.9 & 76.7 & 74.3 & 82.7 & 83.9 & \underline{88.3} & 82.2 & 79.6 & 85.7 & 74.8 & \textbf{89.2} \\
MMStar & 74.4 & 62.2 & 63.3 & 68.1 & 71.5 & \underline{76.6} & 65.3 & 61.2 & \textbf{77.7} & 72.2 & 73.1 \\
SimpleVQA & 36.3 & 27.7 & 32.0 & 36.5 & 38.0 & 45.8 & 33.4 & 28.4 & 42.5 & \underline{53.2} & \textbf{56.9} \\
SEED-Bench (image) & 78.6 & 76.8 & 77.7 & 76.6 & 76.9 & 78.9 & 76.4 & 75.2 & \textbf{80.6} & 76.2 & \underline{79.5} \\
MMBench (dev EN v1.1) & 86.1 & 76.5 & 81.0 & 83.4 & 80.0 & \underline{86.5} & 81.1 & 70.9 & \textbf{88.2} & 84.4 & \textbf{88.2} \\
MMMU (val) & 55.7 & 48.6 & 47.2 & 51.0 & 58.1 & 74.6 & 57.8 & 57.3 & \textbf{76.7} & \underline{75.2} & 72.0 \\
MMMU-Pro & 45.7 & 35.0 & 33.2 & 37.3 & 50.3 & 67.2 & 38.4 & 42.7 & \underline{69.1} & \textbf{70.9} & 63.2 \\
MM-Vet (v1) & 57.4 & 44.3 & 48.2 & 46.8 & 53.4 & 59.9 & 65.3 & 44.8 & 64.1 & \underline{67.1} & \textbf{73.3} \\
MM-IFEval & 72.8 & 54.7 & 60.6 & 58.9 & 62.0 & 79.5 & 57.3 & 61.6 & \textbf{83.0} & \underline{82.0} & 73.2 \\
MuirBench & 66.4 & 61.2 & 58.2 & 57.0 & 65.5 & \textbf{72.8} & 54.8 & 47.5 & 71.9 & 66.0 & \underline{72.7} \\
\midrule
\multicolumn{12}{l}{\textit{Perception}} \\
BLINK & \textbf{71.1} & 68.7 & 61.0 & 60.7 & 63.5 & 69.8 & 57.4 & 52.9 & \underline{70.9} & 68.6 & 68.9 \\
CountBenchQA & \underline{93.0} & 86.4 & 87.1 & 86.4 & 87.1 & 92.6 & 81.3 & 78.2 & \textbf{95.9} & 91.0 & 90.1 \\
HallusionBench & 65.6 & 52.5 & 46.6 & 53.6 & 61.1 & \underline{66.2} & 58.0 & 56.7 & \textbf{68.9} & 59.0 & 65.6 \\
POPE & 88.7 & 86.2 & \underline{88.9} & \textbf{89.2} & 88.1 & 88.1 & 88.3 & 84.2 & 87.6 & 85.0 & \textbf{89.2} \\
PerceptionBench & 37.1 & 28.4 & 27.6 & 26.8 & 29.5 & 39.8 & 27.3 & 28.2 & \underline{43.5} & \textbf{48.8} & 37.7 \\
HR-Bench (4K) & \underline{82.3} & 71.0 & 71.3 & 67.4 & 76.9 & \textbf{88.1} & 55.6 & 65.5 & 77.4 & 80.1 & 79.2 \\
HR-Bench (8K) & \underline{76.2} & 64.9 & 62.1 & 61.4 & 74.4 & \textbf{82.1} & 54.6 & 57.0 & 70.6 & 60.0 & 75.7 \\
ZoomBench & \underline{62.6} & 60.4 & 61.6 & 52.0 & 56.4 & 61.9 & 52.7 & 43.7 & 59.4 & 59.7 & \textbf{65.0} \\
V*Bench & \underline{86.4} & 80.6 & 81.2 & 71.7 & 85.9 & \textbf{89.5} & 71.2 & 44.5 & 69.6 & 79.6 & 74.9 \\
RealWorldQA & \underline{79.3} & 73.1 & 72.9 & 68.2 & 75.7 & \textbf{81.0} & 67.8 & 61.2 & 76.9 & 72.4 & 74.4 \\
CV-Bench & \textbf{88.8} & 85.4 & 86.3 & 82.6 & 84.3 & \underline{88.4} & 80.4 & 77.6 & 87.5 & 76.9 & 82.7 \\
\midrule
\multicolumn{12}{l}{\textit{Document, OCR \& Chart}} \\
DocVQA (val) & 96.7 & 94.9 & 91.8 & 91.8 & 95.6 & \textbf{97.1} & 90.9 & 90.4 & \underline{97.0} & 94.8 & 96.2 \\
TextVQA (val) & 87.9 & 85.8 & \textbf{90.4} & 87.4 & 85.0 & 88.0 & 84.9 & 80.6 & 88.4 & 85.5 & \underline{88.9} \\
OCRBench v1 & \underline{86.3} & 82.2 & 84.7 & 82.1 & 83.6 & 86.0 & 83.5 & 71.8 & 81.1 & 79.8 & \textbf{87.9} \\
OCRBench v2 (En) & 63.5 & 48.1 & 48.3 & 44.1 & 55.4 & \underline{65.7} & 50.3 & 51.3 & \textbf{67.2} & 64.8 & 55.5 \\
ChartQA (test) & \textbf{92.7} & 81.4 & 80.6 & 88.8 & 85.2 & 85.8 & 86.0 & 82.3 & 89.4 & \underline{90.2} & 88.2 \\
InfographicVQA (val) & 86.2 & 70.6 & 65.2 & 72.3 & 85.9 & \underline{90.6} & 67.0 & 71.1 & 89.3 & \textbf{92.4} & 84.0 \\
CharXiv (desc., val) & 87.5 & 65.5 & 69.4 & 73.4 & 84.0 & 92.4 & 67.6 & 85.0 & \textbf{95.8} & \underline{94.3} & 88.2 \\
CharXiv (reas., val) & 70.2 & 44.5 & 38.9 & 44.5 & 58.1 & 68.6 & 46.5 & 46.3 & \textbf{77.1} & \underline{73.6} & 69.2 \\
\midrule
\multicolumn{12}{l}{\textit{Math \& logical reasoning}} \\
LogicVista & 60.4 & 30.2 & 34.9 & 46.1 & 54.4 & 69.8 & 37.6 & 48.3 & \textbf{76.3} & \underline{74.7} & 57.0 \\
MATH-Vision (full) & 51.6 & 28.4 & 22.9 & 30.2 & 41.8 & 72.0 & 33.8 & 40.1 & \underline{73.8} & \textbf{79.9} & 57.5 \\
MathVista (mini) & \underline{84.2} & 68.5 & 68.9 & 71.2 & 75.5 & \textbf{84.8} & 72.7 & 62.7 & 80.4 & 76.9 & 77.7 \\
We-Math (strict) & 68.6 & 20.1 & 23.0 & 47.8 & 59.8 & \textbf{81.0} & 26.2 & 44.2 & \underline{78.2} & 70.3 & 59.1 \\
DynaMath & 79.2 & 57.7 & 53.3 & 63.8 & 73.6 & \underline{84.6} & 61.5 & 63.9 & \textbf{87.6} & \underline{84.6} & 82.2 \\
\bottomrule\end{tabular}
}
\caption{\textbf{Full vision-language results (part 1).}}
\label{tab:vl_full_a}
\end{table}

\begin{table}[H]
\centering
\scriptsize
\setlength{\tabcolsep}{2.4pt}
\resizebox{\linewidth}{!}{\begin{tabular}{lccccccccccc}
\toprule
\textbf{Benchmark} & \makecell{\textbf{LFM3-VL}\\\textbf{2B}} & \makecell{\textbf{LFM3-VL 2B}\\\textbf{(no think)}} & \makecell{LFM2.5-VL\\3B} & \makecell{MiniCPM-V\\4.7 1B} & \makecell{Qwen3.5\\2B} & \makecell{Qwen3.5\\4B} & \makecell{InternVL3.5\\4B} & \makecell{Gemma 4\\E2B} & \makecell{Gemma 4\\12B} & \makecell{GPT-5.6\\Luna} & \makecell{Gemini 3.5\\Flash Lite} \\
\midrule
\multicolumn{12}{l}{\textit{Visual grounding}} \\
RefCOCO-avg & \textbf{90.5} & 87.4 & 87.9 & 86.3 & 78.3 & 87.4 & \underline{88.8} & 68.0 & 82.2 & 81.8 & 81.6 \\
RefCOCO-M & \textbf{95.2} & 92.9 & 94.4 & 92.8 & 90.6 & 93.3 & \underline{94.6} & 76.5 & 88.8 & 89.5 & 87.6 \\
Point-Bench & \textbf{73.8} & 69.6 & 58.7 & 16.8 & 54.0 & 56.7 & 47.3 & 14.3 & \underline{73.4} & 66.8 & 51.4 \\
RefSpatial-Bench & 49.8 & 40.6 & 32.1 & 8.5 & 21.7 & 30.7 & 23.5 & 6.0 & \underline{51.7} & \textbf{52.5} & 33.6 \\
\midrule
\multicolumn{12}{l}{\textit{Embodied reasoning}} \\
EmbSpatial-Bench & \textbf{82.9} & 77.1 & 74.3 & 71.5 & 77.0 & \underline{82.4} & 71.0 & 67.9 & 80.2 & 75.5 & 75.3 \\
ERQA & 48.2 & 40.5 & 39.8 & 44.8 & 41.2 & 52.7 & 37.0 & 37.8 & \textbf{59.5} & \underline{56.5} & 50.5 \\
MindCube (tiny) & \textbf{56.5} & 51.3 & 45.5 & 47.0 & 43.1 & 52.7 & 39.9 & 37.5 & \underline{54.9} & 45.9 & 37.5 \\
SAT (val+test) & \textbf{80.2} & 71.0 & 57.2 & 56.3 & 66.7 & \underline{80.1} & 59.5 & 59.0 & 74.8 & 71.0 & 62.8 \\
RoboSpatial-Home & 63.4 & 51.4 & 48.6 & 41.7 & 47.7 & \textbf{67.4} & 45.4 & 46.9 & \underline{66.9} & 63.7 & 41.4 \\
Where2Place & 44.9 & 42.8 & 42.5 & 6.4 & 30.2 & 47.2 & 24.5 & 18.2 & \underline{49.0} & \textbf{51.6} & 21.0 \\
OpenEQA (EM, video) & 76.3 & 66.0 & 49.2 & 64.2 & 63.8 & 72.8 & 60.6 & 43.2 & 56.4 & \textbf{78.5} & \underline{77.5} \\
VSI-Bench & \underline{63.1} & \textbf{63.3} & 26.5 & 30.6 & 39.8 & 50.5 & 52.9 & 21.3 & 31.2 & 49.2 & 36.5 \\
\midrule
\multicolumn{12}{l}{\textit{GUI understanding}} \\
ScreenSpot-Pro & \underline{55.5} & 49.3 & 22.8 & 4.9 & 38.1 & 50.6 & 21.5 & 1.3 & 25.2 & \textbf{57.4} & 39.2 \\
ScreenSpot-v2 Desktop & \underline{94.6} & \textbf{95.5} & 78.4 & 51.5 & 75.7 & 91.6 & 81.7 & 52.1 & 93.1 & \underline{94.6} & 86.5 \\
ScreenSpot-v2 Mobile & 92.2 & 91.6 & 80.6 & 68.1 & 82.2 & \underline{92.4} & 87.8 & 71.1 & \textbf{93.0} & 88.8 & 80.0 \\
ScreenSpot-v2 Web & \underline{89.9} & 89.7 & 81.9 & 56.8 & 72.5 & 89.7 & 82.8 & 52.9 & \textbf{92.9} & 89.0 & 78.3 \\
\midrule
\multicolumn{12}{l}{\textit{Video}} \\
MVBench & 69.4 & 59.5 & 50.7 & 53.9 & 64.5 & \underline{71.3} & \textbf{72.3} & 45.5 & 54.6 & 68.2 & 64.5 \\
ActivityNet-QA (test) & \textbf{71.2} & 59.1 & 40.8 & 58.0 & 59.4 & 64.1 & 63.0 & 47.7 & 57.2 & \underline{66.8} & 65.6 \\
LVBench & 41.2 & 40.9 & 34.2 & 39.9 & 35.2 & 47.3 & 42.5 & 27.5 & 36.5 & \textbf{58.9} & \underline{58.7} \\
MLVU (dev, M-Avg) & 71.3 & 63.9 & 47.0 & 64.9 & 68.3 & 76.1 & 66.2 & 45.1 & 53.9 & \underline{77.6} & \textbf{78.2} \\
MMVU (val) & 52.9 & 45.1 & 38.9 & 45.9 & 53.8 & 67.5 & 52.0 & 47.7 & 65.5 & \textbf{77.6} & \underline{76.3} \\
MotionBench (dev) & \underline{64.0} & 56.8 & 50.2 & 51.1 & 56.1 & 61.8 & 58.7 & 41.5 & 53.9 & \textbf{67.7} & 61.0 \\
Video-MME (w/o subs) & 62.8 & 57.9 & 44.3 & 57.9 & 59.4 & 71.1 & 61.3 & 48.4 & 62.1 & \textbf{75.7} & \underline{74.0} \\
Video-MME (w/ subs) & 69.0 & 63.1 & 43.1 & 62.1 & 65.1 & \underline{78.3} & 63.0 & 59.1 & 73.3 & \textbf{81.6} & 77.8 \\
Video-MMMU & 49.6 & 39.3 & 22.3 & 50.1 & 51.1 & 69.8 & 58.0 & 57.1 & 72.7 & \textbf{81.1} & \underline{73.9} \\
\midrule
\multicolumn{12}{l}{\textit{Multilingual}} \\
MMMB & 85.2 & 80.4 & 83.0 & 79.6 & 81.4 & 85.1 & 81.5 & 78.8 & \textbf{86.9} & 82.1 & \underline{85.4} \\
Multilingual MMBench & 83.6 & 72.0 & 79.5 & 75.3 & 75.8 & 82.8 & 76.5 & 68.0 & \underline{85.4} & 82.1 & \textbf{86.2} \\
\midrule
\multicolumn{12}{l}{\textit{Agentic}} \\
MM-ToolSandbox (partial) & 42.5 & 32.9 & 21.1 & 16.9 & 15.2 & 31.3 & -- & 23.8 & 43.6 & \underline{56.1} & \textbf{62.4} \\
\bottomrule\end{tabular}
}
\caption{\textbf{Full vision-language results (part 2).}}
\label{tab:vl_full_b}
\end{table}

\section{Vision-Language Scores Across Training Stages}
\label{app:vl_stages}

Tables~\ref{tab:vl_stages}--\ref{tab:vl_stages_part3} report every vision-language benchmark after the final vision mid-training checkpoint, after SFT, and after vision RL and MOPD, with and without thinking (Section~\ref{subsec:vl_eval}).

\begin{table*}[p]
\centering
\small

\setlength{\tabcolsep}{4pt}
\resizebox{\textwidth}{!}{%
\begin{tabular}{@{}lrrrrrr@{}}
\toprule
& \multicolumn{2}{c}{Mid-training} & \multicolumn{2}{c}{SFT} & \multicolumn{2}{c}{RL + MOPD} \\
\cmidrule(lr){2-3}\cmidrule(lr){4-5}\cmidrule(lr){6-7}
Benchmark & Think & No think & Think & No think & Think & No think \\
\midrule
\multicolumn{7}{l}{\textbf{General}} \\
MME & 79.9 & 73.6 & 86.7 & 78.7 & 86.9 & 76.7 \\
MMStar & 63.3 & 57.5 & 71.7 & 60.7 & 74.4 & 62.2 \\
SimpleVQA & 31.0 & 27.4 & 35.2 & 27.7 & 36.3 & 27.7 \\
SEED-Bench (image) & 76.0 & 75.8 & 78.4 & 76.1 & 78.6 & 76.8 \\
MMBench (dev EN v1.1) & 75.2 & 74.1 & 83.7 & 76.2 & 86.1 & 76.5 \\
MMMU (val) & 38.7 & 41.2 & 51.1 & 45.1 & 55.7 & 48.6 \\
MMMU-Pro & 26.4 & 26.7 & 35.8 & 31.4 & 45.7 & 35.0 \\
MM-Vet (v1) & 45.7 & 36.7 & 51.3 & 41.1 & 57.4 & 44.3 \\
MM-IFEval & 51.2 & 42.4 & 58.4 & 50.4 & 72.8 & 54.7 \\
MuirBench & 48.6 & 54.6 & 62.3 & 58.3 & 66.4 & 61.2 \\
\textbf{Average} & \textbf{53.6} & \textbf{51.0} & \textbf{61.5} & \textbf{54.6} & \textbf{66.0} & \textbf{56.4} \\
\addlinespace
\multicolumn{7}{l}{\textbf{Perception}} \\
BLINK & 64.5 & 67.5 & 67.6 & 64.8 & 71.1 & 68.7 \\
CountBenchQA & 84.4 & 80.5 & 91.0 & 86.9 & 93.0 & 86.4 \\
HallusionBench & 54.2 & 51.2 & 64.1 & 53.2 & 65.6 & 52.5 \\
POPE & 86.5 & 88.3 & 88.0 & 86.3 & 88.7 & 86.2 \\
PerceptionBench & 28.3 & 28.5 & 33.7 & 27.8 & 37.1 & 28.4 \\
HR-Bench (4K) & 70.2 & 72.0 & 79.1 & 71.6 & 82.3 & 71.0 \\
HR-Bench (8K) & 68.2 & 67.0 & 75.3 & 67.8 & 76.2 & 64.9 \\
ZoomBench (full + crop average) & 54.9 & 58.2 & 62.1 & 60.7 & 62.6 & 60.4 \\
V*Bench & 84.8 & 85.3 & 83.8 & 81.7 & 86.4 & 80.6 \\
RealWorldQA & 72.2 & 70.5 & 76.3 & 73.9 & 79.3 & 73.1 \\
CV-Bench & 87.0 & 87.9 & 88.1 & 85.0 & 88.8 & 85.4 \\
\textbf{Average} & \textbf{68.7} & \textbf{68.8} & \textbf{73.6} & \textbf{69.0} & \textbf{75.6} & \textbf{68.9} \\
\addlinespace
\bottomrule
\end{tabular}
}
\caption{\textbf{Per-benchmark results across vision training stages, with and without thinking.} Scores are on a 0--100 scale.}
\label{tab:vl_stages}
\end{table*}

\begin{table*}[p]
\centering
\small

\setlength{\tabcolsep}{4pt}
\resizebox{\textwidth}{!}{%
\begin{tabular}{@{}lrrrrrr@{}}
\toprule
& \multicolumn{2}{c}{Mid-training} & \multicolumn{2}{c}{SFT} & \multicolumn{2}{c}{RL + MOPD} \\
\cmidrule(lr){2-3}\cmidrule(lr){4-5}\cmidrule(lr){6-7}
Benchmark & Think & No think & Think & No think & Think & No think \\
\midrule
\multicolumn{7}{l}{\textbf{Document, OCR \& Chart}} \\
DocVQA (val) & 93.6 & 92.8 & 96.2 & 94.9 & 96.7 & 94.9 \\
TextVQA (val) & 85.6 & 83.9 & 86.2 & 85.4 & 87.9 & 85.8 \\
OCRBench v1 & 84.3 & 79.7 & 84.6 & 81.6 & 86.3 & 82.2 \\
OCRBench v2 (En) & 52.4 & 47.1 & 54.6 & 48.0 & 63.5 & 48.1 \\
ChartQA (test) & 89.4 & 82.7 & 91.7 & 82.0 & 92.7 & 81.4 \\
InfographicVQA (val) & 71.9 & 64.9 & 82.1 & 69.6 & 86.2 & 70.6 \\
CharXiv (descriptive, val) & 70.1 & 59.6 & 84.9 & 62.7 & 87.5 & 65.5 \\
CharXiv (reasoning, val) & 48.3 & 41.1 & 60.5 & 39.3 & 70.2 & 44.5 \\
\textbf{Average} & \textbf{74.4} & \textbf{69.0} & \textbf{80.1} & \textbf{70.4} & \textbf{83.9} & \textbf{71.6} \\
\addlinespace
\multicolumn{7}{l}{\textbf{Math \& logical reasoning}} \\
LogicVista & 35.1 & 33.8 & 46.8 & 33.8 & 60.4 & 30.2 \\
MATH-Vision (full) & 18.3 & 17.7 & 34.1 & 22.8 & 51.6 & 28.4 \\
MathVista (mini) & 70.5 & 63.1 & 80.7 & 65.7 & 84.2 & 68.5 \\
We-Math (testmini, strict) & 33.0 & 19.6 & 53.6 & 19.6 & 68.6 & 20.1 \\
DynaMath (average accuracy) & 54.1 & 38.5 & 69.2 & 48.2 & 79.2 & 57.7 \\
\textbf{Average} & \textbf{42.2} & \textbf{34.5} & \textbf{56.9} & \textbf{38.0} & \textbf{68.8} & \textbf{41.0} \\
\addlinespace
\multicolumn{7}{l}{\textbf{Visual grounding}} \\
RefCOCO-avg & 87.9 & 83.0 & 89.2 & 85.3 & 90.5 & 87.4 \\
RefCOCO-M & 93.6 & 88.5 & 94.7 & 92.7 & 95.2 & 92.9 \\
Point-Bench & 69.9 & 64.5 & 71.9 & 70.3 & 73.8 & 69.6 \\
RefSpatial-Bench & 35.0 & 43.3 & 46.2 & 35.0 & 49.8 & 40.6 \\
\textbf{Average} & \textbf{71.6} & \textbf{69.8} & \textbf{75.5} & \textbf{70.8} & \textbf{77.3} & \textbf{72.6} \\
\addlinespace
\bottomrule
\end{tabular}
}
\caption{\textbf{Training-stage results continued from Table~\ref{tab:vl_stages} (2/3).} Scores are on a 0--100 scale.}
\label{tab:vl_stages_part2}
\end{table*}

\begin{table*}[p]
\centering
\small

\setlength{\tabcolsep}{4pt}
\resizebox{\textwidth}{!}{%
\begin{tabular}{@{}lrrrrrr@{}}
\toprule
& \multicolumn{2}{c}{Mid-training} & \multicolumn{2}{c}{SFT} & \multicolumn{2}{c}{RL + MOPD} \\
\cmidrule(lr){2-3}\cmidrule(lr){4-5}\cmidrule(lr){6-7}
Benchmark & Think & No think & Think & No think & Think & No think \\
\midrule
\multicolumn{7}{l}{\textbf{Embodied reasoning}} \\
EmbSpatial-Bench & 75.1 & 77.6 & 81.6 & 76.7 & 82.9 & 77.1 \\
ERQA & 40.8 & 40.5 & 48.3 & 42.0 & 48.2 & 40.5 \\
MindCube (tinybench) & 43.9 & 62.1 & 43.7 & 51.3 & 56.5 & 51.3 \\
SAT (val + test) & 70.1 & 92.1 & 78.1 & 68.4 & 80.2 & 71.0 \\
RoboSpatial-Home & 57.1 & 56.9 & 60.3 & 48.3 & 63.4 & 51.4 \\
Where2Place & 49.9 & 60.5 & 42.7 & 43.5 & 44.9 & 42.8 \\
OpenEQA (episodic memory, video) & 66.2 & 59.2 & 74.0 & 63.3 & 76.3 & 66.0 \\
VSI-Bench & 50.7 & 61.7 & 58.4 & 61.9 & 63.1 & 63.3 \\
\textbf{Average} & \textbf{56.7} & \textbf{63.8} & \textbf{60.9} & \textbf{56.9} & \textbf{64.4} & \textbf{57.9} \\
\addlinespace
\multicolumn{7}{l}{\textbf{GUI understanding}} \\
ScreenSpot-Pro & 42.1 & 42.0 & 51.2 & 47.1 & 55.5 & 49.3 \\
ScreenSpot-v2 Desktop & 89.8 & 93.4 & 93.7 & 94.9 & 94.6 & 95.5 \\
ScreenSpot-v2 Mobile & 88.0 & 89.6 & 91.2 & 93.4 & 92.2 & 91.6 \\
ScreenSpot-v2 Web & 84.9 & 88.3 & 87.9 & 88.6 & 89.9 & 89.7 \\
\textbf{Average} & \textbf{76.2} & \textbf{78.3} & \textbf{81.0} & \textbf{81.0} & \textbf{83.1} & \textbf{81.5} \\
\addlinespace
\multicolumn{7}{l}{\textbf{Video}} \\
MVBench & 55.0 & 58.2 & 65.0 & 59.8 & 69.4 & 59.5 \\
ActivityNet-QA (test) & 65.0 & 60.5 & 70.0 & 56.4 & 71.2 & 59.1 \\
LVBench & 27.8 & 38.9 & 41.4 & 41.0 & 41.2 & 40.9 \\
MLVU (dev, M-Avg) & 54.0 & 64.3 & 69.2 & 64.3 & 71.3 & 63.9 \\
MMVU (val) & 37.3 & 37.3 & 50.4 & 44.5 & 52.9 & 45.1 \\
MotionBench (dev) & 53.4 & 52.0 & 61.6 & 56.9 & 64.0 & 56.8 \\
Video-MME (v1, no subtitles) & 45.9 & 55.8 & 61.0 & 58.0 & 62.8 & 57.9 \\
Video-MME (v1, subtitles) & 47.4 & 61.3 & 65.9 & 62.6 & 69.0 & 63.1 \\
Video-MMMU & 25.8 & 35.7 & 44.0 & 38.8 & 49.6 & 39.3 \\
\textbf{Average} & \textbf{45.7} & \textbf{51.6} & \textbf{58.7} & \textbf{53.6} & \textbf{61.2} & \textbf{54.0} \\
\addlinespace
\multicolumn{7}{l}{\textbf{Multilingual}} \\
MMMB & 79.8 & 79.1 & 84.2 & 80.2 & 85.2 & 80.4 \\
Multilingual MMBench & 69.3 & 69.7 & 79.3 & 70.8 & 83.6 & 72.0 \\
\textbf{Average} & \textbf{74.6} & \textbf{74.4} & \textbf{81.8} & \textbf{75.5} & \textbf{84.4} & \textbf{76.2} \\
\addlinespace
\multicolumn{7}{l}{\textbf{Agentic}} \\
MM-ToolSandbox (partial credit) & 19.7 & 19.4 & 36.0 & 21.4 & 42.5 & 32.9 \\
\textbf{Average} & \textbf{19.7} & \textbf{19.4} & \textbf{36.0} & \textbf{21.4} & \textbf{42.5} & \textbf{32.9} \\
\addlinespace
\textbf{Total average} & \textbf{60.1} & \textbf{60.1} & \textbf{67.6} & \textbf{60.9} & \textbf{71.4} & \textbf{62.1} \\
\bottomrule
\end{tabular}
}
\caption{\textbf{Training-stage results continued from Table~\ref{tab:vl_stages} (3/3).} Scores are on a 0--100 scale.}
\label{tab:vl_stages_part3}
\end{table*}

\section{Decision Models: Vision Benchmarks}
\label{app:d1}

Table~\ref{tab:d1_vision} lists the vision benchmarks used in the d1 average. Each benchmark is read as a decision over its options, on at most 1,000 rows. POPE, MME, and VisualWebBench are close to saturation.

\begin{table}[h]
\centering
\footnotesize
\setlength{\tabcolsep}{6pt}
\begin{tabular}{lcccc}
\toprule
\textbf{Benchmark} & \makecell{\textbf{d1}\\\textbf{2B}} & \makecell{\textbf{d1-Omni}\\\textbf{2B}} & \makecell{d1-omni\\600M} & \makecell{d1\\3B} \\
Total parameters & 1.92B & 2.17B & 0.6B & 3B \\
\midrule
AI2D & \underline{76.7} & 71.5 & 37.1 & \textbf{79.9} \\
BLINK & \textbf{66.2} & \underline{63.5} & 37.7 & 59.2 \\
CountQA & \textbf{51.4} & \underline{45.4} & 26.8 & 42.6 \\
CV-Bench & \textbf{86.1} & \underline{84.0} & 40.8 & 82.1 \\
ERQA & \textbf{45.8} & \underline{42.5} & 27.3 & 39.8 \\
HallusionBench & \textbf{72.1} & \underline{67.5} & 52.6 & 65.3 \\
MMBench & \textbf{87.9} & \underline{85.2} & 54.2 & 84.9 \\
MME & \textbf{85.4} & \underline{83.9} & 61.0 & 82.1 \\
MMMU-Pro & \textbf{26.4} & \underline{24.1} & 11.9 & 18.5 \\
MMRB2 & \textbf{54.2} & \underline{52.6} & 48.3 & 49.5 \\
MMStar & \textbf{67.5} & \underline{61.3} & 31.9 & 59.9 \\
MMVP & \textbf{82.7} & \underline{81.3} & 54.0 & 77.0 \\
NaturalBench & \textbf{81.5} & \underline{80.0} & 58.8 & 79.8 \\
POPE & \underline{88.7} & \textbf{89.9} & 82.7 & 88.6 \\
V* & \textbf{76.4} & \textbf{76.4} & 35.6 & \underline{73.8} \\
VisualPuzzles & \textbf{29.9} & 26.9 & 26.2 & \underline{29.5} \\
VisualWebBench & \textbf{96.2} & \underline{88.6} & 14.9 & 71.4 \\
VL-RewardBench & \textbf{69.3} & \underline{68.8} & 48.1 & 65.0 \\
\bottomrule
\end{tabular}

\caption{\textbf{Vision benchmarks of the d1 models.} Best per row in bold, second best underlined.}
\label{tab:d1_vision}
\end{table}

\section{Serving Throughput}
\label{app:gpu}

Tables~\ref{tab:gpu_text_full} and~\ref{tab:gpu_vl_full} list the output throughput values plotted in Figures~\ref{fig:gpu_text}a and~\ref{fig:gpu_vl}a (one NVIDIA B300, SGLang 0.5.22 with LFM3 support, BF16, mean of 3 runs).

\begin{table}[h]
\centering
\scriptsize
\setlength{\tabcolsep}{3.5pt}
\resizebox{\linewidth}{!}{\begin{tabular}{lrrrrrrrrrrr}
\toprule
\textbf{Model} & 1 & 2 & 4 & 8 & 16 & 32 & 64 & 128 & 256 & 512 & 1024 \\
\midrule
LFM3-1.7B & \textbf{520} & \textbf{965} & \textbf{1,946} & \textbf{3,769} & \textbf{6,909} & \textbf{10,760} & \textbf{19,450} & \textbf{26,600} & \textbf{33,320} & \textbf{38,550} & \textbf{41,710} \\
MiniCPM5-2B & 440 & 887 & 1,714 & 2,977 & 5,978 & 10,130 & 16,080 & 21,160 & 26,560 & 30,330 & 32,170 \\
Qwen3.5-4B & 406 & 723 & 1,339 & 2,410 & 4,086 & 6,296 & 8,830 & 11,020 & 12,780 & 13,770 & 14,160 \\
Qwen3.5-9B & 270 & 492 & 932 & 1,722 & 2,943 & 4,625 & 6,522 & 8,141 & 9,326 & 9,912 & 10,140 \\
Gemma 4 E4B & 236 & 445 & 864 & 1,625 & 2,917 & 4,576 & 7,746 & 10,250 & 12,820 & 14,660 & 16,050 \\
\bottomrule
\end{tabular}
}
\caption{\textbf{Output throughput (tokens/s) of \lfmtext{} and baselines versus number of concurrent requests} (1,024 input / 256 output tokens). Best per column in bold.}
\label{tab:gpu_text_full}
\end{table}

\begin{table}[h]
\centering
\scriptsize
\setlength{\tabcolsep}{3.5pt}
\resizebox{\linewidth}{!}{\begin{tabular}{lrrrrrrrrrrr}
\toprule
\textbf{Model} & 1 & 2 & 4 & 8 & 16 & 32 & 64 & 128 & 256 & 512 & 1024 \\
\midrule
LFM3-VL-2B & 396 & 703 & 1,343 & 2,452 & 4,019 & 6,111 & \textbf{8,438} & \textbf{10,040} & \textbf{11,230} & \textbf{12,300} & \textbf{12,710} \\
LFM2.5-VL-3B & 417 & 724 & 1,297 & 2,050 & 2,819 & 3,663 & 4,718 & 5,415 & 6,183 & 6,522 & 6,367 \\
MiniCPM-V 4.7 1B & \textbf{467} & 781 & 1,365 & 2,339 & 3,648 & 5,098 & 6,119 & 6,899 & 7,507 & 7,950 & 8,020 \\
Qwen3.5-2B & 449 & \textbf{792} & \textbf{1,502} & \textbf{2,587} & \textbf{4,162} & \textbf{6,153} & 7,730 & 9,624 & 10,720 & 11,320 & 11,720 \\
Gemma 4 E2B & 304 & 556 & 1,013 & 1,732 & 2,698 & 3,785 & 5,090 & 5,886 & 6,379 & 6,744 & 6,996 \\
\bottomrule
\end{tabular}
}
\caption{\textbf{Output throughput (tokens/s) of \lfmvl{} and baselines versus number of concurrent requests} (one $512\times512$ image, 1,024 input / 256 output tokens). Best per column in bold.}
\label{tab:gpu_vl_full}
\end{table}

\clearpage
\section{Omni versus Specialist Scores}
\label{app:omni_radar}

\begin{table}[h]
\centering
\small
\begin{tabular}{l l c c c}
\toprule
\textbf{Group} & \textbf{Score} & \textbf{Specialist model} & \textbf{Specialist} & \textbf{LFM3-Omni-2B} \\
\midrule
Text & IFEval & LFM3-1.7B & 96.7 & 82.1 \\
 & GSM8K & LFM3-1.7B & 93.9 & 78.5 \\
 & MMLU-Pro & LFM3-1.7B & 67.3 & 41.9 \\
 & BFCL V4 & LFM3-1.7B & 71.4 & 40.2 \\
 & RULER & LFM3-1.7B & 65.6 & 75.1 \\
\midrule
Vision & General & LFM3-VL-2B & 66.0 & 52.7 \\
 & Perception & LFM3-VL-2B & 75.6 & 65.2 \\
 & Documents & LFM3-VL-2B & 83.9 & 69.6 \\
 & Math \& reasoning & LFM3-VL-2B & 68.8 & 37.6 \\
 & Grounding & LFM3-VL-2B & 77.3 & 64.0 \\
 & Embodied & LFM3-VL-2B & 64.4 & 52.8 \\
 & GUI & LFM3-VL-2B & 83.1 & 69.3 \\
 & Video & LFM3-VL-2B & 61.2 & 54.0 \\
 & Multilingual & LFM3-VL-2B & 84.4 & 73.0 \\
\midrule
Audio & English ASR & LFM3-Audio-2B & 93.8 & 93.6 \\
 & Multilingual ASR & LFM3-Audio-2B & 94.0 & 93.3 \\
 & TTS quality & LFM3-Audio-2B & 76.6 & 76.0 \\
 & VoiceBench & LFM3-Audio-2B & 73.1 & 64.7 \\
 & MMAR & LFM3-Audio-2B & 50.6 & 51.4 \\
 & Spoken tool calling & LFM3-Audio-2B & 58.5 & 52.2 \\
\midrule
Omni & Image \& Audio Understanding & -- & -- & 46.3 \\
 & Video \& Audio Understanding & -- & -- & 54.7 \\
 & Spoken VQA & -- & -- & 58.9 \\
 & Spoken Embodied & -- & -- & 67.4 \\
\bottomrule
\end{tabular}

\caption{\textbf{Normalized scores underlying Figure~\ref{fig:omni_radar}.} The vision rows match Table~\ref{tab:vl}. In the audio rows, speech
recognition is 100 minus the word error rate and TTS quality is 20 times the UTMOSv2 score, and all audio scores come from Tables~\ref{tab:audio} and~\ref{tab:omni-audio-eval}. The LFM3-1.7B scores for IFEval, BFCL V4, and RULER are those of Table~\ref{tab:text}. GSM8K and MMLU-Pro are not in Table~\ref{tab:text} and are evaluated with the same setup (Section~\ref{subsec:text_eval}), with MMLU-Pro averaged over four runs. LFM3-1.7B is tested on RULER at 128K tokens, as in Table~\ref{tab:text}, and LFM3-Omni-2B at its full 32K context. LFM3-Omni-2B answers MMLU-Pro with at most 4,096 output tokens.}
\label{tab:omni_radar}
\end{table}

\section{LiquidCodec Architecture Details and Reconstruction Results}
\label{app:codec}

\begin{table}[t]
\centering
\small
\begin{tabular}{l l}
\toprule
\textbf{Property} & \textbf{Value} \\
\midrule
Parameters & $\approx$74M \\
Sample rate & 24\,kHz \\
Analysis / synthesis & STFT / iSTFT, window 1280, hop 320 (75\,Hz), 641 bins \\
Codec frame & 6 STFT frames = 1920 samples = 80\,ms (12.5\,Hz) \\
Encoder / decoder & 8 LFM3 blocks each (5 conv, 3 attention), width 512 \\
Encoder & causal \\
Decoder input upsampling & $6\times$ nearest-neighbor repetition, 12.5\,Hz $\rightarrow$ 75\,Hz \\
 & each latent embedding is repeated over 6 frames before the LFM3 blocks \\
Decoder attention window & 30 STFT frames (400\,ms), causal \\
Quantizer & grouped FSQ, 12 groups $\times$ 4 dims, levels $(8,7,6,6)$ \\
Codebooks $\times$ codes & $12 \times 2{,}016$ \\
Bitrate & $\approx 1.65$\,kbps \\
\bottomrule
\end{tabular}
\caption{\textbf{LiquidCodec configuration.}}
\label{tab:codec}
\end{table}

Table~\ref{tab:codec} summarizes LiquidCodec's architecture and signal-processing configuration. Table~\ref{tab:codec_recon} lists the reconstruction results summarized in Section~\ref{subsec:codec}. All codecs reconstruct the same test utterances, and Mimi uses 12 of its 32 codebooks.

\begin{table}[t]
\centering
\scriptsize
\setlength{\tabcolsep}{4pt}
\begin{tabular}{l l c c c c c c}
\toprule
\textbf{Test set} & \textbf{Codec} & \textbf{SQMOS} $\uparrow$ & \textbf{PESQ (WB)} $\uparrow$ & \textbf{Mel dist.} $\downarrow$ & \textbf{SECS (ECAPA2)} $\uparrow$ & \textbf{ViSQOL} $\uparrow$ & \textbf{CER (\%)} $\downarrow$ \\
\midrule
LibriSpeech test-clean (English) & \textbf{LiquidCodec BF16} & 4.442 & \underline{2.640} & \textbf{0.120} & \underline{0.785} & \textbf{4.319} & 0.89 \\
 & \textbf{LiquidCodec Q4\_0} & \underline{4.445} & 2.577 & \underline{0.121} & 0.781 & \underline{4.292} & 0.89 \\
 & X-Codec 2 & 4.436 & 2.434 & 0.123 & 0.754 & 4.119 & 0.88 \\
 & NanoCodec & \textbf{4.486} & \textbf{2.942} & 0.122 & \textbf{0.836} & 4.219 & \textbf{0.76} \\
 & Mimi (12 codebooks) & 4.364 & 2.615 & 0.160 & 0.714 & 4.031 & \underline{0.87} \\
\midrule
Seed-TTS (English) & \textbf{LiquidCodec BF16} & \underline{4.463} & 2.326 & \textbf{0.130} & \underline{0.751} & \textbf{4.369} & \underline{0.86} \\
 & \textbf{LiquidCodec Q4\_0} & 4.460 & 2.271 & \underline{0.131} & 0.744 & \underline{4.341} & \underline{0.86} \\
 & X-Codec 2 & 4.436 & 2.099 & 0.140 & 0.745 & 4.105 & \underline{0.86} \\
 & NanoCodec & \textbf{4.467} & \textbf{2.599} & 0.136 & \textbf{0.799} & 4.304 & \textbf{0.73} \\
 & Mimi (12 codebooks) & 4.347 & \underline{2.396} & 0.163 & 0.722 & 4.124 & 1.01 \\
\midrule
Seed-TTS (Mandarin) & \textbf{LiquidCodec BF16} & \textbf{4.407} & \underline{2.429} & \textbf{0.118} & 0.776 & \textbf{4.313} & \underline{6.93} \\
 & \textbf{LiquidCodec Q4\_0} & \underline{4.393} & 2.375 & \underline{0.119} & 0.768 & \underline{4.285} & 7.04 \\
 & X-Codec 2 & 4.387 & 2.237 & 0.126 & \textbf{0.823} & 4.064 & 7.30 \\
 & NanoCodec & \textbf{4.407} & \textbf{2.606} & 0.122 & \underline{0.811} & 4.189 & \textbf{6.41} \\
 & Mimi (12 codebooks) & 4.198 & 2.401 & 0.152 & 0.702 & 3.992 & 7.59 \\
\midrule
FLEURS (German) & \textbf{LiquidCodec BF16} & \underline{4.237} & \underline{2.434} & \textbf{0.120} & 0.807 & \textbf{4.207} & \textbf{3.65} \\
 & \textbf{LiquidCodec Q4\_0} & 4.224 & 2.391 & \underline{0.121} & \underline{0.818} & \underline{4.162} & \underline{3.67} \\
 & X-Codec 2 & \textbf{4.256} & 2.085 & 0.125 & 0.661 & 3.942 & 4.39 \\
 & NanoCodec & 4.202 & \textbf{2.597} & 0.129 & \textbf{0.822} & 4.009 & 3.74 \\
 & Mimi (12 codebooks) & 4.087 & 2.393 & 0.170 & 0.698 & 3.627 & 5.36 \\
\midrule
FLEURS (French) & \textbf{LiquidCodec BF16} & 4.301 & \underline{2.315} & \textbf{0.127} & \textbf{0.825} & \textbf{4.242} & \underline{5.27} \\
 & \textbf{LiquidCodec Q4\_0} & 4.302 & 2.262 & \underline{0.128} & 0.820 & \underline{4.212} & \underline{5.27} \\
 & X-Codec 2 & \textbf{4.317} & 2.019 & 0.134 & 0.606 & 3.914 & 6.84 \\
 & NanoCodec & \underline{4.305} & \textbf{2.500} & 0.137 & \underline{0.824} & 4.072 & \textbf{5.06} \\
 & Mimi (12 codebooks) & 3.876 & 2.207 & 0.192 & 0.710 & 3.758 & 15.95 \\
\midrule
FLEURS (Mandarin) & \textbf{LiquidCodec BF16} & \textbf{4.343} & \underline{2.479} & \textbf{0.121} & \underline{0.794} & \textbf{4.273} & 7.60 \\
 & \textbf{LiquidCodec Q4\_0} & \underline{4.339} & 2.436 & \underline{0.123} & 0.782 & \underline{4.249} & \underline{7.56} \\
 & X-Codec 2 & 4.335 & 2.307 & 0.127 & 0.559 & 4.047 & 8.24 \\
 & NanoCodec & 4.334 & \textbf{2.679} & 0.133 & \textbf{0.845} & 4.164 & \textbf{6.68} \\
 & Mimi (12 codebooks) & 3.916 & 2.179 & 0.191 & 0.616 & 3.837 & 9.51 \\
\midrule
FLEURS (Japanese) & \textbf{LiquidCodec BF16} & 4.347 & \underline{2.233} & \textbf{0.122} & \textbf{0.766} & \textbf{4.162} & \underline{6.80} \\
 & \textbf{LiquidCodec Q4\_0} & 4.327 & 2.188 & \underline{0.123} & \underline{0.756} & \underline{4.120} & 6.83 \\
 & X-Codec 2 & \underline{4.354} & 2.045 & 0.130 & 0.497 & 3.805 & 7.02 \\
 & NanoCodec & \textbf{4.378} & \textbf{2.415} & 0.129 & 0.695 & 4.089 & \textbf{6.02} \\
 & Mimi (12 codebooks) & 4.332 & 2.232 & 0.166 & 0.658 & 3.982 & 12.13 \\
\midrule
FLEURS (Korean) & \textbf{LiquidCodec BF16} & \textbf{4.217} & \textbf{2.637} & \textbf{0.117} & \textbf{0.803} & \textbf{4.176} & 4.45 \\
 & \textbf{LiquidCodec Q4\_0} & \underline{4.214} & \underline{2.599} & \underline{0.118} & \underline{0.800} & \underline{4.146} & \underline{4.30} \\
 & X-Codec 2 & \underline{4.214} & 2.299 & 0.128 & 0.591 & 3.870 & 5.08 \\
 & NanoCodec & 4.212 & 2.589 & 0.137 & 0.769 & 4.018 & \textbf{3.41} \\
 & Mimi (12 codebooks) & 3.843 & 2.165 & 0.178 & 0.543 & 3.530 & 9.37 \\
\bottomrule
\end{tabular}
\caption{\textbf{Codec reconstruction quality.} Bold and underlined scores indicate the best and second-best distinct values per test set and metric, including ties at the reported precision.}
\label{tab:codec_recon}
\end{table}

\section{Embodied Agents: Training and Evaluation Details}
\label{app:embodied}

This appendix gives the formal definitions, training data, and evaluation details of the three embodied models (Section~\ref{sec:embodied}).

\paragraph{Training.} The VLO is trained with next-token cross-entropy on its assistant turns and the VLN model on its five output tokens, with prompts and observations masked. The VLO adapter leaves the vision encoder frozen and is trained with AdamW. The VLN and VLA models use learning-rate warmup and cosine decay. GPU-hours are aggregate device-hours of the training runs behind each reported checkpoint.

\subsection{Orchestration}
\label{app:embodied_orch}

\paragraph{Policy and skill monitor.} At turn $k$, the VLO receives the instruction $x$, the interaction history, and the observation $o_k=(I_k,s_k)$, made of the camera image $I_k$ and the proprioceptive state $s_k$, and emits a thought followed by one tool call or a final message $a_k$:
\begin{equation}
a_k \sim \pi_\theta\big(\cdot \mid x,\ \{(o_j,a_j,r_j)\}_{j<k},\ o_k\big),
\label{eq:embodied_orch_policy}
\end{equation}
where $\pi_\theta$ is the VLO and $r_j$ the JSON result of call $a_j$. The skill monitor $p_\phi$ cancels a running skill at time $t$ when
\begin{equation}
c_t = \mathbb{1}\big[\,p_\phi(\textsf{yes}\mid q_{\text{stop}},\ \sigma_t,\ I_{t_0},\ I_{t-\Delta},\ I_t)\ \ge\ \tau\ \wedge\ \hat y_t \neq \textsf{as planned}\,\big]
\label{eq:embodied_orch_stop}
\end{equation}
equals one. Here $\sigma_t$ is the state record, $I_{t_0}$, $I_{t-\Delta}$, and $I_t$ are the frames at skill start, $\Delta=0.5$\,s ago, and now, $q_{\text{stop}}$ is the question whether to stop, and $\hat y_t$ is the outcome the monitor rates most likely among \textsf{as planned}, \textsf{dropped}, \textsf{target moved}, and \textsf{contact}, read from the same forward pass. The held-out evaluation uses $\tau=0.8$.

\paragraph{Data and training.} The 40,247 training samples come from 18,300 robot episodes and 9,000 auxiliary samples. A scripted teacher with privileged simulator state on a Franka arm in Isaac Sim~\citep{nvidia2026isaacsim} provides 7,900 episodes (about 20,000 samples after repetition), including recovery from injected disturbances. Upsampling their 256-pixel renders to 512 pixels raised closed-loop success from 166 to 196 of 300 episodes in a matched comparison. The rest of the data comes from about 10,500 MuJoCo trajectories on Panda and UR5e arms and about 9,000 tool-use, embodied-reasoning, and pointing samples, including When2Call~\citep{ross2025when2call}, RoboPoint~\citep{yuan2024robopoint}, and PixMo-Points~\citep{deitke2024molmo}. We train a rank-32 LoRA adapter~\citep{hu2022lora} on the language model for one epoch (6.2 GPU-hours on one MI325X), and the monitor as a rank-64 LoRA on d1-2B (0.2 GPU-hours) on 43,700 rows from 295 teacher episodes, labeled from simulator events.

\paragraph{Evaluation.} The ten task families each have 30 seeds that never occur in training, with one rollout per seed. An episode succeeds when task-specific checks on the final scene pass, for example the target in the tray and nothing else moved. Infeasible and ambiguous requests succeed when nothing is moved and the final message is accurate. The scripted teacher and the VLO run on the same seeds, and the UR10e evaluation repeats them with that arm. Monitor training, development, and held-out episodes use disjoint seeds, and the disturbances are applied in simulation while a skill runs. The embodied-reasoning comparison averages CV-Bench, EmbSpatial-Bench, ERQA, MindCube, Point-Bench, RefSpatial-Bench, RoboSpatial-Home, SAT, and Where2Place (Appendix~\ref{app:benchrefs}), and the general comparison averages 256-example subsets of 18 vision-language benchmarks from Section~\ref{sec:vision}, both against the checkpoint the adapter starts from.

\subsection{Navigation}
\label{app:embodied_nav}

\paragraph{Trajectory decoding.} The residual codes $c_1,c_2,c_3$ decode to a trajectory of ten waypoints,
\begin{equation}
\hat{\boldsymbol\delta} \;=\; \mathbf W^{-1}\sum_{\ell=1}^{3}\mathbf C_\ell[c_\ell],
\qquad
\mathbf p_k \;=\; \mathbf p_{k-1}\oplus\hat{\boldsymbol\delta}_k,\quad k=1,\dots,10,\quad \mathbf p_0=\mathbf 0,
\label{eq:embodied_nav}
\end{equation}
where $\mathbf C_\ell\in\mathbb R^{256\times30}$ is the level-$\ell$ codebook and $\hat{\boldsymbol\delta}$ stacks ten relative poses $\hat{\boldsymbol\delta}_k=(\Delta x_k,\Delta y_k,\Delta\theta_k)$ in meters and radians, each in the frame of the previous waypoint, so that $\oplus$ is SE(2) composition. The diagonal weights $\mathbf W$ are chosen so that squared distance in the weighted space approximates the error in waypoint position and heading, and the codebooks are fit in that space by residual $k$-means on expert trajectories.

\paragraph{Data and training.} The training set has 2.8M decisions from 74,600 simulated episodes in scanned and synthetic indoor scenes, none of which appear in the evaluation splits, with route-following, object-goal, and point-goal instructions and randomized robot geometry, plus general vision-language data with 22\% of the sampling weight. Labels come from a clearance-aware expert planner, which in a matched comparison improved RxR success by 11.5 points over shortest-path labels and left R2R unchanged. We fine-tune all parameters with Muon~\citep{jordan2024muon} for 4,000 steps (72 GPU-hours on eight MI325X GPUs).

\paragraph{Evaluation.} Episodes run in habitat-sim in our own harness, whose metrics match the VLN-CE implementations. The 1,000 episodes per split are sampled with seed 0 from R2R-CE val-unseen and RxR-CE English val-unseen, and every model sees the same episodes. The camera renders $480\times270$ RGB with a $120^\circ$ horizontal field of view, and each 0.1\,s step moves the agent at most 0.25\,m and turns it at most $30^\circ$. The simulator waits for each query, and an episode that exhausts its 500-step budget counts as a failure. LightNav-0 runs from its released weights and code (commit \texttt{3015508}). Under its own protocol, with wall sliding and its runner's default stop at the end of the budget, our harness gives 66.3\% on the full R2R split and 73.4\% on the same 1,000 RxR episodes, close to its reported 68.5\% and 73.6\%. The Orin timing is end to end on a Jetson AGX Orin with TensorRT in FP16, for a query with the maximum of 14 frames.

\subsection{Manipulation}
\label{app:embodied_manip}

\paragraph{Action head and loss.} With $K=8$ action queries and $D=32$ padded action dimensions, the training loss and the raw outputs of the head are
\begin{equation}
\mathcal L=\frac{\sum_{b,t,d} m_{btd}\big[(1-g_{bd})\,\lvert z_{btd}-a_{btd}\rvert+g_{bd}\,\mathrm{BCE}\big(\sigma(z_{btd}),a_{btd}\big)\big]}{\sum_{b,t,d} m_{btd}},
\qquad
\mathbf z_{bt}=W^{\text{out}}_{e_b}\,\mathrm{LN}_{e_b}\big(f_\phi(\mathbf h_{b,q_t})\big),
\label{eq:embodied_manip}
\end{equation}
where $b=1,\dots,B$, $t=1,\dots,K$, and $d=1,\dots,D$ index samples, chunk steps, and action dimensions, $a_{btd}$ is the normalized target, $e_b$ the embodiment of sample $b$, $m_{btd}$ masks padded dimensions and steps past the episode end, and $g_{bd}$ marks gripper dimensions (targets in $\{0,1\}$, logits $z_{btd}$). $\mathbf h_{b,q_t}$ is the hidden state at query $t$, $f_\phi$ the shared MLP, and $\mathrm{LN}_e$, $W^{\text{out}}_e$ the output layer of embodiment $e$.

\paragraph{Data and training.} One checkpoint is trained on demonstrations from 15 embodiment configurations: single arms, a mobile manipulator, bimanual platforms, handheld grippers, and two humanoids (Fourier GR1 in simulation, Unitree G1 real and simulated). The data spans about 436,000 episodes and 2,400 hours, 47\% simulated by sample share, from sources including LIBERO~\citep{liu2023libero}, BridgeData~V2~\citep{walke2023bridgedata}, DROID~\citep{khazatsky2024droid}, RT-1~\citep{brohan2022rt1}, GR00T simulation data~\citep{nvidia2025gr00tn1}, and RoboTwin~2.0~\citep{chen2025robotwin2}. All weights are trained with AdamW for 92,000 updates at batch 512 (about 170 GPU-hours on eight MI325X GPUs).

\paragraph{Evaluation.} LIBERO uses the 10 tasks of each suite with its 50 fixed initial states, agent-view and wrist images, and proprioception. RoboCasa-GR1 uses 24 tabletop tasks with 50 episodes each and an ego view. In both, the simulator waits for every query. The Orin timing uses the same device and runtime with the evaluated checkpoint and a LIBERO input at batch size 1. GR00T N1.7's LIBERO results are computed from the success counts in its repository (195, 197, 195, and 189 of 200 episodes), whose stated percentages differ slightly. StarVLA-$\alpha$ 2B is the generalist variant of its model-size ablation, trained jointly on LIBERO, SimplerEnv, RoboTwin~2.0, and RoboCasa-GR1.

\section{Benchmark References}
\label{app:benchrefs}

This appendix lists the source of every benchmark used in this report, grouped by the section in which it appears.

\paragraph{Text model (Table~\ref{tab:text}).} LiveClaw (LiveClawBench)~\citep{li2026liveclawbench}, Claw-Eval~\citep{claweval2026}, BrowseComp-Plus~\citep{chen2025browsecompplus}, WebArena-Verified, an audited release of all WebArena tasks~\citep{zhou2024webarena, servicenow2026webarenaverified}, EnterpriseOps-Gym~\citep{malay2026enterpriseops}, AutomationBench~\citep{shepard2026automationbench}, BFCL V4~\citep{patil2025bfcl}, ToolSandbox~\citep{lu2024toolsandbox}, MCP-Atlas~\citep{bandi2026mcpatlas}, $\tau^3$-bench~\citep{yao2024taubench, barres2025tau2, shi2026tauknowledge}, SWE-bench Verified~\citep{jimenez2024swebench}, SWE-bench Multilingual~\citep{swebenchmultilingual2025}, Terminal-Bench 2.1~\citep{terminalbench2026}, LiveCodeBench~\citep{jain2024livecodebench}, LiveCodeBench Pro~\citep{zheng2025lcbpro}, SciCode~\citep{tian2024scicode}, IFEval~\citep{zhou2023ifeval}, IFBench~\citep{pyatkin2025ifbench}, IFStruct~\citep{liquid2026ifstruct}, Multi-IF~\citep{he2024multiif}, GPQA~\citep{rein2024gpqa}, Humanity's Last Exam~\citep{phan2025hle}, AA-Omniscience~\citep{jackson2025aaomniscience}, AA-LCR~\citep{aa2025lcr}, and RULER~\citep{hsieh2024ruler}. The post-training analyses (Table~\ref{tab:mopd-teachers} and Figure~\ref{fig:posttrain_progress}) also use GSM8K~\citep{cobbe2021gsm8k}, GSM-Plus~\citep{li2024gsmplus}, MATH-500~\citep{lightman2023letsverify}, MATH Level~5~\citep{hendrycks2021math}, AIME and HMMT problems as evaluated by MathArena~\citep{dekoninck2026matharena}, OJBench~\citep{wang2025ojbench}, PinchBench~\citep{kilo2026pinchbench}, GDPval~\citep{patwardhan2026gdpval}, and MMLU-Pro~\citep{wang2024mmlupro}.

\paragraph{Vision-language model (Tables~\ref{tab:vl}, \ref{tab:vl_full_a}, and~\ref{tab:vl_full_b}).} General and perception: MME~\citep{fu2023mme}, MMStar~\citep{chen2024mmstar}, SimpleVQA~\citep{cheng2025simplevqa}, SEED-Bench~\citep{li2024seedbench}, MMBench~\citep{liu2024mmbench}, MMMU~\citep{yue2024mmmu}, MMMU-Pro~\citep{yue2025mmmupro}, MM-Vet~\citep{yu2024mmvet}, MM-IFEval~\citep{ding2025mmifengine}, MuirBench~\citep{wang2025muirbench}, BLINK~\citep{fu2024blink}, CountBenchQA (based on CountBench~\citep{paiss2023countbench}), HallusionBench~\citep{guan2024hallusionbench}, POPE~\citep{li2023pope}, PerceptionBench~\citep{lin2026perceptionbench}, HR-Bench~\citep{wang2025hrbench}, ZoomBench~\citep{wei2026zooming}, V*Bench~\citep{wu2024vstar}, RealWorldQA~\citep{xai2024realworldqa}, and CV-Bench~\citep{tong2024cambrian}. Documents and OCR: DocVQA~\citep{mathew2021docvqa}, TextVQA~\citep{singh2019textvqa}, OCRBench~\citep{liu2024ocrbench}, OCRBench v2~\citep{fu2024ocrbenchv2}, ChartQA~\citep{masry2022chartqa}, InfographicVQA~\citep{mathew2022infographicvqa}, and CharXiv~\citep{wang2024charxiv}. Mathematics: LogicVista~\citep{xiao2024logicvista}, MATH-Vision~\citep{wang2024mathvision}, MathVista~\citep{lu2024mathvista}, We-Math~\citep{qiao2025wemath}, and DynaMath~\citep{zou2025dynamath}. Grounding and embodied reasoning: RefCOCO~\citep{kazemzadeh2014referitgame, yu2016refcoco}, RefCOCO-M~\citep{moondream2025refcocom}, Point-Bench~\citep{cheng2025pointarena}, RefSpatial-Bench~\citep{zhou2025roborefer}, EmbSpatial-Bench~\citep{du2024embspatial}, ERQA~\citep{team2025geminirobotics}, MindCube~\citep{yin2025mindcube}, SAT~\citep{ray2024sat}, RoboSpatial-Home~\citep{song2025robospatial}, Where2Place~\citep{yuan2024robopoint}, OpenEQA~\citep{majumdar2024openeqa}, and VSI-Bench~\citep{yang2025thinking}. GUI: ScreenSpot-Pro~\citep{li2025screenspotpro} and ScreenSpot-v2~\citep{wu2025osatlas}, which extends ScreenSpot~\citep{cheng2024seeclick}. Video: MVBench~\citep{li2024mvbench}, ActivityNet-QA~\citep{yu2019activitynetqa}, LVBench~\citep{wang2024lvbench}, MLVU~\citep{zhou2025mlvu}, MMVU~\citep{zhao2025mmvu}, MotionBench~\citep{hong2025motionbench}, Video-MME~\citep{fu2025videomme}, and Video-MMMU~\citep{hu2025videommmu}. Multilingual: MMMB and Multilingual MMBench~\citep{sun2025parrot}. Agentic: MM-ToolSandbox (partial)~\citep{ma2026mmtoolsandbox}.

\paragraph{Audio and speech (Tables~\ref{tab:audio}, \ref{tab:codec_tts}, and~\ref{tab:codec_recon}).} Open ASR Leaderboard~\citep{open-asr-leaderboard}, FLEURS~\citep{conneau2023fleurs}, Seed-TTS-eval~\citep{anastassiou2024seedtts}, UTMOSv2~\citep{baba2024utmosv2}, VoiceBench~\citep{chen2024voicebench}, MMAR~\citep{ma2025mmar}, MMAU~\citep{sakshi2025mmau}, MMAU-Pro~\citep{kumar2026mmaupro}, MMSU~\citep{wang2026mmsu}, URGENT 2024~\citep{zhang2024urgent}, and LibriSpeech~\citep{panayotov2015librispeech}. The codec evaluation uses SQMOS~\citep{kumar2023torchaudio}, wideband PESQ~\citep{rix2001pesq}, ViSQOL~\citep{hines2015visqol}, and ECAPA2 speaker similarity~\citep{casanova2022yourtts, thienpondt2024ecapa2}.

\paragraph{Omni-modal model (Tables~\ref{tab:omni-crossmodal-eval}--\ref{tab:omni-audio-eval}).} Daily-Omni~\citep{zhou2025dailyomni}, WorldSense~\citep{hong2025worldsense}, AV-SpeakerBench~\citep{nguyen2025avspeakerbench}, and OmniBench~\citep{li2024omnibench}. The vision and audio benchmarks are listed above.

\paragraph{Decision models (Tables~\ref{tab:d1}, \ref{tab:d1_audio}, and~\ref{tab:d1_vision}).} Decision Index~\citep{decisionindex2026}, DecisionBench (Hanno Labs)~\citep{hannolabs2026decisionbench}, Decision Bench (decisionbench.ai)~\citep{decisionbenchai2026}, Fast Decisions~\citep{fastino2026fastdecisions}, JevBench~\citep{standhartinger2026jevbench}, ImajevBench~\citep{imajevbench2026}, WorkflowEvals~\citep{workflowevals2026}, and Typed Decisions~\citep{typeddecisions2026}. Vision decisions additionally use AI2D~\citep{kembhavi2016ai2d}, CountQA~\citep{tamarapalli2025countqa}, MMRB2~\citep{hu2025mmrb2}, MMVP~\citep{tong2024mmvp}, NaturalBench~\citep{li2024naturalbench}, VisualPuzzles~\citep{song2025visualpuzzles}, VisualWebBench~\citep{liu2024visualwebbench}, and VL-RewardBench~\citep{li2025vlrewardbench}. Spoken decisions use SLURP~\citep{bastianelli2020slurp}, Speech-MASSIVE~\citep{lee2024speechmassive}, FLEURS~\citep{conneau2023fleurs}, ESC-50~\citep{piczak2015esc}, and Belebele~\citep{bandarkar2024belebele}.

\end{document}